\documentclass[10pt,twocolumn,letterpaper]{article}
\pdfoutput=1
\ifdefined\pdfsuppressptexinfo\pdfsuppressptexinfo=-1\fi

\usepackage[pagenumbers]{cvpr}

\makeatletter
\patchcmd{\@maketitle}{\vskip .375in}{\kern-\dimexpr\topsep+\partopsep\relax}{}{\PackageError{arxiv}{The space above the title was not removed}{}}
\makeatother

\usepackage{cuted} %

\usepackage{currfile} %

\usepackage{caption} %

\newif\ifpending
\pendingtrue

\usepackage{microtype}

\usepackage{booktabs}
\usepackage{multirow}
\usepackage{amsmath}
\usepackage{amssymb}
\usepackage{xspace}
\newcommand{\pp}{\,pp\xspace}
\newcommand{\piz}{$\pi_0$\xspace}
\newcommand{\pizf}{$\pi_{0.5}$\xspace}
\newcommand{\oft}{OpenVLA-OFT\xspace}
\newcommand{\groot}{GR00T~N1.7\xspace}
\newcommand{\grootsix}{GR00T~N1.6\xspace}
\newcommand{\cosmos}{Cosmos Policy\xspace}
\newcommand{\rynn}{RynnVLA-002\xspace}
\newcommand{\ci}[2]{\,[$#1$,\,$#2$]}

\definecolor{cvprblue}{rgb}{0.21,0.49,0.74}
\usepackage[breaklinks,colorlinks,allcolors=cvprblue]{hyperref}
\hypersetup{
  pdftitle={Not Where You Think: Which Steps Matter to Robot Policies},
  pdfauthor={Haoyun Yang, Ziheng Huang, Ruixi Zhou, Junhao Wu, Xueyang Zhou, Yi Ding, Yongchao Chen}
}

\usepackage{fontawesome5}
\definecolor{linkpage}{HTML}{2B4C7E}
\definecolor{linkcode}{HTML}{1F2328}
\definecolor{linkrule}{HTML}{CFD4DA}
\newcommand{\pageurl}{https://not-where-you-think.github.io/}
\newcommand{\codeurl}{https://github.com/FlowerNeverFade/Not-Where-You-Think}
\newcommand{\paperlink}[4]{\href{#1}{\textcolor{#2}{#3\hspace{0.38em}\textsf{\textbf{#4}}}}}
\newcommand{\paperlinksep}{\hspace{0.95em}{\color{linkrule}\rule[-0.32ex]{0.6pt}{2.3ex}}\hspace{0.95em}}

\title{Not Where You Think: Which Steps Matter to Robot Policies}

\author{%
Haoyun Yang$^{1,2}$\quad
Ziheng Huang$^{1,3}$\quad
Ruixi Zhou$^{1}$\quad
Junhao Wu$^{1,4}$\\
Xueyang Zhou$^{1,5}$\quad
Yi Ding$^{1}$\quad
Yongchao Chen$^{1}$\thanks{Corresponding author.}\\[4pt]
$^{1}$Tsinghua University\quad
$^{2}$Chongqing University\quad
$^{3}$Zhejiang University\\
$^{4}$Dalian University of Technology\quad
$^{5}$Huazhong University of Science and Technology\\[2pt]
{\tt\small 20241536@stu.cqu.edu.cn\quad chenyongchao@mail.tsinghua.edu.cn}\\[6pt]
{\normalsize\paperlink{\pageurl}{linkpage}{\faGlobe}{Project Page}\paperlinksep\paperlink{\codeurl}{linkcode}{\faGithub}{GitHub}}
}

\begin{document}
\maketitle
\begin{strip}
\centering
\includegraphics[width=\linewidth]{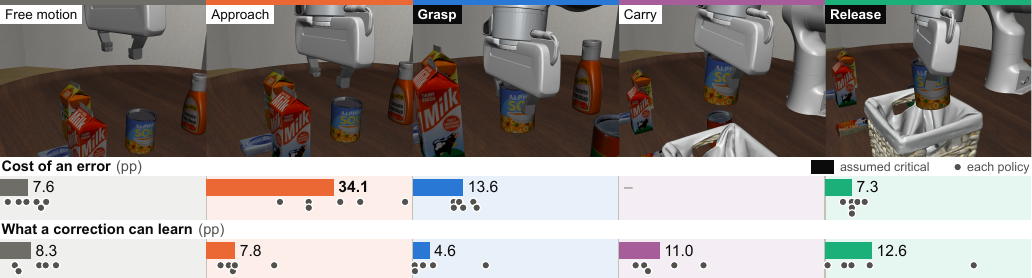}
\captionsetup{hypcap=false}
\captionof{figure}{\textbf{Assumed vs.\ measured.}
Five phases of one LIBERO-Long episode (\oft).
Upper bars: success lost when the hand is pushed by about 4\,cm at each phase (4 VLAs and 2 WAMs $\times$ 10 tasks; --: no pushes were made while carrying).
Lower bars: failures rescued by a residual trained with RL to act only in one 0.8\,s window, beyond those an untrained residual rescues (first object, 5 policies $\times$ 3 tasks).}
\captionsetup{hypcap=true}
\label{fig:teaser}
\end{strip}

\begin{abstract}
A common assumption in robot learning is that the steps that matter are the contact events, such as grasping an object and releasing it.
We test it for closed-loop vision-language-action models and world action models with two measures at each phase of an episode.
\emph{Breaking} measures what an error costs: two branches from the same saved simulator state differ only by a brief horizontal push of the hand.
\emph{Fixing} measures what a correction can recover: a residual policy trained with reinforcement learning may act only inside one short window.
The assumption does not hold.
A push costs the most during the approach before contact, not at the grasp: 7.4 to 34.1 percentage points of success against 4.4 to 13.6 across eight task suites from four benchmarks, significantly more on six.
Corrections are hardest to learn at the grasp.
We find the cause of this reversal in the closed loop.
After a push the hand recovers at most 3.9\% of the offset per control step, and the gripper closes once the hand looks close to the object, without waiting for alignment.
An offset made just before the grasp is thus still there when the gripper closes; an earlier one has time to shrink.
A model built from these measured parts predicts how often an approach push fails: what an error costs depends on how much of it is left when the gripper closes, not on the contact event itself.
\end{abstract}

\section{Introduction}
\label{sec:intro}

People organize manipulation around contact events: they look at each point of contact before the hand arrives and check each contact by touch~\cite{flanagan,johansson2001,johansson2009,flanagan2006}.
Robot learning builds on the same events.
Keyframe methods predict the gripper pose only at key steps such as the pre-grasp, grasp and place poses and leave the motion in between to a planner~\cite{rvt,arm,peract,c2farm}.
Coarse-to-fine imitation replays a demonstration only from the pose where interaction with the object begins~\cite{johns}, and stage-wise RL rewards progress through grasps and placements~\cite{stare}.

Behind these designs lies a common but rarely stated assumption: the steps that matter to a robot policy are the contact events.
Vision-language-action models (VLAs)~\cite{rt2,openvla,pi0,gr00t} and world action models (WAMs), which also learn to predict future observations~\cite{dreamzero,cosmospolicy}, weigh every step equally in their training loss and run in closed loop.
Whether the assumption holds for them has not been tested.

We test it with two measures (\cref{fig:method}).
\emph{Breaking} asks how much an error at a step costs.
From a saved simulator state we run two branches that share the policy's random draws and differ only by a brief horizontal push of the hand; the difference in their success is the cost of a push at that phase.
\emph{Fixing} asks how much a correction at a step can recover.
We freeze the policy, train with reinforcement learning a small residual that may change the actions only inside one 0.8\,s window, and count the failures it rescues beyond those an untrained residual rescues.

We apply both measures to four VLAs and two WAMs on LIBERO-Long~\cite{libero}, with phases labeled from simulator state.
The assumption does not hold (\cref{fig:teaser}).
A push that moves the hand by about 4\,cm costs 34.1 percentage points (pp) of success during the approach, 0.5--1.25\,s before the gripper closes, against 13.6\pp at the closure.
A correction trained at the grasp learns to rescue 10.3\pp fewer failures than one trained in free motion.
Across eight task suites from four benchmarks, the approach costs significantly more than the grasp on six (\cref{tab:env}).

Why do the contact events matter less to these policies than to people?
Because their closed loop is too slow to undo an error made just before the gripper closes.
On LIBERO-Long, the policies command a correction after a push, but the hand recovers at most 3.9\% of the offset per control step.
Most of the offset therefore remains when the gripper closes, and the gripper closes once the hand looks close to the object, off target.
A closed-loop model built from these measured parts predicts, for the VLAs, how much of the offset is left at the closure and how often an approach push leads to failure.

Our contributions are threefold.
(i)~We test the assumption that the steps that matter to a robot policy are the contact events, and show for VLAs and WAMs that it does not hold.
(ii)~We introduce two controlled measures, breaking and fixing, of what an error at a step costs and what a correction there can recover, for any closed-loop policy that can be run from a saved simulator state.
(iii)~We explain why the approach is the fragile phase: the correction is too slow before the closure, and the closure does not wait for alignment.

\section{Related work}
\label{sec:related}

\paragraph{Key steps in manipulation.}
Keyframe and next-best-pose methods predict the gripper pose only at a few key steps and plan the motion in between~\cite{arm,c2farm,peract,rvt}, waypoint extraction compresses demonstrations to the poses a policy must reach~\cite{awe}, and keyframe-focused imitation up-weights the frames where the expert's action changes~\cite{keyframe}.
Other work asks which demonstrations help a policy~\cite{belkhale,cupid}, speeds up low-precision segments more than precise ones~\cite{demospeedup}, or rewards each semantic stage separately~\cite{stare}.

For small imitation policies, state criticality peaks at the alignment just before a grasp~\cite{scrim}, and demonstrations that rush this alignment teach it poorly~\cite{perfectdemo}.
We measure, for closed-loop VLAs and WAMs, which phases are sensitive and which can be corrected.
We also separate this alignment from the contact itself: on LIBERO an error at the closure costs less than half as much, and a correction there is hardest to learn.

\paragraph{VLAs, WAMs and robustness.}
WAMs build the policy on a video or world model and predict future observations together with the actions~\cite{vpp,uva,uwm,worldvla,videogenpolicy,dreamzero,cosmospolicy,rynnvla002}.
Robustness benchmarks perturb layout, objects, camera, lighting or language and report success over the whole episode~\cite{liberoplus,liberopro,vlatest}; a single corrupted observation lowers success~\cite{yamabe}, and a backdoor that makes the hand drift during the approach makes chunked VLAs fail~\cite{silentdrift}.

Work on compounding errors~\cite{rossbagnell,dagger,simchowitz} and on noise injection and corrective augmentation~\cite{dart,ccil} predicts that small errors grow away from the data, and action chunking trades reactivity for consistency~\cite{act,bid,rtc}: re-planning rarely contracts a small action error~\cite{chunkstability}, and its points can be placed by phase~\cite{pacechunk}.
We perturb the motion at one phase against a paired unperturbed branch, and we separate the correction a policy commands from the one the hand carries out.

\paragraph{RL on top of pretrained policies.}
Residual RL learns a correction added to a fixed controller~\cite{johannink,silver} and has been applied to large pretrained policies~\cite{policydecorator,resip,resfit,pld}, switched on where a human intervened~\cite{arc}, and confined to a precision-critical phase or to single subtasks~\cite{rltoken,foresightrrl}.
Other work fine-tunes VLAs end to end with RL~\cite{vlarl,simplevlarl,rl4vla} or distills RL specialists into a generalist~\cite{rldg}.
We use a small residual trained with GRPO~\cite{grpo} as a measuring instrument: we restrict where it may act and compare windows.

\paragraph{Critical states and tokens.}
Deep RL finds critical states from the variance of the return across actions~\cite{criticalstates}, from masks that preserve the return~\cite{statemask,rice}, or from where attacks hurt most~\cite{linattack}.
In RL for language models a few critical tokens carry most of the learning signal~\cite{criticaltokens,beyond8020}, and in RL for VLAs the phases where successful and failed rollouts diverge do~\cite{pcm,temporalgrpo}.
Re-execution from saved states has attributed a VLA's success to its inputs within each phase~\cite{impactvla} and tested whether a failure alarm leaves time to recover~\cite{rescue}; we intervene on the motion at each phase and measure what a learned correction can recover there.

\section{Measuring which steps matter}
\label{sec:method}

\begin{figure*}[t]
\centering
\includegraphics[width=\linewidth]{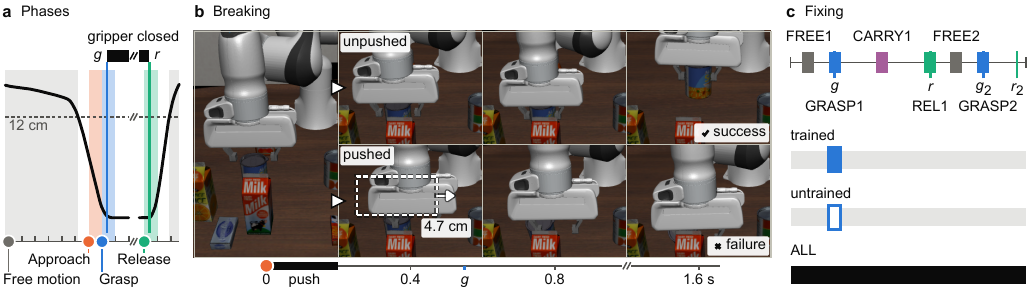}
\caption{\textbf{Breaking and fixing on one \oft run} (LIBERO-Long task~0, initial state~0).
(a)~Phase starts (dots) at query steps (ticks); hand-to-object distance and gripper bar are schematic; tints: free motion (gray) and the chunk executed from each start.
(b)~Branches from one saved state (left); dashed box: the unpushed hand.
(c)~A residual acts in one window (here GRASP1) or at every step (ALL).}
\label{fig:method}
\end{figure*}

\subsection{Policies, tasks and phases}
\label{sec:setup}

\paragraph{Policies.}
We study four VLAs with different action heads, \oft~\cite{oft} (parallel decoding, L1 loss), \piz~\cite{pi0} and \pizf~\cite{pi05} (flow matching) and \groot~\cite{gr00t} (flow-matching diffusion transformer), and two WAMs, \cosmos~\cite{cosmospolicy} (video diffusion) and \rynn~\cite{rynnvla002} (autoregressive).
We use the official LIBERO checkpoints, keep them frozen and run each as its authors do: it predicts a chunk of actions and executes the first $e$ of them before it observes the scene again ($e=8$ for \oft and \groot, 5 for \piz and \pizf, 16 for \cosmos and 10 for \rynn).

\paragraph{Tasks.}
Both measures run on LIBERO-Long~\cite{libero}, at 20\,Hz with delta end-effector control and episodes of at most 520 steps.
Breaking uses all ten tasks with the 50 official initial states of each.
Fixing needs two free-motion segments and two grasps in one episode, so it uses three tasks that place two objects in sequence (tasks 0, 6 and 8; task~4 instead of task~0 for \cosmos).

Breaking also runs on LIBERO-Spatial, LIBERO-Object and LIBERO-Goal, for \groot on a WidowX arm in SimplerEnv~\cite{simplerenv}, for \piz and \pizf on VLABench~\cite{vlabench}, and for \piz, \pizf and \grootsix on RoboCasa365~\cite{robocasa365}; on RoboCasa kitchen tasks~\cite{robocasa} both measures run for \cosmos and \grootsix (\cref{sec:supp-exec,sec:supp-other,sec:supp-robocasa-fix}).

\paragraph{Phases.}
All phase labels come from the unperturbed \emph{base} run of an initial state.
The \emph{closure} $g$ is the first step at which the gripper is commanded to close while an object is within 12\,cm of the hand, and the release $r$ is the first opening after $g$ that completes a placement.
A perturbation can start only where the policy queries a new chunk, so each phase is anchored at a query step of the base run (\cref{fig:method}a).

\emph{Free motion} starts at a random query step before $g$ that is followed by at least $e{+}8$ steps with the gripper open and every object more than 12\,cm away.
The \emph{approach} starts at the last query step at or before $g{-}10$ (0.5--0.85\,s before the closure for the VLAs, up to 0.95 and 1.25\,s for \rynn and \cosmos), the \emph{grasp} at the query step nearest to $g$, and the \emph{release} at the query step nearest to $r$.

\subsection{Breaking: paired perturbations}
\label{sec:breaking}
From the saved state at a start $s$ we run an unpushed branch N and four pushed branches.
A push adds a horizontal offset of size $m$ to the commanded translation of the first four actions of the chunk, in one of the directions $\pm x$, $\pm y$.
With $m=1.0$ in normalized action units the controller's target moves by 5\,cm and the hand ends about 4\,cm from N; $m=0.5$ gives about 2\,cm.
The rest of the chunk runs as planned; then the policy re-observes the scene and finishes the episode.

All branches of a start share the policy's noise seeds, so a pushed branch and N differ by the push and not by the policy's noise; in some scenes the rendering also differs slightly between branches (\cref{sec:supp-noise}).
The \emph{perturbation loss} of a start is the success of N minus the mean success of its four pushed branches.
On LIBERO-Long the six policies give 11{,}254 starts.

\subsection{Fixing: RL confined to one window}
\label{sec:fixing}
A residual policy adds a correction to the translation and rotation of the frozen policy's action during the 16 steps (0.8\,s) of one window and does nothing elsewhere; it never changes the gripper command.
The correction is Gaussian, with a mean bounded by 0.3 per dimension and computed by a small MLP from the privileged state, the policy's next planned actions and the time within the window.

For each policy--task cell we add base runs from further initial states until the cell has about 40 failures; on LIBERO-Long its pool holds every failure and up to 50 successes.
We train with GRPO~\cite{grpo} for 16 iterations on half of the pool, with reward 1 for task success and 0 otherwise, and evaluate on the whole pool with fresh noise.

The \emph{rescue} of a window is the share of base failures that succeed with the residual minus the share that succeed with the frozen policy under the same noise.
An untrained residual in the same window measures what noise alone rescues, and the \emph{learned rescue} is the trained rescue minus this noise-only rescue.
A residual that acts at every step is the positive control; a cell enters the analysis only if this control rescues significantly more than zero failures.

FREE1 lies in free motion before the first grasp, GRASP1 is centered on a closure on the first object, CARRY1 lies while that object is held, and REL1 is centered on its release; FREE2 and GRASP2 are the free motion and the grasp of the second object (\cref{fig:method}c).
FREE1, GRASP1, FREE2 and GRASP2 form a $2{\times}2$ design that separates the phase from the position in the episode.

\subsection{Statistics}
\label{sec:stats}
Each loss compares branches from the same saved state, and fixing compares windows on the same base failures.
A contrast between two phases is the difference of their mean losses within a cell, each over the initial states where the phase occurs (the same for the approach and the grasp).

Within each policy--task cell we bootstrap initial states, resampling both phases of a contrast together, and we pool cells with a DerSimonian--Laird random-effects model~\cite{dersimonian}, whose $z$-test gives the $p$-values.
Analyses that pool pairs across cells use a cluster bootstrap over (policy, task, initial state), with two-sided $p$-values from the same resamples.
We report pooled means in percentage points; per-policy values are in \cref{tab:long} and in \cref{tab:permodel-break,tab:permodel} of the supplementary material, which also gives the intervals.

\section{Which steps matter}
\label{sec:results}
\begin{table}[t]
\centering
\footnotesize
\setlength{\tabcolsep}{1.5pt}
\begin{tabular}{@{}llccccccc@{}}
\toprule
Benchmark & Policies & Base & A & G & R & A$-$G & $p$ & A$-$F \\
\midrule
\multicolumn{2}{@{}l}{LIBERO (4 VLAs, 2 WAMs)} \\
\quad Long &  & 91\% & 34.1 & 13.6 & 7.3 & 20.1 & $<$0.001 & 25.7 \\
\quad Spatial &  & 98\% & 24.6 & 5.6 & 15.5 & 18.7 & $<$0.001 & 20.2 \\
\quad Object &  & 97\% & 23.7 & 4.5 & 3.5 & 18.5 & $<$0.001 & 16.1 \\
\quad Goal &  & 96\% & 26.2 & 5.2 & 18.2 & 21.1 & $<$0.001 & 10.2 \\
RoboCasa & \begin{tabular}[t]{@{}l@{}}\cosmos,\\ \grootsix\end{tabular} & 63\% & 12.6 & 9.3 & 1.2 & 2.5 & 0.21 & 10.2 \\
RoboCasa365 & \begin{tabular}[t]{@{}l@{}}\piz, \pizf,\\ \grootsix\end{tabular} & 57\% & 7.4 & 4.8 & 3.1 & 2.3 & 0.013 & 4.2 \\
SimplerEnv & \groot & 62\% & 8.1 & 4.4 & -- & 3.8 & 0.43 & 12.9 \\
VLABench & \piz, \pizf & 42\% & 18.6 & 6.4 & -- & 11.0 & $<$0.001 & 15.7 \\
\bottomrule
\end{tabular}
\caption{\textbf{Breaking across benchmarks:} success lost (pp) to a push of about 4\,cm during the approach (A), at the grasp (G) and at the release (R; --: too few starts).
Base: success without a push; A$-$G, A$-$F: approach minus grasp and minus free motion, each pooled on its own; $p$ is for A$-$G.}
\label{tab:env}
\end{table}

\subsection{Breaking: the cost of an error}
\label{sec:res-breaking}
An error costs the most during the approach, not at the grasp (\cref{tab:long}).
Pooled over the six policies, a push during the approach costs 34.1\pp of success and one at the grasp 13.6\pp, a paired difference of 20.1\pp ($p<0.001$).
A push in free motion costs 7.6\pp and one at the release 7.3\pp.
The approach is the most fragile phase in every policy, at both push sizes.
Across the eight task suites of \cref{tab:env}, a push during the approach costs significantly more than one at the grasp on six and more than one in free motion on seven.

\begin{table}[t]
\centering
\footnotesize
\setlength{\tabcolsep}{1.5pt}
\begin{tabular}{@{}lcccccccccc@{}}
\toprule
& \multicolumn{6}{c}{Push 1.0} & \multicolumn{4}{c}{Push 0.5} \\
\cmidrule(lr){2-7}\cmidrule(l){8-11}
Policy & F & A & G & R & A$-$G & $p$ & F & A & G & R \\
\midrule
\oft & 12.3 & 41.1 & 16.2 & 7.2 & 24.5 & $<$0.001 & 3.4 & 13.2 & 2.0 & 1.0 \\
\piz & 7.0 & 27.3 & 12.4 & 7.1 & 14.9 & 0.002 & 2.3 & 8.0 & 2.7 & 2.2 \\
\pizf & 5.0 & 19.6 & 11.0 & 4.8 & 8.4 & 0.015 & 1.5 & 5.9 & 2.5 & 0.8 \\
\groot & 10.9 & 35.7 & 13.5 & 10.6 & 22.0 & $<$0.001 & 3.0 & 13.9 & 3.7 & 1.3 \\
\cosmos & 2.1 & 27.3 & 11.0 & 7.2 & 15.6 & 0.003 & 0.7 & 9.8 & 3.3 & 2.2 \\
\rynn & 9.7 & 53.0 & 17.1 & 8.6 & 36.1 & $<$0.001 & 1.6 & 17.7 & 3.0 & 0.5 \\
\midrule
Pooled & 7.6 & 34.1 & 13.6 & 7.3 & 20.1 & $<$0.001 & 1.9 & 11.4 & 2.9 & 1.1 \\
\bottomrule
\end{tabular}
\caption{\textbf{Breaking on LIBERO-Long, per policy:} success lost (pp) to a push of size 1.0 (about 4\,cm) or 0.5 (about 2\,cm) in free motion (F), during the approach (A), at the grasp (G) and at the release (R; nine of the ten tasks).
A$-$G and $p$ as in \cref{tab:env}.}
\label{tab:long}
\end{table}

\paragraph{Displacement.}
At the first re-observation the hand is about 4\,cm from the unpushed branch in every phase.
Binned by this displacement, a push that moves the hand 4\,cm or more costs the four VLAs 35.5\pp during the approach, against at most 18.2\pp in the other phases (\cref{sec:supp-push}).

With the approach push scaled down until the hand moves as far as after the grasp push, the approach still costs the four VLAs 13.1\pp more than the grasp ($p<0.001$; 17.4\pp at the same push command), significantly for each of them.
For the two WAMs, measured on six of the ten tasks, it costs 24.6\pp more ($p<0.001$).
When both pushes move the hand equally far, the approach still costs more than free motion on every suite except SimplerEnv (\cref{par:supp-disp}, ``Displacement'').

Close to contact a push moves the object along with the hand: for the four VLAs the position of the hand relative to the target changes by a median of 2.7\,cm at the grasp, against 4.2\,cm during the approach.
With the grasp pushes reweighted to the misalignment of the approach pushes, the grasp costs the four VLAs 9.2\pp less than the approach, so the object moving along accounts for about half of the gap (\cref{sec:supp-close}).

\paragraph{Timing.}
The cost rises before contact and falls at it.
In the VLAs, free-motion pushes within 1.5\,s of the closure cost 21.8\pp, against 7.1\pp for earlier ones.
When the push start is swept every 0.1\,s from 1.5\,s before to 0.3\,s after the closure, the loss of the four VLAs rises from 14.3\pp to a peak of 31.3\pp 0.7\,s before the closure and falls to 12.5\pp at the closure (five tasks).
Each WAM also loses the most 0.7 to 0.9\,s before the closure and less than half of that at the closure (three and five tasks; \cref{par:supp-timing}, ``Push timing'').

\paragraph{Other LIBERO suites.}
On LIBERO-Spatial, LIBERO-Object and LIBERO-Goal the approach costs 18.7, 18.5 and 21.1\pp more than the grasp ($p<0.001$ each), significantly for each of the six policies.
With the approach push scaled down to move the hand as far as the grasp push, it costs 9.3, 13.9 and 11.6\pp more ($p<0.001$ each), significantly for five, six and five of the six policies (\cref{par:supp-eqdisp-libero}, ``Equal-displacement control'').

On LIBERO-Goal a push in free motion costs 13.5\pp, more than one at the grasp ($p<0.001$).
In one of its tasks, putting the cream cheese in the bowl, a push at the release costs 75.2\pp, the most of the four phases for each policy.
On LIBERO-Spatial, with the approach push scaled down to move the hand as far as the release push, the approach costs 0.6\pp less than the release ($p=0.78$; \cref{par:supp-apprel}, ``Approach and release at equal displacement'').

\paragraph{RoboCasa.}
On ten RoboCasa kitchen tasks~\cite{robocasa}, a push during the approach costs \cosmos and the \grootsix base model more than one in free motion ($p<0.001$ each).
Against a push at the grasp it costs \cosmos 6.6\pp more ($p=0.04$), while \grootsix loses 8.8\pp during the approach and 9.5\pp at the grasp ($p=0.55$).
Pooled over the two models the difference is 2.5\pp ($p=0.21$).

On eight RoboCasa365 kitchen tasks~\cite{robocasa365}, a push costs \piz, \pizf and \grootsix 7.4\pp during the approach and 4.8\pp at the grasp, a paired difference of 2.3\pp ($p=0.013$), and the approach costs 4.2\pp more than free motion ($p=0.001$).
The difference from the grasp is significant for \grootsix alone (\cref{par:supp-rc365}, ``RoboCasa365'').

On both RoboCasa versions a push moves the hand about 3\,cm at the grasp and about 4\,cm during the approach.
With the approach push scaled down to the same displacement, the approach costs 0.3\pp more than the grasp on RoboCasa365 ($p=0.64$) and 2.3\pp less on RoboCasa ($p=0.074$; \cref{par:supp-eqdisp-rc}, ``Equal-displacement control'').

\paragraph{SimplerEnv and VLABench.}
On SimplerEnv~\cite{simplerenv}, \groot on four WidowX tasks loses 8.1\pp to a push during the approach and 4.4\pp to one at the grasp; neither the difference from the grasp ($p=0.43$) nor that from free motion ($p=0.14$) is significant.
On VLABench~\cite{vlabench}, a 4\,cm push held until the policy's next query costs \piz and \pizf 18.6\pp during the approach and 6.4\pp at the grasp, a paired difference of 11.0\pp ($p<0.001$) that is significant for both policies and for a 2\,cm push.
There the push moves the hand equally far in both phases (\cref{tab:disp}).

\paragraph{Other pushes.}
Pooled over the four VLAs, the approach is not the most fragile phase under vertical or rotational pushes.
A vertical push during the approach costs each of the six policies less than a third of a horizontal one, because the gripper still closes at about the same hand height as without the push.
After an upward push it closes later.
An upward push costs each policy more at the grasp, where it lifts the closing fingers off the object, than during the approach (significantly for three; \cref{par:supp-upward}, ``Push types'').

A yaw or a tilt push turns the hand by 11 to 13$^\circ$ and moves it by 0.4 and 1.2\,cm.
During the approach they cost the four VLAs 1.9 and 18.3\pp, against 33.9\pp for a horizontal push at the same starts.
Under these pushes the approach does not cost significantly more than the grasp, and a tilt push costs the most in free motion (21.8\pp; \cref{tab:ptype}).

\paragraph{Real robot.}
On a bimanual Franka, 288 rollouts of \pizf in four tasks replay part of a recorded run; one of eight perturbations is then applied and the policy takes over.
Perturbed during the approach, 16 of 96 rollouts failed, against 4 at the grasp and 10 while carrying.
The approach led in three of the four tasks and exceeded the grasp by 12.5\pp ($p=0.008$).
As in simulation, perturbations during the approach before contact, not those at the grasp, lead to the most failures.

Of the 30 failures, 13 come from one perturbation, the inverted gripper command.
Without it the counts are 10, 4 and 3 of 84.
Approach and grasp no longer differ significantly ($p=0.17$).
The lateral shift, closest to our pushes, caused no failure in 36 rollouts.
These rollouts compare the phases; they give the direction of the effect, not its size (\cref{sec:supp-real}).

\subsection{Fixing: what a correction can learn}
\label{sec:res-fixing}
\begin{figure*}[t]
\centering
\includegraphics[width=\linewidth]{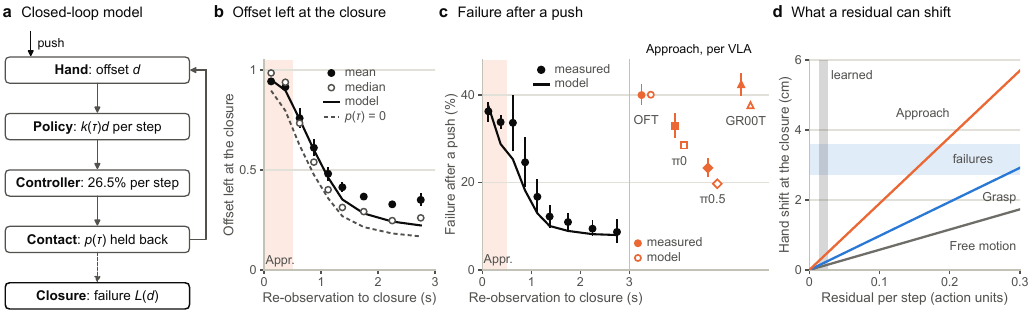}
\caption{\textbf{Why the approach is fragile} (LIBERO-Long, four VLAs).
(a)~The model.
(b)~Share of the push offset left at the closure, by time from the first re-observation to the closure: measured mean and median, the model, and the model without the contact term.
(c)~Failure of pushed branches whose unpushed branch succeeds, same bins; right: approach starts per VLA.
(d)~Shift of the hand at the closure caused by a residual of $u$ action units per step in one window, through the model; band: misalignment of second-object failures at their closure.}
\label{fig:why}
\end{figure*}
\begin{table}[t]
\centering
\footnotesize
\setlength{\tabcolsep}{8pt}
\begin{tabular}{@{}lccc@{}}
\toprule
Window & Trained & Untrained & Learned \\
\midrule
FREE1 & 34.7 & 25.0 & $+$8.3 \\
GRASP1 & 26.3 & 19.0 & $+$4.6 \\
CARRY1 & 21.1 & 8.3 & $+$11.0 \\
REL1 & 23.1 & 9.1 & $+$12.6 \\
FREE2 & 28.5 & 11.5 & $+$15.2 \\
GRASP2 & 7.5 & 8.9 & $-$0.3 \\
\addlinespace[2pt]
RANDOM & 10.4 & 9.3 & $+$0.9 \\
ALL & 50.1 & 26.5 & $+$22.7 \\
\bottomrule
\end{tabular}
\caption{\textbf{Fixing, per window:} base failures rescued (\%) by a trained and by an untrained residual in one 0.8\,s window (RANDOM: at a random step) or at every step (ALL), over the 15 cells that pass the positive control.
Learned: trained minus untrained, pooled on its own (pp).}
\label{tab:fix}
\end{table}

Corrections are hardest to learn at the grasp (\cref{tab:fix}).
We pool the 15 policy--task cells that pass the positive control; \groot fails it in each of its three cells.
On the 352 base failures that reach all four windows of the $2{\times}2$ design, the trained residual rescues 12.2\pp fewer at the grasp than in free motion, while an untrained residual rescues as many ($p=0.84$).
The learned rescue is 10.3\pp lower at the grasp ($p<0.001$), so the gap lies in what training can add.
It is 9.8\pp lower with the cells of \groot included and 8.0\pp lower on the held-out half of the initial states alone, both significantly; with any one cell left out it stays between 9.3 and 11.7\pp lower (\cref{par:supp-heldout-learned,par:supp-allcells}).

\paragraph{Second object.}
The gap lies at the second grasp (\cref{tab:fix}).
On the same 352 failures the learned rescue is 17.7\pp lower than in free motion at the second object and 3.7\pp lower at the first ($p=0.14$).
Free motion before the second object learns no less than free motion at the start of the episode (7.7\pp more), so the deficit belongs to the second grasp, not to the second half of the episode.
For each of the six policies the learned grasp--free contrast is negative (\cref{tab:permodel}).

On the 255 failures in which the policy goes for the right object and finds it where it was, FREE2 learns 23.3\pp and GRASP2 $-2.7$\pp.
Their first closure on the second object comes a median of 1.5\,cm farther from the object's center than in successful runs of the same cell, and it lifts the object in 31\% of the failures, against 97\% of the successful runs (\cref{sec:supp-obj2}).

On RoboCasa, \cosmos passes the positive control in two of three tasks and \grootsix in one.
Over these three cells the grasp window learns 12.0\pp less than free motion ($p=0.19$), and the window in which the drawer is pulled open learns nothing for either policy, 27.8\pp less than free motion ($p<0.001$; \cref{sec:supp-robocasa-fix}).

\subsection{Finer fixing windows}
\label{sec:fine}
No short moment inside a 0.8\,s window is critical.
For the five policies other than \groot (the 15 cells that pass the positive control), we center finer windows from 1.2\,s before to 1.2\,s after each grasp and the first release, and from 0.4\,s before to 0.4\,s after the second release.
No window learns significantly more than free motion at either object.
Around the second object, every window from 1.2\,s before the closure to 0.4\,s after the release learns 11 to 18\pp less than free motion ($p\le0.03$; four of the eight after Bonferroni correction; \cref{par:supp-obj2win}).

Windows anchored on each object's first closure, not on one drawn among re-tries, also learn no more than free motion; the one at the second object learns 13.2\pp less ($p=0.09$; 22.3\pp less, $p=0.08$, for \oft, \pizf and \rynn).
For \piz and \cosmos (six cells), free motion learns less than for the other three policies, and none of their second-object windows differs significantly from it (5.9\pp less to 1.8\pp more; \cref{par:supp-pizcosmos}).

\section{Why the contact events matter less}
\label{sec:why}

An approach push costs the most because most of its offset is still there when the gripper closes: the closed loop removes the offset slowly, and the closure does not wait for alignment.
To show this, we compare, at each step after a push, the translation that the pushed branch commands with that of the unpushed branch, and we follow the hand.
The \emph{commanded gain} is the share of the hand's offset that the policy commands back per step; the \emph{realized} correction is the share that the hand recovers per step.
We measure the parts of this closed loop on LIBERO-Long and combine them into a model (\cref{fig:why}a).

\paragraph{Commanded correction.}
After a push, every policy commands the hand back toward the unpushed path.
Pooled over the six policies, the commanded gain rises to 0.17 per step 1.0--1.2\,s before the closure and is 0.10 in the last 0.2\,s.
From 1.6 to 0.8\,s before the closure it matches the rate at which the human demonstrators converge onto their grasp point, 0.14 to 0.17 per step.
The correction relies on the wrist image: with that image held at its frame before the push, the gain of the VLAs 0.8--1.2\,s before the closure falls from 0.19 to 0.02.
That of \rynn falls from 0.12 to 0.00, while \cosmos keeps 0.08 of 0.18 (\cref{par:supp-wristheld}).

\paragraph{Slow tracking.}
The hand follows the command slowly.
The benchmark's operational-space controller carries out 12.6\% of a commanded step in the first control step and 26.5\% per step in steady motion.
The hand therefore recovers 3.9\% of the offset per step 0.8--1.2\,s before the closure and 1.6\% in the last 0.4\,s.
After an approach push that is first re-observed 0.1--0.45\,s before the closure, the median share of the offset that is still there when the gripper closes is 94 to 98\% for every policy.

Executing fewer actions per query does not make the approach clearly cheaper for \oft, \pizf or \rynn (\cref{sec:supp-mech-exec}).

\paragraph{Closure timing.}
The gripper closes once the hand looks close to the object.
After an approach push the policy keeps commanding the descent, the object stops the hand, and the gripper closes at the same height as without the push but off target (\cref{fig:method}b).
This closure holds the object in 52\% of the branches, against 95\% without the push.
The VLAs close a median of 3 to 7 steps after the unpushed branch.
Branches that close 0 to 2 steps late keep 99\% of the offset, and the 37\% that close more than 8 steps late keep 74 to 85\% of it (\cref{par:supp-delay,tab:delay}).

In single-query probes just before the closure, its timing follows the camera images, not the robot state.
A changed hand height in the robot state leaves 98 to 100\% of the closures at the same step, whereas an image from 0.4\,s earlier withholds 32 to 93\% of them in the VLAs and 7 to 22\% in the WAMs.
With the object moved 3 to 4\,cm sideways, 68\% of the closures of the six policies still happen (\cref{tab:probe}).
The demonstrators also close while still descending; the demonstrations show when to close, never a hand that waits for alignment.

\paragraph{Closed-loop model.}
These parts combine into a model with no parameter fitted to the offsets (\cref{fig:why}a).
After a push of size $m$ that starts at step $s$, the policy first sees the offset $d_{s+e}$ at its next query, $\tau_0$ before the closure.
From then on it commands $k(\tau)\,d$ per step toward the unpushed path, where $\tau$ is the time to the closure and $d$ the offset at its query, and it plans again after its $e$ executed actions.

A contact term holds back the realized shift in the share $p(\tau)$ of queries where the hand touches the target.
In the last 0.4\,s before the closure this happens in 48\% of the queries, and while it does the hand carries out 3\% of the commanded correction per step, against 12\% without contact.
The controller follows each commanded step with a lag, so that the commanded shift $c_t$ and the offset $d_t$ evolve as
\begin{equation}
\begin{aligned}
c_t&=-k(\tau_q)\bigl(1-p(\tau_t)\bigr)\,d_q,\quad q\le t<q+e,\\
d_{t+1}&=d_t+a\,c_t+b\,v_t,\quad v_{t+1}=a'c_t+b'v_t,
\end{aligned}
\label{eq:loop}
\end{equation}
where $q$ runs over the queries from $s+e$ on, $v_t$ is the hand's velocity times the 0.05\,s step, and $a=0.126$, $b=0.542$, $a'=0.203$, $b'=0.210$ follow from the controller.

The push adds $c_t=5m$\,cm in its four steps, and $S(\tau_0)=d_g/d_{s+e}$ is the share of the offset left when the gripper closes at the unpushed time $g$.
A constant command is carried out at $\alpha=26.5\%$ per step in steady motion, so between queries the hand removes about
\begin{equation}
r(\tau)=\alpha\,k(\tau)\bigl(1-p(\tau)\bigr)
\label{eq:rate}
\end{equation}
of the offset per step.
With the gain, the contact share and the controller taken from their own measurements, the model reproduces the share of the offset left at the closure in the four VLAs (\cref{fig:why}b): 89.8\% against 91.5\% measured when the first re-observation comes 0.25--0.5\,s before the closure.

A failure curve fitted on free-motion pushes only then gives, for a pushed branch whose unpushed branch succeeds,
\begin{equation}
\begin{aligned}
P(\text{fail})&\approx L\bigl(S(\tau_0)\,d_{s+e}\bigr),\\
\operatorname{logit}L(d)&=\beta_0+\beta_1 d+\beta_2 d^2.
\end{aligned}
\label{eq:fail}
\end{equation}
For the approach it predicts 31.4\% failure against 34.6\% measured (\cref{fig:why}c), and for each VLA it is within 5\pp of the measured failure.
In this account, what a push costs depends on how close to the closure its offset is first seen and how fast the loop removes it there, not on the phase it falls in.
Matched on the misalignment at the closure, an approach push costs the six policies 1.1\pp more than a grasp push that starts before the closure ($p=0.57$; \cref{par:supp-contact-matched}).

After an approach push the model, which closes every branch at the unpushed time, leaves about 91\% of the offset whatever the delay of the closure, so it matches the measured share on average, not at each delay.
For pushes that start 0.5 to 0.3\,s before the closure, the runs of \oft and \pizf fail up to 24.4 and 12.1\pp less often than it gives.
With each WAM's own parameters it gives 55.9\% failure for the approach pushes of \rynn, against 54.9\% measured.
For \cosmos it gives 15.1\% against 25.0\% and does not match (\cref{par:supp-cosmos-model}, ``Other policies and RoboCasa'').

\begin{figure}[t]
\centering
\includegraphics[width=\linewidth]{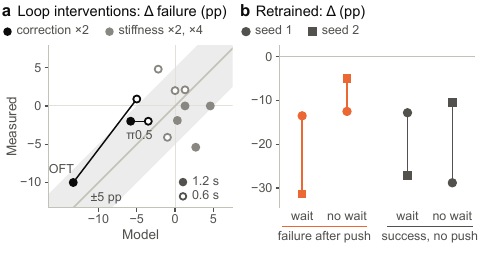}
\caption{\textbf{Tests of the closed-loop account.}
(a)~Failure change of \oft and \pizf for pushes 1.2 or 0.6\,s before the closure; band: $\pm5$\pp.
(b)~\oft retrained with recovery segments, against training without them; wait: the gripper waits for alignment.}
\label{fig:tests}
\end{figure}

\paragraph{Loop interventions.}
We change one part of the loop at a time, for pushes that start 1.2\,s before the closure, with time to correct, or 0.6\,s before it, like an approach push; no parameter of the model is refitted (\cref{fig:tests}a).
Pooled over \oft, \pizf and \rynn, doubling the horizontal command that the policy adds because of the push lowers the failure more when there is time to correct (by 9.0\pp against 1.0\pp; $p<0.001$ for the difference), as the model predicts.
For \pizf alone it changes the failure by $-2.0$\pp at both times, so for \pizf the offset left at the closure does not decide the outcome as the account assumes.

Of the twelve changes of \oft and \pizf under the doubled correction and two stiffer controllers, nine lie within 5\pp of the model or have a 95\% interval that contains it.
For \rynn, including the quadrupled correction, five of eight do (\cref{par:supp-rynn-loop}).

Switching off the collisions between the fingers and the target until the closure lowers the share of the offset left at the closure by 0.8 to 4.7 points, against 6 to 14 in the model without the contact term (\oft and \pizf).

Up to the closure of the unpushed branch, the hand corrects the push at the same rate with the collisions on and off, as the model with its contact term predicts.
After the push it keeps moving outward for one or two steps, and then it carries out less of the policy's correction than the model's controller would.
The contact term absorbs this slower response, not contact itself (\cref{par:supp-holdback}, ``What holds the correction back'').

\paragraph{Origins of the parts.}
The gain and the closure match those of the demonstrations, whatever the action head: every policy commands 0.16 to 0.18 per step 1.0--1.2\,s before the closure, about the demonstrators' rate of convergence, and closes, as they do, while the hand still descends.
This match is observed, not manipulated.
Trained to imitate the demonstrations, the policies reproduce an approach that needs neither a faster correction nor a gripper that waits.
In the last 0.4\,s the gain of the VLAs is 0.181 within 2\,cm of the demonstrations and 0.065 beyond 3\,cm, as expected under the covariate shift that makes imitation errors compound~\cite{rossbagnell,dart}.

In the demonstrations the height above the grasp point and the lateral distance to it shrink together, and each alone predicts the step before the closure command with an AUC of 0.97.
Of the states within 0.5\,cm of the closure height, 4.5\% are 2\,cm or more off to the side, so the data rarely show a policy which of the two cues to use, the situation in which behavior cloning can rely on the wrong cause~\cite{dehaan,geirhos}.

Retraining \oft with recovery segments, in which the gripper stays open until the hand is aligned again, makes it close less often when the object is moved sideways and lowers its failure after an approach push (\cref{fig:tests}b).
For one of the two training seeds, segments with the same pushes and no wait lower that failure as much.
The retrained policy succeeds 12.8 and 27.2\pp less often without pushes (two seeds; \cref{sec:supp-mech-retrain}).

\paragraph{Fixing at the grasp.}
At the grasp the needed correction is large, but the residual learns a small one, 0.010 to 0.027 action units per dimension against a bound of 0.3.
Fed through the model, a residual of this size moves the hand by at most 0.5\,cm at the closure, against a median misalignment of 2.7 to 3.6\,cm when the second-object failures of \oft and \rynn close (\cref{fig:why}d).
The needed correction $u^\ast$ per step, held in one direction over the $n_w=16$ steps of a window, lies $z=\sqrt{n_w}\,u^\ast/\sigma=5.7$ to $7.7$ standard deviations outside the exploration noise, which is drawn independently at every step with $\sigma=0.1$.

Holding the exploration noise in one direction, with $\sigma=0.15$, brings this correction within 1.0 to 1.3 standard deviations.
Training then adds 1.4\pp at the second grasp, against 35.4\pp in the free motion before it (\oft and \rynn, two tasks).
At the grasp the policy gradients from failures and successes point in nearly opposite directions and their sum keeps 24\% of their length, against 77\% in free motion (\cref{par:supp-gradients}, ``Opposing gradients'').

At the first grasp the deficit is small because every failure of the $2{\times}2$ design occurs at the second object, whose windows exist only once the first object is placed; a first-object window reaches them only by changing the rest of the run.

\paragraph{Other explanations.}
Three intuitive explanations, each tested with an intervention whose outcome it predicts, hold at most in part: denser demonstrations around grasps, on-the-spot correction near objects, and grasp failures sealed during the approach (\cref{sec:supp-why}).

\section{Discussion and limitations}
\label{sec:discussion}

\paragraph{Implications.}
Methods that concentrate keyframes, data, loss weight or human interventions on the grasp rest on the assumption we tested; for these policies the approach before contact matters more.
Corrections confined to the grasp are less likely to pay off than corrections in free motion: the same residual learns more in the free motion before the object.
The cause points to the remedy: a faster correction before contact, or a closure that waits for alignment.

\paragraph{Limitations.}
Breaking and fixing run in simulation, with released checkpoints and phases defined by rules.
Outside LIBERO we measure one to three policies per task suite.
Breaking perturbs the hand, not the image; fixing uses one kind of correction, a residual that cannot change the gripper command.
The closure probes and the closed-loop account cover LIBERO-Long and its controller.
The real-robot rollouts cover one policy.

\section*{LLM Usage Statement}
We used a large language model (Claude, Anthropic) as a coding and writing assistant.
It helped write and debug the code that runs the experiments and analyses, produced the figures from our result files, and drafted and edited the text of this paper.
The authors designed the experiments, checked every number against the result files, and verified every reference; they take full responsibility for the content.
No language model was used to generate or alter experimental data.

{
    \small
    \bibliographystyle{ieeenat_fullname}
    \bibliography{main}

\begin{thebibliography}{79}
\providecommand{\natexlab}[1]{#1}
\providecommand{\url}[1]{\texttt{#1}}
\expandafter\ifx\csname urlstyle\endcsname\relax
  \providecommand{\doi}[1]{doi: #1}\else
  \providecommand{\doi}{doi: \begingroup \urlstyle{rm}\Url}\fi

\bibitem[Agia et~al.(2025)Agia, Sinha, Yang, Antonova, Pavone, Nishimura,
  Itkina, and Bohg]{cupid}
Christopher Agia, Rohan Sinha, Jingyun Yang, Rika Antonova, Marco Pavone,
  Haruki Nishimura, Masha Itkina, and Jeannette Bohg.
\newblock {CUPID}: Curating data your robot loves with influence functions.
\newblock In \emph{Conference on Robot Learning (CoRL)}, pages 2907--2932,
  2025.

\bibitem[Ahmedt-Aristizabal et~al.(2026)Ahmedt-Aristizabal, Khamis, Armin, and
  Petersson]{rescue}
David Ahmedt-Aristizabal, Abdelwahed Khamis, Mohammad~Ali Armin, and Lars
  Petersson.
\newblock {RESCUE}: Is this alarm worth acting on? {Counterfactual} evaluation
  of {VLA} runtime monitors.
\newblock \emph{arXiv preprint arXiv:2610.13516}, 2026.

\bibitem[Ankile et~al.(2025)Ankile, Simeonov, Shenfeld, Torne, and
  Agrawal]{resip}
Lars Ankile, Anthony Simeonov, Idan Shenfeld, Marcel Torne, and Pulkit Agrawal.
\newblock From imitation to refinement -- residual {RL} for precise assembly.
\newblock In \emph{IEEE International Conference on Robotics and Automation
  (ICRA)}, pages 1--8, 2025.

\bibitem[Ankile et~al.(2026)Ankile, Jiang, Duan, Shi, Abbeel, and
  Nagabandi]{resfit}
Lars Ankile, Zhenyu Jiang, Rocky Duan, Guanya Shi, Pieter Abbeel, and Anusha
  Nagabandi.
\newblock Residual off-policy {RL} for finetuning behavior cloning policies.
\newblock In \emph{IEEE International Conference on Robotics and Automation
  (ICRA)}, pages 5789--5796, 2026.

\bibitem[Bagaria et~al.(2026)Bagaria, Grampurohit, and Verma]{pcm}
Vaidehi Bagaria, Nikshep Grampurohit, and Pulkit Verma.
\newblock Learn where outcomes diverge: Efficient {VLA} {RL} via probabilistic
  chunk masking.
\newblock \emph{arXiv preprint arXiv:2605.16154}, 2026.

\bibitem[Belkhale et~al.(2023)Belkhale, Cui, and Sadigh]{belkhale}
Suneel Belkhale, Yuchen Cui, and Dorsa Sadigh.
\newblock Data quality in imitation learning.
\newblock In \emph{Advances in Neural Information Processing Systems
  (NeurIPS)}, 2023.

\bibitem[Black et~al.(2025{\natexlab{a}})Black, Brown, Darpinian, Dhabalia,
  Driess, Esmail, Equi, Finn, Fusai, Galliker, et~al.]{pi05}
Kevin Black, Noah Brown, James Darpinian, Karan Dhabalia, Danny Driess, Adnan
  Esmail, Michael~Robert Equi, Chelsea Finn, Niccolo Fusai, Manuel~Y. Galliker,
  et~al.
\newblock {$\pi_{0.5}$}: a vision-language-action model with open-world
  generalization.
\newblock In \emph{Conference on Robot Learning (CoRL)}, pages 17--40,
  2025{\natexlab{a}}.

\bibitem[Black et~al.(2025{\natexlab{b}})Black, Brown, Driess, Esmail, Equi,
  Finn, Fusai, Groom, Hausman, Ichter, et~al.]{pi0}
Kevin Black, Noah Brown, Danny Driess, Adnan Esmail, Michael Equi, Chelsea
  Finn, Niccolo Fusai, Lachy Groom, Karol Hausman, Brian Ichter, et~al.
\newblock {$\pi_0$}: A vision-language-action flow model for general robot
  control.
\newblock In \emph{Robotics: Science and Systems (RSS)}, 2025{\natexlab{b}}.

\bibitem[Black et~al.(2025{\natexlab{c}})Black, Galliker, and Levine]{rtc}
Kevin Black, Manuel~Y. Galliker, and Sergey Levine.
\newblock Real-time execution of action chunking flow policies.
\newblock In \emph{Advances in Neural Information Processing Systems
  (NeurIPS)}, 2025{\natexlab{c}}.

\bibitem[Cen et~al.(2025{\natexlab{a}})Cen, Huang, Yuan, Li, Yuan, Yu, Hou,
  Jiang, Guo, Li, et~al.]{rynnvla002}
Jun Cen, Siteng Huang, Yuqian Yuan, Kehan Li, Hangjie Yuan, Chaohui Yu, Bohan
  Hou, Yuming Jiang, Jiayan Guo, Xin Li, et~al.
\newblock {RynnVLA-002}: A unified vision-language-action and world model.
\newblock \emph{arXiv preprint arXiv:2511.17502}, 2025{\natexlab{a}}.

\bibitem[Cen et~al.(2025{\natexlab{b}})Cen, Yu, Yuan, Jiang, Huang, Guo, Li,
  Song, Luo, Wang, et~al.]{worldvla}
Jun Cen, Chaohui Yu, Hangjie Yuan, Yuming Jiang, Siteng Huang, Jiayan Guo, Xin
  Li, Yibing Song, Hao Luo, Fan Wang, et~al.
\newblock {WorldVLA}: Towards autoregressive action world model.
\newblock \emph{arXiv preprint arXiv:2506.21539}, 2025{\natexlab{b}}.

\bibitem[Cheng et~al.(2023)Cheng, Wu, Yu, Sun, Guo, and Xing]{statemask}
Zelei Cheng, Xian Wu, Jiahao Yu, Wenhai Sun, Wenbo Guo, and Xinyu Xing.
\newblock {StateMask}: Explaining deep reinforcement learning through state
  mask.
\newblock In \emph{Advances in Neural Information Processing Systems
  (NeurIPS)}, 2023.

\bibitem[Cheng et~al.(2024)Cheng, Wu, Yu, Yang, Wang, and Xing]{rice}
Zelei Cheng, Xian Wu, Jiahao Yu, Sabrina Yang, Gang Wang, and Xinyu Xing.
\newblock {RICE}: Breaking through the training bottlenecks of reinforcement
  learning with explanation.
\newblock In \emph{International Conference on Machine Learning (ICML)}, pages
  8203--8228, 2024.

\bibitem[Ciftci et~al.(2026)Ciftci, Kang, Sathya, and Bansal]{scrim}
Yusuf~Umut Ciftci, Joonwon Kang, Ajay~Suresha Sathya, and Somil Bansal.
\newblock Where small mistakes matter: Quantifying state criticality for
  imitation learning.
\newblock In \emph{Conference on Robot Learning (CoRL)}, 2026.

\bibitem[de~Haan et~al.(2019)de~Haan, Jayaraman, and Levine]{dehaan}
Pim de Haan, Dinesh Jayaraman, and Sergey Levine.
\newblock Causal confusion in imitation learning.
\newblock In \emph{Advances in Neural Information Processing Systems
  (NeurIPS)}, pages 11693--11704, 2019.

\bibitem[DerSimonian and Laird(1986)]{dersimonian}
Rebecca DerSimonian and Nan Laird.
\newblock Meta-analysis in clinical trials.
\newblock \emph{Controlled Clinical Trials}, 7\penalty0 (3):\penalty0 177--188,
  1986.

\bibitem[Fei et~al.(2025)Fei, Wang, Shi, Dai, Cai, Qian, Ji, He, Zhang, Fei,
  et~al.]{liberoplus}
Senyu Fei, Siyin Wang, Junhao Shi, Zihao Dai, Jikun Cai, Pengfang Qian, Li Ji,
  Xinzhe He, Shiduo Zhang, Zhaoye Fei, et~al.
\newblock {LIBERO-Plus}: In-depth robustness analysis of vision-language-action
  models.
\newblock \emph{arXiv preprint arXiv:2510.13626}, 2025.

\bibitem[Flanagan and Johansson(2003)]{flanagan}
J.~Randall Flanagan and Roland~S. Johansson.
\newblock Action plans used in action observation.
\newblock \emph{Nature}, 424\penalty0 (6950):\penalty0 769--771, 2003.

\bibitem[Flanagan et~al.(2006)Flanagan, Bowman, and Johansson]{flanagan2006}
J.~Randall Flanagan, Miles~C. Bowman, and Roland~S. Johansson.
\newblock Control strategies in object manipulation tasks.
\newblock \emph{Current Opinion in Neurobiology}, 16\penalty0 (6):\penalty0
  650--659, 2006.

\bibitem[Geirhos et~al.(2020)Geirhos, Jacobsen, Michaelis, Zemel, Brendel,
  Bethge, and Wichmann]{geirhos}
Robert Geirhos, J{\"o}rn-Henrik Jacobsen, Claudio Michaelis, Richard Zemel,
  Wieland Brendel, Matthias Bethge, and Felix~A. Wichmann.
\newblock Shortcut learning in deep neural networks.
\newblock \emph{Nature Machine Intelligence}, 2\penalty0 (11):\penalty0
  665--673, 2020.

\bibitem[Goyal(2026)]{chunkstability}
Aryan Goyal.
\newblock Measuring the stability assumption behind action chunking.
\newblock \emph{arXiv preprint arXiv:2610.01626}, 2026.

\bibitem[Goyal et~al.(2023)Goyal, Xu, Guo, Blukis, Chao, and Fox]{rvt}
Ankit Goyal, Jie Xu, Yijie Guo, Valts Blukis, Yu-Wei Chao, and Dieter Fox.
\newblock {RVT}: Robotic view transformer for {3D} object manipulation.
\newblock In \emph{Conference on Robot Learning (CoRL)}, pages 694--710, 2023.

\bibitem[Guo et~al.(2025)Guo, Xue, Xu, and Xu]{demospeedup}
Lingxiao Guo, Zhengrong Xue, Zijing Xu, and Huazhe Xu.
\newblock {DemoSpeedup}: Accelerating visuomotor policies via entropy-guided
  demonstration acceleration.
\newblock In \emph{Conference on Robot Learning (CoRL)}, pages 599--609, 2025.

\bibitem[Hu et~al.(2025)Hu, Guo, Wang, Chen, Wang, Zhang, Sreenath, Lu, and
  Chen]{vpp}
Yucheng Hu, Yanjiang Guo, Pengchao Wang, Xiaoyu Chen, Yen-Jen Wang, Jianke
  Zhang, Koushil Sreenath, Chaochao Lu, and Jianyu Chen.
\newblock Video prediction policy: A generalist robot policy with predictive
  visual representations.
\newblock In \emph{International Conference on Machine Learning (ICML)}, 2025.

\bibitem[James and Davison(2022)]{arm}
Stephen James and Andrew~J. Davison.
\newblock {Q-Attention}: Enabling efficient learning for vision-based robotic
  manipulation.
\newblock \emph{IEEE Robotics and Automation Letters}, 7\penalty0 (2):\penalty0
  1612--1619, 2022.

\bibitem[James et~al.(2022)James, Wada, Laidlow, and Davison]{c2farm}
Stephen James, Kentaro Wada, Tristan Laidlow, and Andrew~J. Davison.
\newblock Coarse-to-fine {Q}-attention: Efficient learning for visual robotic
  manipulation via discretisation.
\newblock In \emph{IEEE/CVF Conference on Computer Vision and Pattern
  Recognition (CVPR)}, pages 13729--13738, 2022.

\bibitem[Johannink et~al.(2019)Johannink, Bahl, Nair, Luo, Kumar, Loskyll,
  Ojea, Solowjow, and Levine]{johannink}
Tobias Johannink, Shikhar Bahl, Ashvin Nair, Jianlan Luo, Avinash Kumar,
  Matthias Loskyll, Juan~Aparicio Ojea, Eugen Solowjow, and Sergey Levine.
\newblock Residual reinforcement learning for robot control.
\newblock In \emph{IEEE International Conference on Robotics and Automation
  (ICRA)}, pages 6023--6029, 2019.

\bibitem[Johansson and Flanagan(2009)]{johansson2009}
Roland~S. Johansson and J.~Randall Flanagan.
\newblock Coding and use of tactile signals from the fingertips in object
  manipulation tasks.
\newblock \emph{Nature Reviews Neuroscience}, 10\penalty0 (5):\penalty0
  345--359, 2009.

\bibitem[Johansson et~al.(2001)Johansson, Westling, B{\"a}ckstr{\"o}m, and
  Flanagan]{johansson2001}
Roland~S. Johansson, G{\"o}ran Westling, Anders B{\"a}ckstr{\"o}m, and
  J.~Randall Flanagan.
\newblock Eye--hand coordination in object manipulation.
\newblock \emph{Journal of Neuroscience}, 21\penalty0 (17):\penalty0
  6917--6932, 2001.

\bibitem[Johns(2021)]{johns}
Edward Johns.
\newblock Coarse-to-fine imitation learning: Robot manipulation from a single
  demonstration.
\newblock In \emph{IEEE International Conference on Robotics and Automation
  (ICRA)}, 2021.

\bibitem[Karino et~al.(2020)Karino, Ohmura, and Kuniyoshi]{criticalstates}
Izumi Karino, Yoshiyuki Ohmura, and Yasuo Kuniyoshi.
\newblock Identifying critical states by the action-based variance of expected
  return.
\newblock In \emph{Artificial Neural Networks and Machine Learning -- {ICANN}
  2020}, pages 366--378. Springer, 2020.

\bibitem[Ke et~al.(2024)Ke, Zhang, Deshpande, Srinivasa, and Gupta]{ccil}
Liyiming Ke, Yunchu Zhang, Abhay Deshpande, Siddhartha Srinivasa, and Abhishek
  Gupta.
\newblock {CCIL}: Continuity-based data augmentation for corrective imitation
  learning.
\newblock In \emph{International Conference on Learning Representations
  (ICLR)}, 2024.

\bibitem[Kim and Park(2026)]{impactvla}
Jinwoong Kim and Sangjin Park.
\newblock {IMPACT-VLA}: Interaction-aware multimodal propagation attribution
  via counterfactual trajectories for vision-language-action policies.
\newblock \emph{arXiv preprint arXiv:2609.15005}, 2026.

\bibitem[Kim et~al.(2024)Kim, Pertsch, Karamcheti, Xiao, Balakrishna, Nair,
  Rafailov, Foster, Sanketi, Vuong, et~al.]{openvla}
Moo~Jin Kim, Karl Pertsch, Siddharth Karamcheti, Ted Xiao, Ashwin Balakrishna,
  Suraj Nair, Rafael Rafailov, Ethan~P. Foster, Pannag~R. Sanketi, Quan Vuong,
  et~al.
\newblock {OpenVLA}: An open-source vision-language-action model.
\newblock In \emph{Conference on Robot Learning (CoRL)}, pages 2679--2713,
  2024.

\bibitem[Kim et~al.(2025)Kim, Finn, and Liang]{oft}
Moo~Jin Kim, Chelsea Finn, and Percy Liang.
\newblock Fine-tuning vision-language-action models: Optimizing speed and
  success.
\newblock In \emph{Robotics: Science and Systems (RSS)}, 2025.

\bibitem[Kim et~al.(2026)Kim, Gao, Lin, Lin, Ge, Lam, Liang, Song, Liu, Finn,
  et~al.]{cosmospolicy}
Moo~Jin Kim, Yihuai Gao, Tsung-Yi Lin, Yen-Chen Lin, Yunhao Ge, Grace Lam,
  Percy Liang, Shuran Song, Ming-Yu Liu, Chelsea Finn, et~al.
\newblock {Cosmos Policy}: Fine-tuning video models for visuomotor control and
  planning.
\newblock In \emph{International Conference on Learning Representations
  (ICLR)}, 2026.

\bibitem[Laskey et~al.(2017)Laskey, Lee, Fox, Dragan, and Goldberg]{dart}
Michael Laskey, Jonathan Lee, Roy Fox, Anca Dragan, and Ken Goldberg.
\newblock {DART}: Noise injection for robust imitation learning.
\newblock In \emph{Conference on Robot Learning (CoRL)}, pages 143--156, 2017.

\bibitem[Li et~al.(2026)Li, Zuo, Yu, Zhang, Yang, Zhang, Zhu, Zhang, Chen, Cui,
  et~al.]{simplevlarl}
Haozhan Li, Yuxin Zuo, Jiale Yu, Yuhao Zhang, Zhaohui Yang, Kaiyan Zhang,
  Xuekai Zhu, Yuchen Zhang, Tianxing Chen, Ganqu Cui, et~al.
\newblock {SimpleVLA-RL}: Scaling {VLA} training via reinforcement learning.
\newblock In \emph{International Conference on Learning Representations
  (ICLR)}, 2026.

\bibitem[Li et~al.(2025)Li, Gao, Sadigh, and Song]{uva}
Shuang Li, Yihuai Gao, Dorsa Sadigh, and Shuran Song.
\newblock Unified video action model.
\newblock In \emph{Robotics: Science and Systems (RSS)}, 2025.

\bibitem[Li et~al.(2024)Li, Hsu, Gu, Mees, Pertsch, Walke, Fu, Lunawat, Sieh,
  Kirmani, et~al.]{simplerenv}
Xuanlin Li, Kyle Hsu, Jiayuan Gu, Oier Mees, Karl Pertsch, Homer~Rich Walke,
  Chuyuan Fu, Ishikaa Lunawat, Isabel Sieh, Sean Kirmani, et~al.
\newblock Evaluating real-world robot manipulation policies in simulation.
\newblock In \emph{Conference on Robot Learning (CoRL)}, pages 3705--3728,
  2024.

\bibitem[Liang et~al.(2025)Liang, Tokmakov, Liu, Sudhakar, Shah, Ambrus, and
  Vondrick]{videogenpolicy}
Junbang Liang, Pavel Tokmakov, Ruoshi Liu, Sruthi Sudhakar, Paarth Shah, Rares
  Ambrus, and Carl Vondrick.
\newblock Video generators are robot policies.
\newblock \emph{arXiv preprint arXiv:2508.00795}, 2025.

\bibitem[Lin et~al.(2017)Lin, Hong, Liao, Shih, Liu, and Sun]{linattack}
Yen-Chen Lin, Zhang-Wei Hong, Yuan-Hong Liao, Meng-Li Shih, Ming-Yu Liu, and
  Min Sun.
\newblock Tactics of adversarial attack on deep reinforcement learning agents.
\newblock In \emph{International Joint Conference on Artificial Intelligence
  (IJCAI)}, pages 3756--3762, 2017.

\bibitem[Lin et~al.(2025)Lin, Liang, Xu, Liu, Wang, Luo, Shi, Li, Yang, and
  Tu]{criticaltokens}
Zicheng Lin, Tian Liang, Jiahao Xu, Qiuzhi Liu, Xing Wang, Ruilin Luo, Chufan
  Shi, Siheng Li, Yujiu Yang, and Zhaopeng Tu.
\newblock Critical tokens matter: Token-level contrastive estimation enhances
  {LLM}'s reasoning capability.
\newblock In \emph{International Conference on Machine Learning (ICML)}, pages
  37906--37918, 2025.

\bibitem[Liu et~al.(2023)Liu, Zhu, Gao, Feng, Liu, Zhu, and Stone]{libero}
Bo Liu, Yifeng Zhu, Chongkai Gao, Yihao Feng, Qiang Liu, Yuke Zhu, and Peter
  Stone.
\newblock {LIBERO}: Benchmarking knowledge transfer for lifelong robot
  learning.
\newblock In \emph{Advances in Neural Information Processing Systems (NeurIPS),
  Datasets and Benchmarks Track}, 2023.

\bibitem[Liu et~al.(2025{\natexlab{a}})Liu, Gao, Wei, Chen, Liao, Wu, Yu, and
  Wang]{rl4vla}
Jijia Liu, Feng Gao, Bingwen Wei, Xinlei Chen, Qingmin Liao, Yi Wu, Chao Yu,
  and Yu Wang.
\newblock What can {RL} bring to {VLA} generalization? {An} empirical study.
\newblock In \emph{Advances in Neural Information Processing Systems
  (NeurIPS)}, 2025{\natexlab{a}}.

\bibitem[Liu et~al.(2026{\natexlab{a}})Liu, Li, Shu, Wang, Chao, Chen, and
  Shen]{perfectdemo}
Mingyu Liu, Zeju Li, Jiuhe Shu, Hanqing Wang, Yuhao Chao, Hao Chen, and Chunhua
  Shen.
\newblock Perfect demo makes poor teacher: Learning robust alignment from
  critical motion segments.
\newblock \emph{arXiv preprint arXiv:2606.15587}, 2026{\natexlab{a}}.

\bibitem[Liu et~al.(2025{\natexlab{b}})Liu, Hamid, Xie, Lee, Du, and Finn]{bid}
Yuejiang Liu, Jubayer~Ibn Hamid, Annie Xie, Yoonho Lee, Maximilian Du, and
  Chelsea Finn.
\newblock Bidirectional decoding: Improving action chunking via guided
  test-time sampling.
\newblock In \emph{International Conference on Learning Representations
  (ICLR)}, 2025{\natexlab{b}}.

\bibitem[Liu et~al.(2026{\natexlab{b}})Liu, Zhang, Liu, and
  Boularias]{foresightrrl}
Yuhan Liu, Xinyu Zhang, Litao Liu, and Abdeslam Boularias.
\newblock Foresight residual {RL} for long-horizon robot manipulation with
  vision-language-action models.
\newblock In \emph{IEEE/RSJ International Conference on Intelligent Robots and
  Systems (IROS)}, 2026{\natexlab{b}}.

\bibitem[Lu et~al.(2025)Lu, Guo, Zhang, Zhou, Jiang, Gao, Tang, and
  Wang]{vlarl}
Guanxing Lu, Wenkai Guo, Chubin Zhang, Yuheng Zhou, Haonan Jiang, Zifeng Gao,
  Yansong Tang, and Ziwei Wang.
\newblock {VLA-RL}: Towards masterful and general robotic manipulation with
  scalable reinforcement learning.
\newblock \emph{arXiv preprint arXiv:2505.18719}, 2025.

\bibitem[Nasiriany et~al.(2024)Nasiriany, Maddukuri, Zhang, Parikh, Lo, Joshi,
  Mandlekar, and Zhu]{robocasa}
Soroush Nasiriany, Abhiram Maddukuri, Lance Zhang, Adeet Parikh, Aaron Lo,
  Abhishek Joshi, Ajay Mandlekar, and Yuke Zhu.
\newblock {RoboCasa}: Large-scale simulation of household tasks for generalist
  robots.
\newblock In \emph{Robotics: Science and Systems (RSS)}, 2024.

\bibitem[Nasiriany et~al.(2026)Nasiriany, Nasiriany, Maddukuri, and
  Zhu]{robocasa365}
Soroush Nasiriany, Sepehr Nasiriany, Abhiram Maddukuri, and Yuke Zhu.
\newblock {RoboCasa365}: A large-scale simulation framework for training and
  benchmarking generalist robots.
\newblock In \emph{International Conference on Learning Representations
  (ICLR)}, 2026.

\bibitem[Nie et~al.(2026)Nie, Li, Liu, Lao, Zhang, Zhang, and Huang]{pacechunk}
Junnan Nie, Jiayi Li, Chenghao Liu, Junyi Lao, Jiachen Zhang, Tianle Zhang, and
  Songfang Huang.
\newblock {PACE}: Phase-aware chunk execution for robot policies with action
  chunking.
\newblock In \emph{Advances in Neural Information Processing Systems
  (NeurIPS)}, 2026.

\bibitem[{NVIDIA} et~al.(2025){NVIDIA}, Bjorck, Casta{\~n}eda, Cherniadev, Da,
  Ding, Fan, Fang, Fox, Hu, et~al.]{gr00t}
{NVIDIA}, Johan Bjorck, Fernando Casta{\~n}eda, Nikita Cherniadev, Xingye Da,
  Runyu Ding, Linxi~``Jim'' Fan, Yu Fang, Dieter Fox, Fengyuan Hu, et~al.
\newblock {GR00T N1}: An open foundation model for generalist humanoid robots.
\newblock \emph{arXiv preprint arXiv:2503.14734}, 2025.

\bibitem[Ross and Bagnell(2010)]{rossbagnell}
St{\'e}phane Ross and J.~Andrew Bagnell.
\newblock Efficient reductions for imitation learning.
\newblock In \emph{International Conference on Artificial Intelligence and
  Statistics (AISTATS)}, pages 661--668, 2010.

\bibitem[Ross et~al.(2011)Ross, Gordon, and Bagnell]{dagger}
St{\'e}phane Ross, Geoffrey~J. Gordon, and J.~Andrew Bagnell.
\newblock A reduction of imitation learning and structured prediction to
  no-regret online learning.
\newblock In \emph{International Conference on Artificial Intelligence and
  Statistics (AISTATS)}, pages 627--635, 2011.

\bibitem[Schulman et~al.(2017)Schulman, Wolski, Dhariwal, Radford, and
  Klimov]{ppo}
John Schulman, Filip Wolski, Prafulla Dhariwal, Alec Radford, and Oleg Klimov.
\newblock Proximal policy optimization algorithms.
\newblock \emph{arXiv preprint arXiv:1707.06347}, 2017.

\bibitem[Shao et~al.(2024)Shao, Wang, Zhu, Xu, Song, Bi, Zhang, Zhang, Li, Wu,
  et~al.]{grpo}
Zhihong Shao, Peiyi Wang, Qihao Zhu, Runxin Xu, Junxiao Song, Xiao Bi, Haowei
  Zhang, Mingchuan Zhang, Y.~K. Li, Y. Wu, et~al.
\newblock {DeepSeekMath}: Pushing the limits of mathematical reasoning in open
  language models.
\newblock \emph{arXiv preprint arXiv:2402.03300}, 2024.

\bibitem[Shi et~al.(2023)Shi, Sharma, Zhao, and Finn]{awe}
Lucy~Xiaoyang Shi, Archit Sharma, Tony~Z. Zhao, and Chelsea Finn.
\newblock Waypoint-based imitation learning for robotic manipulation.
\newblock In \emph{Conference on Robot Learning (CoRL)}, pages 2195--2209,
  2023.

\bibitem[Shridhar et~al.(2022)Shridhar, Manuelli, and Fox]{peract}
Mohit Shridhar, Lucas Manuelli, and Dieter Fox.
\newblock {Perceiver-Actor}: A multi-task transformer for robotic manipulation.
\newblock In \emph{Conference on Robot Learning (CoRL)}, pages 785--799, 2022.

\bibitem[Silver et~al.(2018)Silver, Allen, Tenenbaum, and Kaelbling]{silver}
Tom Silver, Kelsey Allen, Josh Tenenbaum, and Leslie Kaelbling.
\newblock Residual policy learning.
\newblock \emph{arXiv preprint arXiv:1812.06298}, 2018.

\bibitem[Simchowitz et~al.(2025)Simchowitz, Pfrommer, and
  Jadbabaie]{simchowitz}
Max Simchowitz, Daniel Pfrommer, and Ali Jadbabaie.
\newblock The pitfalls of imitation learning when actions are continuous.
\newblock \emph{arXiv preprint arXiv:2503.09722}, 2025.

\bibitem[Singh et~al.(2026)Singh, Caniot, Tokekar, and Abi-Farraj]{arc}
Anukriti Singh, Maxime Caniot, Pratap Tokekar, and Firas Abi-Farraj.
\newblock When, where, and what to correct: Human-guided adaptive residual
  correction for robot policies.
\newblock \emph{arXiv preprint arXiv:2610.37547}, 2026.

\bibitem[Wang et~al.(2025{\natexlab{a}})Wang, Yu, Gao, Zheng, Liu, Lu, Dang,
  Chen, Yang, Zhang, et~al.]{beyond8020}
Shenzhi Wang, Le Yu, Chang Gao, Chujie Zheng, Shixuan Liu, Rui Lu, Kai Dang,
  Xionghui Chen, Jianxin Yang, Zhenru Zhang, et~al.
\newblock Beyond the 80/20 rule: High-entropy minority tokens drive effective
  reinforcement learning for {LLM} reasoning.
\newblock In \emph{Advances in Neural Information Processing Systems
  (NeurIPS)}, 2025{\natexlab{a}}.

\bibitem[Wang et~al.(2025{\natexlab{b}})Wang, Zhou, Song, Huang, Shu, and
  Ma]{vlatest}
Zhijie Wang, Zhehua Zhou, Jiayang Song, Yuheng Huang, Zhan Shu, and Lei Ma.
\newblock {VLATest}: Testing and evaluating vision-language-action models for
  robotic manipulation.
\newblock \emph{Proceedings of the ACM on Software Engineering}, 2\penalty0
  ({FSE}):\penalty0 1615--1638, 2025{\natexlab{b}}.

\bibitem[Wen et~al.(2021)Wen, Lin, Qian, Gao, and Jayaraman]{keyframe}
Chuan Wen, Jierui Lin, Jianing Qian, Yang Gao, and Dinesh Jayaraman.
\newblock Keyframe-focused visual imitation learning.
\newblock In \emph{International Conference on Machine Learning (ICML)}, pages
  11123--11133, 2021.

\bibitem[Xiao et~al.(2025)Xiao, Lin, Peng, Xue, He, Xie, Hu, Wu, Luo, Fan, Shi,
  and Zhu]{pld}
Wenli Xiao, Haotian Lin, Andy Peng, Haoru Xue, Tairan He, Yuqi Xie, Fengyuan
  Hu, Jimmy Wu, Zhengyi Luo, Linxi Fan, Guanya Shi, and Yuke Zhu.
\newblock Self-improving vision-language-action models with data generation via
  residual {RL}.
\newblock \emph{arXiv preprint arXiv:2511.00091}, 2025.

\bibitem[Xu et~al.(2026{\natexlab{a}})Xu, Shang, Wang, and
  Ferrara]{silentdrift}
Bingxin Xu, Yuzhang Shang, Binghui Wang, and Emilio Ferrara.
\newblock {SilentDrift}: Exploiting action chunking for stealthy backdoor
  attacks on vision-language-action models.
\newblock In \emph{Findings of the Association for Computational Linguistics
  (ACL)}, 2026{\natexlab{a}}.

\bibitem[Xu et~al.(2025{\natexlab{a}})Xu, Li, Luo, and Levine]{rldg}
Charles Xu, Qiyang Li, Jianlan Luo, and Sergey Levine.
\newblock {RLDG}: Robotic generalist policy distillation via reinforcement
  learning.
\newblock In \emph{Robotics: Science and Systems (RSS)}, 2025{\natexlab{a}}.

\bibitem[Xu et~al.(2026{\natexlab{b}})Xu, Springenberg, Equi, Amin, Esmail,
  Levine, and Ke]{rltoken}
Charles Xu, Jost~Tobias Springenberg, Michael Equi, Ali Amin, Adnan Esmail,
  Sergey Levine, and Liyiming Ke.
\newblock {RL} token: Bootstrapping online {RL} with vision-language-action
  models.
\newblock \emph{arXiv preprint arXiv:2604.23073}, 2026{\natexlab{b}}.

\bibitem[Xu et~al.(2025{\natexlab{b}})Xu, Zhai, Kong, Fu, Gordon, An, and
  Busam]{stare}
Feng Xu, Guangyao Zhai, Xin Kong, Tingzhong Fu, Daniel F.~N. Gordon, Xueli An,
  and Benjamin Busam.
\newblock {STARE-VLA}: Progressive stage-aware reinforcement for fine-tuning
  vision-language-action models.
\newblock \emph{arXiv preprint arXiv:2512.05107}, 2025{\natexlab{b}}.

\bibitem[Yamabe and Sakuma(2026)]{yamabe}
Shojiro Yamabe and Jun Sakuma.
\newblock Are vision-language-action models robust to one-step observation
  perturbations?
\newblock \emph{arXiv preprint arXiv:2609.32550}, 2026.

\bibitem[Ye et~al.(2026)Ye, Ge, Zheng, Gao, Yu, Kurian, Indupuru, Tan, Zhu,
  Xiang, et~al.]{dreamzero}
Seonghyeon Ye, Yunhao Ge, Kaiyuan Zheng, Shenyuan Gao, Sihyun Yu, George
  Kurian, Suneel Indupuru, You~Liang Tan, Chuning Zhu, Jiannan Xiang, et~al.
\newblock World action models are zero-shot policies.
\newblock \emph{arXiv preprint arXiv:2602.15922}, 2026.

\bibitem[Yuan et~al.(2025)Yuan, Mu, Tao, Fang, Zhang, and Su]{policydecorator}
Xiu Yuan, Tongzhou Mu, Stone Tao, Yunhao Fang, Mengke Zhang, and Hao Su.
\newblock {Policy Decorator}: Model-agnostic online refinement for large policy
  model.
\newblock In \emph{International Conference on Learning Representations
  (ICLR)}, 2025.

\bibitem[Zhang et~al.(2025)Zhang, Xu, Liu, Yu, Li, Gao, Fei, Yin, Wu, Jiang,
  and Qiu]{vlabench}
Shiduo Zhang, Zhe Xu, Peiju Liu, Xiaopeng Yu, Yuan Li, Qinghui Gao, Zhaoye Fei,
  Zhangyue Yin, Zuxuan Wu, Yu-Gang Jiang, and Xipeng Qiu.
\newblock {VLABench}: A large-scale benchmark for language-conditioned robotics
  manipulation with long-horizon reasoning tasks.
\newblock In \emph{IEEE/CVF International Conference on Computer Vision
  (ICCV)}, pages 11142--11152, 2025.

\bibitem[Zhao et~al.(2023)Zhao, Kumar, Levine, and Finn]{act}
Tony~Z. Zhao, Vikash Kumar, Sergey Levine, and Chelsea Finn.
\newblock Learning fine-grained bimanual manipulation with low-cost hardware.
\newblock In \emph{Robotics: Science and Systems (RSS)}, 2023.

\bibitem[Zhou et~al.(2025)Zhou, Xu, Tie, Chen, Zhang, Chu, Zhou, and
  Sun]{liberopro}
Xueyang Zhou, Yangming Xu, Guiyao Tie, Yongchao Chen, Guowen Zhang, Duanfeng
  Chu, Pan Zhou, and Lichao Sun.
\newblock {LIBERO-PRO}: Towards robust and fair evaluation of
  vision-language-action models beyond memorization.
\newblock \emph{arXiv preprint arXiv:2510.03827}, 2025.

\bibitem[Zhou et~al.(2026)Zhou, Gao, Wu, Zheng, and Qiang]{temporalgrpo}
Yao Zhou, Hang Gao, Fengge Wu, Changwen Zheng, and Wenwen Qiang.
\newblock Temporal {GRPO}: Beyond trajectory-level credit in
  vision-language-action reinforcement learning.
\newblock \emph{arXiv preprint arXiv:2608.13026}, 2026.

\bibitem[Zhu et~al.(2025)Zhu, Yu, Feng, Burchfiel, Shah, and Gupta]{uwm}
Chuning Zhu, Raymond Yu, Siyuan Feng, Benjamin Burchfiel, Paarth Shah, and
  Abhishek Gupta.
\newblock Unified world models: Coupling video and action diffusion for
  pretraining on large robotic datasets.
\newblock In \emph{Robotics: Science and Systems (RSS)}, 2025.

\bibitem[Zitkovich et~al.(2023)Zitkovich, Yu, Xu, Xu, Xiao, Xia, Wu, Wohlhart,
  Welker, Wahid, et~al.]{rt2}
Brianna Zitkovich, Tianhe Yu, Sichun Xu, Peng Xu, Ted Xiao, Fei Xia, Jialin Wu,
  Paul Wohlhart, Stefan Welker, Ayzaan Wahid, et~al.
\newblock {RT-2}: Vision-language-action models transfer web knowledge to
  robotic control.
\newblock In \emph{Conference on Robot Learning (CoRL)}, pages 2165--2183,
  2023.

\end{thebibliography}
}

\clearpage
\setcounter{section}{0}
\setcounter{table}{0}
\setcounter{figure}{0}
\renewcommand{\thesection}{S\arabic{section}}
\renewcommand{\thetable}{S\arabic{table}}
\renewcommand{\thefigure}{S\arabic{figure}}
\renewcommand{\theHsection}{S\arabic{section}}
\renewcommand{\theHtable}{S\arabic{table}}
\renewcommand{\theHfigure}{S\arabic{figure}}
\renewcommand{\topfraction}{0.8}
\renewcommand{\dbltopfraction}{0.8}
\renewcommand{\textfraction}{0.2}
\renewcommand{\floatpagefraction}{0.9}
\renewcommand{\dblfloatpagefraction}{0.8}
\setcounter{dbltopnumber}{3}
\raggedbottom
\hyphenation{timing}
\maketitlesupplementary

\section{Overview}
\label{sec:supp-overview}

This supplement gives the details and the results that the main paper refers to.
Sections, figures and tables of the main paper are cited by their main-paper numbers (\eg, Sec.~3.3, Fig.~2); those of the supplement carry an S.
\begin{itemize}
\item \Cref{sec:supp-impl} (Sec.~3): execution of the policies (\cref{tab:models}), noise seeds, the RoboCasa setup, rendering, phase rules, branches, the residual and its training (\cref{tab:rlhyper}), the pools of initial states (\cref{tab:cells}) and the statistics.
\item \Cref{sec:supp-breaking} (Sec.~4.1): the perturbation loss per policy and task, by the hand's displacement and by the time to the first closure (\cref{fig:supp-breaking}), the phase contrasts, sensitivity analyses (\cref{tab:sens,tab:permodel-break}) and differences without a push, including the rendering of tasks 2, 3, 8 and 9 (\cref{tab:noise}).
It also covers what the push does, the timing of free-motion pushes (\cref{tab:freetime}), the displacement of the target in the wrist image (\cref{tab:pixels}) and what a push leaves for the grasp (\cref{tab:close}).
It ends with outcomes by failure type, push direction, other benchmarks (\cref{tab:gen,tab:gen-other,tab:disp,tab:rc-noise}), push types (\cref{tab:ptype}) and push timing (\cref{fig:supp-sweep}).
\item \Cref{sec:supp-fixing} (Secs.~4.2 and 4.3): the held-out half of the initial states (\cref{tab:split-windows,tab:split-contrasts,tab:split-fine}), the closure windows split by attempt (\cref{tab:attempt}), what the second-object failures are, and the time left after the second grasp.
It also covers the per-policy numbers of \cref{fig:supp-fixing}b (\cref{tab:permodel}), single cells and training pools, and RoboCasa (\cref{tab:rc-cells,tab:rcfix}).
\item \Cref{sec:supp-mech} (Sec.~5): the commanded and realized corrections, the controller, contact and closure, the distance to a workable grasp and the differences between the policies.
It also covers the closed-loop model (\cref{tab:model}), the delayed closure after a push (\cref{tab:delay}), the model for the two WAMs and RoboCasa (\cref{tab:rc-model}), the execution length (\cref{tab:exec}) and changes of the gain, the controller and contact (\cref{tab:loop}).
It ends with fixing (how far a residual can move the hand, fixed corrections, the training signal, exploration held in one direction, the first grasp and what can be learned in each window), the single-query probes and retraining with recovery segments (\cref{tab:recov}).
\item \Cref{sec:supp-why} (Sec.~5, Other explanations): the three intuitive explanations (\cref{tab:why,fig:supp-why}): for H1 the demonstrations, the fine-tunes A--D and their fragility; for H2 the delayed feedback, the hand offsets and the held wrist image (\cref{tab:fw}); for H3 the finer windows and the steering check (\cref{tab:h3}).
\item \Cref{sec:supp-real} (Sec.~4.1): the real-robot rollouts (\cref{fig:supp-real,tab:real}).
\end{itemize}
All values are in percentage points (pp) unless stated otherwise.

\section{Implementation details}
\label{sec:supp-impl}

\subsection{Policies, execution and noise seeds}
\label{sec:supp-exec}
\begin{table}[t]
\centering
\small
\setlength{\tabcolsep}{3.2pt}
\begin{tabular}{@{}llccc@{}}
\toprule
Policy & Action head & $e$ & Success & Used in \\
\midrule
\oft~\cite{oft} & parallel MLP, L1 & 8 & 93.6 & B, F, F$^+$ \\
\piz~\cite{pi0} & flow matching & 5 & 81.4 & B, F, F$^+$ \\
\pizf~\cite{pi05} & flow matching & 5 & 93.6 & B, F, F$^+$ \\
\groot~\cite{gr00t} & DiT flow matching & 8 & 86.4 & B, F$^\dagger$ \\
\cosmos~\cite{cosmospolicy} & video diffusion & 16 & 97.8 & B, F, F$^+$ \\
\rynn~\cite{rynnvla002} & autoregressive & 10 & 91.8 & B, F, F$^+$ \\
\bottomrule
\end{tabular}
\caption{\textbf{Policies.} $e$: actions executed per query; success: our unperturbed runs, 10 tasks $\times$ 50 initial states (\%); B: breaking, F: fixing, F$^+$: finer fixing windows, all on LIBERO-Long; $^\dagger$fails the fixing positive control, reported in \cref{sec:supp-permodel}.}
\label{tab:models}
\end{table}
We use the official LIBERO checkpoints of the six policies (\cref{tab:models}) with the preprocessing of their authors' LIBERO evaluation, and keep them frozen.
\oft~\cite{oft}, \piz~\cite{pi0}, \pizf~\cite{pi05} and \groot~\cite{gr00t} are VLAs, and \cosmos~\cite{cosmospolicy} and \rynn~\cite{rynnvla002} are WAMs.
LIBERO-Long (LIBERO-10) runs at 20\,Hz with delta end-effector control, and an episode ends after 520 steps~\cite{libero}.
Besides LIBERO-Long, the six policies run the breaking measure on LIBERO-Spatial, LIBERO-Object and LIBERO-Goal (\cref{sec:supp-other}).
On RoboCasa, both measures run with \cosmos and \grootsix (\cref{sec:supp-other,sec:supp-robocasa-fix}).

Each policy predicts a chunk of actions and executes its first $e$ actions before it observes the scene again.
\oft executes 8 actions, and its L1 head draws no noise.
\piz and \pizf execute 5 actions, the re-planning interval of the official openpi LIBERO client.
\groot executes 8 of the 16 actions it predicts.
\cosmos executes all 16 actions of its chunk, with 5 denoising steps.
\rynn executes all 10 actions of its chunk, and its action head draws no noise.
As in its official evaluation, its episodes start with 10 no-op steps.

Every policy query draws its noise from a seed that depends only on a salt, the initial state and the time step (the first 48 bits of the SHA-256 hash of the three).
Two rollouts with the same salt therefore draw the same noise at the same step of the same initial state.
Base runs use the salt of the base run; all branches of the breaking measure keep it, except the resampled branch S (\cref{sec:supp-branches}).
The fixing measure trains with one salt per iteration and evaluates with fresh salts (\cref{sec:supp-residual}).

The base run of each initial state records a simulator snapshot before every step.
A branch or an RL rollout restores the snapshot at its start step.
It first executes the rest of the chunk that the base run was executing at that step, so everything before the start repeats the base run.
In tasks 3, 8 and 9 of LIBERO-Long and task 4 of LIBERO-Spatial, the LIBERO environment places fixtures such as the stove or the cabinet at positions that depend on how many times it has been reset before; in four resets with one seed they lie up to 2.3\,cm apart.
A snapshot holds these positions, so every branch and RL rollout runs in the scene of its base run.

\paragraph{RoboCasa.}
RoboCasa follows the evaluation of \cosmos.
The initial states of a task lie in five test kitchens (layout and style), ten in each, with held-out object instances.
Each initial state is a new scene built from a fixed seed, so every process rebuilds the same scene and initial state.
An episode starts with ten no-op steps and ends after 500 steps (600 for CoffeeServeMug and 700 for PnPCounterToSink), and the robot's mobile base stays still.
Breaking uses ten tasks with 50 such initial states each (\cref{sec:supp-other}), and fixing three tasks with further initial states from the same kitchens (\cref{sec:supp-robocasa-fix}).

\cosmos runs its official RoboCasa checkpoint with the settings of that evaluation.
It sees the two third-person cameras and the wrist camera at 224 pixels, together with the gripper and end-effector pose.
Each picture passes once through JPEG compression, as its training images did.
It predicts 32 actions per query and executes the first 16, with 5 denoising steps.
On PnPCabToCounter, the official evaluation script succeeds in 15 of 50 episodes and our implementation in 16 (the two draw different initial states and noise).

A snapshot holds the MuJoCo integration state together with the state of the controller, the gripper, the fixtures (\eg, whether the microwave is on) and the random number generators.
A restore in another process first rebuilds the scene.
Within a control step, robosuite samples its observations inside the last physics substep, 2\,ms before the final state.
We give the policy the final state instead, in base runs and branches alike, so a snapshot is complete and a restore repeats the continuation exactly.

When the GPU renderer draws a state again, a few pixels can differ by one gray level, most of them in reflections.
The breaking measure therefore reuses the pictures that the base run drew whenever a branch is in a state of the base run, so N repeats the base run at every start (\cref{sec:supp-other}).
The fixing measure instead draws its own (\cref{sec:supp-robocasa-fix}).

\paragraph{Rendering.}
LIBERO scenes are drawn either by MuJoCo's EGL renderer on the GPU or by Mesa's software rasterizer on the CPU; the two give slightly different images.
In our checks on LIBERO-Goal, runs restored from the same snapshot repeat each other's simulated state bit for bit.
They do not always repeat the run that saved it: one step after a restore, the joint positions can differ from that run's by up to $4\times10^{-5}$.
Executing the saved actions after a restore repeated three of four runs exactly.
In the fourth, the joint positions differed by up to 0.05 after 60 steps.

The GPU renderer can also draw the same state in two or three versions, with up to 15 pixels of the wrist image one gray level apart.
The version can change between two renders of the same state in a row; the third-person image did not differ.
Restoring a snapshot also leaves the burner flame as the previous episode in the same process ended, until the next step.
In a scene with a stove, the first picture after a restore can therefore show a flame that the state does not have, or miss one.

\paragraph{Renderer by experiment.}
GPU rendering is used for the breaking measure of the four VLAs and all its variants (push timing, push types and directions, the shift of the target in the wrist image, delayed feedback and held wrist image, the control with the scaled approach push, and the runs on LIBERO-Spatial, LIBERO-Object and LIBERO-Goal).
For the two WAMs, it is used for the vertical pushes and the control with the scaled approach push on LIBERO-Long, and for the runs on LIBERO-Spatial, LIBERO-Object and LIBERO-Goal.
Software rendering is used for the breaking measure of the two WAMs on LIBERO-Long; for three tasks per WAM, the base runs that supply the starts are drawn on the GPU.

GPU rendering is also used for the probes and the gain, controller and contact interventions, for the recovery fine-tunes and their control, for most of the fixing measure, and for RoboCasa.
Software rendering is used for the fine-tunes of \cref{sec:supp-h1} and the execution-length ablation.

Within the fixing measure, software rendering is used for the windows anchored at the first closure or opening and the free-motion windows they are compared with, for the finer windows of \piz and \cosmos, and for the CARRY1, RANDOM and REL1 windows of \groot.
It is also used for one of the three training seeds of REL1 (14 cells), CARRY1 (5 cells, two seeds in one of them) and RANDOM (1 cell).

\paragraph{Effect of the renderer.}
Drawing the same unperturbed starts with the other renderer, on a different GPU, changes the success of the six policies by $-2.1$ to $+8.3$\pp on one fixing cell each (pooled $+2.2$\pp\ci{-1.1}{+5.8}).
The other checks also change the GPU along with the renderer.
For six \oft fine-tunes, the change is $-4.0$ to $+2.0$\pp on five tasks, and every 95\% interval includes zero.

When \cosmos starts drawn on the GPU are continued without a push in software, 94.7\% of them end as before ($-0.7$\pp\ci{-3.3}{+2.3}).
The first closure comes at the same step in 94\% of approach starts.
For \rynn the same check gives 88.6\% ($+0.3$\pp\ci{-3.5}{+4.3}), with the first closure within two steps in 97\% of approach starts.
For the same fine-tuned \oft policy, the share of the push offset left at a closure nine or more steps late differs by at most 0.01 between the renderers (two training seeds).
By comparison, the gap between \cosmos and the VLAs on the same measure is 0.13 to 0.19.

For the fine-tunes B, C and D of \cref{sec:supp-h1} and the first training seed, the renderer changes the success by $-2.0$ to $-0.8$\pp on the same five tasks.
The differences B $-$ C, B $-$ A and D $-$ A change by $+1.2$\ci{-4.0}{+6.4}, $+0.4$\ci{-4.8}{+5.6} and $0.0$\pp\ci{-5.2}{+5.6}.
For the second seed, the change is $-1.2$ to $+4.4$\pp, and the three differences change by $+4.8$\ci{-0.8}{+10.4}, $+8.0$\ci{+1.6}{+14.8} and $+2.4$\pp\ci{-4.4}{+9.6}.

The change in B $-$ A comes almost entirely from task~4, where B succeeds at 38 of 50 initial states in software and at 23 on the GPU.
B stays 30 and 38\pp below A with the two renderers.
With the same renderer, another GPU changes 10 to 12\% of the outcomes of A, as many as the change of renderer (8 to 16\%).

On the five tasks drawn with both renderers, the two seeds of A lie 11.6\pp\ci{6.0}{17.2} and 5.2\pp\ci{-0.4}{+10.8} below the official \oft checkpoint when all are drawn on the GPU.
When A is drawn in software, they lie 12.0 and 8.0\pp below.
Between one recovery fine-tune and its control, the difference in success on two tasks changed by 10\pp\ci{2}{18} with the renderer.
All comparisons between the recovery fine-tunes and their control are therefore drawn on the GPU.

In the fixing measure, the $2{\times}2$ windows use GPU-rendered runs only.
Restricting CARRY1, REL1 and RANDOM to GPU-rendered runs changes their learned rescue by at most 0.6\pp, and REL1 $-$ FREE1 from $-10.6$ to $-8.8$\pp.
The windows anchored at the first closure or opening are compared with free-motion windows that are trained and evaluated in software as well.
For \oft, \pizf and \rynn, the learned rescue of these free-motion windows minus that of the GPU-rendered ones is $+1.7$\pp\ci{-3.6}{+6.9} for FREE1 and $-5.2$\pp\ci{-12.9}{+2.5} for FREE2 (two training seeds each).

In the six cells of the finer windows of \piz and \cosmos, the free-motion windows are also trained with software rendering.
Their learned rescue minus that of the GPU-rendered ones is $+3.0$\pp\ci{-4.2}{+10.3} for FREE1 and $-2.2$\pp\ci{-9.7}{+5.4} for FREE2.
For FREE1 of \piz alone it is $+8.3$\pp\ci{+1.9}{+14.7} ($p=0.011$).

\subsection{Phase rules}
\label{sec:supp-phases}
All rules read the base run's simulator state and commanded actions.
\emph{Free motion} is a step at which the gripper is commanded open and every object is more than 12\,cm from the hand.
A \emph{grasp onset} is a step at which the gripper command switches from open to closed while an object is within 12\,cm of the hand at some step within three steps of it.
A \emph{release onset} is a step at which the command switches from closed to open.

On RoboCasa, distances are measured to the task object or to the handle, knob or button of the target fixture.
A task without a gripper closure uses the first contact of the gripper with the target part in place of the grasp onset.

\paragraph{Breaking starts.}
$g$ is the first grasp onset of the base run.
$r$ is the first release onset after $g$ such that a placement goal of the task (an ``on'' or ``in'' predicate) that is false at $g$ holds 15 steps later (or at the end of the episode).
Starts are query steps of the base run.

The free-motion start is a query step $s$ drawn at random (with a generator seeded by the start) among those whose $e{+}8$ steps $[s, s{+}e{+}8)$ are all free motion and end at or before $g$.
The approach start is the last query step at or before $g{-}10$, and the grasp start the query step nearest to $g$ (the earlier one on a tie).
The release start is the query step nearest to $r$, or the last query step of the base run if the run ends before that step.

Of the $4\times10\times50=2{,}000$ base runs, 46 have no $g$ and therefore no approach or grasp start, and 441 have no $r$.
This leaves the $2{,}000+1{,}954+1{,}954+1{,}559=7{,}467$ starts of the four VLAs (\cref{tab:outcomes}).
Of the 46 runs without $g$, 26 are runs of task 5 in which the rule misses the grasp of the book, all successful; the other 20 fail.
With the delayed branches (\cref{sec:supp-branches}), the four VLAs run 134{,}406 rollouts.
The two WAMs add 3{,}787 starts and 68{,}166 rollouts, so the six policies have 11{,}254 starts on LIBERO-Long.

The grasp-onset rule also does not count a closure on a fixture.
In all 200 base runs of task 2, the gripper closes on the stove knob before it grasps the moka pot.
The 33 free-motion starts within 1.5\,s before this closure cost 12.9\pp, against 8.7\pp for the task's other 161 ($+4.2$\pp\ci{-2.5}{+11.1}; intervals from resampling the starts).
Across all tasks, 40 free-motion starts lie within 1.5\,s before a closure that the rule does not count.
Leaving them out changes the free-motion loss pooled over starts from 9.1 to 9.0\pp.

\paragraph{Fixing windows.}
The completion of the first subtask, $c_1$, is the first step at which a goal predicate becomes true and stays true for 10 steps.
A goal that already holds at step 0 counts only if it is undone and redone.
$r_1$ is the last release onset within 15 steps after $c_1$.
Grasp onsets before $r_1$ belong to the first object and those after $r_1$ to the second.
Release onsets after the first grasp onset of the first object and up to $r_1$ belong to the first object.

Windows are 16 steps long.
FREE1 lies before the first grasp onset of the first object, and FREE2 between $r_1{+}2$ and the first grasp onset of the second object.
Both are chosen with every step free motion; if no such window exists, the windows farthest from all objects are used.
GRASP1 and GRASP2 are centered on a grasp onset of their object, and REL1 on a release onset of the first object.

CARRY1 is centered at least 16 steps after a grasp onset of the first object, with the gripper commanded closed over the whole window, and ends by the next release onset.
RANDOM starts at a uniformly random step, and ALL covers the whole episode.
When a run offers several windows of a kind, each training rollout draws one at random.
The evaluation draws one per initial state and uses it for the trained residual, the untrained residual and the frozen policy alike.

The finer windows of Sec.~4.3 are $[o{-}32, o{-}16)$, $[o{-}16, o)$, $[o{-}8, o{+}8)$, $[o, o{+}16)$ and $[o{+}16, o{+}32)$ around a grasp onset $o$ of either object (centers $-1.2$, $-0.4$, $0$, $+0.4$ and $+1.2$\,s).
The same five lie around a release onset of the first object, and the middle three around a release onset of the second object.
A window that would leave the episode is dropped.

\subsection{Breaking: branches and statistics}
\label{sec:supp-branches}
From a start $s$ we run the unpushed branch N (normal feedback) and the unpushed delayed branch D$_0$.
D$_0$ replays N's first $e{+}8$ actions and queries the policy at $s{+}e{+}8$.
For each push direction ($\pm x$, $\pm y$) and size $m\in\{0.5,1.0\}$ we run a pushed branch P: N's first $e$ actions, with $m$ added to the commanded $x$ or $y$ translation of the first four.
A pushed delayed branch PD executes N's first $e{+}8$ actions with the same push.

For the stochastic policies \piz, \pizf and \groot, we also run a branch S that differs from N only by a new noise salt.
A zero-size push (branch Z) checks on a subset of starts that the push procedure itself leaves N unchanged (\cref{tab:noise}).
The environment clips every executed action to $[-1,1]$.
This removes part of a push when the policy's own command is already large (\cref{tab:push}).

The perturbation loss of a start averages its four push directions.
Within a policy--task cell, the loss of a phase is the mean over its starts.
Its interval comes from 2{,}000 bootstrap resamples of the initial states, and the H2 contrast (\cref{sec:supp-h2}) is computed within each resample.
Cells are pooled with a DerSimonian--Laird random-effects model~\cite{dersimonian} weighted by the bootstrap variances.
A cell whose bootstrap standard error is zero gets $0.5/n$, where $n$ is its number of initial states.

The $p$-value of a pooled value is that of its two-sided $z$-test, the pooled mean divided by its standard error.
Finer breakdowns (displacement and timing bins of \cref{fig:supp-breaking}b and c, push directions in \cref{tab:dir}, hand offsets in \cref{tab:offset}) pool all pairs and resample (policy, task, initial state) clusters 2{,}000 times.
Their two-sided $p$-values come from the same resamples.
Throughout, brackets after a value and bars in the figures give its 95\% interval, and a difference is significant when this interval excludes zero.

\subsection{Fixing: residual, training, evaluation and statistics}
\label{sec:supp-residual}
\Cref{tab:rlhyper} lists the settings of the residual and of its training.
The privileged state holds the end-effector position and axis-angle orientation, the two gripper finger positions, each object's position relative to the end effector, the positions of articulated joints and the task's goal predicates.
It is normalized with the mean and standard deviation of the cell's base runs.

\paragraph{Pool of initial states.}
Each cell starts from 100 base runs: the 50 official initial states and 50 others from the same distribution.
If these have fewer than 30 failures, further initial states from the same distribution are run, 64 at a time.
This goes on until the cell has 40 failures or a policy-specific cap of 600 to 1{,}000 initial states is reached.
A cell that fails in fewer than 3\% of its first 100 runs gets no RL (\cosmos on task~0, which fails once).

The pool holds every failure and 50 successes (all 22 successes in \piz task~8, which has no more).
\Cref{tab:cells} lists the pools.
Within each outcome, the initial states are ordered by a hash of their key and assigned alternately to a training and a held-out half.
Training uses only the training half.
An initial state takes part in a window only if its base run contains that window.

\paragraph{Evaluation.}
From the window start of each initial state we run the trained residual (its mean), the untrained residual and the frozen policy alone.
The untrained residual is the residual before training, with zero mean and the initial standard deviation, sampled with its own seed.
All three use the same fresh noise salts: one for \oft and \rynn, which draw no noise, and two for \piz, \pizf, \groot and \cosmos.
The salt of the base run is not used: because the failures were selected on exactly that noise, any change of noise would look like a rescue.

\paragraph{Statistics.}
The gain of a rollout is its success minus the mean success of the frozen-policy rollouts from the same window start.
The gains of an initial state are averaged over its training seeds and evaluation salts.
The rescue of a window is the mean gain over the initial states whose base run failed.
Its learned part is the per-initial-state difference between the trained and the untrained residual.
The $2{\times}2$ contrasts use the initial states that have all four windows FREE1, GRASP1, FREE2 and GRASP2.

Within a cell, intervals come from 4{,}000 bootstrap resamples of the initial states, drawn within each base outcome, and $p$-values from 4{,}000 random sign flips.
Cells are pooled with the DerSimonian--Laird model.
A cell whose bootstrap standard error is zero gets $1.5/n$ for $n$ base failures.
The $p$-value of a pooled contrast is that of its two-sided $z$-test.
A cell passes the positive control if the residual trained at every step (ALL) has a positive rescue with sign-flip $p<0.05$ (\cref{tab:cells}).
The 15 cells of \oft, \piz, \pizf, \cosmos and \rynn pass, and the three of \groot do not.

\paragraph{Restarted runs.}
Each run saves the residual and the optimizer state after every training iteration.
A run can restart from its last saved iteration, with newly seeded random number generators.
A restarted evaluation runs in full.
Of the 917 training runs of the fixing measure on LIBERO-Long, 35 restarted, 27 of them during training.

Leaving out these 27 runs changes the pooled results by at most 1.8\pp and the significance of no learned contrast.
Two trained contrasts with free motion whose intervals ended within 2\pp of zero then include zero.
One is the contrast of CARRY1, on all initial states and on the held-out half.
The other is that of the window 1.2\,s before the first release, on all initial states (\cref{tab:split-fine}).
On RoboCasa none of the 54 training runs, each of 16 iterations, restarted.

\paragraph{Sensitivity to the pooling model.}
We also pool with the Hartung--Knapp--Sidik--Jonkman interval in place of the normal one: a $t$ distribution with $k{-}1$ degrees of freedom and a variance no smaller than DerSimonian--Laird's.
The pooled losses and phase contrasts of breaking for the four VLAs (40 cells) and the $2{\times}2$ fixing contrasts (15 cells) then keep their significance, with one exception.
For example, the learned grasp--free contrast becomes $-10.3$\pp\ci{-16.2}{-4.5}, and approach minus grasp at push 1.0 $+17.4$\pp\ci{12.4}{22.4}.
The exception is the learned FREE2$\,-\,$FREE1 contrast, which becomes $+7.7$\pp\ci{-1.1}{+16.5}.

\begin{table}[tp]
\centering
\small
\setlength{\tabcolsep}{3pt}
\begin{tabular}{@{}lp{5.15cm}@{}}
\toprule
Setting & Value \\
\midrule
Window & 16 steps (0.8\,s); ALL: whole episode \\
Input & privileged state (normalized, clipped to $\pm10$), the frozen policy's next 4 planned actions ($4\times7$), time within the window \\
Network & MLP, 2 hidden layers of 256 units, GELU; output layer initialized to zero \\
Correction & mean $0.3\tanh(\cdot)$ per dimension, added to the 6 translation and rotation commands; gripper unchanged; action clipped to $[-1,1]$ \\
Standard deviation & learned, one per dimension; initial 0.1 (translation) and 0.05 (rotation); kept in $[0.02, 0.6]$ \\
\midrule
Algorithm & GRPO~\cite{grpo} with the clipped objective of PPO~\cite{ppo}, clip 0.2 \\
Iterations & 16 \\
Initial states & 8 per iteration, cycling through the training half \\
Group & 8 rollouts per initial state, one noise salt per iteration \\
Reward & 1 for task success, 0 otherwise \\
Advantage & normalized within the group; groups with equal rewards skipped \\
Update & 4 epochs, minibatches of 256 steps, each rollout weighted equally; Adam, learning rate $3\times10^{-4}$, gradient norm clipped to 1 \\
Seeds & 3 per window, 2 per finer window, 1 for ALL and for every window of \groot \\
\bottomrule
\end{tabular}
\caption{\textbf{Residual and training settings of the fixing measure.}}
\label{tab:rlhyper}
\end{table}

\begin{table}[tp]
\centering
\small
\setlength{\tabcolsep}{3pt}
\begin{tabular}{@{}lrrrlr@{}}
\toprule
& \multicolumn{3}{c}{Base failures} & & \\
\cmidrule(lr){2-4}
Cell & all & 1st & 2nd & ALL rescue (\%) & $p$ \\
\midrule
\multicolumn{6}{@{}l}{\oft} \\
\quad task 0 & 43 & 18 & 25 & $79.1$\,[$67.4$,\,$90.7$] & $<0.001$ \\
\quad task 6 & 42 & 2 & 40 & $76.2$\,[$64.3$,\,$88.1$] & $<0.001$ \\
\quad task 8 & 41 & 3 & 38 & $52.4$\,[$35.4$,\,$68.3$] & $<0.001$ \\
\multicolumn{6}{@{}l}{\piz} \\
\quad task 0 & 47 & 26 & 21 & $17.0$\,[$3.2$,\,$30.9$] & $0.033$ \\
\quad task 6 & 42 & 2 & 40 & $21.4$\,[$10.7$,\,$32.1$] & $<0.001$ \\
\quad task 8 & 78 & 51 & 27 & $53.5$\,[$45.2$,\,$61.5$] & $<0.001$ \\
\multicolumn{6}{@{}l}{\pizf} \\
\quad task 0 & 46 & 19 & 27 & $37.0$\,[$25.0$,\,$50.0$] & $<0.001$ \\
\quad task 6 & 41 & 10 & 31 & $26.8$\,[$17.1$,\,$37.8$] & $<0.001$ \\
\quad task 8 & 38 & 6 & 32 & $43.4$\,[$30.3$,\,$55.9$] & $<0.001$ \\
\multicolumn{6}{@{}l}{\cosmos} \\
\quad task 4 & 19 & 2 & 17 & $55.3$\,[$34.2$,\,$73.7$] & $<0.001$ \\
\quad task 6 & 32 & 4 & 28 & $32.8$\,[$20.3$,\,$45.3$] & $<0.001$ \\
\quad task 8 & 48 & 3 & 45 & $33.9$\,[$22.4$,\,$44.8$] & $<0.001$ \\
\multicolumn{6}{@{}l}{\rynn} \\
\quad task 0 & 46 & 11 & 35 & $73.9$\,[$60.9$,\,$84.8$] & $<0.001$ \\
\quad task 6 & 44 & 1 & 43 & $93.2$\,[$84.1$,\,$100.0$] & $<0.001$ \\
\quad task 8 & 48 & 0 & 48 & $55.2$\,[$42.7$,\,$67.7$] & $<0.001$ \\
\multicolumn{6}{@{}l}{\groot$^\dagger$} \\
\quad task 0 & 41 & 17 & 24 & $12.2$\,[$-1.2$,\,$+25.6$] & $0.124$ \\
\quad task 6 & 40 & 4 & 36 & $10.0$\,[$-5.0$,\,$+25.0$] & $0.270$ \\
\quad task 8 & 40 & 7 & 33 & $8.8$\,[$-6.2$,\,$+23.8$] & $0.304$ \\
\bottomrule
\end{tabular}
\caption{\textbf{Fixing cells.} Base failures in the pool of each policy--task cell, split by the subtask at which the recorded base run failed (1st: the first object is never placed).
ALL rescue: the positive control (residual trained at every step), with its interval and sign-flip $p$; $^\dagger$no \groot cell passes it.}
\label{tab:cells}
\end{table}

\section{Breaking: robustness checks and further results}
\label{sec:supp-breaking}
\begin{table*}[tp]
\centering
\small
\setlength{\tabcolsep}{5pt}
\begin{tabular}{@{}rrccccc@{}}
\toprule
Starts & Cells & Push & Free motion & Approach & Grasp & Release \\
\midrule
\multicolumn{7}{@{}l}{\textit{All starts}} \\
\quad 7{,}467 & 40 & 0.5 & $2.6$\,[$1.4$,\,$3.8$] & $10.1$\,[$7.8$,\,$12.5$] & $2.8$\,[$1.7$,\,$3.8$] & $1.0$\,[$0.4$,\,$1.6$] \\
\quad  &  & 1.0 & $8.8$\,[$6.4$,\,$11.2$] & $31.0$\,[$24.9$,\,$37.1$] & $13.3$\,[$10.5$,\,$16.0$] & $7.1$\,[$5.2$,\,$9.0$] \\
\addlinespace[2pt]
\multicolumn{7}{@{}l}{\textit{Tasks 0, 1, 4, 5, 6, 7 (rendering bit-exact across branches)}} \\
\quad 4{,}517 & 24 & 0.5 & $3.3$\,[$1.7$,\,$4.9$] & $11.0$\,[$7.7$,\,$14.3$] & $1.7$\,[$0.9$,\,$2.5$] & $1.4$\,[$0.5$,\,$2.4$] \\
\quad  &  & 1.0 & $11.3$\,[$7.8$,\,$14.7$] & $33.7$\,[$24.7$,\,$42.8$] & $10.5$\,[$7.4$,\,$13.5$] & $9.6$\,[$6.3$,\,$12.9$] \\
\addlinespace[2pt]
\multicolumn{7}{@{}l}{\textit{Free-motion starts whose unpushed branch touches a fixture or the table dropped}} \\
\quad 7{,}462 & 40 & 0.5 & $2.6$\,[$1.4$,\,$3.8$] & $10.1$\,[$7.8$,\,$12.5$] & $2.8$\,[$1.7$,\,$3.8$] & $1.0$\,[$0.4$,\,$1.6$] \\
\quad  &  & 1.0 & $8.8$\,[$6.5$,\,$11.2$] & $31.0$\,[$24.9$,\,$37.1$] & $13.3$\,[$10.5$,\,$16.0$] & $7.1$\,[$5.2$,\,$9.0$] \\
\addlinespace[2pt]
\multicolumn{7}{@{}l}{\textit{Release starts whose unpushed branch ends within $e{+}8$ steps dropped}} \\
\quad 7{,}416 & 40 & 0.5 & $2.6$\,[$1.4$,\,$3.8$] & $10.1$\,[$7.8$,\,$12.5$] & $2.8$\,[$1.7$,\,$3.8$] & $1.3$\,[$0.5$,\,$2.0$] \\
\quad  &  & 1.0 & $8.8$\,[$6.4$,\,$11.2$] & $31.0$\,[$24.9$,\,$37.1$] & $13.3$\,[$10.5$,\,$16.0$] & $8.0$\,[$5.8$,\,$10.1$] \\
\bottomrule
\end{tabular}
\caption{\textbf{Perturbation loss per phase under the three sensitivity analyses} (pp, DerSimonian--Laird over the policy--task cells of the four VLAs, with intervals; normal feedback).
Starts: starts kept over all phases; cells: policy--task cells.}
\label{tab:sens}
\end{table*}

\begin{figure*}[tp]
\centering
\includegraphics[width=\linewidth]{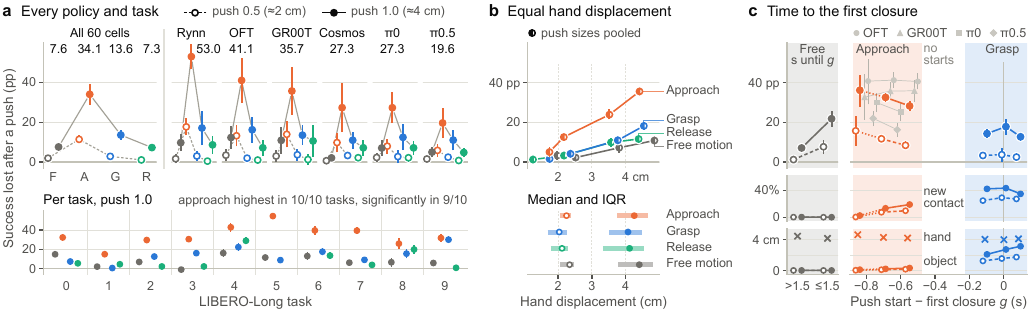}
\caption{\textbf{Breaking.} Perturbation loss; filled: push 1.0, open: push 0.5.
(a)~Six policies, by phase (F free motion, A approach, G grasp, R release): pooled, per policy and per task.
(b)~Four VLAs, by the hand's displacement from the unpushed branch at the first re-observation.
(c)~Four VLAs, by when the push starts relative to the first closure $g$; below: share of pushes that touch something new, and displacement of the hand and of the most-moved object.}
\label{fig:supp-breaking}
\end{figure*}

\begin{table*}[tp]
\centering
\small
\setlength{\tabcolsep}{3.5pt}
\begin{tabular}{@{}llcccccc@{}}
\toprule
Policy & Push & Free motion & Approach & Grasp & Release & Approach $-$ grasp & $p$ \\
\midrule
\multicolumn{8}{@{}l}{\textit{All ten tasks}} \\
\quad \oft & 0.5 & $3.4$\,[$0.3$,\,$6.5$] & $13.2$\,[$7.9$,\,$18.5$] & $2.0$\,[$0.6$,\,$3.4$] & $1.0$\,[$-0.3$,\,$+2.3$] &  &  \\
\quad  & 1.0 & $12.3$\,[$6.7$,\,$17.9$] & $41.1$\,[$29.9$,\,$52.2$] & $16.2$\,[$9.8$,\,$22.6$] & $7.2$\,[$3.2$,\,$11.1$] & $+24.5$\,[$+15.7$,\,$+33.3$] & $<$0.001 \\
\quad \piz & 0.5 & $2.3$\,[$0.0$,\,$4.6$] & $8.0$\,[$4.2$,\,$11.8$] & $2.7$\,[$-0.5$,\,$+6.0$] & $2.2$\,[$0.1$,\,$4.2$] &  &  \\
\quad  & 1.0 & $7.0$\,[$3.2$,\,$10.9$] & $27.3$\,[$19.6$,\,$35.0$] & $12.4$\,[$5.9$,\,$18.9$] & $7.1$\,[$3.6$,\,$10.7$] & $+14.9$\,[$+5.3$,\,$+24.6$] & 0.002 \\
\quad \pizf & 0.5 & $1.5$\,[$0.3$,\,$2.8$] & $5.9$\,[$2.7$,\,$9.0$] & $2.5$\,[$0.6$,\,$4.3$] & $0.8$\,[$0.3$,\,$1.3$] &  &  \\
\quad  & 1.0 & $5.0$\,[$2.3$,\,$7.6$] & $19.6$\,[$12.0$,\,$27.3$] & $11.0$\,[$5.8$,\,$16.2$] & $4.8$\,[$2.4$,\,$7.2$] & $+8.4$\,[$+1.6$,\,$+15.2$] & 0.015 \\
\quad \groot & 0.5 & $3.0$\,[$-0.2$,\,$+6.2$] & $13.9$\,[$7.4$,\,$20.5$] & $3.7$\,[$0.6$,\,$6.8$] & $1.3$\,[$-1.3$,\,$+3.9$] &  &  \\
\quad  & 1.0 & $10.9$\,[$4.2$,\,$17.6$] & $35.7$\,[$23.8$,\,$47.6$] & $13.5$\,[$8.6$,\,$18.4$] & $10.6$\,[$2.7$,\,$18.5$] & $+22.0$\,[$+11.5$,\,$+32.4$] & $<$0.001 \\
\quad \cosmos & 0.5 & $0.7$\,[$0.2$,\,$1.2$] & $9.8$\,[$4.9$,\,$14.7$] & $3.3$\,[$1.5$,\,$5.0$] & $2.2$\,[$0.5$,\,$3.9$] &  &  \\
\quad  & 1.0 & $2.1$\,[$0.6$,\,$3.5$] & $27.3$\,[$15.0$,\,$39.6$] & $11.0$\,[$6.7$,\,$15.3$] & $7.2$\,[$3.3$,\,$11.1$] & $+15.6$\,[$+5.5$,\,$+25.6$] & 0.003 \\
\quad \rynn & 0.5 & $1.6$\,[$-0.7$,\,$+4.0$] & $17.7$\,[$13.4$,\,$22.0$] & $3.0$\,[$0.3$,\,$5.7$] & $0.5$\,[$-0.5$,\,$+1.4$] &  &  \\
\quad  & 1.0 & $9.7$\,[$5.4$,\,$14.0$] & $53.0$\,[$46.9$,\,$59.2$] & $17.1$\,[$8.5$,\,$25.7$] & $8.6$\,[$4.2$,\,$13.1$] & $+36.1$\,[$+25.8$,\,$+46.3$] & $<$0.001 \\
\addlinespace[2pt]
\multicolumn{8}{@{}l}{\textit{Tasks 0, 1, 4, 5, 6, 7 (rendering bit-exact across branches)}} \\
\quad \oft & 0.5 & $5.4$\,[$0.8$,\,$10.0$] & $15.2$\,[$6.8$,\,$23.6$] & $1.1$\,[$0.2$,\,$2.0$] & $1.5$\,[$-0.3$,\,$+3.4$] &  &  \\
\quad  & 1.0 & $17.3$\,[$11.1$,\,$23.4$] & $44.2$\,[$26.5$,\,$61.9$] & $13.0$\,[$5.6$,\,$20.3$] & $10.5$\,[$2.1$,\,$19.0$] &  &  \\
\quad \piz & 0.5 & $2.0$\,[$-1.7$,\,$+5.7$] & $6.9$\,[$1.9$,\,$12.0$] & $1.8$\,[$-0.6$,\,$+4.1$] & $3.1$\,[$-1.0$,\,$+7.2$] &  &  \\
\quad  & 1.0 & $6.7$\,[$1.4$,\,$12.0$] & $27.0$\,[$14.7$,\,$39.3$] & $8.1$\,[$1.8$,\,$14.3$] & $9.4$\,[$3.2$,\,$15.5$] &  &  \\
\quad \pizf & 0.5 & $1.6$\,[$-0.2$,\,$+3.4$] & $4.9$\,[$1.1$,\,$8.7$] & $1.3$\,[$-0.1$,\,$+2.7$] & $0.9$\,[$0.3$,\,$1.6$] &  &  \\
\quad  & 1.0 & $4.6$\,[$1.3$,\,$8.0$] & $19.5$\,[$8.6$,\,$30.4$] & $8.3$\,[$2.4$,\,$14.2$] & $6.5$\,[$2.4$,\,$10.5$] &  &  \\
\quad \groot & 0.5 & $4.5$\,[$1.4$,\,$7.7$] & $18.3$\,[$8.8$,\,$27.9$] & $4.1$\,[$1.7$,\,$6.5$] & $2.1$\,[$-2.4$,\,$+6.6$] &  &  \\
\quad  & 1.0 & $16.8$\,[$7.9$,\,$25.7$] & $44.0$\,[$28.4$,\,$59.5$] & $12.9$\,[$5.3$,\,$20.6$] & $12.3$\,[$0.3$,\,$24.3$] &  &  \\
\bottomrule
\end{tabular}
\caption{\textbf{Perturbation loss per policy} (pp, DerSimonian--Laird over the policy's tasks, with intervals; normal feedback).
The top block gives the per-policy values of Table~2 of the main paper; the bottom block covers the VLAs, whose rendering is bit-exact across branches on these tasks (\cref{sec:supp-noise}).
Approach $-$ grasp: the paired difference at push 1.0, pooled on its own over the policy's tasks, with the $p$ of its two-sided $z$-test.}
\label{tab:permodel-break}
\end{table*}

\begin{table*}[tp]
\centering
\small
\setlength{\tabcolsep}{4.5pt}
\begin{tabular}{@{}llcccccccccccc@{}}
\toprule
& & \multicolumn{10}{c}{Task} & \multicolumn{2}{c}{All starts of the tasks} \\
\cmidrule(lr){3-12}\cmidrule(lr){13-14}
Branches & Policy & 0 & 1 & 2 & 3 & 4 & 5 & 6 & 7 & 8 & 9 & 0, 1, 4--7 & 2, 3, 8, 9 \\
\midrule
D$_0$ vs.\ N & OFT & $0/0$ & $0/0$ & $84/1$ & $4/0$ & $0/0$ & $0/0$ & $0/0$ & $0/0$ & $100/6$ & $28/0$ & $0.0$ & $1.7$ \\
 & GR00T & $0/0$ & $0/0$ & $93/3$ & $6/1$ & $0/0$ & $0/0$ & $0/0$ & $0/0$ & $99/21$ & $34/3$ & $0.0$ & $7.1$ \\
\addlinespace[3pt]
S vs.\ N & GR00T & $10$ & $5$ & $3$ & $12$ & $11$ & $1$ & $7$ & $6$ & $29$ & $19$ & $7.0$ & $16.3$ \\
 & $\pi_{0.5}$ & $1$ & $0$ & $1$ & $3$ & $5$ & $4$ & $9$ & $3$ & $30$ & $6$ & $3.6$ & $10.4$ \\
 & $\pi_0$ & $8$ & $7$ & $9$ & $4$ & $24$ & $11$ & $19$ & $7$ & $25$ & $17$ & $12.7$ & $13.1$ \\
\addlinespace[3pt]
Z & & $0/87$ & $0/10$ & $9/9$ & $1/5$ & $0/7$ & $0/3$ & $0/90$ & $0/5$ & $10/10$ & $8/12$ & $0/202$ & $28/36$ \\
\bottomrule
\end{tabular}
\caption{\textbf{Differences between branches without a push} (\% of starts; 126--200 starts per policy and task; OFT: \oft, GR00T: \groot).
D$_0$ vs.\ N: the unpushed delayed branch (policies with $e{=}8$); per task: actions differ at some step / outcome differs.
S vs.\ N: outcome differs with a new noise salt (stochastic policies).
Z: zero-size pushes that do not repeat N / zero-size pushes run.
Last two columns: share of starts whose outcome differs (Z: counts), over the tasks with bit-exact rendering (0, 1, 4--7) and over the others.}
\label{tab:noise}
\end{table*}

\begin{table*}[tp]
\centering
\small
\setlength{\tabcolsep}{5pt}
\begin{tabular}{@{}llccccccc@{}}
\toprule
& & \multicolumn{3}{c}{Hand offset from N (cm)} & Offset shrinks & New contact & Object & Push removed \\
\cmidrule(lr){3-5}
Phase & Push & after the push & at step $e$ & PD at $e{+}8$ & in PD (\%) & in push (\%) & moved (cm) & by the bound \\
\midrule
Free motion & 0.5 & $1.8$ & $2.3$ & $2.6$ & $0$ & $0$ & $0.0$ & $0.01$ \\
 & 1.0 & $3.5$ & $4.4$ & $5.0$ & $0$ & $0$ & $0.0$ & $0.11$ \\
\addlinespace[2pt]
Approach & 0.5 & $1.8$ & $2.2$ & $2.5$ & $4$ & $8$ & $0.1$ & $0.00$ \\
 & 1.0 & $3.5$ & $4.3$ & $4.9$ & $4$ & $15$ & $0.3$ & $0.06$ \\
\addlinespace[2pt]
Grasp & 0.5 & $1.7$ & $2.0$ & $2.2$ & $3$ & $26$ & $1.5$ & $0.00$ \\
 & 1.0 & $3.4$ & $4.1$ & $4.5$ & $1$ & $39$ & $2.7$ & $0.03$ \\
\addlinespace[2pt]
Release & 0.5 & $1.8$ & $2.1$ & $2.4$ & $5$ & $19$ & $1.3$ & $0.00$ \\
 & 1.0 & $3.4$ & $4.1$ & $4.8$ & $5$ & $25$ & $2.4$ & $0.04$ \\
\bottomrule
\end{tabular}
\caption{\textbf{What the push does} (all pushed pairs).
Hand offset: horizontal distance of the pushed hand from N (median) after the push (step 4), at step $e$ and at $e{+}8$ in the pushed delayed branch PD.
Offset shrinks: the PD offset at $e{+}8$ is below 0.8 of that after the push.
New contact: the pushed branch touches something during the push that N does not.
Object moved: largest displacement of any object relative to N at step $e{+}8$ (median).
Push removed by the bound: mean amount of the push removed per pushed step by the action bound $[-1,1]$ (normalized action units, $x$ and $y$ summed).}
\label{tab:push}
\end{table*}

\begin{table*}[tp]
\centering
\small
\setlength{\tabcolsep}{5pt}
\begin{tabular}{@{}lccccc@{}}
\toprule
& & \multicolumn{2}{c}{More than 1.5\,s before $g$} & \multicolumn{2}{c}{Within 1.5\,s of $g$} \\
\cmidrule(lr){3-4}\cmidrule(lr){5-6}
Policy & Starts & Push 0.5 & Push 1.0 & Push 0.5 & Push 1.0 \\
\midrule
\oft & 441\,/\,56 & $2.0$\,[$-0.1$,\,$+4.0$] & $10.1$\,[$7.7$,\,$12.6$] & $8.9$\,[$2.0$,\,$15.1$] & $29.9$\,[$20.3$,\,$38.6$] \\
\groot & 444\,/\,53 & $0.4$\,[$-2.5$,\,$+3.4$] & $7.2$\,[$3.9$,\,$10.6$] & $17.5$\,[$8.9$,\,$25.9$] & $39.6$\,[$31.9$,\,$47.2$] \\
\piz & 399\,/\,73 & $1.8$\,[$-1.3$,\,$+4.7$] & $5.9$\,[$2.8$,\,$8.7$] & $6.2$\,[$-1.7$,\,$+14.3$] & $17.5$\,[$8.5$,\,$26.0$] \\
\pizf & 406\,/\,82 & $0.7$\,[$-1.4$,\,$+2.9$] & $4.8$\,[$2.6$,\,$7.0$] & $1.8$\,[$-3.8$,\,$+6.7$] & $8.5$\,[$3.4$,\,$13.4$] \\
\midrule
All 40 cells & 1690\,/\,264 & $1.2$\,[$-0.1$,\,$+2.5$] & $7.1$\,[$5.7$,\,$8.5$] & $7.7$\,[$4.0$,\,$11.3$] & $21.8$\,[$17.8$,\,$25.6$] \\
\bottomrule
\end{tabular}
\caption{\textbf{Free-motion starts by the time left until the first closure $g$} (perturbation loss, pp; pairs pooled within each policy, intervals from 2{,}000 resamples of (policy, task, initial state); \cref{fig:supp-breaking}c).
Starts: free-motion starts more than 1.5\,s before $g$ / within 1.5\,s of it; the 46 free-motion starts of base runs without a closure are not included.}
\label{tab:freetime}
\end{table*}

\begin{table*}[tp]
\centering
\small
\setlength{\tabcolsep}{5pt}
\begin{tabular}{@{}lccccc@{}}
\toprule
Target shift in the & & & & & Approach $-$ free / \\
wrist image (\% of width) & Free motion & Approach & Grasp & Release & grasp / release \\
\midrule
0--5 & $0.1$\,{\footnotesize[$-1.7$,\,$+1.8$]} & $10.4$\,{\footnotesize[$5.2$,\,$15.2$]} & $2.6$\,{\footnotesize[$1.1$,\,$4.0$]} & $5.0$\,{\footnotesize[$1.4$,\,$8.8$]} & $+10.3$\,/\,$+7.9$\,/\,$+5.4$ \\
\quad\footnotesize pairs & \footnotesize 2925 & \footnotesize 432 & \footnotesize 4232 & \footnotesize 219 & \\
5--10 & $4.0$\,{\footnotesize[$2.7$,\,$5.3$]} & $12.2$\,{\footnotesize[$10.5$,\,$13.9$]} & $5.2$\,{\footnotesize[$3.7$,\,$6.6$]} & $2.9$\,{\footnotesize[$1.8$,\,$4.2$]} & $+8.2$\,/\,$+7.0$\,/\,$+9.3$ \\
\quad\footnotesize pairs & \footnotesize 8579 & \footnotesize 6587 & \footnotesize 6076 & \footnotesize 3954 & \\
10--15 & $12.8$\,{\footnotesize[$11.0$,\,$14.4$]} & $26.6$\,{\footnotesize[$24.7$,\,$28.5$]} & $13.2$\,{\footnotesize[$11.3$,\,$15.1$]} & $7.9$\,{\footnotesize[$6.2$,\,$9.5$]} & $+13.8$\,/\,$+13.4$\,/\,$+18.7$ \\
\quad\footnotesize pairs & \footnotesize 3940 & \footnotesize 4997 & \footnotesize 2985 & \footnotesize 2989 & \\
15--20 & $11.0$\,{\footnotesize[$5.4$,\,$16.8$]} & $30.7$\,{\footnotesize[$28.3$,\,$33.2$]} & $20.2$\,{\footnotesize[$17.8$,\,$22.7$]} & $33.0$\,{\footnotesize[$27.6$,\,$38.6$]} & $+19.7$\,/\,$+10.5$\,/\,$-2.3$ \\
\quad\footnotesize pairs & \footnotesize 100 & \footnotesize 2300 & \footnotesize 1845 & \footnotesize 349 & \\
${\ge}20$ & $12.5$\,{\footnotesize[$3.0$,\,$21.4$]} & $27.0$\,{\footnotesize[$23.9$,\,$29.9$]} & $25.7$\,{\footnotesize[$21.2$,\,$30.3$]} & \footnotesize(1) & $+14.5$\,/\,$+1.3$\,/\,-- \\
\quad\footnotesize pairs & \footnotesize 88 & \footnotesize 1316 & \footnotesize 494 & \footnotesize 1 & \\
\midrule
${<}15$ (88\%) & $5.5$ & $18.1$ & $6.1$ & $5.1$ & $+12.6$\,/\,$+12.0$\,/\,$+13.0$ \\
\bottomrule
\end{tabular}
\caption{\textbf{Perturbation loss by how far the push moves the target in the wrist image} (pp; push sizes pooled; intervals from 2{,}000 resamples of (policy, task, initial state); pairs: pushed branches in the cell).
The target (the object of the first closure, or the placement target at the release) is projected into the 256$\times$256 wrist render at step $e$, when the policy first looks again, in the pushed branch and in N.
Last row: all pairs with a shift below 15\% of the width (share of all pairs in brackets).}
\label{tab:pixels}
\end{table*}

\begin{table*}[tp]
\centering
\small
\setlength{\tabcolsep}{5pt}
\begin{tabular}{@{}lccc@{}}
\toprule
Misalignment at the re-observation (cm) & Free motion & Approach & Grasp \\
\midrule
0--1 & -- & $16.0$\,{\footnotesize[$-12.0$,\,$+40.0$]} {\footnotesize(25)} & $2.7$\,{\footnotesize[$0.8$,\,$4.4$]} {\footnotesize(1349)} \\
1--2 & $2.7$\,{\footnotesize[$0.0$,\,$5.4$]} {\footnotesize(408)} & $18.2$\,{\footnotesize[$11.8$,\,$25.1$]} {\footnotesize(236)} & $4.6$\,{\footnotesize[$2.2$,\,$6.8$]} {\footnotesize(1537)} \\
2--3 & $3.5$\,{\footnotesize[$0.4$,\,$6.5$]} {\footnotesize(678)} & $19.6$\,{\footnotesize[$15.9$,\,$23.4$]} {\footnotesize(861)} & $11.8$\,{\footnotesize[$9.4$,\,$14.3$]} {\footnotesize(1415)} \\
3--4 & $7.2$\,{\footnotesize[$4.7$,\,$9.8$]} {\footnotesize(1309)} & $25.1$\,{\footnotesize[$22.6$,\,$27.7$]} {\footnotesize(2082)} & $21.7$\,{\footnotesize[$19.1$,\,$24.3$]} {\footnotesize(1643)} \\
4--5 & $11.1$\,{\footnotesize[$9.5$,\,$12.6$]} {\footnotesize(4270)} & $33.7$\,{\footnotesize[$31.8$,\,$35.6$]} {\footnotesize(3959)} & $23.7$\,{\footnotesize[$20.9$,\,$26.4$]} {\footnotesize(1677)} \\
$\geq5$ & $9.3$\,{\footnotesize[$6.6$,\,$11.9$]} {\footnotesize(1142)} & $52.1$\,{\footnotesize[$47.6$,\,$56.3$]} {\footnotesize(653)} & $28.7$\,{\footnotesize[$21.8$,\,$35.9$]} {\footnotesize(195)} \\
\midrule
All pairs & $9.1$\,{\footnotesize[$7.7$,\,$10.4$]} {\footnotesize(7816)} & $30.9$\,{\footnotesize[$29.3$,\,$32.4$]} {\footnotesize(7816)} & $13.9$\,{\footnotesize[$12.5$,\,$15.3$]} {\footnotesize(7816)} \\
Median misalignment (cm) & 4.4 & 4.2 & 2.7 \\
\midrule
\multicolumn{4}{@{}l}{\textit{First closure of the pushed branch}} \\
Delay after the unpushed branch's (steps, IQR) & $+2$ {\footnotesize[$-3$, $+8$]} & $+4$ {\footnotesize[$+0$, $+25$]} & $+0$ {\footnotesize[$+0$, $+0$]} \\
Within 4 steps of it (\%) & $44$\,{\footnotesize[$43$,\,$45$]} & $43$\,{\footnotesize[$42$,\,$45$]} & $98$\,{\footnotesize[$98$,\,$99$]} \\
Misalignment at the closure (cm, IQR) & 1.3 {\footnotesize[0.7, 2.3]} & 3.8 {\footnotesize[2.6, 4.7]} & 0.0 {\footnotesize[0.0, 1.0]} \\
Holds the object: pushed / unpushed (\%) & 84 / 94 & 55 / 94 & 83 / 95 \\
\bottomrule
\end{tabular}
\caption{\textbf{What a push leaves for the grasp} (push 1.0; perturbation loss in pp with intervals from 2{,}000 resamples of (policy, task, initial state); pairs in brackets).
Misalignment: horizontal shift of the target relative to the hand, pushed minus unpushed branch.
First closure: onset near an object after the start (grasp starts close at the start).
Misalignment at the closure: the hand's position relative to the target, pushed minus unpushed, each at its first closure.
Holds: the object rises 3\,cm within 60 steps and is not dropped before the next opening.}
\label{tab:close}
\end{table*}

\begin{table*}[tp]
\centering
\small
\setlength{\tabcolsep}{5pt}
\begin{tabular}{@{}lllrcc rcccc@{}}
\toprule
& & & & Success & Subtasks & & \multicolumn{4}{c}{Failure type (\% of failures)} \\
\cmidrule(lr){8-11}
Phase & Branch & Push & Rollouts & (\%) & done & Failures & no closure & not lifted & dropped & not placed \\
\midrule
Free motion & N & -- & 2{,}000 & $88.6$ & $1.85$ & 227 & $30$ & $37$ & $2$ & $31$ \\
 & D$_0$ & -- & 2{,}000 & $89.0$ & $1.85$ & 219 & $31$ & $40$ & $3$ & $26$ \\
 & P & 0.5 & 8{,}000 & $86.4$ & $1.81$ & 1{,}090 & $27$ & $44$ & $2$ & $27$ \\
 & P & 1.0 & 8{,}000 & $79.5$ & $1.70$ & 1{,}639 & $28$ & $45$ & $2$ & $26$ \\
 & PD & 0.5 & 8{,}000 & $85.3$ & $1.79$ & 1{,}173 & $26$ & $45$ & $2$ & $26$ \\
 & PD & 1.0 & 8{,}000 & $76.7$ & $1.65$ & 1{,}864 & $27$ & $47$ & $2$ & $23$ \\
\addlinespace[2pt]
Approach & N & -- & 1{,}954 & $89.6$ & $1.87$ & 204 & $20$ & $48$ & $1$ & $31$ \\
 & D$_0$ & -- & 1{,}954 & $89.6$ & $1.87$ & 204 & $21$ & $43$ & $2$ & $34$ \\
 & P & 0.5 & 7{,}816 & $79.0$ & $1.70$ & 1{,}639 & $20$ & $52$ & $2$ & $26$ \\
 & P & 1.0 & 7{,}816 & $58.7$ & $1.38$ & 3{,}229 & $25$ & $50$ & $2$ & $23$ \\
 & PD & 0.5 & 7{,}816 & $78.0$ & $1.68$ & 1{,}720 & $22$ & $50$ & $3$ & $25$ \\
 & PD & 1.0 & 7{,}816 & $56.6$ & $1.35$ & 3{,}392 & $24$ & $52$ & $2$ & $23$ \\
\addlinespace[2pt]
Grasp & N & -- & 1{,}954 & $89.8$ & $1.87$ & 200 & $24$ & $43$ & $2$ & $30$ \\
 & D$_0$ & -- & 1{,}954 & $90.5$ & $1.88$ & 185 & $22$ & $45$ & $3$ & $29$ \\
 & P & 0.5 & 7{,}816 & $86.8$ & $1.83$ & 1{,}030 & $21$ & $47$ & $3$ & $29$ \\
 & P & 1.0 & 7{,}816 & $75.9$ & $1.67$ & 1{,}884 & $24$ & $46$ & $2$ & $28$ \\
 & PD & 0.5 & 7{,}816 & $87.3$ & $1.84$ & 989 & $20$ & $47$ & $4$ & $30$ \\
 & PD & 1.0 & 7{,}816 & $75.4$ & $1.66$ & 1{,}922 & $22$ & $46$ & $3$ & $28$ \\
\addlinespace[2pt]
Release & N & -- & 1{,}559 & $91.8$ & $2.02$ & 128 & $26$ & $52$ & $3$ & $19$ \\
 & D$_0$ & -- & 1{,}559 & $92.1$ & $2.02$ & 123 & $29$ & $57$ & $1$ & $13$ \\
 & P & 0.5 & 6{,}236 & $89.3$ & $1.99$ & 668 & $27$ & $56$ & $1$ & $16$ \\
 & P & 1.0 & 6{,}236 & $82.5$ & $1.90$ & 1{,}089 & $30$ & $55$ & $1$ & $14$ \\
 & PD & 0.5 & 6{,}236 & $89.5$ & $1.99$ & 652 & $28$ & $55$ & $2$ & $15$ \\
 & PD & 1.0 & 6{,}236 & $80.5$ & $1.88$ & 1{,}217 & $33$ & $54$ & $1$ & $12$ \\
\bottomrule
\end{tabular}
\caption{\textbf{Outcomes of all branches by failure type.}
N: unpushed, normal feedback; D$_0$: unpushed, delayed; P: pushed, normal; PD: pushed, delayed.
Subtasks done: mean number of task goals that hold at the end of the episode.
Failure type (from the closures after the last completed subtask): no closure near an object; closures, but no object rose 3\,cm within 60 steps (not lifted); an object rose, then fell 5\,cm relative to the hand before the next opening command (dropped); an object was held until an opening command without finishing the subtask (not placed).}
\label{tab:outcomes}
\end{table*}

\begin{table*}[tp]
\centering
\small
\setlength{\tabcolsep}{4.5pt}
\begin{tabular}{@{}llrcccccc@{}}
\toprule
& & & \multicolumn{3}{c}{Push 0.5} & \multicolumn{3}{c}{Push 1.0} \\
\cmidrule(lr){4-6}\cmidrule(lr){7-9}
Phase & Direction & Pairs & Normal & Delayed & Delay cost & Normal & Delayed & Delay cost \\
\midrule
Free motion & toward & 2{,}698 & $+0.8$ & $+3.3$ & $+2.6$\,[$+0.9$,\,$+4.2$] & $+4.8$ & $+9.3$ & $+4.5$\,[$+2.6$,\,$+6.3$] \\
 & away & 2{,}698 & $+2.2$ & $+4.3$ & $+2.0$\,[$+0.1$,\,$+3.9$] & $+9.7$ & $+13.0$ & $+3.3$\,[$+1.3$,\,$+5.3$] \\
 & sideways & 2{,}420 & $+3.4$ & $+3.8$ & $+0.4$\,[$-1.8$,\,$+2.6$] & $+13.1$ & $+15.5$ & $+2.4$\,[$+0.0$,\,$+4.8$] \\
\addlinespace[2pt]
Approach & toward & 2{,}452 & $+10.2$ & $+11.3$ & $+1.1$\,[$-0.7$,\,$+2.9$] & $+29.0$ & $+31.2$ & $+2.2$\,[$+0.1$,\,$+4.3$] \\
 & away & 2{,}452 & $+9.9$ & $+11.4$ & $+1.5$\,[$-0.4$,\,$+3.4$] & $+27.7$ & $+30.1$ & $+2.4$\,[$+0.2$,\,$+4.6$] \\
 & sideways & 2{,}912 & $+11.4$ & $+12.0$ & $+0.5$\,[$-1.5$,\,$+2.5$] & $+35.1$ & $+36.8$ & $+1.7$\,[$-0.4$,\,$+3.8$] \\
\addlinespace[2pt]
Grasp & toward & 2{,}452 & $+0.8$ & $+1.0$ & $+0.2$\,[$-1.2$,\,$+1.7$] & $+6.4$ & $+7.3$ & $+0.9$\,[$-0.7$,\,$+2.6$] \\
 & away & 2{,}452 & $+5.9$ & $+6.0$ & $+0.0$\,[$-1.5$,\,$+1.6$] & $+23.0$ & $+24.3$ & $+1.2$\,[$-0.6$,\,$+3.1$] \\
 & sideways & 2{,}912 & $+2.2$ & $+2.7$ & $+0.4$\,[$-1.1$,\,$+2.0$] & $+12.4$ & $+14.0$ & $+1.6$\,[$-0.0$,\,$+3.2$] \\
\addlinespace[2pt]
Release & toward & 1{,}202 & $+0.8$ & $+1.8$ & $+1.0$\,[$-0.3$,\,$+2.3$] & $+4.6$ & $+5.8$ & $+1.2$\,[$-0.3$,\,$+3.1$] \\
 & away & 1{,}202 & $+4.2$ & $+4.7$ & $+0.6$\,[$-0.8$,\,$+2.1$] & $+15.6$ & $+22.2$ & $+6.6$\,[$+4.3$,\,$+9.1$] \\
 & sideways & 1{,}352 & $+1.9$ & $+2.4$ & $+0.5$\,[$-0.9$,\,$+2.0$] & $+10.9$ & $+15.3$ & $+4.4$\,[$+2.3$,\,$+6.4$] \\
\bottomrule
\end{tabular}
\caption{\textbf{Loss by push direction relative to the target} (pp; pairs pooled, intervals from 2{,}000 resamples of (policy, task, initial state) clusters).
Target: the object grasped at $g$ for free-motion, approach and grasp starts, the placement target for release starts.
Toward/away: the push direction is within 60$^\circ$ of the direction from the hand to the target, or of its opposite; sideways otherwise.
Normal/delayed: perturbation loss with normal or delayed feedback; delay cost: delayed minus normal.}
\label{tab:dir}
\end{table*}

\subsection{Phase contrasts}
\label{sec:supp-contrasts}
Sec.~4.1 compares two phases by the difference of their mean losses within each policy--task cell.
Each phase is averaged over the initial states where it occurs.
The differences are pooled over the 60 cells of the six policies, like the losses themselves.
The approach and the grasp always occur in the same initial states, so their difference is paired.

The other phases occur in different numbers of initial states.
Of the 3{,}000 initial states of the 60 cells, free motion occurs in 3{,}000 on LIBERO-Long, 2{,}980 on LIBERO-Spatial, 3{,}000 on LIBERO-Object and 2{,}975 on LIBERO-Goal.
The approach and the grasp occur in 2{,}949, 2{,}999, 3{,}000 and 1{,}914, and the release in 2{,}356, 235, 2{,}202 and 610.

Every base run in which a phase occurs gives that phase a start, also when the unpushed branch N fails.
Where N fails, a push cannot lower success, so the loss of such a start is zero or negative.
New policy noise alone also changes some outcomes (\cref{tab:noise,tab:rc-noise}).
Because the release is the first opening that completes a placement, N succeeds at 93 to 100\% of the release starts.
N fails at 2.5 to 9.2\% of the free-motion starts on the four LIBERO suites, at 38\% on RoboCasa, 43\% on RoboCasa365, 58\% on VLABench and 69\% on SimplerEnv.
The release and free motion are therefore averaged partly over different runs.

At push 1.0 the approach costs 25.7\pp\ci{21.6}{29.9} more than free motion and 20.1\pp\ci{15.7}{24.6} more than the grasp.
The grasp costs 5.6\pp\ci{3.3}{7.9} more than free motion, and the release differs from free motion by $+0.3$\pp\ci{-1.7}{+2.3}.
For the four VLAs alone (40 cells) the approach costs 21.9\pp\ci{17.8}{25.9} more than free motion, 17.4\pp\ci{12.6}{22.2} more than the grasp and 20.3\pp\ci{15.5}{25.1} more than the release.
Their grasp costs 4.3\pp\ci{1.4}{7.3} more than free motion, and their release differs from free motion by $-0.7$\pp\ci{-3.5}{+2.0}.

For the two WAMs (20 cells) the approach costs 33.6\pp\ci{24.3}{42.8} more than free motion and 25.7\pp\ci{16.3}{35.1} more than the grasp.
At push 0.5 the six policies lose 1.9, 11.4, 2.9 and 1.1\pp in free motion, the approach, the grasp and the release.
The approach then costs 8.3\pp\ci{6.3}{10.4} more than the grasp.

We also restrict each contrast to the initial states that have both of its phases and pool the per-state differences in the same way.
This changes the significance of three contrasts reported in this supplement.
On LIBERO-Object the release minus free motion of \rynn goes from $-9.7$\pp\ci{-20.4}{+1.0} to $-14.4$\pp\ci{-25.1}{-3.7}.
On RoboCasa the grasp minus free motion of \cosmos goes from $+5.4$\pp\ci{+0.5}{+10.2} to $+4.1$\pp\ci{-1.2}{+9.3}.
On SimplerEnv the grasp minus free motion goes from $+17.1$\pp\ci{+1.3}{+33.0} to $+10.2$\pp\ci{-0.1}{+20.6}.

On RoboCasa, pooled over both models, the release minus free motion goes from $-2.4$\pp\ci{-6.9}{+2.0} to $-18.9$\pp\ci{-24.4}{-13.5}.
The mean of the grasp and the release minus free motion goes from $+3.7$\pp\ci{+0.9}{+6.5} to $+2.6$\pp\ci{-0.1}{+5.3}.
On RoboCasa365, pooled over the three policies, the release minus free motion goes from $+1.1$\pp\ci{-2.2}{+4.5} to $-10.9$\pp\ci{-15.4}{-6.3}, and approach minus the release from $+7.4$\pp to $+20.9$\pp.
Approach minus grasp, approach minus free motion and grasp minus free motion stay at $+2.3$, $+4.2$ and $+2.3$\pp and keep their significance.

For the four VLAs on LIBERO-Spatial, approach minus the release goes from $+7.3$\pp\ci{+3.3}{+11.3} to $+3.0$\pp\ci{-2.7}{+8.6}.
No other contrast pooled over the six policies or the four VLAs of a LIBERO suite changes significance.
Among the other per-policy contrasts, significance changes for approach minus free motion of four policies on LIBERO-Goal.
It also changes for the release minus free motion of \groot on LIBERO-Object, of each RoboCasa model, of \piz and \pizf on RoboCasa365, and on SimplerEnv (from three initial states).
The same holds for approach minus the release of three policies on LIBERO-Spatial and of \grootsix on RoboCasa365.

On VLABench, whose 13 release starts come from one task, the release minus free motion and approach minus the release change significance pooled over the two policies.
The former also changes for each policy and the latter for \piz.
Approach minus grasp, whose two phases share their initial states, changes on LIBERO-Goal alone ($+22.5$\pp against $+21.1$\pp), because of the weight of the cells with one to three such states.
On LIBERO-Long, LIBERO-Spatial and LIBERO-Object the approach and the grasp minus free motion change by at most 0.1\pp.

Under the restriction, the release minus free motion becomes $-1.2$\pp\ci{-3.6}{+1.3} on LIBERO-Long ($-3.0$\pp\ci{-6.2}{+0.2} for the four VLAs, whose approach then costs 22.5\pp more than their release).
It becomes $-5.3$\pp\ci{-7.9}{-2.7} on LIBERO-Object ($-5.3$\pp\ci{-7.6}{-3.0} for the four VLAs) and $+9.7$\pp\ci{+5.3}{+14.1} on LIBERO-Spatial ($+7.5$\pp\ci{+4.0}{+10.9} for the four VLAs).
On LIBERO-Goal it becomes $+1.3$\pp\ci{-11.1}{+13.7}.
There the approach costs 14.5\pp\ci{10.5}{18.5} more than free motion and the grasp 8.4\pp\ci{5.4}{11.4} less, as in the base runs that have a closure $g$.

Under the restriction, on RoboCasa the approach costs 9.3\pp\ci{5.7}{12.9} more than free motion and 32.9\pp\ci{25.0}{40.7} more than the release.
On SimplerEnv two tasks have free-motion starts (26, against 100 approach starts in the same tasks).
There approach minus free motion goes from $+12.9$\pp\ci{-4.4}{+30.1} to $+4.4$\pp\ci{-21.6}{+30.5}.
On VLABench, approach minus free motion goes from $+15.7$\pp to $+16.6$\pp and grasp minus free motion from $+4.2$\pp\ci{-1.8}{+10.2} to $+5.1$\pp\ci{-0.7}{+10.8}.
Approach minus grasp stays at $+11.0$\pp.

\subsection{Sensitivity analyses}
\label{sec:supp-sens}
For the four VLAs, the ordering of the phases holds on the bit-exact tasks and without fixture contacts.
\Cref{tab:sens} repeats the pooled analysis three times.
First, on the six tasks whose rendering is bit-exact across branches (tasks 0, 1, 4, 5, 6 and 7; \cref{sec:supp-noise}).
Second, without the free-motion starts whose unpushed branch touches a fixture or the table between steps $s$ and $s{+}e{+}8$; this removes 5 starts.
Third, without the release starts whose unpushed branch completes the task within $e{+}8$ steps of the start; this removes 51 starts.
In these starts the push may not be applied in full, and normal and delayed feedback cannot differ.

In every analysis and at both push sizes, the approach is the most fragile phase and the release the least fragile.
On the six bit-exact tasks the approach costs 33.7\pp\ci{24.7}{42.8} at push 1.0, about three times as much as free motion (11.3\pp) and the grasp (10.5\pp).
Free motion and the grasp swap places relative to all starts, at push 1.0 (11.3 against 10.5\pp) and at push 0.5 (3.3 against 1.7\pp), with overlapping intervals.

Dropping the five free-motion starts that touch a fixture or the table changes no pooled value, overall or per policy, by more than 0.1\pp.
Dropping the short release starts raises the release loss from 7.1 to 8.0\pp at push 1.0 and from 1.0 to 1.3\pp at push 0.5, still the lowest of the four phases.

\Cref{tab:permodel-break} gives the losses of each policy.
The approach is the most fragile phase of every policy at both push sizes, on all ten tasks and on the six bit-exact tasks.

\subsection{Differences without a push}
\label{sec:supp-noise}
\Cref{tab:noise} shows how often branches that receive no push differ from the unpushed branch N.
For \oft and \groot ($e{=}8$), the delayed branch D$_0$ replays N's actions for 8 steps and then queries the policy at the same step as N.
It therefore repeats N exactly unless the rendering differs.
On tasks 0, 1, 4, 5, 6 and 7, D$_0$ never departs from N, and none of 202 zero-size pushes changes N.

In the stove, cabinet and microwave scenes (tasks 2, 3, 8 and 9) the rendering is not bit-repeatable.
In these scenes D$_0$ departs from N in up to 100\% of the starts and ends differently in up to 21\% (\groot, task 8).
There 28 of 36 zero-size pushes change N.
Rendering noise can reach pushed and unpushed branches alike.
Without these four tasks the approach is still the most fragile phase (\cref{tab:sens}).

Every pushed branch executes N's first chunk except for the pushed components.
This holds in all 60{,}372 pushed branches on LIBERO-Long, all 44{,}808 on LIBERO-Object, all 36{,}852 on LIBERO-Spatial and all 29{,}652 on LIBERO-Goal.
N itself need not repeat the base run that labels the phases.
Restoring a saved state and executing the same actions does not always repeat the original run bit for bit (Rendering in \cref{sec:supp-exec}).
Two runs restored from the same state agree on the six bit-exact tasks.

On the six bit-exact tasks all 202 zero-size pushes repeat N's actions exactly, and so do 97 of the 101 branches WZ of \cref{sec:supp-h2}, in which nothing is held.
The exceptions in these comparisons are two policy--task cells, \piz on task~1 and \pizf on task~6.
In them the policy's output differs between runs by about $10^{-3}$ action units.
There N's first actions already differ from those of the base run at all 199 and at 157 of the 197 starts.
The largest difference within the first chunk has a median of 0.003 and 0.002 action units.
This is about as much as the rendering differences of tasks 2 and 8 and 27 to 47 times less than a new draw of the policy's noise.

The four other WZ branches come from these 157 starts and depart from N at their first query, with the same outcome.
A pushed branch may differ from N by as much besides the push.
The pushed branches are run separately from N, so such differences may also occur in other cells of \piz and \pizf without showing in these comparisons.
A new draw of the policy's noise leaves the success rate unchanged (below), so these much smaller differences add noise to the comparison but should add no bias.

Elsewhere on the six bit-exact tasks N repeats the base run exactly at 81 to 84\% of the starts, and on LIBERO-Object at 59 to 63\%, depending on the VLA, and at 63 and 55\% for \cosmos and \rynn.
N ends differently from the base run at 1 to 5\% of all starts on LIBERO-Long and fewer than 1\% on LIBERO-Object (also for \cosmos and \rynn).

Leaving out either of the two cells of \piz and \pizf, or both, changes the phase losses and the approach-minus-grasp contrast by at most 1.1\pp.
Without both (38 cells), a push costs 9.1, 32.1, 13.4 and 7.2\pp in free motion, the approach, the grasp and the release.
The approach then costs $+18.3$\pp\ci{+13.4}{+23.3} more than the grasp, against $+17.4$\pp with all 40 cells.

On LIBERO-Spatial, N repeats the base run exactly at 94 to 95\% of the starts for \oft, \groot, \cosmos and \rynn.
For \piz in 7 of the 10 cells and for \pizf in 5, N's first actions differ from those of the base run at every start.
The median largest difference within the first chunk is 0.003 to 0.004 and 0.002 action units.
In their other cells N repeats the base run at 92 to 98\% of the starts.
N ends differently from the base run at 42 of the 9{,}213 starts.

Leaving out these 12 cells changes the six-policy phase losses and the approach-minus-grasp contrast by at most 2.6\pp.
Without them (48 cells) the approach costs $+21.0$\pp\ci{+16.2}{+25.7} more than the grasp, against $+18.7$\pp with all 60 cells.

On LIBERO-Goal, N repeats the base run exactly at 79.4\% (\oft) and 77.8\% (\groot) of the starts.
In the task that turns on the stove, N departs from the base run at the first step at most starts for each VLA.
Restoring a saved state does not restore the displayed burner flame.
The first image after a restore therefore shows the flame left by the previous episode of that environment process, and one step later the images agree.
The pushed branches execute N's first chunk and query the policy only after this update, so the comparison is unaffected.
The task's base runs have no closure within 12\,cm of an object, so all its starts are free-motion starts.

For \piz in 2 of the 10 cells and for \pizf in 6, one of them the stove task, N repeats the base run at none of the starts and departs from it at the first step at most of them.
In the other seven the median largest difference within the first chunk is 0.003 (\piz) and 0.002 action units (\pizf), as on LIBERO-Spatial.
Leaving out these 8 cells changes the phase losses and the approach-minus-grasp contrast by at most 3.1\pp.

For the stochastic policies, a new noise salt alone (branch S) changes the outcome of 7.0\% (\groot), 3.6\% (\pizf) and 12.7\% (\piz) of the starts on the bit-exact tasks.
Over all starts of the three policies, it changes the outcome of 13.0\% of the free-motion starts, 10.6\% of the approach starts, 9.5\% of the grasp starts and 5.4\% of the release starts.

Yet a new noise salt leaves the success rate unchanged.
N minus S is $+0.3$\pp\ci{-0.7}{+1.3}, $-0.3$\pp\ci{-1.3}{+0.6}, $-0.3$\pp\ci{-1.1}{+0.6} and 0.0\pp\ci{-0.7}{+0.6} in these phases (values of the push-1.0 analysis).
A pushed branch draws the same noise as N.
On the bit-exact tasks it therefore differs from N only through the push and the small differences in the policy's output above.

\subsection{What the push does}
\label{sec:supp-push}
\Cref{tab:push} describes the push physically, for the four VLAs.
By the end of the push the hand is 1.7--1.8\,cm (push 0.5) or 3.4--3.5\,cm (push 1.0) from where it is in N.
When the policy first looks again, at step $e$, it is 2.0--2.3 or 4.1--4.4\,cm away, in every phase.
Binned by this displacement (\cref{fig:supp-breaking}b), the approach stays the most fragile phase: at 4\,cm or more it costs 35.5\pp, against at most 18.2\pp in the other phases.
The action bound removes little of the push: at most 0.11 normalized action units per step ($x$ and $y$ summed), in free motion at push 1.0.

In free motion the push makes the hand touch something new in fewer than 0.5\% of the pairs.
At the grasp it does so in 26\% (push 0.5) and 39\% (push 1.0) of the pairs, and the most-moved object ends 1.5 and 2.7\,cm (median) from where it is in N.
At the approach the figures are 8\% and 15\%, and 0.1 and 0.3\,cm.
Objects and the table rarely stop the hand.
In the pushed delayed branch PD the policy does not act until step $e{+}8$, so only contact with an object or the table can shrink the offset.
There the offset shrinks below 0.8 of its value after the push in at most 5\% of the pairs.

\subsection{Timing of free-motion pushes}
\label{sec:supp-freetime}
\Cref{tab:freetime} splits the free-motion starts of \cref{fig:supp-breaking}c by the time left until the first closure.
At push 1.0, a free-motion push within 1.5\,s of the closure costs more than an earlier one in every policy, by 3.7 (\pizf, with overlapping intervals) to 32.4\pp (\groot).
Pooled, it costs 21.8 against 7.1\pp.
Fragility therefore rises while the hand is still more than 12\,cm from every object.
Approach starts lose 28 to 36\pp, and within each policy the loss changes by less than 6\pp across the approach.
From 0.2\,s before to just after the closure the loss is 12.7 to 17.8\pp.

\subsection{Displacement of the target in the wrist image}
\label{sec:supp-pixels}
The policies see a push through their cameras.
Near an object the wrist camera is close to the target, so the same push moves the target farther in the wrist image (\cref{tab:pixels}).
At push 1.0 the target moves by a median of 10.1\% of the image width in free motion, 14.6\% in the approach, 11.8\% at the grasp and 11.4\% at the release.
Its median distance from the camera is 31, 18, 15 and 27\,cm; at the grasp the push often moves the object along with the hand.
The target lies outside the image in the pushed branch in 6, 5, 3 and 0\% of these pushes.
Of the 59{,}736 pairs of \cref{fig:supp-breaking}b, 54{,}408 have a target among the scene's objects.

Binned by the target's shift in the wrist image, the approach remains the most fragile phase in every bin below 15\% of the width, which holds 88\% of the pairs.
There it costs 12.6, 12.0 and 13.0\pp more than free motion, the grasp and the release (intervals from $+10.6$ to $+14.8$).
It is the most fragile phase of each policy in the 5--10\% and 10--15\% bins.

For larger shifts the gap narrows.
With shifts of at least 20\% the grasp loses about as much as the approach ($+1.3$\pp\ci{-3.8}{+6.4}).
So does the release in its 349 pairs with shifts of 15 to 20\% ($-2.3$\pp\ci{-8.3}{+3.6}).
The larger shift in the wrist image can therefore explain the approach's fragility only at the largest shifts.

\subsection{What a push leaves for the grasp}
\label{sec:supp-close}
Close to contact a push moves the object along with the hand.
It therefore changes the hand's position relative to the target less than the hand's own position (\cref{tab:close}).
At the first re-observation, the hand's position relative to the target changes by a median of 2.7\,cm at the grasp, against 4.2\,cm at the approach and 4.4\,cm in free motion.

Binned by this misalignment, the approach costs more than the grasp in every bin with enough pairs.
Weighting the grasp bins by the approach's misalignment gives a grasp loss of 21.7\pp\ci{19.8}{23.5}, 9.2\pp\ci{7.2}{11.2} below the approach.
About half of the raw gap is therefore due to the object moving along.

After an approach push the policy closes before it has re-aligned the hand.
The pushed branch's first closure comes a median of 4 steps after the unpushed branch's (within 4 steps of it in 43\% of the pairs).
At its closure the hand's position relative to the target then differs from the unpushed branch's by a median of 3.8\,cm, nearly the misalignment the push left.
After a free-motion push, which leaves about 2.4\,s until the closure, it differs by 1.3\,cm.
The first closure holds the object in 55\% of the pushed approach branches, against 94\% without the push and 84\% after a free-motion push.
Pairs without a closure count as not holding.

\subsection{Outcomes by failure type}
\label{sec:supp-outcomes}
\Cref{tab:outcomes} counts the outcomes of every branch; each pushed start contributes four directions.
A push at the approach lowers success the most, from 89.6\% in N to 58.7\% at push 1.0.
It does not produce a different kind of failure.
In every phase and branch, 37--57\% of the failures close the gripper without lifting an object, 20--33\% never close near an object, 12--34\% hold an object without placing it, and 1--4\% drop it.

\subsection{Direction of the push}
\label{sec:supp-dir}
\Cref{tab:dir} splits the pushes by their direction relative to the target.
Release starts whose target is not an object of the scene have no direction.
At the grasp and the release, a push away from the target costs more than a push toward it (23.0 against 6.4\pp at the grasp and 15.6 against 4.6\pp at the release, push 1.0).

At the approach, every direction is costly: 29.0\pp toward the object, 27.7\pp away from it and 35.1\pp sideways.
A push during the approach therefore costs success even when it moves the hand toward the object it is about to grasp.
The delay cost is largest for release pushes away from the placement target ($+6.6$\pp\ci{+4.3}{+9.1} at push 1.0).

\subsection{Other benchmarks, push types and push timing}
\label{sec:supp-other}
\begin{table*}[tp]
\centering
\footnotesize
\setlength{\tabcolsep}{4pt}
\begin{tabular}{@{}lccccccc@{}}
\toprule
& \multicolumn{4}{c}{Perturbation loss} & Approach & Free motion & Starts / \\
\cmidrule(lr){2-5}
Policy & Free motion & Approach & Grasp & Release & $-$ grasp & late $-$ early & base success \\
\midrule
\multicolumn{8}{@{}l}{\textit{LIBERO-Long}} \\
All (60 cells) & $+7.6$ & $+34.1$ & $+13.6$ & $+7.3$ & $+20.1$ & -- & 11{,}254 / 91\% \\
 & \footnotesize[$+6.0$,\,$+9.1$] & \footnotesize[$+28.7$,\,$+39.4$] & \footnotesize[$+11.2$,\,$+16.0$] & \footnotesize[$+5.7$,\,$+8.8$] & \footnotesize[$+15.7$,\,$+24.6$] &  & \\
\addlinespace[3pt]
\multicolumn{8}{@{}l}{\textit{LIBERO-Spatial}} \\
All (60 cells) & $+4.0$ & $+24.6$ & $+5.6$ & $+15.5$ & $+18.7$ & $-0.1$ & 9{,}213 / 98\% \\
 & \footnotesize[$+3.1$,\,$+4.9$] & \footnotesize[$+20.4$,\,$+28.8$] & \footnotesize[$+4.5$,\,$+6.7$] & \footnotesize[$+10.8$,\,$+20.2$] & \footnotesize[$+14.8$,\,$+22.7$] & \footnotesize[$-1.1$,\,$+0.8$] & \\
\oft & $+5.3$ & $+36.1$ & $+6.7$ & $+25.0$ & $+29.6$ & $+1.5$ &  \\
 & \footnotesize[$+2.9$,\,$+7.6$] & \footnotesize[$+25.1$,\,$+47.2$] & \footnotesize[$+3.9$,\,$+9.5$] & \footnotesize[$+23.0$,\,$+26.9$] & \footnotesize[$+17.1$,\,$+42.1$] & \footnotesize[$-2.6$,\,$+5.5$] & \\
\piz & $+4.4$ & $+14.5$ & $+3.7$ & $+9.1$ & $+11.0$ & $+1.2$ &  \\
 & \footnotesize[$+1.6$,\,$+7.2$] & \footnotesize[$+10.2$,\,$+18.9$] & \footnotesize[$+1.0$,\,$+6.4$] & \footnotesize[$+1.3$,\,$+17.0$] & \footnotesize[$+6.2$,\,$+15.8$] & \footnotesize[$-1.8$,\,$+4.1$] & \\
\pizf & $+0.6$ & $+7.5$ & $+1.5$ & $+8.5$ & $+5.7$ & $-0.3$ &  \\
 & \footnotesize[$+0.1$,\,$+1.2$] & \footnotesize[$+3.7$,\,$+11.3$] & \footnotesize[$+0.6$,\,$+2.4$] & \footnotesize[$+3.6$,\,$+13.3$] & \footnotesize[$+2.3$,\,$+9.1$] & \footnotesize[$-1.7$,\,$+1.1$] & \\
\groot & $+5.8$ & $+25.8$ & $+6.3$ & $+12.0$ & $+19.7$ & $+2.0$ &  \\
 & \footnotesize[$+3.4$,\,$+8.2$] & \footnotesize[$+18.3$,\,$+33.3$] & \footnotesize[$+4.8$,\,$+7.8$] & \footnotesize[$+2.4$,\,$+21.5$] & \footnotesize[$+11.4$,\,$+27.9$] & \footnotesize[$-0.5$,\,$+4.6$] & \\
\cosmos & $+1.9$ & $+28.8$ & $+10.3$ & $+26.8$ & $+18.7$ & $-1.4$ &  \\
 & \footnotesize[$+1.0$,\,$+2.7$] & \footnotesize[$+19.4$,\,$+38.2$] & \footnotesize[$+6.6$,\,$+14.1$] & \footnotesize[$+10.2$,\,$+43.4$] & \footnotesize[$+6.1$,\,$+31.3$] & \footnotesize[$-2.5$,\,$-0.3$] & \\
\rynn & $+7.1$ & $+33.7$ & $+6.7$ & $+14.6$ & $+26.8$ & $-0.6$ &  \\
 & \footnotesize[$+3.6$,\,$+10.6$] & \footnotesize[$+19.6$,\,$+47.9$] & \footnotesize[$+3.8$,\,$+9.5$] & \footnotesize[$+1.7$,\,$+27.5$] & \footnotesize[$+14.8$,\,$+38.7$] & \footnotesize[$-4.3$,\,$+3.1$] & \\
\addlinespace[3pt]
\multicolumn{8}{@{}l}{\textit{LIBERO-Object}} \\
All (60 cells) & $+7.1$ & $+23.7$ & $+4.5$ & $+3.5$ & $+18.5$ & $+2.4$ & 11{,}202 / 97\% \\
 & \footnotesize[$+5.5$,\,$+8.7$] & \footnotesize[$+19.9$,\,$+27.5$] & \footnotesize[$+3.5$,\,$+5.4$] & \footnotesize[$+2.5$,\,$+4.4$] & \footnotesize[$+15.2$,\,$+21.8$] & \footnotesize[$-0.4$,\,$+5.2$] & \\
\oft & $+10.9$ & $+25.4$ & $+3.0$ & $+2.4$ & $+22.0$ & $-6.6$ &  \\
 & \footnotesize[$+6.8$,\,$+14.9$] & \footnotesize[$+16.4$,\,$+34.5$] & \footnotesize[$+1.0$,\,$+5.0$] & \footnotesize[$+0.5$,\,$+4.3$] & \footnotesize[$+13.3$,\,$+30.7$] & \footnotesize[$-12.2$,\,$-1.1$] & \\
\piz & $+6.5$ & $+29.9$ & $+4.9$ & $+2.1$ & $+24.5$ & $+0.9$ &  \\
 & \footnotesize[$+3.8$,\,$+9.3$] & \footnotesize[$+19.6$,\,$+40.2$] & \footnotesize[$+2.6$,\,$+7.3$] & \footnotesize[$+0.7$,\,$+3.5$] & \footnotesize[$+14.0$,\,$+35.0$] & \footnotesize[$-3.2$,\,$+5.0$] & \\
\pizf & $+2.8$ & $+15.9$ & $+2.9$ & $+1.9$ & $+12.2$ & $-0.3$ &  \\
 & \footnotesize[$+1.0$,\,$+4.6$] & \footnotesize[$+9.6$,\,$+22.1$] & \footnotesize[$+1.0$,\,$+4.8$] & \footnotesize[$+0.5$,\,$+3.4$] & \footnotesize[$+6.9$,\,$+17.6$] & \footnotesize[$-3.8$,\,$+3.2$] & \\
\groot & $+5.5$ & $+29.4$ & $+7.6$ & $+2.3$ & $+21.3$ & $+9.4$ &  \\
 & \footnotesize[$+3.3$,\,$+7.8$] & \footnotesize[$+20.0$,\,$+38.9$] & \footnotesize[$+4.0$,\,$+11.2$] & \footnotesize[$+0.7$,\,$+3.9$] & \footnotesize[$+14.7$,\,$+28.0$] & \footnotesize[$0.0$,\,$+18.8$] & \\
\cosmos & $+0.6$ & $+11.7$ & $+2.5$ & $+3.5$ & $+8.4$ & $-0.5$ &  \\
 & \footnotesize[$0.0$,\,$+1.1$] & \footnotesize[$+6.9$,\,$+16.5$] & \footnotesize[$+1.1$,\,$+3.9$] & \footnotesize[$+1.4$,\,$+5.6$] & \footnotesize[$+3.8$,\,$+12.9$] & \footnotesize[$-1.6$,\,$+0.5$] & \\
\rynn & $+18.1$ & $+30.2$ & $+7.4$ & $+7.9$ & $+22.4$ & $+9.9$ &  \\
 & \footnotesize[$+9.4$,\,$+26.7$] & \footnotesize[$+16.3$,\,$+44.0$] & \footnotesize[$+2.8$,\,$+11.9$] & \footnotesize[$+3.6$,\,$+12.1$] & \footnotesize[$+10.8$,\,$+33.9$] & \footnotesize[$+0.4$,\,$+19.5$] & \\
\addlinespace[3pt]
\multicolumn{8}{@{}l}{\textit{LIBERO-Goal}} \\
All (60 cells) & $+13.5$ & $+26.2$ & $+5.2$ & $+18.2$ & $+21.1$ & $+0.3$ & 7{,}413 / 96\% \\
 & \footnotesize[$+11.2$,\,$+15.9$] & \footnotesize[$+20.0$,\,$+32.5$] & \footnotesize[$+3.6$,\,$+6.7$] & \footnotesize[$+14.2$,\,$+22.3$] & \footnotesize[$+16.3$,\,$+26.0$] & \footnotesize[$-2.8$,\,$+3.3$] & \\
\oft & $+19.4$ & $+35.6$ & $+9.7$ & $+18.7$ & $+25.6$ & $-0.9$ &  \\
 & \footnotesize[$+11.6$,\,$+27.2$] & \footnotesize[$+14.9$,\,$+56.2$] & \footnotesize[$+3.3$,\,$+16.1$] & \footnotesize[$+7.7$,\,$+29.6$] & \footnotesize[$+9.6$,\,$+41.7$] & \footnotesize[$-10.0$,\,$+8.2$] & \\
\piz & $+14.7$ & $+17.7$ & $+1.8$ & $+16.8$ & $+14.9$ & $-5.0$ &  \\
 & \footnotesize[$+8.6$,\,$+20.9$] & \footnotesize[$+7.2$,\,$+28.3$] & \footnotesize[$-0.2$,\,$+3.7$] & \footnotesize[$+1.3$,\,$+32.4$] & \footnotesize[$+6.0$,\,$+23.8$] & \footnotesize[$-14.4$,\,$+4.5$] & \\
\pizf & $+5.7$ & $+5.5$ & $+1.1$ & $+17.5$ & $+3.1$ & $+1.1$ &  \\
 & \footnotesize[$+2.7$,\,$+8.6$] & \footnotesize[$+2.5$,\,$+8.6$] & \footnotesize[$-0.4$,\,$+2.6$] & \footnotesize[$+6.8$,\,$+28.3$] & \footnotesize[$+0.8$,\,$+5.4$] & \footnotesize[$-0.6$,\,$+2.7$] & \\
\groot & $+11.7$ & $+24.6$ & $+2.3$ & $+20.3$ & $+21.3$ & $-2.3$ &  \\
 & \footnotesize[$+6.6$,\,$+16.8$] & \footnotesize[$+11.1$,\,$+38.0$] & \footnotesize[$-0.7$,\,$+5.3$] & \footnotesize[$+4.0$,\,$+36.5$] & \footnotesize[$+9.0$,\,$+33.6$] & \footnotesize[$-10.0$,\,$+5.4$] & \\
\cosmos & $+3.3$ & $+29.5$ & $+8.1$ & $+24.2$ & $+20.6$ & $+21.0$ &  \\
 & \footnotesize[$+1.3$,\,$+5.2$] & \footnotesize[$+19.1$,\,$+39.9$] & \footnotesize[$+4.7$,\,$+11.6$] & \footnotesize[$+10.4$,\,$+38.0$] & \footnotesize[$+13.3$,\,$+27.9$] & \footnotesize[$-3.0$,\,$+44.9$] & \\
\rynn & $+26.1$ & $+41.4$ & $+7.7$ & $+14.1$ & $+36.5$ & $+4.7$ &  \\
 & \footnotesize[$+16.1$,\,$+36.2$] & \footnotesize[$+25.0$,\,$+57.8$] & \footnotesize[$+2.8$,\,$+12.7$] & \footnotesize[$+6.6$,\,$+21.7$] & \footnotesize[$+22.3$,\,$+50.6$] & \footnotesize[$-4.6$,\,$+14.1$] & \\
\bottomrule
\end{tabular}
\caption{\textbf{Breaking on four LIBERO suites} (push 1.0, normal feedback; pp; DerSimonian--Laird over policy--task cells; interval below each value).
LIBERO-Long: the starts of the main text; free motion late $-$ early (--) is in \cref{tab:freetime} for the four VLAs.
Free motion late $-$ early: free-motion starts that begin within 1.5\,s of the first closure minus earlier ones.
A cell without starts in a phase is left out of that phase.
Base success: unpushed base runs from the 50 initial states of every task.}
\label{tab:gen}
\end{table*}

\begin{table*}[tp]
\centering
\footnotesize
\setlength{\tabcolsep}{4pt}
\begin{tabular}{@{}lccccccc@{}}
\toprule
& \multicolumn{4}{c}{Perturbation loss} & Approach & Free motion & Starts / \\
\cmidrule(lr){2-5}
Policy & Free motion & Approach & Grasp & Release & $-$ grasp & late $-$ early & base success \\
\midrule
\multicolumn{8}{@{}l}{\textit{RoboCasa}} \\
All (20 cells) & $+3.1$ & $+12.6$ & $+9.3$ & $+1.2$ & $+2.5$ & -- & 3{,}089 / 63\% \\
 & \footnotesize[$+0.4$,\,$+5.8$] & \footnotesize[$+9.3$,\,$+15.8$] & \footnotesize[$+6.6$,\,$+12.0$] & \footnotesize[$+0.2$,\,$+2.3$] & \footnotesize[$-1.4$,\,$+6.4$] &  & \\
\cosmos & $+4.6$ & $+16.3$ & $+9.3$ & $+1.0$ & $+6.6$ & -- & 1{,}512 / 64\% \\
 & \footnotesize[$+1.7$,\,$+7.4$] & \footnotesize[$+11.7$,\,$+21.0$] & \footnotesize[$+5.3$,\,$+13.2$] & \footnotesize[$-0.4$,\,$+2.3$] & \footnotesize[$+0.3$,\,$+12.8$] &  & \\
\grootsix & $+1.2$ & $+8.8$ & $+9.5$ & $+1.7$ & $-1.3$ & -- & 1{,}577 / 63\% \\
 & \footnotesize[$-4.1$,\,$+6.5$] & \footnotesize[$+5.1$,\,$+12.6$] & \footnotesize[$+5.3$,\,$+13.8$] & \footnotesize[$0.0$,\,$+3.5$] & \footnotesize[$-5.8$,\,$+3.1$] &  & \\
\addlinespace[3pt]
\multicolumn{8}{@{}l}{\textit{RoboCasa365}} \\
All (24 cells) & $+2.9$ & $+7.4$ & $+4.8$ & $+3.1$ & $+2.3$ & -- & 3{,}672 / 57\% \\
 & \footnotesize[$+1.2$,\,$+4.6$] & \footnotesize[$+5.0$,\,$+9.7$] & \footnotesize[$+2.4$,\,$+7.1$] & \footnotesize[$+1.1$,\,$+5.0$] & \footnotesize[$+0.5$,\,$+4.1$] &  & \\
\piz & $+3.0$ & $+7.1$ & $+3.6$ & $+5.3$ & $+3.5$ & -- & 1{,}196 / 48\% \\
 & \footnotesize[$-0.6$,\,$+6.6$] & \footnotesize[$+2.2$,\,$+11.9$] & \footnotesize[$-0.3$,\,$+7.5$] & \footnotesize[$-0.5$,\,$+11.1$] & \footnotesize[$-1.0$,\,$+8.0$] &  & \\
\pizf & $+4.3$ & $+8.0$ & $+7.6$ & $+2.1$ & $+0.6$ & -- & 1{,}256 / 62\% \\
 & \footnotesize[$+1.1$,\,$+7.5$] & \footnotesize[$+4.6$,\,$+11.3$] & \footnotesize[$+2.5$,\,$+12.7$] & \footnotesize[$-1.4$,\,$+5.5$] & \footnotesize[$-1.8$,\,$+3.0$] &  & \\
\grootsix & $+1.7$ & $+7.1$ & $+3.3$ & $+3.2$ & $+3.3$ & -- & 1{,}220 / 63\% \\
 & \footnotesize[$-0.8$,\,$+4.2$] & \footnotesize[$+2.4$,\,$+11.8$] & \footnotesize[$+0.5$,\,$+6.1$] & \footnotesize[$-0.6$,\,$+7.0$] & \footnotesize[$+0.7$,\,$+6.0$] &  & \\
\addlinespace[3pt]
\multicolumn{8}{@{}l}{\textit{SimplerEnv}} \\
\groot (4 cells) & $-13.2$ & $+8.1$ & $+4.4$ & $+1.2$ & $+3.8$ & -- & 445 / 62\% \\
 & \footnotesize[$-29.8$,\,$+3.4$] & \footnotesize[$-6.6$,\,$+22.8$] & \footnotesize[$-2.5$,\,$+11.3$] & \footnotesize[$-2.5$,\,$+4.8$] & \footnotesize[$-5.6$,\,$+13.2$] &  & \\
\addlinespace[3pt]
\multicolumn{8}{@{}l}{\textit{VLABench}} \\
All (20 cells) & $+2.5$ & $+18.6$ & $+6.4$ & $0.0$ & $+11.0$ & -- & 2{,}603 / 42\% \\
 & \footnotesize[$-0.3$,\,$+5.3$] & \footnotesize[$+12.5$,\,$+24.6$] & \footnotesize[$+3.3$,\,$+9.6$] & \footnotesize[$-1.4$,\,$+1.4$] & \footnotesize[$+6.1$,\,$+15.8$] &  & \\
\piz & $+2.2$ & $+18.0$ & $+5.5$ & $0.0$ & $+11.8$ & -- & 1{,}329 / 46\% \\
 & \footnotesize[$-2.0$,\,$+6.4$] & \footnotesize[$+10.0$,\,$+26.0$] & \footnotesize[$+1.4$,\,$+9.5$] & \footnotesize[$-2.0$,\,$+2.0$] & \footnotesize[$+5.2$,\,$+18.4$] &  & \\
\pizf & $+2.9$ & $+19.1$ & $+7.7$ & $0.0$ & $+10.2$ & -- & 1{,}274 / 38\% \\
 & \footnotesize[$-1.0$,\,$+6.8$] & \footnotesize[$+9.5$,\,$+28.8$] & \footnotesize[$+1.9$,\,$+13.5$] & \footnotesize[$-2.0$,\,$+2.0$] & \footnotesize[$+2.8$,\,$+17.6$] &  & \\
\bottomrule
\end{tabular}
\caption{\textbf{Breaking on RoboCasa, RoboCasa365, SimplerEnv and VLABench} (normal feedback; pp; DerSimonian--Laird over policy--task cells; interval below each value).
Push 1.0, or a 4\,cm push on SimplerEnv and VLABench; RoboCasa365 rows use the benchmark authors' checkpoints.
A cell without starts in a phase is left out of that phase.
Free motion late $-$ early: free-motion starts within 1.5\,s of the first closure minus earlier ones (--: no such starts, except two on VLABench).
Base success: unpushed base runs from 50 initial states, seeds or configurations per task.}
\label{tab:gen-other}
\end{table*}

\begin{table}[tp]
\centering
\footnotesize
\setlength{\tabcolsep}{2pt}
\begin{tabular}{@{}lcccc@{}}
\toprule
Task suite & Free motion & Approach & Grasp & Release \\
\midrule
LIBERO-Long & 4.6 {\footnotesize[3.9,\,5.0]} & 4.4 {\footnotesize[3.9,\,4.9]} & 4.2 {\footnotesize[3.6,\,4.6]} & 4.3 {\footnotesize[3.4,\,4.7]} \\
LIBERO-Spatial & 4.4 {\footnotesize[3.1,\,4.9]} & 4.3 {\footnotesize[3.6,\,4.8]} & 3.8 {\footnotesize[2.8,\,4.4]} & 2.6 {\footnotesize[1.4,\,3.8]} \\
LIBERO-Object & 4.2 {\footnotesize[3.4,\,4.9]} & 4.3 {\footnotesize[3.8,\,4.7]} & 3.5 {\footnotesize[2.4,\,4.2]} & 4.3 {\footnotesize[3.8,\,4.5]} \\
LIBERO-Goal & 4.3 {\footnotesize[3.3,\,4.9]} & 4.4 {\footnotesize[3.7,\,4.8]} & 3.5 {\footnotesize[2.4,\,4.3]} & 3.9 {\footnotesize[2.5,\,4.6]} \\
VLABench & 3.9 {\footnotesize[3.9,\,3.9]} & 3.9 {\footnotesize[3.6,\,4.0]} & 3.9 {\footnotesize[3.7,\,3.9]} & -- \\
SimplerEnv & 3.9 {\footnotesize[3.8,\,3.9]} & 3.8 {\footnotesize[3.7,\,3.9]} & 3.6 {\footnotesize[2.8,\,3.9]} & -- \\
RoboCasa & 5.1 {\footnotesize[4.4,\,5.2]} & 3.9 {\footnotesize[2.3,\,4.7]} & 2.9 {\footnotesize[1.1,\,4.3]} & 3.8 {\footnotesize[2.4,\,4.7]} \\
RoboCasa365 & 4.7 {\footnotesize[3.9,\,5.0]} & 3.7 {\footnotesize[2.5,\,4.5]} & 2.7 {\footnotesize[1.2,\,3.8]} & 4.0 {\footnotesize[3.4,\,4.6]} \\
\bottomrule
\end{tabular}
\caption{\textbf{How far a push moves the hand.}
Horizontal distance of the hand from N when the pushed branch next queries the policy, both at that step (cm; median with quartiles).
Each cell uses the branches of push 1.0 (the 4\,cm push on VLABench and SimplerEnv) that reach this query, for the policies of Table~1 of the main paper.
Cells with fewer than 20 such branches are left out (--).}
\label{tab:disp}
\end{table}

\begin{table}[tp]
\centering
\footnotesize
\setlength{\tabcolsep}{1.2pt}
\begin{tabular}{@{}lcccc@{}}
\toprule
Policy & Free motion & Approach & Grasp & Release \\
\midrule
\multicolumn{5}{@{}l}{\textit{RoboCasa}} \\
\cosmos & $-0.2$ & $+0.7$ & $+0.3$ & $+0.1$ \\
 & \scriptsize[$-1.8$,\,$+1.4$] & \scriptsize[$-0.6$,\,$+2.0$] & \scriptsize[$-0.7$,\,$+1.3$] & \scriptsize[$-1.0$,\,$+1.2$] \\
 & \footnotesize 8.8\% & \footnotesize 5.7\% & \footnotesize 3.7\% & \footnotesize 2.2\% \\
\addlinespace[3pt]
\grootsix & $+2.3$ & $+0.7$ & $+0.4$ & $0.0$ \\
 & \scriptsize[$-3.2$,\,$+7.8$] & \scriptsize[$-2.0$,\,$+3.4$] & \scriptsize[$-3.5$,\,$+4.3$] & \scriptsize[$-1.1$,\,$+1.1$] \\
 & \footnotesize 24.3\% & \footnotesize 12.1\% & \footnotesize 11.7\% & \footnotesize 1.7\% \\
\addlinespace[3pt]
\multicolumn{5}{@{}l}{\textit{RoboCasa365}} \\
\piz & $+1.9$ & $+1.9$ & $+1.7$ & $+0.5$ \\
 & \scriptsize[$-3.5$,\,$+7.3$] & \scriptsize[$-2.7$,\,$+6.4$] & \scriptsize[$-2.8$,\,$+6.2$] & \scriptsize[$-1.6$,\,$+2.5$] \\
 & \footnotesize 26.0\% & \footnotesize 21.5\% & \footnotesize 22.0\% & \footnotesize 4.9\% \\
\addlinespace[3pt]
\pizf & $+6.1$ & $+3.2$ & $+3.0$ & $+0.1$ \\
 & \scriptsize[$+1.8$,\,$+10.5$] & \scriptsize[$-0.8$,\,$+7.2$] & \scriptsize[$-0.5$,\,$+6.5$] & \scriptsize[$-1.1$,\,$+1.2$] \\
 & \footnotesize 21.2\% & \footnotesize 17.7\% & \footnotesize 14.8\% & \footnotesize 3.6\% \\
\addlinespace[3pt]
\grootsix & $+1.1$ & $-0.7$ & $+0.4$ & $+0.6$ \\
 & \scriptsize[$-1.6$,\,$+3.9$] & \scriptsize[$-3.6$,\,$+2.2$] & \scriptsize[$-2.4$,\,$+3.3$] & \scriptsize[$-1.1$,\,$+2.3$] \\
 & \footnotesize 18.3\% & \footnotesize 14.5\% & \footnotesize 13.1\% & \footnotesize 3.4\% \\
\addlinespace[3pt]
\multicolumn{5}{@{}l}{\textit{VLABench}} \\
\piz & $+2.3$ & $+2.4$ & $+1.0$ & $+20.0$ \\
 & \scriptsize[$-2.0$,\,$+6.5$] & \scriptsize[$-2.7$,\,$+7.5$] & \scriptsize[$-1.7$,\,$+3.7$] & \scriptsize[$-19.3$,\,$+59.3$] \\
 & \footnotesize 26.0\% & \footnotesize 18.4\% & \footnotesize 11.2\% & \footnotesize 20.0\% \\
\addlinespace[3pt]
\pizf & $+2.9$ & $+2.0$ & $+0.2$ & $+25.0$ \\
 & \scriptsize[$-2.8$,\,$+8.6$] & \scriptsize[$-2.6$,\,$+6.7$] & \scriptsize[$-1.0$,\,$+1.5$] & \scriptsize[$-6.9$,\,$+56.9$] \\
 & \footnotesize 33.4\% & \footnotesize 21.4\% & \footnotesize 12.5\% & \footnotesize 25.0\% \\
\addlinespace[3pt]
\multicolumn{5}{@{}l}{\textit{SimplerEnv}} \\
\groot & $-15.7$ & $+1.4$ & $+1.8$ & $0.0$ \\
 & \scriptsize[$-36.4$,\,$+5.0$] & \scriptsize[$-5.1$,\,$+7.9$] & \scriptsize[$-4.1$,\,$+7.7$] & \scriptsize[$-1.0$,\,$+1.0$] \\
 & \footnotesize 30.8\% & \footnotesize 22.6\% & \footnotesize 21.6\% & \footnotesize 0.0\% \\
\bottomrule
\end{tabular}
\caption{\textbf{A new noise draw alone on RoboCasa, RoboCasa365, VLABench and SimplerEnv} (starts of push 1.0 or of the 4\,cm push).
Success of N minus that of S, an unpushed branch with new policy noise (pp; DerSimonian--Laird over the tasks of each policy; interval below), and the share of starts whose outcome differs.
On RoboCasa365, \grootsix is the benchmark authors' checkpoint.}
\label{tab:rc-noise}
\end{table}

\Cref{tab:gen} repeats the breaking measurement on LIBERO-Spatial, LIBERO-Object and LIBERO-Goal, and \cref{tab:gen-other} on RoboCasa.
The protocol is that of the main text: one start per phase from each of the 50 initial states of every task, push 1.0 in the four horizontal directions, and the same estimator.
LIBERO-Long is given for reference.

\paragraph{LIBERO-Object.}
Every task puts one object into a basket.
The unpushed runs of the four VLAs succeed in 97.7\% of the episodes.
The approach costs the most there as well (25.2\pp).
It costs more than the grasp by $+20.1$\pp\ci{+16.0}{+24.1}, significantly for every VLA ($+12.2$ to $+24.5$\pp).

For the four VLAs, two results differ from LIBERO-Long.
The grasp costs 4.5\pp, about as much as free motion ($-1.7$\pp\ci{-3.4}{0.0}), and the release less than free motion ($-3.5$\pp\ci{-5.5}{-1.4}).
Free-motion starts within 1.5\,s of the first closure cost no more than earlier ones ($+0.7$\pp\ci{-2.7}{+4.1}, against $+14.6$\pp on LIBERO-Long).
They cost more for \groot ($+9.4$\pp) and less for \oft ($-6.6$\pp).
None of the 362 zero-size pushes on LIBERO-Object changes N.

For \cosmos and \rynn on LIBERO-Object (3{,}716 starts), the unpushed runs succeed in 99.6 and 93.0\% of the episodes.
The approach also costs them the most (11.7 and 30.2\pp) and more than the grasp, by $+8.4$\pp\ci{+3.8}{+12.9} and $+22.4$\pp\ci{+10.8}{+33.9}.
Free motion costs \cosmos $+0.6$\pp, and its grasp and release cost more than free motion ($+2.3$\pp\ci{+0.5}{+4.1} and $+3.4$\pp\ci{+0.7}{+6.0}).

For \rynn the grasp costs less than free motion ($-10.4$\pp\ci{-18.1}{-2.7}; the release $-9.7$\pp\ci{-20.4}{+1.0}).
As for the VLAs on LIBERO-Long, its free-motion starts within 1.5\,s of the first closure cost more than earlier ones ($+9.9$\pp\ci{+0.4}{+19.5}).
\cosmos has such starts in one task ($-0.5$\pp\ci{-1.6}{+0.5}).
None of their 186 zero-size pushes changes N.
Pooled over the six policies (60 cells, 11{,}202 starts), the approach costs 23.7\pp and the grasp 4.5\pp, a paired difference of $+18.5$\pp\ci{+15.2}{+21.8}.

\paragraph{LIBERO-Spatial.}
Every task picks up a black bowl and places it on a plate.
The unpushed runs of the four VLAs also succeed in 97.7\% of the episodes.
The approach costs the most there as well (21.2\pp).
It costs more than the grasp by $+16.7$\pp\ci{+12.4}{+21.0}, significantly for every VLA ($+5.7$ to $+29.6$\pp).

As on LIBERO-Object, the grasp costs about as much as free motion ($+0.5$\pp\ci{-0.5}{+1.4}).
Free-motion starts within 1.5\,s of the first closure cost no more than earlier ones ($+0.4$\pp\ci{-0.8}{+1.5}).
Of the 334 zero-size pushes, 332 repeat N exactly.
The other two, both in task~7, depart from N 15 and 16 steps after the start, by less than 0.004 action units at first, and end as N does.

Unlike on LIBERO-Long and LIBERO-Object, the release costs more than free motion ($+7.1$\pp\ci{+3.5}{+10.6}, 160 starts).
In these 160 initial states approach minus the release is $+3.0$\pp\ci{-2.7}{+8.6} (\cref{sec:supp-contrasts}).
For \pizf the release costs more than the approach (8.5 against 7.5\pp).
For \oft one cell with a single release start carries 96\% of the weight of the release loss; without this cell the release costs $+23.8$\pp\ci{+14.3}{+33.3}.

For \cosmos and \rynn on LIBERO-Spatial (3{,}055 starts), the unpushed runs succeed in 96.4 and 98.6\% of the episodes.
The approach also costs them the most (28.8 and 33.7\pp) and more than the grasp, by $+18.7$\pp\ci{+6.1}{+31.3} and $+26.8$\pp\ci{+14.8}{+38.7}.
Free motion costs \cosmos $+1.9$\pp, and its grasp and release cost more than free motion ($+8.8$\pp\ci{+4.6}{+13.0} and $+25.4$\pp\ci{+8.7}{+42.1}).

For \rynn the grasp costs about as much as free motion ($-0.6$\pp\ci{-3.9}{+2.7}).
Free-motion starts within 1.5\,s of the first closure cost no more than earlier ones ($-1.4$\pp\ci{-2.5}{-0.3} for \cosmos, in six tasks, and $-0.6$\pp\ci{-4.3}{+3.1} for \rynn).
None of their 148 zero-size pushes changes N.

Pooled over the six policies (60 cells, 9{,}213 starts), the approach costs 24.6\pp and the grasp 5.6\pp, a paired difference of $+18.7$\pp\ci{+14.8}{+22.7}.
The release costs $+11.2$\pp\ci{+6.5}{+15.9} more than free motion.
These losses compare pushes of the same command.
A push at the release moves the hand a median 2.6\,cm on LIBERO-Spatial (quartiles 1.4 and 3.8\,cm), against 4.3\,cm during the approach (\cref{tab:disp}).

At 95 of the 235 release starts the unpushed episode ends within three steps.
The push is then applied for one to three of its four steps, and the hand has moved 0.5, 1.3 and 2.2\,cm when the policy is next queried.
Where the push is applied in full it has moved 3.7\,cm.
The push is cut short in the same way at 20.8\% of the release starts on LIBERO-Goal, 7.9\% on LIBERO-Object and 0.7\% on LIBERO-Long, so the release losses of the four suites include such pushes.

Pairing the approach and the release branch of the same initial state and push direction (235 initial states), approach minus the release is $+10.4$\pp\ci{+6.3}{+14.5} over all pairs.
It is $-3.7$\pp\ci{-11.6}{+3.8} where both branches leave the hand at least 3\,cm from N (133 initial states) and $-12.2$\pp\ci{-21.5}{-2.8} where their displacements differ by less than 0.5\,cm (104).

Release branches that end before their next query (192 of the 940 on LIBERO-Spatial, all of them successful) have no displacement there and are in neither of these two sets.
These two sets are selected by the displacement the branches happened to produce.
The control below instead scales the approach push so that it moves the hand as far as the release push.

Under these two restrictions the release costs \pizf more ($-31.7$\pp\ci{-45.7}{-16.7} and $-28.1$\pp\ci{-44.8}{-11.4}) and \oft more under the second ($-10.5$\pp\ci{-27.8}{+5.7} and $-26.3$\pp\ci{-47.9}{-5.3}).
The approach costs \groot more under the first ($+16.7$\pp\ci{+2.2}{+30.4} and $+6.7$\pp\ci{-21.4}{+33.3}).
The intervals of \piz, \cosmos and \rynn include zero.

In the task that takes the bowl out of the top drawer the approach costs more over all pairs ($+45.6$\pp\ci{+36.2}{+55.0}) and where both branches leave the hand at least 3\,cm from N ($+24.5$\pp\ci{+6.2}{+41.2}).
It does not cost more where the displacements differ by less than 0.5\,cm ($0.0$\pp\ci{-25.9}{+25.0}, 26 pairs).
Over the other nine tasks the two restricted differences are $-10.0$\pp\ci{-17.8}{-2.3} and $-14.8$\pp\ci{-24.8}{-4.8}.

Binned by the displacement of each branch, a push at the release costs 28.5\pp at 3 to 4\,cm and 49.7\pp at 4\,cm or more (165 and 165 branches), against 14.6 and 32.8\pp during the approach.
These bins hold different initial states, since a release start exists in 235 of the 2{,}999 initial states with an approach start.
Approach minus free motion keeps its size at matched displacements ($+22.5$\pp\ci{+21.3}{+23.6} and $+21.9$\pp\ci{+20.4}{+23.3}) and is positive for each policy.

\paragraph{LIBERO-Goal.}
The ten tasks share one kitchen.
The unpushed runs of the six policies succeed in 96.3\% of the episodes.
A closure counts only where the gripper closes within 12\,cm of an object.
In opening the middle drawer the gripper never closes.
In turning on the stove it closes on the knob, 29 to 37\,cm from the nearest object.
In pushing the plate to the front of the stove it closes in 6 of the 300 base runs.
These three tasks therefore have few starts outside free motion.

In putting the wine bottle on top of the cabinet the gripper closes in every base run.
In 170 of the 300 runs, all successful, the bottle's reference point lies 12.0 to 15.3\,cm from where the hand grasps it, so the rule misses these grasps.
In putting the wine bottle on the rack the same happens in 12 of the 300 runs.
In all, the unpushed runs of 14 of the 60 cells have no closure within 12\,cm of an object.
The approach and the grasp therefore come from 46 cells, 7 or 8 per policy, and the release from 36.

Pooled over the six policies (60 cells, 7{,}413 starts), the approach costs 26.2\pp, the release 18.2\pp, free motion 13.5\pp and the grasp 5.2\pp.
The approach costs $+21.1$\pp\ci{+16.3}{+26.0} more than the grasp, significantly for every policy ($+3.1$\pp for \pizf to $+36.5$\pp for \rynn).
For \pizf the release costs more than the approach (17.5 against 5.5\pp), as on LIBERO-Spatial, and free motion costs about as much as the approach (5.7\pp).

The six-policy values above are pooled over cells, as in the main text.
Pooled over starts, the release costs 37.0\pp\ci{34.0}{40.2} and the approach 28.4\pp\ci{26.9}{29.8}.
The two poolings differ because of one task, putting the cream cheese in the bowl.
It holds 265 of the 610 release starts.
A push at the release there costs each policy 70.5 to 81.0\pp (75.2\pp\ci{72.0}{78.5} pooled), the most of the four phases for each policy.
Its six cells carry 16\% of the weight of the cell pool.
In 12 other cells (74 starts) no push at the release changes the outcome, and these cells carry 36\%.

Without the cream-cheese task the release costs 7.2\pp pooled over starts.
With displacements matched as on LIBERO-Spatial, approach minus the release over the other nine tasks is $+18.1$\pp\ci{+12.4}{+23.5} and $+15.8$\pp\ci{+10.1}{+21.5}.
Of their 1{,}380 release branches, 218 end before their next query, all of them successful, and are in neither set.

In putting the wine bottle on the rack, a push at the release moves the hand a median 2.7\,cm.
Over all pairs the approach costs more there ($+6.1$\pp\ci{+0.3}{+11.8}).
In the two displacement-matched sets the release costs more ($-25.5$\pp\ci{-37.7}{-13.6} and $-29.8$\pp\ci{-47.5}{-13.6}).
Of the task's 296 release branches, 78 end before their next query, all of them successful, and are in neither set.

On LIBERO-Long, LIBERO-Spatial and LIBERO-Object the approach costs the most under either pooling.
Pooled over starts it costs 34.0, 24.8 and 23.9\pp, against at most 14.1, 17.3 and 7.5\pp for another phase.
At matched displacements the approach still costs more than the release on LIBERO-Long, for each policy ($+22.3$\pp\ci{+20.5}{+24.0} and $+22.0$\pp\ci{+19.8}{+24.2}).
There 22 release branches of \cosmos and \rynn without a recorded displacement at their next query are left out.

On LIBERO-Object, at matched displacements, the approach costs more than the release, pooled ($+17.8$\pp\ci{+16.3}{+19.3} and $+18.8$\pp\ci{+17.1}{+20.5}) and for each policy except \cosmos ($+2.2$\pp\ci{-1.0}{+5.3} and $-0.7$\pp\ci{-5.3}{+4.0}).
The two sets also leave out the release branches that end before their next query, 47 of 9{,}424 on LIBERO-Long and 951 of 8{,}808 on LIBERO-Object, all of them successful.
The approach still costs more than free motion on both suites, for each policy ($+27.2$ and $+26.9$\pp and $+15.5$ and $+15.4$\pp).
On LIBERO-Spatial it still costs more than free motion and the grasp, but no longer more than the release (control below).

On LIBERO-Goal free motion costs more than on the other suites.
The grasp therefore costs less than free motion ($-10.6$\pp\ci{-14.2}{-7.0}, against $-2.3$\pp on LIBERO-Object pooled over the same six policies).
The approach still costs more than free motion ($+10.2$\pp\ci{+5.0}{+15.4}).
The release costs about as much as free motion ($+2.4$\pp\ci{-6.7}{+11.6}).
Free-motion starts within 1.5\,s of the first closure cost no more than earlier ones ($+0.3$\pp\ci{-2.8}{+3.3}).

In putting the wine bottle on top of the cabinet, free-motion starts cost 31.2\pp in the runs where the rule misses the grasp and 31.4\pp in the others.
Restricted to base runs with a closure that counts, free motion costs 14.1\pp\ci{11.3}{16.9}.
The grasp then costs less than free motion and the approach more, as over all base runs ($-8.4$\pp\ci{-11.4}{-5.4} and $+14.5$\pp\ci{+10.5}{+18.5}).

In pushing the plate, the approach and the grasp come from one initial state for \oft, \piz and \groot and from three for \rynn.
A push during the approach there costs nothing ($-16.7$\pp for \rynn), against 22 to 28\pp in free motion over all 50 initial states.
Without these four cells the approach costs 29.1\pp and the grasp 5.8\pp.
The approach then costs $+23.0$\pp\ci{+17.5}{+28.5} more than the grasp and $+13.7$\pp\ci{+9.7}{+17.8} more than free motion.

Free-motion starts within 1.5\,s before the hand first touches anything (on the stove, before it closes on the knob) cost no more than the task's other free-motion starts in two tasks: opening the middle drawer ($+0.6$\pp\ci{-2.8}{+4.5}) and turning on the stove ($-0.9$\pp\ci{-3.3}{+1.2}).
In opening the top drawer before putting the bowl inside they cost 19.6\pp\ci{12.1}{26.7} more (30.9 against 11.3\pp).
All three intervals come from resampling the starts.

Of the 391 zero-size pushes, 375 repeat N exactly (\piz 58 of 68, \pizf 57 of 60, \groot 60 of 62, \rynn 55 of 56, all 145 for \oft and \cosmos).
The other 16, in eight cells, depart from N 10 to 160 steps after the start, at a chunk boundary, and one of them ends differently.
Leaving these cells out changes the phase losses and the approach-minus-grasp contrast by at most 0.7\pp.

Replaying seven of these starts three or four times repeats the simulated state bit for bit.
The policy returns the same output for the same picture whatever else is in its batch.
At six of the seven, the renderer draws the wrist picture at the step where Z departs from N in two or more versions, 1 to 15 pixels one gray level apart.

\paragraph{Release by task.}
With every start weighted equally and the six policies pooled, the release costs more than the approach in six tasks of the four LIBERO suites.
These are the cream-cheese task of LIBERO-Goal, three LIBERO-Spatial tasks with 3 to 13 release starts each, and two LIBERO-Object tasks.
The two LIBERO-Object tasks put the chocolate pudding and the butter in the basket (16.6 against 11.1\pp and 8.1 against 6.2\pp).
In the chocolate-pudding task the release costs more than the approach for \pizf, \cosmos and \rynn and less for \oft, \piz and \groot.

With the same weighting, the release loss among the other LIBERO-Goal tasks is highest in putting the wine bottle on the rack: 23.0\pp, against 26.4\pp for the approach.
Among the LIBERO-Long tasks it is highest with two mugs on two plates: 28.9\pp, against 42.9\pp for the approach.

\paragraph{RoboCasa.}
On RoboCasa the ten tasks are five pick-and-place tasks (PnPCounterToCab, PnPCabToCounter, PnPCounterToSink, PnPSinkToCounter and CoffeeServeMug), three that grasp a handle or a knob (OpenDrawer, OpenSingleDoor and TurnOnStove), and two that press or push without closing the gripper (TurnOnMicrowave and TurnOnSinkFaucet).
For these two, the grasp start is the first contact with the target part.
The five pick-and-place tasks have a release; the other five do not.
The unpushed runs of \cosmos succeed in 63.8\% of the episodes, N repeats the base run at all 1{,}512 starts, and Z repeats N at all 306.

For \cosmos the approach costs more than every other phase: 6.6\pp\ci{0.3}{12.8} more than the grasp, 12.2\pp\ci{5.9}{18.5} more than free motion and 14.2\pp\ci{7.6}{20.7} more than the release.
The approach and the grasp cost 15.6 and 13.8\pp in pick-and-place tasks (difference 2.1\pp\ci{-5.9}{+10.1}) and 13.7 and 6.0\pp with handles and knobs (7.2\pp\ci{3.3}{11.2}).
Where the gripper presses or pushes, they cost 21.2 and 5.4\pp (15.2\pp\ci{-10.9}{+41.4}).
This interval is wide because the two cells differ.
Pooled over starts instead of cells, the difference is 14.2\pp\ci{8.7}{19.4}.

For \cosmos, unlike on LIBERO, the grasp of a pick-and-place task costs nearly as much as its approach.
Relative to free motion, the grasp costs $+5.4$\pp\ci{+0.5}{+10.2}, and the mean of the grasp and the release (the grasp alone where there is no release) $+2.3$\pp\ci{-1.1}{+5.7}.
At push 0.5 the approach still costs more than every other phase (7.2\pp, against 2.2\pp at the grasp; difference 4.0\pp\ci{0.9}{7.1}).
A new noise draw alone changes the loss of a phase by $-0.2$ to $+0.7$\pp.

We also run \grootsix~\cite{gr00t}, NVIDIA's released base model.
RoboCasa's robot, a Franka Panda arm on a mobile base, is among the embodiments of its pretraining, so we use it without fine-tuning.
As in its released RoboCasa evaluation, it receives three camera images rendered at 512 and resized to 256 pixels and executes 8 actions per query.

\grootsix runs from the same 500 initial states of the same ten tasks as \cosmos, with the same step limit per task (500 to 700 steps).
With the 720 steps of its own evaluation it succeeds in 25 of 50 runs of PnPCounterToCab, against 47.5\% in the model's released results.
Its unpushed runs succeed in 63.0\% of the episodes, N repeats the base run at all 1{,}577 starts, and Z repeats N at all 306.

For \grootsix the approach costs 8.8\pp\ci{5.1}{12.6}, more than free motion (by 8.4\pp\ci{4.6}{12.1}) and the release (by 10.9\pp\ci{5.9}{15.9}, five tasks).
It does not cost more than the grasp, which costs 9.5\pp\ci{5.3}{13.8}: approach minus grasp is $-1.3$\pp\ci{-5.8}{+3.1} ($p=0.55$), and $-2.9$\pp\ci{-6.4}{+0.6} at push 0.5.
As for \cosmos, the grasp of a pick-and-place task costs about as much as its approach (14.0 and 12.3\pp).
With handles and knobs \grootsix loses more at the grasp (7.5 against 3.7\pp), and in the two pressing tasks less (2.7 against 9.1\pp).
None of these differences is significant.

Pooled over both models (20 cells, 3{,}089 starts), the approach costs 12.6\pp and the grasp 9.3\pp, a difference of $+2.5$\pp\ci{-1.4}{+6.4} ($p=0.21$).
The approach costs 10.2\pp\ci{6.7}{13.8} more than free motion and 12.2\pp\ci{8.6}{15.8} more than the release ($p<0.001$ each).
Free motion late $-$ early cannot be estimated: every free-motion start lies at least 2.7\,s (median 5.5\,s; \grootsix 1.8 and 5.6\,s) before the first grasp or contact, so all would count as early on LIBERO-Long.

A new noise draw alone (branch S) changes the success of \grootsix by 0.0 to $+2.3$\pp per phase on average.
Yet it changes the outcome of 24.3\% of its free-motion starts, against 8.8\% for \cosmos (\cref{tab:rc-noise}).
In free motion the loss of \grootsix is negative in four tasks: $-14.0$\pp\ci{-24.5}{-4.5} in OpenDrawer, $-18.6$\pp\ci{-36.2}{-1.3} in OpenSingleDoor, $-6.0$\pp\ci{-17.5}{+5.0} in TurnOnSinkFaucet and $-5.5$\pp\ci{-18.0}{+7.5} in PnPSinkToCounter.
A new noise draw alone gives $-6.0$, $-5.1$, $-12.0$ and $-2.0$\pp in these tasks.

\paragraph{RoboCasa365.}
On RoboCasa365~\cite{robocasa365}, \piz, \pizf and \grootsix run the multi-task checkpoints released by the benchmark's authors, with the authors' evaluation settings.
This \grootsix is not the base model above.
\piz and \pizf see three camera images resized and padded to 224 pixels and a 16-dimensional state, and query every 5 steps; \grootsix executes 8 actions per query.
All three output 12-dimensional actions that include the mobile base and the torso.

Scenes come from the pretraining split, and an episode ends at the benchmark's step limit for its task.
The $k$-th initial state of a task is the scene built from seed $k$ ($k=0$ to $49$), the same for every policy.
Where robocasa orders the candidate regions of a counter by memory address, we keep their order of appearance, so that every process builds the same scene from a seed.
Snapshots, the state given to the policy and the reuse of the base run's pictures are as on RoboCasa (\cref{sec:supp-impl}).
A push of 1.0 moves the commanded arm position by 5\,cm per step.

The benchmark's Atomic-Seen set has 17 atomic tasks other than navigation.
We take the tasks in which each policy succeeds in at least 5 of 20 episodes (seeds 0 to 19), the grasp or first contact can be labeled in at least 80\% of the successful ones, and an episode repeats exactly when run again from the start or from a mid-episode snapshot.
Ten tasks meet these conditions; in the other seven, some policy succeeds too rarely.

We leave out SlideDishwasherRack and TurnOnSinkFaucet and use the other eight.
They are four pick-and-place tasks (PickPlaceCounterToCabinet, PickPlaceCounterToStove, PickPlaceDrawerToCounter and PickPlaceSinkToCounter), three that open a fixture (OpenCabinet, OpenDrawer and OpenStandMixerHead) and CloseFridge, which pushes a door closed.

In CloseFridge the grasp start is the first contact with the door.
In OpenStandMixerHead most runs push the head up with the gripper open, and the grasp start is the first contact with the head at 139 of its 146 grasp starts.
The four pick-and-place tasks have a release; the other four do not.
The unpushed runs succeed in 47.8\% (\piz), 62.0\% (\pizf) and 62.5\% (\grootsix) of the episodes, N repeats the base run at all 3{,}672 starts, and Z repeats N at all 766.

Pooled over the 24 cells (\cref{tab:gen-other}), a push costs 7.4\pp during the approach, 4.8\pp at the grasp, 3.1\pp at the release and 2.9\pp in free motion.
The approach costs more than every other phase: 2.3\pp\ci{0.5}{4.1} more than the grasp ($p=0.013$), 4.2\pp\ci{1.7}{6.7} more than free motion and 7.4\pp\ci{4.8}{10.0} more than the release.
The grasp costs 2.3\pp\ci{0.1}{4.6} more than free motion ($p=0.042$).
These differences are much smaller than on LIBERO.

\leavevmode\phantomsection\label{par:supp-rc365}Approach minus grasp is significant for \grootsix ($+3.3$\pp\ci{+0.7}{+6.0}) but not for \piz ($+3.5$\pp\ci{-1.0}{+8.0}) or \pizf ($+0.6$\pp\ci{-1.8}{+3.0}).
By task group it is significant in the pick-and-place tasks ($+3.1$\pp\ci{+0.2}{+6.1}) but not in the fixture tasks ($+2.2$\pp\ci{-0.8}{+5.2}) or in CloseFridge ($+0.4$\pp\ci{-3.3}{+4.2}).
Approach minus free motion is significant for \pizf alone ($+3.9$\pp\ci{+0.5}{+7.4}).
In CloseFridge a push in free motion costs \grootsix more than one during the approach ($-5.9$\pp\ci{-10.6}{-1.2}).

At push 0.5 the approach and free motion both cost 2.3\pp, and approach minus grasp is $+0.9$\pp\ci{-0.2}{+2.1} ($p=0.12$).
Pooled over starts instead of cells, approach minus grasp is $+2.5$\pp\ci{+1.1}{+3.8} ($+3.8$, $-0.1$ and $+3.7$\pp for \piz, \pizf and \grootsix).
Free motion late $-$ early cannot be estimated: every free-motion start lies at least 1.6\,s before the first grasp or contact.

A new noise draw alone changes the outcome of 13 to 26\% of the free-motion, approach and grasp starts (\cref{tab:rc-noise}).
In free motion it costs 2.7\pp\ci{0.4}{5.1}, about as much as the push (2.9\pp), and for \pizf more (6.1 against 4.3\pp).
During the approach and at the grasp it costs 0.9 and 1.5\pp.

\paragraph{Displacement.}
On both RoboCasa versions a push moves the hand less at the grasp than in the other phases.
At the policy's next query a push of 1.0 leaves the hand a median 3.9\,cm from N on RoboCasa365 (quartiles 2.5 and 4.7\,cm; horizontal distance, \cref{tab:disp}).
This distance is 4.7\,cm in free motion, 3.7\,cm during the approach and 4.0\,cm at the release, but 2.7\,cm at the grasp, and 0.6 to 2.0\,cm at the grasp in the three fixture tasks.
On RoboCasa it is 4.2\,cm over all phases, 3.9\,cm during the approach and 2.9\,cm at the grasp.
On LIBERO-Long it is 4.2 to 4.6\,cm in every phase.

Binned by the horizontal displacement of each pushed branch as in \cref{fig:supp-breaking}b (push 0.5 and 1.0), on RoboCasa365 the approach costs 10.8\pp at 3 to 4\,cm and 9.5\pp at 4\,cm or more.
The grasp costs 7.4 and 10.7\pp there, and free motion 0.7 and 4.0\pp.
Approach minus grasp is $+3.4$\pp\ci{0.0}{+6.8} and $-1.2$\pp\ci{-4.6}{+2.1}, and $-3.1$ and $+0.1$\pp with each start binned by the mean displacement of its four pushes.
For \pizf the grasp costs more at 4\,cm or more ($-7.0$\pp\ci{-12.8}{-1.1}).

We also pair the approach and the grasp branch of the same initial state and push direction (push 1.0).
On RoboCasa365 approach minus grasp is then $+0.1$\pp\ci{-2.3}{+2.6} where both leave the hand at least 3\,cm from N (816 initial states).
Where their displacements differ by less than 0.5\,cm it is $+0.3$\pp\ci{-2.1}{+2.7} (789 initial states; $-0.5$\pp with each start's mean displacement).

On RoboCasa, binned in the same way, the approach costs 11.6 and 20.0\pp and the grasp 13.3 and 21.7\pp at 3 to 4\,cm and at 4\,cm or more.
Approach minus grasp is $-1.7$\pp\ci{-6.7}{+3.0} and $-1.7$\pp\ci{-5.2}{+1.9}, and $+1.4$\pp at 4\,cm or more with each start's mean displacement.
The paired difference is $-1.7$\pp\ci{-4.4}{+1.4} with both displacements of at least 3\,cm ($+2.0$\pp with each start's mean displacement) and $-2.8$\pp\ci{-5.5}{-0.3} within 0.5\,cm.

For \cosmos the approach still costs more at 4\,cm or more (27.2 against 17.7\pp, $+9.5$\pp\ci{+4.7}{+14.2}).
Its paired difference is $+4.1$\pp\ci{0.0}{+8.3} with both displacements of at least 3\,cm and $+0.3$\pp\ci{-3.4}{+4.4} within 0.5\,cm.
For the \grootsix base model the grasp costs more: $-12.6$\pp\ci{-17.6}{-7.9} at 4\,cm or more and $-5.5$\pp\ci{-9.0}{-1.9} within 0.5\,cm.

Paired with the free-motion branch of the same initial state and push direction, the grasp costs $+2.4$\pp\ci{+0.8}{+4.1} more than free motion on RoboCasa365 over all pairs.
It costs $+7.0$\pp\ci{+4.3}{+9.7} more where both branches leave the hand at least 3\,cm from N, and $+9.8$\pp\ci{+6.1}{+13.5} more where their displacements differ by less than 0.5\,cm.
On RoboCasa the three values are $+7.1$\pp\ci{+5.2}{+9.1}, $+15.3$\pp\ci{+12.4}{+18.2} and $+17.9$\pp\ci{+13.9}{+22.4}.

On LIBERO-Spatial, LIBERO-Object and LIBERO-Goal a push at the grasp also moves the hand less than one during the approach (3.8, 3.5 and 3.5\,cm against 4.3, 4.3 and 4.4\,cm).
There the approach still costs more when the two displacements are matched, significantly for each of the six policies.
With both displacements of at least 3\,cm the paired difference is $+18.5$\pp\ci{+17.2}{+19.7}, $+21.3$\pp\ci{+20.0}{+22.5} and $+24.8$\pp\ci{+23.0}{+26.7}.
Within 0.5\,cm it is $+13.6$\pp\ci{+12.0}{+15.1}, $+19.8$\pp\ci{+18.2}{+21.4} and $+19.8$\pp\ci{+17.6}{+22.2}.

On LIBERO-Long the two paired differences are $+20.1$\pp\ci{+18.6}{+21.5} and $+16.4$\pp\ci{+14.5}{+18.2}, significant for each of the six policies.
On VLABench a push moves the hand 3.9\,cm during the approach and at the grasp alike, and the paired differences are $+14.1$\pp\ci{+11.6}{+16.7} and $+12.8$\pp\ci{+10.0}{+15.5}, significant for each of the two policies.
On SimplerEnv a push at the grasp moves the hand 3.6\,cm against 3.8\,cm during the approach (less than 3\,cm in 30\% of the grasp branches), and the paired differences are $-1.2$\pp\ci{-6.0}{+3.8} and $-0.9$\pp\ci{-6.2}{+4.8}.

Where the unpushed episode ends before the next query is due, the pushed branch queries the policy when the actions of N run out.
On VLABench and SimplerEnv most release branches end before their next query, so \cref{tab:disp} leaves out the release.
VLABench has 5 and 8 release starts for \piz and \pizf (\cref{tab:rc-noise}).

\leavevmode\phantomsection\label{par:supp-disp}Approach minus free motion keeps its sign and significance at matched displacements on the seven suites where it is significant.
Under the two restrictions it is $+5.3$\pp\ci{+3.2}{+7.5} and $+7.5$\pp\ci{+4.5}{+10.5} on RoboCasa365, $+13.3$\pp\ci{+10.9}{+15.7} and $+13.7$\pp\ci{+10.5}{+17.0} on RoboCasa, $+15.1$\pp\ci{+13.6}{+16.7} and $+14.5$\pp\ci{+12.5}{+16.5} on LIBERO-Goal and $+17.8$\pp\ci{+15.3}{+20.1} and $+15.9$\pp\ci{+13.2}{+18.8} on VLABench.
The values for LIBERO-Long, LIBERO-Spatial and LIBERO-Object are given above.

\paragraph{Equal-displacement control.}
The comparisons above select branches by the displacement they happened to produce.
As a control, on both RoboCasa versions we repeat the approach push with a smaller size.
For each initial state and push direction, this size is the one at which the push should move the hand as far as the grasp push of 1.0 did.
It is read off the displacements of the two approach branches (push 0.5 and 1.0).

An approach branch and the grasp branch it is scaled to form a pair: 4{,}480 pairs on RoboCasa365 (from 1{,}120 initial states, counted for each policy) and 3{,}763 on RoboCasa (from 942).
On RoboCasa, five pairs in which the grasp branch ends before the policy's next query are left out.
In 24.0\% of the pairs on RoboCasa365 and 33.7\% of the pairs on RoboCasa the grasp push already moves the hand farther than either approach push.
There the approach push that moves it farther is kept.

Both branches of a pair are run for this control, because the frames of a pushed branch are rendered anew each time and a repeated branch need not match the original one.
Repeated, the pushed branches of the breaking measure reach the same displacement at the next query in every case.
They reach the same outcome in 98.0\% (RoboCasa365; 97.5 to 98.2\% for its three policies) and 99.3\% (RoboCasa; 99.3\% for \cosmos and 99.2\% for the \grootsix base model).
The mean loss of the repeated branches minus that of the original ones is $-0.21$\pp\ci{-0.61}{+0.17} and $-0.29$\pp\ci{-0.59}{-0.04}.

For \grootsix on RoboCasa365 this difference is $-0.7$\pp\ci{-1.4}{0.0} ($-0.9$\pp\ci{-1.7}{-0.3} over its grasp branches and $+0.2$\pp\ci{-1.9}{+2.3} over its approach branches).
Its approach minus grasp below is $+0.3$\pp\ci{-1.6}{+2.3} with the repeated branches and $-0.7$\pp\ci{-2.4}{+1.0} with the original ones.

For the \grootsix base model on RoboCasa this difference is $-0.5$\pp\ci{-0.8}{-0.2} ($-0.3$\pp\ci{-0.6}{+0.1} over its grasp branches and $-1.1$\pp\ci{-2.1}{-0.3} over its approach branches).
Its approach minus grasp below is $-4.0$\pp\ci{-7.7}{-0.2} with the repeated branches and $-3.9$\pp\ci{-7.8}{-0.1} with the original ones.

The scaled push leaves the hand a median 2.5\,cm from N on RoboCasa365 (2.7\,cm at the grasp).
Its displacement lies within 0.5\,cm of the grasp displacement in 87.7\% of the pairs (98.9\% of those in which the grasp displacement can be reached).
On RoboCasa these figures are 2.6\,cm, 2.9\,cm, 80.3\% and 96.4\%.

\leavevmode\phantomsection\label{par:supp-eqdisp-rc}On RoboCasa365 the scaled approach push then costs 4.9\pp and the grasp push 4.5\pp (7.4 and 4.8\pp at the same push command, Table~1 of the main paper).
Approach minus grasp, pooled as in that table, is $+0.3$\pp\ci{-1.0}{+1.7} ($p=0.64$; $+2.3$\pp there).
For \piz, \pizf and \grootsix, each pooled over its own cells, it is $+1.9$\pp\ci{-1.0}{+4.8}, $-1.2$\pp\ci{-3.4}{+0.9} and $+0.3$\pp\ci{-1.6}{+2.3} ($+3.5$, $+0.6$ and $+3.3$\pp at the same push command).

Over the pairs matched within 0.5\,cm approach minus grasp is $+0.4$\pp\ci{-1.0}{+1.9}, and over those of them in which the approach push moves the hand no farther than the grasp push, $-0.3$\pp\ci{-2.2}{+1.4}.
For \pizf the grasp costs more over the matched pairs in which the approach push moves the hand no farther ($-4.2$\pp\ci{-7.3}{-1.0}).
Approach minus grasp is $+0.5$\pp\ci{-0.9}{+2.0} over the pairs whose grasp displacement can be reached, $-0.2$\pp\ci{-2.8}{+2.5} over the others, and $+0.6$\pp\ci{-1.0}{+2.2} where the scaled size is at least 0.1.

By task group, approach minus grasp is $-1.2$\pp\ci{-3.1}{+0.6} in the fixture tasks, $+1.2$\pp\ci{-0.9}{+3.3} in the pick-and-place tasks and $+1.7$\pp\ci{-1.7}{+5.0} in CloseFridge.
Its interval excludes zero in one of the eight tasks (PickPlaceDrawerToCounter, $+4.6$\pp\ci{+0.4}{+8.7}).

On RoboCasa the scaled approach push then costs 6.8\pp and the grasp push 9.2\pp (12.6 and 9.3\pp at the same push command, Table~1 of the main paper).
Approach minus grasp, pooled as in that table, is $-2.3$\pp\ci{-4.7}{+0.2} ($p=0.074$; $+2.5$\pp there).
For \cosmos and the \grootsix base model, each pooled over its own cells, it is $-0.7$\pp\ci{-4.1}{+2.8} and $-4.0$\pp\ci{-7.7}{-0.2} ($+6.6$ and $-1.3$\pp at the same push command).

Over the pairs matched within 0.5\,cm approach minus grasp is $-2.7$\pp\ci{-4.2}{-1.1}, and over those of them in which the approach push moves the hand no farther than the grasp push, $-2.5$\pp\ci{-4.4}{-0.6}.
Pooled over the policies, the grasp costs more over both sets of matched pairs, while the difference in the form of Table~1 is not significant.
For the \grootsix base model the grasp costs more over the pairs matched within 0.5\,cm ($-4.1$\pp\ci{-6.4}{-2.0}) and over the matched pairs in which the approach push moves the hand no farther ($-3.9$\pp\ci{-6.7}{-1.0}).

Approach minus grasp is $-2.2$\pp\ci{-3.8}{-0.5} over the pairs whose grasp displacement can be reached, $-2.4$\pp\ci{-5.2}{+0.3} over the others, and $-2.4$\pp\ci{-4.3}{-0.4} where the scaled size is at least 0.1.
By task group it is $-5.0$\pp\ci{-7.6}{-2.6} in the tasks with handles and knobs, $-1.3$\pp\ci{-3.6}{+1.0} in the pick-and-place tasks and $-0.4$\pp\ci{-2.3}{+1.6} in the two pressing tasks.
Its interval excludes zero in four of the ten tasks: CoffeeServeMug, $-9.2$\pp\ci{-13.8}{-4.8}; OpenSingleDoor, $-10.3$\pp\ci{-14.9}{-5.7}; TurnOnMicrowave, $+3.4$\pp\ci{+0.8}{+6.1}; and TurnOnSinkFaucet, $-3.9$\pp\ci{-6.8}{-1.3}.

With the original branches of the breaking measure in place of their repeats, approach minus grasp, pooled as in Table~1, is $-0.1$\pp\ci{-1.4}{+1.1} on RoboCasa365 ($+2.0$\pp\ci{-0.9}{+4.8}, $-1.6$\pp\ci{-3.9}{+0.6} and $-0.7$\pp\ci{-2.4}{+1.0} for \piz, \pizf and \grootsix).
On RoboCasa it is $-2.2$\pp\ci{-4.7}{+0.4} ($-0.5$\pp\ci{-3.9}{+2.9} and $-3.9$\pp\ci{-7.8}{-0.1} for \cosmos and the \grootsix base model).

Where a fixture holds the hand at the grasp, the matched approach push is close to zero.
The scaled size is below 0.1 in 9.0\% and 10.5\% of the pairs on RoboCasa365 and RoboCasa, and zero in 2.3\% and 3.8\%, where the unpushed branch N stands in for the approach branch.
An equal displacement is not an equal force: this control compares the phases at equal displacement, whereas Table~1 of the main paper compares them at equal push command.

The same control runs on LIBERO-Spatial, LIBERO-Goal and LIBERO-Object with the six policies.
There the breaking measure has a single push size, 1.0, so the size of the scaled approach push is the grasp displacement divided by the displacement of the approach push of 1.0.

This gives 11{,}996 pairs on LIBERO-Spatial (from 2{,}999 initial states, counted for each policy), 7{,}649 on LIBERO-Goal (from 1{,}913) and 12{,}000 on LIBERO-Object (from 3{,}000).
Seven pairs on LIBERO-Goal in which a branch ends before the policy's next query are left out.
In 30.9\% of the pairs on LIBERO-Spatial, 29.2\% of the pairs on LIBERO-Goal and 25.3\% of the pairs on LIBERO-Object the grasp push already moves the hand farther than the approach push of 1.0.
There the approach push of 1.0 is kept.

Repeated, the pushed branches of the breaking measure reach the same displacement at the next query in every case except for four policies on LIBERO-Object (below).
They reach the same outcome in 99.5\% (LIBERO-Spatial; 97.1 to 100.0\% for its six policies), 99.7\% (LIBERO-Goal; 98.5 to 100.0\% for its six policies) and 97.4\% (LIBERO-Object; 94.9 to 100.0\% for its six policies).
The mean loss of the repeated branches minus that of the original ones is $+0.11$\pp\ci{+0.01}{+0.23}, $+0.10$\pp\ci{-0.01}{+0.22} and $-0.36$\pp\ci{-0.63}{-0.11}.

On LIBERO-Spatial, for five of the six policies every repeated branch has the same outcome as the original one.
For \piz 97.1\% do, and the mean loss of its repeated branches minus that of the original ones is $+0.7$\pp\ci{0.0}{+1.3} ($+0.8$\pp\ci{+0.1}{+1.4} over its grasp branches and $+0.5$\pp\ci{-1.1}{+2.1} over its approach branches).

On LIBERO-Goal, for two of the six policies every repeated branch has the same outcome as the original one.
For \piz, \pizf, \groot and \rynn 98.5, 99.5, 99.9 and 99.9\% do.
The mean loss of their repeated branches minus that of the original ones is $+0.3$\pp\ci{-0.3}{+1.0}, $+0.2$\pp\ci{-0.1}{+0.6}, $0.0$\pp\ci{-0.2}{+0.2} and $+0.1$\pp\ci{0.0}{+0.2}.
Over their grasp branches it is $+0.5$\pp\ci{-0.2}{+1.3}, $+0.2$\pp\ci{-0.2}{+0.6}, $-0.1$\pp\ci{-0.2}{0.0} and $+0.1$\pp\ci{0.0}{+0.2}, and over their approach branches $-0.3$\pp\ci{-1.4}{+0.6}, $+0.2$\pp\ci{0.0}{+0.8}, $+0.3$\pp\ci{0.0}{+0.8} and $0.0$\pp\ci{0.0}{0.0}.

On LIBERO-Object, for two of the six policies every repeated branch has the same outcome as the original one.
For \oft, \piz, \pizf and \groot 97.1, 95.4, 96.8 and 94.9\% do.
The mean loss of their repeated branches minus that of the original ones is $-0.4$\pp\ci{-1.1}{+0.2}, $-0.5$\pp\ci{-1.3}{+0.3}, $-0.6$\pp\ci{-1.3}{+0.1} and $-0.6$\pp\ci{-1.5}{+0.3}.
Over their grasp branches it is $-0.3$\pp\ci{-0.9}{+0.2}, $-0.2$\pp\ci{-0.9}{+0.5}, $-0.4$\pp\ci{-1.1}{+0.2} and $-0.6$\pp\ci{-1.4}{+0.3}, and over their approach branches $-1.0$\pp\ci{-3.7}{+1.7}, $-1.8$\pp\ci{-4.4}{+0.9}, $-1.3$\pp\ci{-3.7}{+0.9} and $-0.8$\pp\ci{-3.9}{+2.2}.

On LIBERO-Object the control of \oft, \piz, \pizf and \groot runs in a configuration that does not repeat the simulator states of their breaking measure exactly.
Their repeated branches execute the same actions up to the next query.
The hand position there differs from that of the original branch in 341 of 10{,}104 branches, by less than 0.1\,cm in all but 14 of them (largest difference 0.51\,cm).

The repeated branches of the four policies have the same outcome as the original ones in 96.1\% of the cases (97.5\% of the grasp branches and 90.6\% of the approach branches).
For \cosmos and \rynn it is 100.0\%: their repeated branches reach the next query in exactly the state of the original ones.
The mean loss of the repeated branches minus that of the original ones is $-0.54$\pp\ci{-0.94}{-0.17} for the four policies and zero for \cosmos and \rynn.

The unpushed branch N of these four policies is that of the breaking measure, so the loss of each phase compares branches from the two configurations.
N has the same outcome at the approach and the grasp start in 99.2\% of their initial states, where it cancels in approach minus grasp.

With N repeated in the configuration of the control as well, approach minus grasp is $+13.8$\pp\ci{+11.0}{+16.6} over all cells and $+14.5$\pp\ci{+11.0}{+18.1} over the cells of these four policies ($+13.9$ and $+14.7$\pp with the N of the breaking measure).
It stays significant for each of the six policies, and the losses of the scaled approach push and of the grasp push of the four policies are 19.4 and 4.2\pp with either N.
The repeated N has the same outcome as the original one at 99.1\% of the starts, and the same outcome at the approach and the grasp start in 98.5\% of their initial states.

The scaled push leaves the hand a median 3.5\,cm from N on LIBERO-Spatial (3.8\,cm at the grasp).
Its displacement lies within 0.5\,cm of the grasp displacement in 76.4\% of the pairs (91.5\% of those in which the grasp displacement can be reached).
On LIBERO-Goal these figures are 3.3\,cm, 3.5\,cm, 81.3\% and 94.5\%.
On LIBERO-Object these figures are 3.4\,cm, 3.5\,cm, 85.5\% and 94.6\%.
The scaled size is below 0.1 in 1.1\%, 0.4\% and 2.3\% of the pairs.

\leavevmode\phantomsection\label{par:supp-eqdisp-libero}On LIBERO-Spatial the scaled approach push then costs 15.3\pp and the grasp push 5.7\pp (24.6 and 5.6\pp at the same push command, Table~1 of the main paper).
Approach minus grasp, pooled as in that table, is $+9.3$\pp\ci{+7.0}{+11.6} ($p<0.001$; $+18.7$\pp there).

For \oft, \piz, \pizf, \groot, \cosmos and \rynn, each pooled over its own cells, this difference is $+18.5$\pp\ci{+10.7}{+26.3}, $+4.0$\pp\ci{+0.4}{+7.5}, $+2.9$\pp\ci{+1.1}{+4.7}, $+11.3$\pp\ci{+4.6}{+18.1}, $+6.3$\pp\ci{-1.2}{+13.9} and $+12.3$\pp\ci{+5.7}{+18.9} ($+29.6$, $+11.0$, $+5.7$, $+19.7$, $+18.7$ and $+26.8$\pp at the same push command).
For \cosmos the difference pooled over its cells is not significant ($p=0.10$).
Over its pairs matched within 0.5\,cm it is $+9.6$\pp\ci{+6.5}{+12.6}.

Over the pairs matched within 0.5\,cm approach minus grasp is $+10.9$\pp\ci{+9.9}{+11.9}, and over those of them in which the approach push moves the hand no farther than the grasp push, $+9.7$\pp\ci{+8.2}{+11.2}.
For \piz the interval includes zero over the matched pairs in which the approach push moves the hand no farther ($+2.6$\pp\ci{-0.8}{+6.0}).
Approach minus grasp is $+11.1$\pp\ci{+10.0}{+12.2} over the pairs whose grasp displacement can be reached, $+5.9$\pp\ci{+4.4}{+7.3} over the others, and $+11.2$\pp\ci{+10.1}{+12.3} where the scaled size is at least 0.1 ($+0.8$\pp\ci{-3.3}{+4.7} where it is below 0.1, 128 pairs).

By task, its interval lies above zero in eight of the ten tasks and includes zero in the other two (the bowl between the plate and the ramekin, $+0.2$\pp\ci{-2.1}{+2.3}; the bowl on the ramekin, $+0.9$\pp\ci{-2.2}{+4.0}).
The difference is negative in eight of the 60 policy--task cells.
The lowest is $-13.0$\pp, for \cosmos in the task with the bowl between the plate and the ramekin (9.5\pp for the scaled approach push against 22.5\pp for the grasp push).

On LIBERO-Goal the scaled approach push then costs 17.3\pp and the grasp push 5.8\pp.
Approach minus grasp, pooled from the per-state differences of each cell (\cref{sec:supp-contrasts}), is $+11.6$\pp\ci{+8.6}{+14.5} ($p<0.001$).
In this form the approach and the grasp cost 27.8 and 5.7\pp at the same push command, and approach minus grasp is $+22.5$\pp ($+21.1$\pp in Table~1).

For \oft, \piz, \pizf, \groot, \cosmos and \rynn, each pooled over its own cells, approach minus grasp is $+14.1$\pp\ci{+5.2}{+23.0}, $+7.8$\pp\ci{+4.8}{+10.8}, $+0.8$\pp\ci{-1.0}{+2.6}, $+13.2$\pp\ci{+6.9}{+19.5}, $+12.7$\pp\ci{+7.8}{+17.7} and $+18.2$\pp\ci{+6.6}{+29.8}.
At the same push command it is $+29.2$, $+17.5$, $+3.2$, $+24.2$, $+20.6$ and $+36.1$\pp in this form; \cref{tab:gen} gives these values in the form of Table~1.
For \pizf the difference pooled over its cells is not significant ($p=0.40$).
Over its pairs matched within 0.5\,cm it is $+2.7$\pp\ci{+0.8}{+4.6}.

Over the pairs matched within 0.5\,cm approach minus grasp is $+14.0$\pp\ci{+12.8}{+15.4}, and over those of them in which the approach push moves the hand no farther than the grasp push, $+13.4$\pp\ci{+11.5}{+15.5}.
Approach minus grasp is $+13.7$\pp\ci{+12.4}{+15.1} over the pairs whose grasp displacement can be reached, $+6.5$\pp\ci{+4.4}{+8.7} over the others, and $+13.7$\pp\ci{+12.4}{+15.2} where the scaled size is at least 0.1 ($+6.5$\pp\ci{-7.1}{+21.9} where it is below 0.1, 31 pairs).

By task, its interval lies above zero in seven of the eight tasks with a grasp start and includes zero in the other one (pushing the plate to the front of the stove, $0.0$\pp\ci{-12.5}{+12.5}).
The difference is negative in three of the 46 policy--task cells.
The lowest is $-2.0$\pp, for \pizf in putting the bowl on the stove (1.0\pp for the scaled approach push against 3.0\pp for the grasp push).

On LIBERO-Object the scaled approach push then costs 18.9\pp and the grasp push 4.3\pp (23.7 and 4.5\pp at the same push command, Table~1 of the main paper).
Approach minus grasp, pooled as in that table, is $+13.9$\pp\ci{+11.0}{+16.7} ($p<0.001$; $+18.5$\pp there).

For \oft, \piz, \pizf, \groot, \cosmos and \rynn, each pooled over its own cells, this difference is $+15.0$\pp\ci{+7.1}{+22.9}, $+19.0$\pp\ci{+9.3}{+28.8}, $+9.0$\pp\ci{+4.1}{+14.0}, $+15.8$\pp\ci{+7.1}{+24.5}, $+6.0$\pp\ci{+1.4}{+10.5} and $+18.7$\pp\ci{+7.7}{+29.8} ($+22.0$, $+24.5$, $+12.2$, $+21.3$, $+8.4$ and $+22.4$\pp at the same push command).

Over the pairs matched within 0.5\,cm approach minus grasp is $+14.2$\pp\ci{+13.2}{+15.2}, and over those of them in which the approach push moves the hand no farther than the grasp push, $+14.5$\pp\ci{+13.0}{+15.9}.
Approach minus grasp is $+13.2$\pp\ci{+12.2}{+14.2} over the pairs whose grasp displacement can be reached, $+17.1$\pp\ci{+15.2}{+19.3} over the others, and $+13.6$\pp\ci{+12.6}{+14.6} where the scaled size is at least 0.1 ($+0.7$\pp\ci{-1.1}{+2.5} where it is below 0.1, 279 pairs).

By task, its interval lies above zero in nine of the ten tasks and includes zero in the other one (the BBQ sauce, $+2.2$\pp\ci{-1.2}{+5.3}).
The difference is negative in four of the 60 policy--task cells.
The lowest is $-9.5$\pp, for \cosmos in the task with the BBQ sauce (4.5\pp for the scaled approach push against 14.0\pp for the grasp push).

With the original branches of the breaking measure in place of their repeats, approach minus grasp, pooled over the cells, is $+9.4$\pp\ci{+7.1}{+11.7} on LIBERO-Spatial.
For \oft, \piz, \pizf, \groot, \cosmos and \rynn it is then $+18.5$\pp\ci{+10.7}{+26.3}, $+4.5$\pp\ci{+1.2}{+7.7}, $+2.9$\pp\ci{+1.1}{+4.7}, $+11.3$\pp\ci{+4.6}{+18.1}, $+6.3$\pp\ci{-1.2}{+13.9} and $+12.3$\pp\ci{+5.7}{+18.9}.

With the original branches, approach minus grasp is $+11.7$\pp\ci{+8.7}{+14.6} on LIBERO-Goal, and for the six policies in the same order $+14.1$\pp\ci{+5.2}{+23.0}, $+8.1$\pp\ci{+5.0}{+11.2}, $+0.8$\pp\ci{-1.1}{+2.7}, $+13.1$\pp\ci{+6.8}{+19.3}, $+12.7$\pp\ci{+7.8}{+17.7} and $+18.3$\pp\ci{+6.7}{+29.8}.
On LIBERO-Object it is $+13.8$\pp\ci{+11.0}{+16.7}, and for the six policies $+15.0$\pp\ci{+7.0}{+23.0}, $+19.3$\pp\ci{+9.8}{+28.9}, $+9.1$\pp\ci{+3.9}{+14.4}, $+15.3$\pp\ci{+7.1}{+23.5}, $+6.0$\pp\ci{+1.4}{+10.5} and $+18.7$\pp\ci{+7.7}{+29.8}.

On LIBERO-Object, over the cells of \oft, \piz, \pizf and \groot, approach minus grasp is $+14.6$\pp\ci{+11.0}{+18.2} with the original branches and $+14.7$\pp\ci{+11.1}{+18.2} with the repeated ones.
Over the cells of \cosmos and \rynn it is $+12.4$\pp\ci{+7.3}{+17.4} with the original branches and $+12.4$\pp\ci{+7.3}{+17.4} with the repeated ones.
Without the 14 pairs in which the hand of a repeated branch is 0.1\,cm or more from its position in the original branch at the next query, approach minus grasp on LIBERO-Object, pooled over the cells, is $+13.9$\pp\ci{+11.1}{+16.7}.

\paragraph{Equal displacement on LIBERO-Long.}
On LIBERO-Long the same control runs with the four VLAs.
There the breaking measure has the pushes of 0.5 and 1.0, so the size of the scaled approach push is read off the displacements of the two approach branches, as on the two RoboCasa versions.
This gives 7{,}816 pairs (from 1{,}954 initial states, counted for each policy).

In 40.3\% of the pairs the grasp push already moves the hand farther than either approach push, and the approach push that moves it farther is kept.
The scaled push leaves the hand a median 3.9\,cm from N (4.1\,cm at the grasp).
Its displacement lies within 0.5\,cm of the grasp displacement in 82.7\% of the pairs (98.3\% of those in which the grasp displacement can be reached).
The scaled size is below 0.1 in four pairs.

On LIBERO-Long the control runs in a configuration that does not reproduce the simulator states of the breaking measure exactly.
Up to the next query the repeated branches execute the same actions.
At that query the hand position differs from that of the original branch in 516 of 11{,}170 branches, by less than 0.1\,cm in all but 64 of them (largest difference 0.99\,cm).

The repeated branches have the same outcome as the original ones in 89.8\% of the cases: 91.5\% of the grasp branches and 85.8\% of the approach branches.
In the six tasks whose rendering is bit-exact across branches (\cref{sec:supp-noise}) 91.6\% agree, and in the other four 87.2\%.
The mean loss of the repeated branches minus that of the original ones is $+0.01$\pp\ci{-0.61}{+0.58}.

For \oft, \piz, \pizf and \groot, 91.7, 88.2, 91.6 and 87.5\% of the repeated branches have the same outcome as the original one.
The mean loss of their repeated branches minus that of the original ones is $+0.6$\pp\ci{-0.5}{+1.7}, $+0.6$\pp\ci{-0.8}{+1.8}, $-0.8$\pp\ci{-1.8}{+0.3} and $-0.3$\pp\ci{-1.6}{+1.0}.
Over their grasp branches it is $+0.5$\pp\ci{-0.7}{+1.7}, $+0.3$\pp\ci{-1.1}{+1.5}, $-1.0$\pp\ci{-2.1}{+0.2} and $-0.2$\pp\ci{-1.6}{+1.4}, and over their approach branches $+1.0$\pp\ci{-1.3}{+3.3}, $+1.4$\pp\ci{-1.5}{+4.3}, $-0.4$\pp\ci{-2.7}{+1.9} and $-0.7$\pp\ci{-3.1}{+1.9}.

The unpushed branch N is that of the breaking measure, so the loss of each phase compares branches from the two configurations.
N has the same outcome at the approach and the grasp start in 96.5\% of the initial states, where it cancels in approach minus grasp.
With N repeated in the configuration of the control as well, approach minus grasp is $+13.4$\pp\ci{+9.4}{+17.5} ($+13.1$\pp with the N of the breaking measure), and it stays significant for each of the four policies.
The losses of the scaled approach push and of the grasp push are then 26.5 and 12.7\pp (26.5 and 13.1\pp with the N of the breaking measure).

The repeated N has the same outcome as the original one at 94.0\% of the starts (94.7\% in the six tasks whose rendering is bit-exact across branches and 93.0\% in the other four).
It has the same outcome at the approach and the grasp start in 93.7\% of the initial states.
Its success rate differs from that of the original N by $-0.3$\pp\ci{-1.1}{+0.6}.
For \pizf it is lower ($-1.3$\pp\ci{-2.7}{-0.1}), and the intervals of the other three policies include zero.

On LIBERO-Long the scaled approach push then costs 26.5\pp and the grasp push 13.1\pp (31.0 and 13.3\pp at the same push command, \cref{tab:sens}).
Approach minus grasp, pooled over the 40 cells of the four VLAs, is $+13.1$\pp\ci{+9.1}{+17.1} ($p<0.001$; $+17.4$\pp at the same push command, \cref{sec:supp-contrasts}).
For \oft, \piz, \pizf and \groot it is $+18.3$\pp\ci{+9.9}{+26.7}, $+12.1$\pp\ci{+4.8}{+19.5}, $+6.5$\pp\ci{+0.8}{+12.1} and $+16.0$\pp\ci{+7.2}{+24.8} ($+24.5$, $+14.9$, $+8.4$ and $+22.0$\pp at the same push command, \cref{tab:permodel-break}).

Over the pairs matched within 0.5\,cm, approach minus grasp is $+13.5$\pp\ci{+11.9}{+15.2}, and over those of them in which the approach push moves the hand no farther than the grasp push $+11.6$\pp\ci{+9.4}{+13.9}.
For \pizf the interval includes zero over the matched pairs in which the approach push moves the hand no farther ($+1.9$\pp\ci{-2.1}{+6.0}).
Over the pairs whose grasp displacement can be reached, approach minus grasp is $+13.5$\pp\ci{+11.7}{+15.5}, over the others $+11.5$\pp\ci{+9.3}{+13.7}, and where the scaled size is at least 0.1, $+13.6$\pp\ci{+11.7}{+15.5}.

By task, the interval of approach minus grasp lies above zero in seven of the ten tasks and includes zero in the other three (task~1, $+3.5$\pp\ci{0.0}{+6.9}; task~8, $+4.9$\pp\ci{-2.1}{+12.3}; task~9, $+0.2$\pp\ci{-4.5}{+4.6}).
Pooled over the cells of the six tasks whose rendering is bit-exact across branches it is $+17.4$\pp\ci{+11.7}{+23.1}, and over those of the other four $+6.7$\pp\ci{+2.6}{+10.9} ($+22.6$ and $+9.5$\pp at the same push command).
The difference is negative in five of the 40 policy--task cells; the lowest is $-9.0$\pp, for \piz in task~9 (27.0\pp for the scaled approach push against 36.0\pp for the grasp push).

With the original branches of the breaking measure in place of their repeats, approach minus grasp, pooled over the cells, is $+12.9$\pp\ci{+8.8}{+17.1} ($+18.4$\pp\ci{+10.5}{+26.3}, $+11.7$\pp\ci{+3.4}{+19.9}, $+5.8$\pp\ci{-0.1}{+11.8} and $+16.0$\pp\ci{+6.5}{+25.5} for \oft, \piz, \pizf and \groot).
Without the 64 pairs in which the hand of a repeated branch is 0.1\,cm or more from its position in the original branch at the next query, approach minus grasp, pooled over the cells, is $+13.0$\pp\ci{+9.0}{+17.0}.

\paragraph{Equal displacement for the WAMs.}
For \cosmos and \rynn the control is a separate measurement, drawn on the GPU, on the six tasks of LIBERO-Long whose rendering is bit-exact across branches (tasks 0, 1, 4, 5, 6 and 7).
The unpushed branch N, the approach pushes of 0.5 and 1.0, the grasp push of 1.0 and the scaled approach push all start from the same base runs and run in one configuration.
No branch is therefore repeated, and every loss is taken against this N.
This gives 2{,}376 pairs (from 594 initial states, counted for each policy).

In 32.8\% of the pairs the grasp push already moves the hand farther than either approach push, and the approach push that moves it farther is kept.
The scaled push leaves the hand a median 4.2\,cm from N (4.4\,cm at the grasp).
Its displacement lies within 0.5\,cm of the grasp displacement in 74.0\% of the pairs (88.2\% of those in which the grasp displacement can be reached), and the scaled size is below 0.1 in two pairs.

The scaled approach push then costs 35.1\pp and the grasp push 10.0\pp (44.1 and 10.0\pp at the same push command).
Approach minus grasp, pooled over the 12 cells, is $+24.6$\pp\ci{+12.6}{+36.5} ($p<0.001$; $+33.4$\pp at the same push command).
For \cosmos and \rynn it is $+13.6$\pp\ci{+0.5}{+26.6} ($p=0.04$) and $+35.8$\pp\ci{+22.6}{+49.0} ($p<0.001$), and at the same push command $+21.1$ and $+46.4$\pp.
The difference is negative in one of the 12 policy--task cells, $-0.5$\pp for \cosmos in task~6 (14.5\pp for the scaled approach push against 15.0\pp for the grasp push).

Over the pairs matched within 0.5\,cm, approach minus grasp is $+26.2$\pp\ci{+23.2}{+28.9}, and over those of them in which the approach push moves the hand no farther than the grasp push $+22.3$\pp\ci{+18.3}{+26.0}.
Over the pairs whose grasp displacement can be reached it is $+27.8$\pp\ci{+24.6}{+30.9}, over the others $+17.1$\pp\ci{+12.7}{+21.3}, and where the scaled size is at least 0.1, $+27.9$\pp\ci{+24.7}{+31.0}.
By task, its interval lies above zero in each of the six tasks.

The breaking measure of these two policies is drawn in software and starts from other base runs.
There, approach minus grasp at the same push command over the same six tasks is $+33.2$\pp\ci{+19.2}{+47.3} ($+20.9$ and $+46.9$\pp for \cosmos and \rynn; $+25.7$\pp over all ten tasks).
Here it is $+33.4$\pp ($+21.1$ and $+46.4$\pp), and the difference between the two measurements, paired by initial state, is $+1.0$\pp\ci{-1.5}{+3.5}.

For the four VLAs the corresponding differences on these six tasks are $+17.4$\pp with the scaled push and $+22.6$\pp at the same push command, against $+6.7$ and $+9.5$\pp on the other four tasks (above).
The control does not cover those four tasks for the two WAMs.

\paragraph{Approach and release at equal displacement.}
On LIBERO-Spatial the same control compares the approach with the release, with the six policies.
A release start exists in 235 initial states (counted for each policy).
At 187 of them the unpushed episode ends before the next query is due, so the pushed branch queries the policy when N's actions run out.
At 95 of these (40\% of the release starts) it ends within three steps, and the release push is applied for one to three of its four steps.

The scaled approach push is aimed at the displacement of the release branch at its next query, or at its last step where the branch ends earlier.
This displacement is a median 2.4\,cm over all 940 pairs and 3.5\,cm over the 560 in which the release push is applied in full.
In 15.6\% of the pairs the release push already moves the hand farther than the approach push of 1.0, which is kept, and the scaled size is below 0.1 in 2.4\%.

The scaled push leaves the hand a median 2.4\,cm from N (2.4\,cm at the release).
Its displacement lies within 0.5\,cm of the release displacement in 83.7\% of the pairs (91.3\% of those in which the release displacement can be reached).
Repeated, the pushed branches of the breaking measure reach the same displacement at the next query in every case and the same outcome in 99.1\% (96.1 to 100.0\% for the six policies).
The mean loss of the repeated branches minus that of the original ones is $+0.18$\pp\ci{-0.37}{+0.83}.

Every repeated branch has the same outcome as the original one for five of the six policies.
For \piz 96.1\% do, and the mean loss of its repeated branches minus that of the original ones is $+0.8$\pp\ci{-1.9}{+3.5} ($+0.9$\pp\ci{-1.8}{+3.5} over its release branches and $0.0$\pp\ci{-12.0}{+10.7} over its approach branches).

Pooled over the pairs, the scaled approach push then costs 17.6\pp and the release push 17.6\pp (27.8 and 17.3\pp at the same push command).
Approach minus the release is $0.0$\pp\ci{-3.2}{+3.1} ($+10.4$\pp\ci{+6.3}{+14.5} at the same push command).
It is $+2.2$\pp\ci{-1.2}{+5.4} over the pairs matched within 0.5\,cm and $+1.6$\pp\ci{-3.5}{+7.0} over those of them in which the approach push moves the hand no farther than the release push.
Over the pairs whose release displacement can be reached with a scaled size of at least 0.1 it is $+2.5$\pp\ci{-1.0}{+5.7}.

Over the 560 pairs in which the release push is applied in full (140 initial states), the four differences above are $-1.2$\pp\ci{-5.9}{+3.6}, $+1.6$\pp\ci{-3.4}{+6.7}, $0.0$\pp\ci{-8.5}{+8.5} and $+3.1$\pp\ci{-2.2}{+8.8} ($+6.2$\pp\ci{+0.9}{+12.0} at the same push command).
Over the other 380 pairs the first of them is $+1.8$\pp\ci{-1.3}{+5.0} ($+16.6$\pp\ci{+11.1}{+22.4} at the same push command).

Among all pairs, approach minus the release is $+2.6$\pp\ci{-0.7}{+5.8} over the 793 whose release displacement can be reached and $-14.3$\pp\ci{-24.5}{-4.1} over the other 147.
In these 147 pairs the approach push of 1.0 moves the hand less far than the release push.
Over the 192 pairs whose unpushed episode lasts until the next query is due it is $-7.8$\pp\ci{-16.7}{+0.5}.
Over the 535 pairs whose release branch runs past its next query it is $-9.5$\pp\ci{-14.7}{-4.5}; this set leaves out the 405 release branches that end at or before that query, all of them successful.

\leavevmode\phantomsection\label{par:supp-apprel}Pooled over cells as in Table~1 of the main paper, approach minus the release is $-0.6$\pp\ci{-4.7}{+3.5} over all pairs ($p=0.78$) and $-2.0$\pp\ci{-8.9}{+5.0} where the release push is applied in full ($p=0.58$).
Of the 48 cells, 24 hold at most three initial states.
For \oft, \piz, \pizf, \groot, \cosmos and \rynn the difference over all pairs is $0.0$\pp\ci{-11.5}{+11.5}, $-3.9$\pp\ci{-8.8}{+1.3}, $-6.4$\pp\ci{-11.8}{-1.0}, $+8.7$\pp\ci{0.0}{+18.3}, $+2.7$\pp\ci{-6.8}{+12.2} and $+5.9$\pp\ci{-2.0}{+13.8}.

Where the release push is applied in full, the differences of the six policies are $-9.4$\pp\ci{-23.4}{+6.2}, $-10.0$\pp\ci{-20.0}{0.0}, $-15.9$\pp\ci{-23.9}{-6.8}, $+9.4$\pp\ci{-1.0}{+19.8}, $+3.4$\pp\ci{-8.6}{+15.5} and $+10.4$\pp\ci{-1.0}{+21.9}.
For \pizf the release costs more over all pairs ($-6.4$\pp\ci{-11.8}{-1.0}) and, where the release push is applied in full, over all pairs ($-15.9$\pp\ci{-23.9}{-6.8}) and over the pairs matched within 0.5\,cm ($-13.0$\pp\ci{-22.2}{-2.5}).

For \groot the approach costs more over the pairs matched within 0.5\,cm ($+11.9$\pp\ci{+3.3}{+21.4}) and over the matched pairs in which the approach push moves the hand no farther ($+25.7$\pp\ci{+10.5}{+40.5}).
Where the release push is applied in full, these two differences are $+13.0$\pp\ci{+3.5}{+23.3} and $+28.1$\pp\ci{+10.7}{+43.8}.
For \cosmos the approach costs more where the release push is applied in full, over the pairs matched within 0.5\,cm ($+13.9$\pp\ci{+2.4}{+25.3}).

By task, over all pairs, the interval of approach minus the release includes zero in eight of the ten tasks.
It lies above zero in one (the bowl in the top drawer, $+20.6$\pp\ci{+13.1}{+28.7}) and below zero in one (the bowl on the cookie box, $-8.7$\pp\ci{-16.3}{-1.1}).
Where the release push is applied in full, its interval includes zero in seven of the ten tasks, lies above zero in one (the bowl in the top drawer, $+26.0$\pp\ci{+15.4}{+36.5}) and lies below zero in two (the bowl on the cookie box, $-18.8$\pp\ci{-31.2}{-3.1}; the bowl on the cabinet, $-10.0$\pp\ci{-18.9}{-0.6}).

With the original release branches of the breaking measure in place of their repeats, approach minus the release is $+0.2$\pp\ci{-3.0}{+3.3} over all pairs and $-0.9$\pp\ci{-5.5}{+4.1} where the release push is applied in full.
At an equal displacement the approach no longer costs more than the release on LIBERO-Spatial, over all pairs and where the release push is applied in full.

\paragraph{SimplerEnv.}
On SimplerEnv~\cite{simplerenv}, \groot with its released checkpoint for the Bridge setup runs four WidowX tasks that need no ray tracing: carrot on plate, spoon on towel, eggplant in basket and stack cube, each from seeds 0 to 49.
The seeds select 21 of the 24 Bridge layouts; seeds that share a layout differ in the policy's sampling noise.
\groot executes four steps per query at 5\,Hz.

The WidowX controller adds each action to the previous target, so an offset added in one step persists.
The push adds 4\,cm to the first step of a chunk (0.2\,s), in each of the four horizontal directions.
At the next query the median offset of the hand from N is 3.8\,cm in three tasks and 3.1\,cm in the eggplant task, where the hand is sometimes blocked.

Starts are taken per phase as on LIBERO, with the time constants converted to steps at 5\,Hz.
The hand reaches the object early in an episode, so free motion has 26 starts, in two tasks, and the release 21, against 199 each in the approach and at the grasp.
Free motion late $-$ early cannot be estimated: every free-motion start lies at least 1.6\,s before the first closure.
The unpushed runs succeed in 61.5\% of the episodes (123 of 200), N repeats the base run at all 445 starts, and Z repeats N at all 24.

The approach costs 8.1\pp\ci{-6.6}{+22.8} and the grasp 4.4\pp\ci{-2.5}{+11.3}, a paired difference of $+3.8$\pp\ci{-5.6}{+13.2} ($p=0.43$), in the same direction as on LIBERO but not significant.
The approach loss comes almost entirely from the eggplant task (32.7\pp, against $-3.0$ to $+4.5$\pp in the other three tasks), where approach minus grasp is $+20.4$\pp.
A new noise draw alone changes the outcome of 22.6 and 21.6\% of the approach and grasp starts and costs 1.4\pp\ci{-5.1}{+7.9} and 1.8\pp\ci{-4.1}{+7.7} there (\cref{tab:rc-noise}).

Free motion costs $-13.2$\pp\ci{-29.8}{+3.4}, and grasp minus free motion is $+17.1$\pp\ci{+1.3}{+33.0} (from two tasks; \cref{sec:supp-contrasts}).
Paired within the same initial state and push direction (26 initial states), grasp minus free motion is $+9.6$\pp\ci{0.0}{+19.2} over all pairs.
It is $+14.5$\pp\ci{+2.6}{+25.9} where both branches leave the hand at least 3\,cm from N and $+14.7$\pp\ci{+4.1}{+26.0} where their displacements differ by less than 0.5\,cm (23 initial states), so it does not shrink at matched displacements.

At these 26 free-motion starts N succeeds 8 times, and a new noise draw alone gives $-15.7$\pp\ci{-36.4}{+5.0}.
The negative loss in free motion, on which grasp minus free motion rests, therefore appears without any push.
For a new noise draw alone, grasp minus free motion over the same 26 initial states is $+3.8$\pp\ci{-7.7}{+15.4}, and the push adds $+5.8$\pp\ci{-8.7}{+20.2} to it.
Resampling layouts instead of seeds leaves these results unchanged (approach minus grasp $+3.6$\pp\ci{-6.0}{+13.2}).

\paragraph{VLABench.}
On VLABench~\cite{vlabench}, \piz and \pizf with the checkpoints released by the benchmark's authors run the ten Track~1 tasks, each from its 50 configurations, which all differ.
VLABench runs MuJoCo at 10\,Hz with absolute end-effector targets: each action is a target pose that an inverse-kinematics controller tracks.
Both policies execute the first five actions of each chunk (0.5\,s) and see three camera images.

A push that offsets the first steps of a chunk and leaves its remaining targets unchanged is undone by the controller: the hand returns to the planned path before the policy looks again.
On LIBERO, a displaced hand stays displaced until the policy corrects it.
To give the policy the same situation, we hold the push until the next query.

The target is offset by 2\,cm in the first step and by 4\,cm from the second step to the end of the chunk; from the next query on, all targets come from the policy.
Both policies predict actions relative to the current pose, so the next chunk starts from the displaced hand.
At the next query the hand is a median 3.9\,cm from N.
We render without multisampling, so that a state always yields the same image.

Starts are taken per phase as on LIBERO, with the time constants converted to steps at 10\,Hz.
The unpushed runs succeed in 46.4\% (\piz) and 38.4\% (\pizf) of the episodes, N repeats the base run at all 2{,}603 starts, and Z repeats N at all 154.
One task, selecting a painting, presses a button and has no grasp, so the approach and the grasp come from 18 cells.
Release starts are rare (13, all in the fruit task), because the benchmark counts a placement as a success and ends the episode while the object is still held.

The approach costs 18.6\pp\ci{12.5}{24.6} and the grasp 6.4\pp\ci{3.3}{9.6}, a paired difference of $+11.0$\pp\ci{+6.1}{+15.8} ($p<0.001$).
It is significant for each policy: $+11.8$\pp\ci{+5.2}{+18.4} for \piz and $+10.2$\pp\ci{+2.8}{+17.6} for \pizf.
The grasp costs $+4.2$\pp\ci{-1.8}{+10.2} more than free motion; paired within the same initial state and push direction, $+5.3$\pp\ci{+2.8}{+8.0} ($+5.1$ and $+5.6$\pp for \piz and \pizf).

MuJoCo becomes unstable (non-finite accelerations) in 1.4 to 1.7\% of the pushed branches, depending on the push, in 1.3\% of the branches with a new noise draw (34 of 2{,}603) and in 15 of the 1{,}000 unpushed base runs.
Such a run or branch counts as a failure.
Without the starts at which N or a pushed branch becomes unstable, approach minus grasp is $+11.0$\pp\ci{+6.3}{+15.8}.
Without the two cells of the toy task, whose reference point lies far from where the hand grasps the toy, it is $+11.3$\pp\ci{+6.0}{+16.7}.

With a 2\,cm push, approach minus grasp is $+6.0$\pp\ci{+3.1}{+8.8}.
A 4\,cm push that is removed after the second step is undone by the controller to about 1.5\,mm before the next query.
It costs 6.2\pp during the approach instead of 18.6\pp.
Held minus removed is $+12.5$\pp\ci{+8.5}{+16.6} during the approach and $+2.6$\pp\ci{+0.8}{+4.4} at the grasp.
For the removed push the approach costs $+2.4$\pp\ci{-0.2}{+5.0} more than the grasp ($p=0.07$).

A new noise draw alone (branch S, run at every start) changes the outcome of 26 to 33\% of the free-motion starts, 18 to 21\% of the approach starts and 11 to 13\% of the grasp starts of the two policies (\cref{tab:rc-noise}).
In free motion it costs 2.6\pp\ci{-0.8}{+6.0}, as much as the push (2.5\pp).
During the approach and at the grasp it costs 2.2\pp\ci{-1.1}{+5.6} and 0.4\pp\ci{-0.6}{+1.4}, against 18.6 and 6.4\pp for the push.

\begin{table*}[tp]
\centering
\footnotesize
\setlength{\tabcolsep}{4.5pt}
\begin{tabular}{@{}lccccccc@{}}
\toprule
& \multicolumn{4}{c}{Perturbation loss} & Approach & Approach & Hand \\
\cmidrule(lr){2-5}
(a) Push & Free motion & Approach & Grasp & Release & $-$ grasp & $-$ free & offset \\
\midrule
\multicolumn{8}{@{}l}{\emph{Pooled (DerSimonian--Laird)}} \\
Horizontal & $+9.9$ & $+33.9$ & $+10.1$ & $+9.1$ & $+23.1$ & $+23.0$ & 4.1--4.4\,cm \\
 & \scriptsize[$+6.5$,\,$+13.3$] & \scriptsize[$+24.3$,\,$+43.4$] & \scriptsize[$+6.7$,\,$+13.5$] & \scriptsize[$+5.9$,\,$+12.4$] & \scriptsize[$+15.6$,\,$+30.7$] & \scriptsize[$+16.7$,\,$+29.3$] & \\
Up, $+z$ & $+1.2$ & $+3.0$ & $+23.5$ & $+0.7$ & $-16.1$ & $+1.0$ & 4.9\,cm \\
 & \scriptsize[$-0.7$,\,$+3.1$] & \scriptsize[$+0.6$,\,$+5.4$] & \scriptsize[$+15.4$,\,$+31.7$] & \scriptsize[$-0.8$,\,$+2.1$] & \scriptsize[$-23.0$,\,$-9.2$] & \scriptsize[$-0.9$,\,$+2.9$] & \\
Down, $-z$ & $+7.5$ & $+1.4$ & $+0.3$ & $0.0$ & $+0.7$ & $-5.8$ & 2.4\,cm \\
 & \scriptsize[$+3.8$,\,$+11.3$] & \scriptsize[$-1.2$,\,$+4.0$] & \scriptsize[$-1.4$,\,$+2.0$] & \scriptsize[$-1.1$,\,$+1.2$] & \scriptsize[$-0.8$,\,$+2.2$] & \scriptsize[$-10.0$,\,$-1.6$] & \\
Yaw, $\pm$ about $z$ & $+3.6$ & $+1.9$ & $+1.4$ & $+0.8$ & $+0.8$ & $-0.3$ & 11$^\circ$ \\
 & \scriptsize[$+0.9$,\,$+6.2$] & \scriptsize[$+0.3$,\,$+3.5$] & \scriptsize[$+0.1$,\,$+2.6$] & \scriptsize[$-0.6$,\,$+2.2$] & \scriptsize[$-0.9$,\,$+2.4$] & \scriptsize[$-2.5$,\,$+1.9$] & \\
Tilt, $\pm$ about $x$ & $+21.8$ & $+18.3$ & $+12.9$ & $+7.8$ & $+5.0$ & $-3.4$ & 13$^\circ$ \\
 & \scriptsize[$+15.0$,\,$+28.6$] & \scriptsize[$+12.2$,\,$+24.5$] & \scriptsize[$+8.3$,\,$+17.6$] & \scriptsize[$+4.5$,\,$+11.1$] & \scriptsize[$-1.3$,\,$+11.4$] & \scriptsize[$-8.7$,\,$+1.9$] & \\
\midrule
\multicolumn{8}{@{}l}{\emph{Plain mean over the cells}} \\
Horizontal & $+10.8$ & $+33.9$ & $+10.9$ & $+10.8$ & $+23.0$ & $+23.1$ & \\
 & \scriptsize[$+6.6$,\,$+15.0$] & \scriptsize[$+25.9$,\,$+41.9$] & \scriptsize[$+6.1$,\,$+15.7$] & \scriptsize[$+5.3$,\,$+16.4$] & \scriptsize[$+16.2$,\,$+29.8$] & \scriptsize[$+17.0$,\,$+29.3$] & \\
Up, $+z$ & $+3.8$ & $+6.9$ & $+25.2$ & $+2.3$ & $-18.3$ & $+3.1$ & \\
 & \scriptsize[$+0.5$,\,$+7.2$] & \scriptsize[$+2.9$,\,$+10.9$] & \scriptsize[$+14.7$,\,$+35.7$] & \scriptsize[$+0.1$,\,$+4.4$] & \scriptsize[$-27.8$,\,$-8.8$] & \scriptsize[$-0.4$,\,$+6.6$] & \\
Down, $-z$ & $+9.8$ & $+3.4$ & $+0.9$ & $-0.4$ & $+2.5$ & $-6.4$ & \\
 & \scriptsize[$+5.5$,\,$+14.2$] & \scriptsize[$-1.7$,\,$+8.4$] & \scriptsize[$-3.3$,\,$+5.0$] & \scriptsize[$-2.5$,\,$+1.7$] & \scriptsize[$-1.3$,\,$+6.4$] & \scriptsize[$-11.9$,\,$-1.0$] & \\
Yaw, $\pm$ about $z$ & $+3.5$ & $+2.3$ & $+0.4$ & $+1.2$ & $+1.9$ & $-1.2$ & \\
 & \scriptsize[$+0.4$,\,$+6.6$] & \scriptsize[$-0.1$,\,$+4.7$] & \scriptsize[$-1.9$,\,$+2.7$] & \scriptsize[$-0.8$,\,$+3.3$] & \scriptsize[$-0.5$,\,$+4.3$] & \scriptsize[$-3.9$,\,$+1.6$] & \\
Tilt, $\pm$ about $x$ & $+22.3$ & $+18.2$ & $+13.6$ & $+9.1$ & $+4.6$ & $-4.1$ & \\
 & \scriptsize[$+15.9$,\,$+28.7$] & \scriptsize[$+11.6$,\,$+24.8$] & \scriptsize[$+8.4$,\,$+18.9$] & \scriptsize[$+5.0$,\,$+13.3$] & \scriptsize[$-2.4$,\,$+11.6$] & \scriptsize[$-10.6$,\,$+2.4$] & \\
\bottomrule
\end{tabular}

\vspace{6pt}
\begin{tabular}{@{}lccccc@{}}
\toprule
& \multicolumn{5}{c}{Approach $-$ grasp} \\
\cmidrule(lr){2-6}
(b) Policy & Horizontal & Up & Down & Yaw & Tilt \\
\midrule
\multicolumn{6}{@{}l}{\emph{Pooled (DerSimonian--Laird)}} \\
\oft & $+30.5$ & $-29.2$ & $+2.6$ & $+1.7$ & $+7.6$ \\
 & \scriptsize[$+16.0$,\,$+45.1$] & \scriptsize[$-52.4$,\,$-5.9$] & \scriptsize[$-1.1$,\,$+6.3$] & \scriptsize[$-2.6$,\,$+6.1$] & \scriptsize[$-14.7$,\,$+29.8$] \\
\piz & $+20.5$ & $-13.2$ & $+0.9$ & $+4.8$ & $+5.9$ \\
 & \scriptsize[$+6.4$,\,$+34.7$] & \scriptsize[$-29.1$,\,$+2.7$] & \scriptsize[$-2.4$,\,$+4.2$] & \scriptsize[$-0.6$,\,$+10.2$] & \scriptsize[$-8.0$,\,$+19.7$] \\
\pizf & $+11.6$ & $-6.9$ & $+0.1$ & $+0.4$ & $+1.7$ \\
 & \scriptsize[$-0.1$,\,$+23.2$] & \scriptsize[$-15.5$,\,$+1.6$] & \scriptsize[$-2.1$,\,$+2.3$] & \scriptsize[$-1.9$,\,$+2.7$] & \scriptsize[$-5.3$,\,$+8.8$] \\
\groot & $+30.6$ & $-15.0$ & $0.0$ & $+0.1$ & $+5.4$ \\
 & \scriptsize[$+18.9$,\,$+42.3$] & \scriptsize[$-25.5$,\,$-4.6$] & \scriptsize[$-7.1$,\,$+7.0$] & \scriptsize[$-4.6$,\,$+4.8$] & \scriptsize[$-6.8$,\,$+17.6$] \\
\midrule
\multicolumn{6}{@{}l}{\emph{Plain mean over the cells}} \\
\oft & $+30.5$ & $-29.7$ & $+7.3$ & $+3.0$ & $+7.4$ \\
 & \scriptsize[$+15.1$,\,$+45.9$] & \scriptsize[$-58.7$,\,$-0.7$] & \scriptsize[$-1.6$,\,$+16.3$] & \scriptsize[$-3.7$,\,$+9.6$] & \scriptsize[$-19.6$,\,$+34.4$] \\
\piz & $+20.4$ & $-15.7$ & $+2.7$ & $+4.7$ & $+4.9$ \\
 & \scriptsize[$+3.8$,\,$+37.0$] & \scriptsize[$-39.6$,\,$+8.2$] & \scriptsize[$-4.3$,\,$+9.8$] & \scriptsize[$-3.2$,\,$+12.7$] & \scriptsize[$-12.1$,\,$+22.0$] \\
\pizf & $+11.2$ & $-11.1$ & $-2.0$ & $+0.2$ & $+0.7$ \\
 & \scriptsize[$-4.9$,\,$+27.3$] & \scriptsize[$-37.6$,\,$+15.4$] & \scriptsize[$-11.5$,\,$+7.5$] & \scriptsize[$-4.1$,\,$+4.5$] & \scriptsize[$-7.6$,\,$+8.9$] \\
\groot & $+29.8$ & $-16.7$ & $+2.0$ & $-0.3$ & $+5.3$ \\
 & \scriptsize[$+15.2$,\,$+44.4$] & \scriptsize[$-30.8$,\,$-2.5$] & \scriptsize[$-9.8$,\,$+13.8$] & \scriptsize[$-3.9$,\,$+3.3$] & \scriptsize[$-11.1$,\,$+21.7$] \\
\bottomrule
\end{tabular}
\caption{\textbf{Other push types} (pp; 24 policy--task cells: \oft, \piz, \pizf and \groot on tasks 0, 1, 4, 5, 6 and 7, the first 25 official initial states each; 2{,}259 starts; interval below each value).
(a)~Pooled over the cells by DerSimonian--Laird and as plain means; (b)~the same over each policy's cells.
Horizontal: the pushes of the breaking measure along $\pm x$ and $\pm y$ (size 1.0) at the same starts.
Hand offset: median offset from the unpushed branch at the first re-observation (vertical distance or angle; horizontal: the medians per phase of \cref{tab:push}).}
\label{tab:ptype}
\end{table*}

\paragraph{Push types.}
For \oft and \pizf on the first 25 official initial states of tasks 0, 1, 4, 5, 6 and 7, every phase start of the breaking measure is also pushed vertically.
The push adds $+1.0$ (up) or $-1.0$ (down) to the vertical translation of the first four executed actions.
These pushes are compared with the horizontal pushes of the breaking measure at the same starts (1{,}129 starts: 300 in free motion, 292 at the approach, 292 at the grasp and 245 at the release).
\Cref{tab:ptype} pools them with those of \groot and \piz below.

During the approach a vertical push costs \oft 4.5\pp\ci{-0.4}{+9.3} up and 3.1\pp\ci{-1.2}{+7.3} down and \pizf 0.2\pp\ci{-1.7}{+2.1} and 0.5\pp\ci{-1.7}{+2.6}.
A horizontal push costs \oft 44.4\pp\ci{26.4}{62.3} and \pizf 20.7\pp\ci{9.0}{32.3}.
Horizontal minus vertical is $+35.0$ and $+36.8$\pp for \oft and $+19.6$ and $+18.4$\pp for \pizf, every interval excluding 0.
As plain means over the cells, a vertical push costs 9.4 and 8.0\pp for \oft and 1.3 and 2.7\pp for \pizf (up and down).

At the grasp an upward push costs \oft 38.6\pp\ci{12.5}{64.6} and \pizf 8.5\pp\ci{0.2}{16.8}, $+24.7$\pp\ci{+3.7}{+45.8} and $-1.2$\pp\ci{-9.2}{+6.9} relative to a horizontal one.
A downward push costs them 0.1 and 0.7\pp there.
In 121 of the 143 \oft branches and 138 of the 139 \pizf branches whose unpushed run succeeds, the closing command has been issued by the end of the push.
An upward push then lifts the hand while the fingers close, and 44.6 and 13.8\% of these branches fail.

A downward push in free motion costs \oft 13.3\pp\ci{6.4}{20.1} and \pizf 0.2\pp.
It makes most branches close earlier, a median of 8 steps, at about the unpushed closure distance.
The \oft branches that fail close 2.8\,cm sideways of the unpushed closure point, against 0.95\,cm for those that succeed (\pizf: 1.8 and 0.9\,cm).

For \cosmos and \rynn the same vertical pushes are run on the same tasks and initial states (441 and 450 starts in free motion, at the approach and at the grasp).
The four horizontal pushes are run at the same starts.
During the approach a vertical push costs \cosmos 0.7\pp\ci{-1.9}{+3.2} up and 2.7\pp\ci{-0.4}{+5.9} down and \rynn 0.2\pp\ci{-5.0}{+5.5} and 7.3\pp\ci{-0.0}{+14.5}.
A horizontal push costs \cosmos 30.1\pp\ci{14.9}{45.3} and \rynn 59.0\pp\ci{46.8}{71.1}.

Horizontal minus vertical is $+28.2$ and $+24.5$\pp for \cosmos and $+56.4$ and $+49.1$\pp for \rynn, every interval excluding 0.
As plain means over the cells, a vertical push costs 2.0 and 6.0\pp for \cosmos and 2.7 and 10.0\pp for \rynn (up and down).
After an upward push both close a median of 9 steps (0.45\,s) after the unpushed branch, with the hand 0.07\,cm above the unpushed closure height.
After a downward push, which leaves the hand 1.7 and 2.0\,cm low, \cosmos closes at the unpushed time and \rynn one step earlier, with the hand 0.05 and 0.44\,cm below the unpushed closure height.

At the grasp an upward push costs \rynn 63.4\pp\ci{37.7}{89.2}, $+49.7$\pp\ci{+20.5}{+79.0} more than a horizontal one, and \cosmos 9.9\pp\ci{0.3}{19.4} ($+3.1$\pp\ci{-5.9}{+12.1}).
The closing command has been issued within the push in 78 and 62\% of the branches whose unpushed run succeeds, and 69.7 and 16.9\% of these fail.
A downward push in free motion costs \rynn 9.8\pp\ci{1.9}{17.7} and \cosmos $-0.1$\pp.

For \groot and \piz the same vertical pushes are run on the same tasks and initial states (450 and 432 starts in free motion, at the approach and at the grasp).
They are compared with the horizontal pushes of the breaking measure at the same starts.
During the approach a vertical push costs \groot 10.2\pp\ci{1.8}{18.7} up and 6.9\pp\ci{-4.1}{+18.0} down and \piz 3.9\pp\ci{-5.8}{+13.6} and $-4.7$\pp\ci{-13.0}{+3.6}.
A horizontal push costs \groot 45.3\pp\ci{29.4}{61.2} and \piz 24.7\pp\ci{9.4}{40.0}.

Horizontal minus vertical is $+33.2$ and $+36.5$\pp for \groot and $+20.2$ and $+30.8$\pp for \piz, every interval excluding 0.
As plain means over the cells, a vertical push costs 12.0 and 8.7\pp for \groot and 5.0 and $-5.8$\pp for \piz (up and down).
After an upward push they close a median of 8 and 10 steps (0.40 and 0.50\,s) after the unpushed branch, with the hand 0.09 and 0.02\,cm above the unpushed closure height.
After a downward push, which leaves the hand 2.0 and 2.3\,cm low, they close 2 and 4 steps earlier, 0.05 and 0.10\,cm below the unpushed closure height.

At the grasp an upward push costs \groot 28.5\pp\ci{11.1}{45.9} and \piz 19.1\pp\ci{0.6}{37.5}, $+13.0$\pp\ci{-2.4}{+28.5} and $+14.9$\pp\ci{-0.4}{+30.1} more than a horizontal one.
The closing command has been issued within the push in 121 of the 141 \groot branches and in all 120 \piz branches whose unpushed run succeeds, and 38.0 and 32.5\% of these fail.
A downward push in free motion costs \groot 14.1\pp\ci{5.4}{22.7} and \piz 6.9\pp\ci{-0.1}{+13.9}.

Pooled over the four VLAs (24 cells; \cref{tab:ptype}), a vertical push costs 3.0\pp up and 1.4\pp down during the approach, against 33.9\pp for a horizontal push.
An upward push costs 23.5\pp\ci{15.4}{31.7} at the grasp, 12.6\pp\ci{5.8}{19.4} more than a horizontal one.
DerSimonian--Laird pooling gives cells without any loss far more weight than the others: four to six times the median weight of the other cells for vertical pushes during the approach.
\Cref{tab:ptype} therefore also gives plain means over the cells, with intervals that treat the cells as a sample ($t$ distribution).

In \cref{tab:ptype} the horizontal pushes are compared with the unpushed branch of the breaking measure and the other pushes with an unpushed branch of their own.
The two unpushed branches are identical in 21 of the 24 cells (not for \pizf on tasks 4 and 6 and \piz on task 6) and end differently at 24 of the 2{,}259 starts, all in these three cells.

\leavevmode\phantomsection\label{par:supp-upward}For upward pushes the grasp costs more than the approach for each of the six policies.
Approach minus grasp is $-29.2$\pp\ci{-52.4}{-5.9} for \oft, $-13.2$\pp\ci{-29.1}{+2.7} for \piz, $-6.9$\pp\ci{-15.5}{+1.6} for \pizf, $-15.0$\pp\ci{-25.5}{-4.6} for \groot, $-8.3$\pp\ci{-18.2}{+1.6} for \cosmos and $-60.4$\pp\ci{-84.7}{-36.2} for \rynn, and $-16.1$\pp\ci{-23.0}{-9.2} pooled over the four VLAs.
The difference is significant for \oft, \groot and \rynn, while the intervals of \piz, \pizf and \cosmos include 0.

At the first re-observation an upward push leaves the hand about 5\,cm above N (4.3\,cm at the grasp).
A downward push leaves it 4.9, 2.1 and 4.3\,cm below N in free motion, at the approach and at the release, and 0.5\,cm at the grasp, where the object or the table stops the hand.
In both directions each of the six policies closes the gripper with the hand within 0.5\,cm of its unpushed closure height (medians from $-0.44$ to $+0.09$\,cm; \oft and \pizf in \cref{sec:supp-mech-model}).
After an upward push it closes 8 to 10 steps late.

For the four VLAs, every phase start of the vertical measurement also receives a rotational push (\cref{tab:ptype}; 2{,}259 starts in 24 cells).
It adds $\pm0.5$ to the rotation about the vertical axis (yaw) or about the hand's horizontal $x$ axis (tilt) in the first four executed actions.
At the first re-observation a yaw push has turned the hand by a median of 10.8$^\circ$ and a tilt push by 12.9$^\circ$.
At the approach they have moved it by 0.4 and 1.2\,cm, against 4.3\,cm for a horizontal push (\cref{tab:push}).

During the approach a yaw push costs 1.9\pp\ci{0.3}{3.5} and a tilt push 18.3\pp\ci{12.2}{24.5}, against 33.9\pp\ci{24.3}{43.4} for a horizontal push at the same starts.
Horizontal minus yaw is $+31.4$\pp\ci{+22.4}{+40.3}, and horizontal minus tilt $+15.4$\pp\ci{+8.4}{+22.3}.
For neither rotation, and for no single policy, does the approach cost significantly more than the grasp.
Approach minus grasp is $+0.8$\pp\ci{-0.9}{+2.4} for yaw and $+5.0$\pp\ci{-1.3}{+11.4} for tilt (as a plain mean over the cells $+4.6$\pp\ci{+1.4}{+7.8}, or $-2.4$ to $+11.6$\pp treating the cells as a sample).

A yaw push costs at most 3.6\pp in any phase.
A tilt push costs the most in free motion: 21.8\pp\ci{15.0}{28.6} (31.0, 27.7 and 28.9\pp for \oft, \piz and \groot and 2.1\pp for \pizf).
That is 11.0\pp\ci{5.7}{16.3} more than a horizontal push.
At the grasp it costs 12.9\pp and at the release 7.8\pp.

\begin{figure*}[t]
\centering
\includegraphics[width=\linewidth]{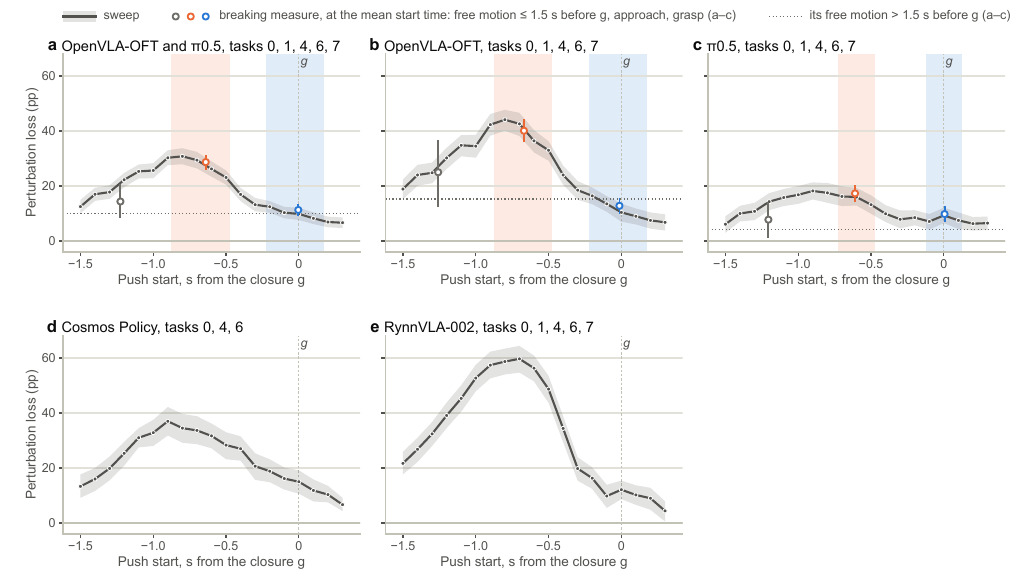}
\caption{\textbf{Loss by the start of the push} (LIBERO-Long, 50 official initial states per task, push 1.0 in the four horizontal directions; $g$: first closure of the base run).
Line and band: loss pooled over the starts of the sweep and its 95\% interval.
In (a--c), open markers: the starts of the breaking measure at their mean start time, with 95\% intervals; dotted line: its free-motion starts more than 1.5\,s before $g$; tints: the range of its approach and grasp starts.}
\label{fig:supp-sweep}
\end{figure*}
\paragraph{Push timing.}
For \oft and \pizf on the 50 official initial states of tasks 0, 1, 4, 6 and 7, a push of size 1.0 is applied in each of the four horizontal directions.
It starts every 2 steps from 30 steps (1.5\,s) before the first closure $g$ of the base run to 6 steps (0.3\,s) after it.
This gives 19 start times per initial state and 9{,}500 starts in all (\cref{fig:supp-sweep}).

Most of these starts do not lie on a query step of the base run, so N and the pushed branches query the policy anew at the start instead of continuing the base run's action chunk.
N then differs from the base run from its first step and remains the paired reference of the pushed branches, which differ from it by the push alone.
In the breaking measure every start lies on a query step.
At each start time the loss is pooled over the starts, with intervals from 2{,}000 resamples of (policy, task, initial state).

The loss rises from 12.5\pp\ci{10.1}{14.9} 1.5\,s before the closure to 30.8\pp\ci{27.9}{33.8} at 0.8\,s and falls to 9.8\pp\ci{7.7}{12.1} at the closure and 6.7\pp\ci{4.7}{8.6} 0.3\,s after it.
Pooled for each policy, N succeeds in 93 to 98\% of the starts at every start time (84 to 96\% for \pizf on task 6), so the shape comes from the push.
The 191 pushes of size zero repeat N exactly.

At the starts whose N succeeds, the pushed branches fail in 16.2\%\ci{14.5}{17.9} 1.5\,s before the closure, 34.2\%\ci{31.7}{36.9} at 0.8\,s, 16.6\%\ci{14.7}{18.6} at 0.3\,s and 12.5\%\ci{10.9}{14.2} at the closure.
\oft fails in 22.8, 47.7 and 22.2\% at 1.5, 0.8 and 0.3\,s before the closure and \pizf in 9.7, 20.8 and 11.1\%.

Both policies lose the most 0.7 to 0.9\,s before the closure, \oft 44.1\pp\ci{39.8}{48.0} at 0.8\,s and \pizf 18.2\pp\ci{15.0}{21.3} at 0.9\,s, and 10.4 and 9.3\pp at the closure.
Several tasks contribute to the peak.
For \oft, tasks 0, 4, 6 and 7 lose the most 1.1 to 0.7\,s before the closure (43 to 57\pp) and task 1 at most 14\pp at any start time.
For \pizf, tasks 0 and 7 lose 30 to 32 and 16 to 22\pp from 1.2 to 0.7\,s, task 1 at most 6\pp, and tasks 4 and 6 vary between 9 and 25\pp from 1.0\,s to the closure without a clear peak.

The approach and grasp starts of the breaking measure for the same policies, tasks and push size lose about as much as the sweep at the same time.
They lose 28.7\pp\ci{25.9}{31.4} at a mean of 0.64\,s before the closure, against 26.2 and 29.4\pp at 0.6 and 0.7\,s, and 11.3\pp\ci{9.2}{13.4} at the closure, against 9.8\pp.
The 94 free-motion starts of the breaking measure within 1.5\,s of the closure lose less (14.4\pp\ci{8.3}{20.7} at a mean of 1.23\,s before it, against 22.2\pp at 1.2\,s).

\leavevmode\phantomsection\label{par:supp-timing}For \cosmos on the 50 official initial states of tasks 0, 4 and 6, the same sweep (2{,}850 starts) gives a loss of 13.3\pp\ci{9.2}{17.7} 1.5\,s before the closure, 37.0\pp\ci{31.8}{42.2} at 0.9\,s, 15.0\pp\ci{10.7}{19.2} at the closure and 6.7\pp\ci{4.3}{9.2} 0.3\,s after it.
At the starts whose N succeeds, the pushed branches fail in 16.6\%\ci{13.4}{19.9} 1.5\,s before the closure, 41.0\%\ci{37.0}{45.3} at 0.9\,s, 23.4\%\ci{19.3}{27.8} at 0.3\,s and 17.9\%\ci{14.9}{21.4} at the closure.

Task 0 loses 29.0 to 30.5\pp from 1.2 to 0.9\,s before the closure, task 4 the most at 0.7\,s (53.0\pp) and task 6 at 0.9\,s (36.0\pp); at the closure they lose 8.5, 25.0 and 11.5\pp.
N succeeds in 95 to 99\% of the starts at every start time, and the 57 pushes of size zero end as N does.
On the same three tasks, \oft and \pizf together lose at most 36.0\pp, at 0.8\,s, and 14.4\pp at the closure.

For \rynn on the 50 official initial states of the five tasks, the same sweep (4{,}750 starts) gives a loss of 21.7\pp\ci{17.7}{25.9} 1.5\,s before the closure, 59.7\pp\ci{54.7}{64.4} at 0.7\,s, 12.1\pp\ci{8.7}{15.4} at the closure and 4.4\pp\ci{0.6}{7.9} 0.3\,s after it.
At the starts whose N succeeds, the pushed branches fail in 30.9\%\ci{28.3}{34.0} 1.5\,s before the closure, 70.0\%\ci{66.6}{73.4} at 0.7\,s, 30.3\%\ci{27.1}{33.3} at 0.3\,s and 17.7\%\ci{15.2}{20.5} at the closure.

Every task loses the most 1.0 to 0.6\,s before the closure (task 6 at 1.0\,s, 72.0\pp; task 0 at 0.9\,s, 41.5\pp; task 1 at 0.8\,s, 61.0\pp; task 4 at 0.7 and 0.6\,s, 69.5\pp; task 7 at 0.7\,s, 74.0\pp) and at most 20.5\pp at the closure.
N succeeds in 85 to 90\% of the starts at every start time (70 to 100\% per task), and the 86 pushes of size zero end as N does.
On the same five tasks, \oft and \pizf together lose at most 30.8\pp, at 0.8\,s, and 9.8\pp at the closure.

For \groot and \piz on the 50 official initial states of the same five tasks, the same sweep (4{,}748 and 4{,}731 starts) gives a loss of 21.3\pp\ci{16.5}{26.0} and 10.9\pp\ci{7.1}{14.7} 1.5\,s before the closure, 41.2\pp\ci{36.7}{45.6} at 0.8\,s and 26.8\pp\ci{22.8}{30.9} at 0.7\,s.
At the closure they lose 17.1\pp\ci{13.4}{20.8} and 13.4\pp\ci{9.4}{17.2}, and 0.3\,s after it 12.7\pp\ci{9.2}{16.1} and 6.9\pp\ci{2.9}{10.8}.
At the starts whose N succeeds, the pushed branches fail in 31.0 and 18.1\% 1.5\,s before the closure, 48.6 and 33.2\% at these peaks, 24.9 and 19.8\% at 0.3\,s and 21.9 and 19.9\% at the closure.

For \groot, tasks 6 and 7 lose the most at 0.8 and 0.9\,s (56 and 52\pp), task 0 at 1.3\,s (42\pp), task 4 at 0.4\,s (58\pp, and 36\pp at the closure), and task 1 at most 19\pp.
For \piz, tasks 6 and 7 lose the most at 0.7\,s (36 and 32\pp), task 0 at 1.3 and 0.7\,s (33 and 32\pp), task 4 at 0.6 and 0.4\,s (37 and 38\pp), and task 1 at most 8\pp.
N succeeds in 88 to 94\% of the starts at every start time for both, and the 93 and 91 pushes of size zero repeat N exactly.

Pooled over the four VLAs on the five tasks (18{,}979 starts), the loss rises from 14.3\pp\ci{12.3}{16.2} 1.5\,s before the closure to 31.3\pp\ci{29.4}{33.4} at 0.7\,s (31.2\pp at 0.8\,s) and falls to 12.5\pp\ci{10.8}{14.2} at the closure and 8.2\pp\ci{6.6}{9.9} 0.3\,s after it.
Each VLA loses the most 0.7 to 0.9\,s before the closure.
At the closure \oft and \groot lose less than half of their peak, and \piz and \pizf about half (13.4 against 26.8\pp and 9.3 against 18.2\pp).

\section{Fixing: held-out initial states and per-policy results}
\label{sec:supp-fixing}
\begin{figure*}[t]
\centering
\includegraphics[width=\linewidth]{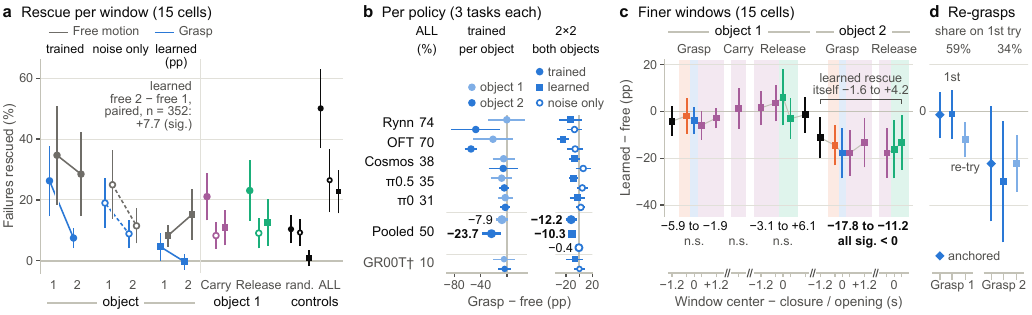}
\caption{\textbf{Fixing.} Base failures rescued by a residual acting in one 0.8\,s window or at every step (ALL: positive control); filled: trained, open: untrained, squares: learned part.
(a)~By window, pooled over the 15 passing cells.
(b)~Grasp minus free motion per policy; right: the $2{\times}2$ contrast.
(c)~Finer windows: learned rescue minus that of free motion of the same object, over the cells of \cref{tab:split-fine}.
(d)~Windows anchored on each object's first closure, and closure windows split by attempt; nine cells of \oft, \pizf and \rynn.}
\label{fig:supp-fixing}
\end{figure*}

\begin{table*}[tp]
\centering
\small
\setlength{\tabcolsep}{5pt}
\begin{tabular}{@{}llccc@{}}
\toprule
Window & Residual & All initial states & Held-out half & Training half \\
\midrule
FREE1 & trained & $34.7$\,[$18.5$,\,$50.9$] & $34.1$\,[$17.9$,\,$50.3$] & $35.2$\,[$18.6$,\,$51.9$] \\
\footnotesize 655\,/\,325\,/\,330 & untrained & $25.0$\,[$13.8$,\,$36.3$] & $23.6$\,[$10.8$,\,$36.4$] & $25.8$\,[$14.1$,\,$37.4$] \\
 & learned & $+8.3$\,[$+4.7$,\,$+11.8$] & $+9.2$\,[$+5.3$,\,$+13.0$] & $+6.9$\,[$+1.3$,\,$+12.6$] \\
\addlinespace[2pt]
GRASP1 & trained & $26.3$\,[$14.7$,\,$37.8$] & $26.6$\,[$13.5$,\,$39.8$] & $25.4$\,[$14.9$,\,$35.9$] \\
\footnotesize 622\,/\,306\,/\,316 & untrained & $19.0$\,[$10.8$,\,$27.3$] & $18.1$\,[$9.4$,\,$26.9$] & $18.2$\,[$9.7$,\,$26.8$] \\
 & learned & $+4.6$\,[$+0.1$,\,$+9.2$] & $+4.5$\,[$-1.0$,\,$+10.0$] & $+3.5$\,[$-1.1$,\,$+8.0$] \\
\addlinespace[2pt]
CARRY1 & trained & $21.1$\,[$13.3$,\,$28.8$] & $18.7$\,[$12.0$,\,$25.4$] & $21.8$\,[$12.7$,\,$30.8$] \\
\footnotesize 595\,/\,294\,/\,301 & untrained & $8.3$\,[$4.0$,\,$12.6$] & $9.6$\,[$4.3$,\,$15.0$] & $5.2$\,[$0.6$,\,$9.8$] \\
 & learned & $+11.0$\,[$+5.1$,\,$+16.8$] & $+6.4$\,[$+0.7$,\,$+12.0$] & $+13.9$\,[$+7.1$,\,$+20.8$] \\
\addlinespace[2pt]
REL1 & trained & $23.1$\,[$13.1$,\,$33.0$] & $22.0$\,[$12.8$,\,$31.2$] & $23.3$\,[$12.5$,\,$34.2$] \\
\footnotesize 617\,/\,302\,/\,315 & untrained & $9.1$\,[$4.1$,\,$14.1$] & $10.2$\,[$4.4$,\,$16.0$] & $6.0$\,[$0.8$,\,$11.3$] \\
 & learned & $+12.6$\,[$+5.0$,\,$+20.2$] & $+9.6$\,[$+2.3$,\,$+16.9$] & $+14.2$\,[$+6.3$,\,$+22.0$] \\
\addlinespace[2pt]
FREE2 & trained & $28.5$\,[$14.7$,\,$42.4$] & $28.4$\,[$14.4$,\,$42.4$] & $28.5$\,[$12.8$,\,$44.1$] \\
\footnotesize 435\,/\,224\,/\,211 & untrained & $11.5$\,[$5.7$,\,$17.3$] & $12.7$\,[$5.8$,\,$19.6$] & $7.6$\,[$2.0$,\,$13.2$] \\
 & learned & $+15.2$\,[$+6.9$,\,$+23.5$] & $+12.5$\,[$+4.8$,\,$+20.2$] & $+16.2$\,[$+7.0$,\,$+25.5$] \\
\addlinespace[2pt]
GRASP2 & trained & $7.5$\,[$4.2$,\,$10.8$] & $6.5$\,[$2.8$,\,$10.1$] & $8.2$\,[$3.8$,\,$12.6$] \\
\footnotesize 395\,/\,204\,/\,191 & untrained & $8.9$\,[$4.2$,\,$13.5$] & $6.2$\,[$1.0$,\,$11.4$] & $8.1$\,[$4.0$,\,$12.2$] \\
 & learned & $-0.3$\,[$-2.9$,\,$+2.3$] & $+0.7$\,[$-2.7$,\,$+4.0$] & $+1.5$\,[$-2.8$,\,$+5.7$] \\
\addlinespace[2pt]
RANDOM & trained & $10.4$\,[$5.8$,\,$14.9$] & $12.3$\,[$6.8$,\,$17.8$] & $7.6$\,[$3.1$,\,$12.0$] \\
\footnotesize 655\,/\,325\,/\,330 & untrained & $9.3$\,[$4.8$,\,$13.8$] & $11.7$\,[$5.7$,\,$17.8$] & $5.8$\,[$2.3$,\,$9.4$] \\
 & learned & $+0.9$\,[$-1.7$,\,$+3.4$] & $+1.6$\,[$-2.1$,\,$+5.2$] & $+0.9$\,[$-1.6$,\,$+3.4$] \\
\addlinespace[2pt]
ALL & trained & $50.1$\,[$37.1$,\,$63.1$] & $49.1$\,[$36.1$,\,$62.0$] & $51.4$\,[$36.5$,\,$66.2$] \\
\footnotesize 655\,/\,325\,/\,330 & untrained & $26.5$\,[$16.0$,\,$36.9$] & $23.6$\,[$11.9$,\,$35.3$] & $28.9$\,[$17.6$,\,$40.1$] \\
 & learned & $+22.7$\,[$+15.6$,\,$+29.8$] & $+23.3$\,[$+15.4$,\,$+31.2$] & $+21.5$\,[$+13.8$,\,$+29.3$] \\
\bottomrule
\end{tabular}
\caption{\textbf{Rescue per window on all initial states, on the held-out half and on the training half} (\% of base failures, DerSimonian--Laird over the 15 cells that pass the positive control on all initial states, with intervals).
Trained: the trained residual; untrained: the same residual before training (noise only); learned: trained minus untrained, per cell, pooled separately (pp).
Small numbers: base failures with that window, summed over the 15 cells (all\,/\,held-out\,/\,training).
``All initial states'': the values of Table~3 of the main paper.}
\label{tab:split-windows}
\end{table*}

\begin{table*}[tp]
\centering
\small
\setlength{\tabcolsep}{5pt}
\begin{tabular}{@{}lcccc@{}}
\toprule
Contrast (pp) & Failures & All initial states & Held-out half & Training half \\
\midrule
\multicolumn{5}{@{}l}{\textit{Trained residual, all base failures that have both windows}} \\
GRASP1 $-$ FREE1 & \footnotesize 622\,/\,306\,/\,316 & $-7.9$\,[$-17.1$,\,$+1.3$] & $-7.0$\,[$-16.0$,\,$+2.1$] & $-8.9$\,[$-19.3$,\,$+1.5$] \\
GRASP2 $-$ FREE2 & \footnotesize 353\,/\,186\,/\,167 & $-23.7$\,[$-38.4$,\,$-8.9$] & $-26.2$\,[$-41.1$,\,$-11.3$] & $-22.0$\,[$-39.3$,\,$-4.6$] \\
CARRY1 $-$ FREE1 & \footnotesize 595\,/\,294\,/\,301 & $-11.9$\,[$-22.7$,\,$-1.0$] & $-12.0$\,[$-23.1$,\,$-0.9$] & $-11.4$\,[$-22.7$,\,$-0.2$] \\
REL1 $-$ FREE1 & \footnotesize 617\,/\,302\,/\,315 & $-10.6$\,[$-23.1$,\,$+2.0$] & $-10.3$\,[$-23.9$,\,$+3.3$] & $-10.6$\,[$-24.1$,\,$+2.8$] \\
RANDOM $-$ FREE1 & \footnotesize 655\,/\,325\,/\,330 & $-23.3$\,[$-36.0$,\,$-10.6$] & $-20.0$\,[$-32.3$,\,$-7.7$] & $-26.3$\,[$-40.3$,\,$-12.4$] \\
GRASP1 $-$ RANDOM & \footnotesize 622\,/\,306\,/\,316 & $+14.5$\,[$+6.7$,\,$+22.2$] & $+11.9$\,[$+3.0$,\,$+20.8$] & $+16.1$\,[$+8.0$,\,$+24.1$] \\
GRASP2 $-$ RANDOM & \footnotesize 395\,/\,204\,/\,191 & $-5.2$\,[$-11.8$,\,$+1.4$] & $-8.6$\,[$-15.1$,\,$-2.1$] & $+0.9$\,[$-17.4$,\,$+19.2$] \\
\addlinespace[2pt]
\multicolumn{5}{@{}l}{\textit{Trained residual, $2{\times}2$ on the base failures that have all four windows}} \\
\quad Semantic: grasp $-$ free$^\ast$ & \footnotesize 352\,/\,185\,/\,167 & $-12.2$\,[$-20.7$,\,$-3.7$] & $-13.0$\,[$-23.1$,\,$-2.9$] & $-11.4$\,[$-19.9$,\,$-2.8$] \\
\quad Late: object 2 $-$ object 1 & \footnotesize 352\,/\,185\,/\,167 & $-9.2$\,[$-20.4$,\,$+2.0$] & $-8.5$\,[$-20.1$,\,$+3.1$] & $-8.7$\,[$-19.2$,\,$+1.8$] \\
\quad Interaction & \footnotesize 352\,/\,185\,/\,167 & $-23.9$\,[$-41.0$,\,$-6.7$] & $-26.3$\,[$-42.3$,\,$-10.3$] & $-19.7$\,[$-40.0$,\,$+0.7$] \\
\quad GRASP1 $-$ FREE1 & \footnotesize 352\,/\,185\,/\,167 & $+0.3$\,[$-7.2$,\,$+7.9$] & $+1.5$\,[$-7.3$,\,$+10.3$] & $-2.6$\,[$-13.4$,\,$+8.2$] \\
\quad GRASP2 $-$ FREE2 & \footnotesize 352\,/\,185\,/\,167 & $-23.7$\,[$-38.4$,\,$-9.0$] & $-26.3$\,[$-41.2$,\,$-11.3$] & $-21.9$\,[$-39.4$,\,$-4.5$] \\
\quad FREE2 $-$ FREE1 & \footnotesize 352\,/\,185\,/\,167 & $+2.7$\,[$-11.8$,\,$+17.1$] & $+5.0$\,[$-10.9$,\,$+20.9$] & $+1.7$\,[$-12.1$,\,$+15.6$] \\
\addlinespace[2pt]
\multicolumn{5}{@{}l}{\textit{Untrained residual (noise only), $2{\times}2$ on the base failures that have all four windows}} \\
\quad Semantic: grasp $-$ free$^\ast$ & \footnotesize 352\,/\,185\,/\,167 & $-0.4$\,[$-4.7$,\,$+3.8$] & $-2.4$\,[$-10.3$,\,$+5.5$] & $+0.5$\,[$-5.8$,\,$+6.7$] \\
\quad Late: object 2 $-$ object 1 & \footnotesize 352\,/\,185\,/\,167 & $-10.3$\,[$-20.1$,\,$-0.4$] & $-9.2$\,[$-19.9$,\,$+1.4$] & $-11.7$\,[$-22.9$,\,$-0.5$] \\
\quad Interaction & \footnotesize 352\,/\,185\,/\,167 & $-7.6$\,[$-16.5$,\,$+1.3$] & $-11.1$\,[$-26.3$,\,$+4.2$] & $-5.9$\,[$-19.5$,\,$+7.7$] \\
\quad GRASP1 $-$ FREE1 & \footnotesize 352\,/\,185\,/\,167 & $+3.4$\,[$-1.7$,\,$+8.5$] & $+2.2$\,[$-5.0$,\,$+9.5$] & $+3.1$\,[$-3.3$,\,$+9.5$] \\
\quad GRASP2 $-$ FREE2 & \footnotesize 352\,/\,185\,/\,167 & $-4.1$\,[$-11.2$,\,$+3.1$] & $-7.1$\,[$-17.4$,\,$+3.2$] & $0.0$\,[$-9.1$,\,$+9.1$] \\
\quad FREE2 $-$ FREE1 & \footnotesize 352\,/\,185\,/\,167 & $-6.7$\,[$-16.5$,\,$+3.2$] & $-5.8$\,[$-17.4$,\,$+5.8$] & $-7.6$\,[$-17.0$,\,$+1.9$] \\
\addlinespace[2pt]
\multicolumn{5}{@{}l}{\textit{Learned part (trained $-$ untrained), $2{\times}2$ on the base failures that have all four windows}} \\
\quad Semantic: grasp $-$ free$^\ast$ & \footnotesize 352\,/\,185\,/\,167 & $-10.3$\,[$-15.5$,\,$-5.2$] & $-8.0$\,[$-12.7$,\,$-3.3$] & $-11.2$\,[$-19.8$,\,$-2.7$] \\
\quad Late: object 2 $-$ object 1 & \footnotesize 352\,/\,185\,/\,167 & $+0.8$\,[$-3.0$,\,$+4.6$] & $+0.6$\,[$-4.5$,\,$+5.7$] & $+1.7$\,[$-4.4$,\,$+7.7$] \\
\quad Interaction & \footnotesize 352\,/\,185\,/\,167 & $-15.1$\,[$-27.8$,\,$-2.5$] & $-13.8$\,[$-28.1$,\,$+0.6$] & $-12.9$\,[$-26.1$,\,$+0.2$] \\
\quad GRASP1 $-$ FREE1$^\ast$ & \footnotesize 352\,/\,185\,/\,167 & $-3.7$\,[$-8.5$,\,$+1.2$] & $-1.6$\,[$-9.8$,\,$+6.7$] & $-4.5$\,[$-12.9$,\,$+3.8$] \\
\quad GRASP2 $-$ FREE2$^\ast$ & \footnotesize 352\,/\,185\,/\,167 & $-17.7$\,[$-28.6$,\,$-6.9$] & $-16.4$\,[$-27.6$,\,$-5.2$] & $-19.2$\,[$-32.1$,\,$-6.3$] \\
\quad FREE2 $-$ FREE1$^\ast$ & \footnotesize 352\,/\,185\,/\,167 & $+7.7$\,[$+0.2$,\,$+15.3$] & $+7.9$\,[$-1.5$,\,$+17.3$] & $+9.2$\,[$+0.1$,\,$+18.4$] \\
\bottomrule
\end{tabular}
\caption{\textbf{Contrasts of the fixing measure on all initial states, on the held-out half and on the training half} (pp of base failures rescued, DerSimonian--Laird over the 15 passing cells).
Failures: base failures in the contrast, summed over the cells (all\,/\,held-out\,/\,training).
Semantic: mean of the two grasp windows minus mean of the two free-motion windows; late: mean of the two object-2 windows minus mean of the two object-1 windows; interaction: (GRASP2 $-$ FREE2) $-$ (GRASP1 $-$ FREE1).
$^\ast$Quoted in the main paper.}
\label{tab:split-contrasts}
\end{table*}

\begin{table*}[tp]
\centering
\small
\setlength{\tabcolsep}{5pt}
\begin{tabular}{@{}lccccc@{}}
\toprule
& & \multicolumn{2}{c}{Learned $-$ free motion} & \multicolumn{2}{c}{Trained $-$ free motion} \\
\cmidrule(lr){3-4}\cmidrule(lr){5-6}
Window center & Failures & All initial states & Held-out half & All initial states & Held-out half \\
\midrule
\multicolumn{6}{@{}l}{\textit{First grasp (vs.\ FREE1)}} \\
\quad $-1.2$\,s & \footnotesize 622\,/\,306 & $-4.1$\,[$-10.4$,\,$+2.1$] & $-1.7$\,[$-9.9$,\,$+6.5$] & $-8.4$\,[$-15.5$,\,$-1.2$] & $-7.1$\,[$-14.1$,\,$-0.1$] \\
\quad $-0.4$\,s & \footnotesize 622\,/\,306 & $-1.9$\,[$-9.5$,\,$+5.7$] & $+1.6$\,[$-7.5$,\,$+10.7$] & $-6.3$\,[$-14.9$,\,$+2.2$] & $-4.7$\,[$-12.4$,\,$+2.9$] \\
\quad $0$\,s & \footnotesize 622\,/\,306 & $-3.8$\,[$-9.7$,\,$+2.1$] & $-4.1$\,[$-12.1$,\,$+3.9$] & $-7.9$\,[$-17.0$,\,$+1.2$] & $-6.9$\,[$-16.0$,\,$+2.1$] \\
\quad $+0.4$\,s & \footnotesize 622\,/\,306 & $-5.9$\,[$-12.0$,\,$+0.3$] & $-4.3$\,[$-12.7$,\,$+4.1$] & $-13.2$\,[$-21.1$,\,$-5.3$] & $-11.8$\,[$-18.8$,\,$-4.7$] \\
\quad $+1.2$\,s & \footnotesize 621\,/\,305 & $-2.8$\,[$-7.2$,\,$+1.6$] & $-1.0$\,[$-7.3$,\,$+5.2$] & $-15.4$\,[$-26.0$,\,$-4.7$] & $-14.7$\,[$-25.6$,\,$-3.8$] \\
\addlinespace[2pt]
\multicolumn{6}{@{}l}{\textit{Carry (vs.\ FREE1)}} \\
\quad CARRY1 & \footnotesize 380\,/\,189 & $+1.3$\,[$-7.3$,\,$+9.8$] & $-0.9$\,[$-11.6$,\,$+9.8$] & $-17.9$\,[$-34.7$,\,$-1.0$] & $-20.0$\,[$-38.2$,\,$-1.8$] \\
\addlinespace[2pt]
\multicolumn{6}{@{}l}{\textit{First release (vs.\ FREE1)}} \\
\quad $-1.2$\,s & \footnotesize 617\,/\,302 & $+1.6$\,[$-5.8$,\,$+8.9$] & $+3.0$\,[$-4.5$,\,$+10.5$] & $-9.4$\,[$-18.4$,\,$-0.4$] & $-8.2$\,[$-17.0$,\,$+0.5$] \\
\quad $-0.4$\,s & \footnotesize 617\,/\,302 & $+3.6$\,[$-4.3$,\,$+11.5$] & $+5.3$\,[$-3.1$,\,$+13.8$] & $-8.8$\,[$-18.3$,\,$+0.7$] & $-9.0$\,[$-19.2$,\,$+1.2$] \\
\quad $0$\,s & \footnotesize 386\,/\,190 & $+6.1$\,[$-5.9$,\,$+18.0$] & $+4.4$\,[$-7.9$,\,$+16.6$] & $-13.5$\,[$-34.3$,\,$+7.3$] & $-16.9$\,[$-38.3$,\,$+4.4$] \\
\quad $+0.4$\,s & \footnotesize 617\,/\,302 & $-3.1$\,[$-11.7$,\,$+5.6$] & $-0.6$\,[$-9.8$,\,$+8.6$] & $-14.3$\,[$-27.4$,\,$-1.1$] & $-13.3$\,[$-25.8$,\,$-0.9$] \\
\quad $+1.2$\,s & \footnotesize 616\,/\,301 & $-1.4$\,[$-9.1$,\,$+6.3$] & $-1.8$\,[$-10.6$,\,$+7.1$] & $-11.9$\,[$-25.2$,\,$+1.4$] & $-11.9$\,[$-25.6$,\,$+1.7$] \\
\addlinespace[2pt]
\multicolumn{6}{@{}l}{\textit{Second grasp (vs.\ FREE2)}} \\
\quad $-1.2$\,s & \footnotesize 353\,/\,186 & $-11.2$\,[$-20.0$,\,$-2.3$] & $-12.4$\,[$-21.1$,\,$-3.6$] & $-17.7$\,[$-29.5$,\,$-5.9$] & $-23.0$\,[$-36.7$,\,$-9.2$] \\
\quad $-0.4$\,s & \footnotesize 353\,/\,186 & $-14.5$\,[$-23.0$,\,$-6.0$] & $-15.0$\,[$-24.7$,\,$-5.4$] & $-23.5$\,[$-36.2$,\,$-10.9$] & $-27.6$\,[$-41.2$,\,$-14.0$] \\
\quad $0$\,s & \footnotesize 353\,/\,186 & $-17.7$\,[$-28.6$,\,$-6.8$] & $-16.3$\,[$-27.5$,\,$-5.1$] & $-23.7$\,[$-38.4$,\,$-8.9$] & $-26.3$\,[$-41.3$,\,$-11.3$] \\
\quad $+0.4$\,s & \footnotesize 353\,/\,186 & $-17.8$\,[$-27.5$,\,$-8.1$] & $-17.8$\,[$-28.4$,\,$-7.2$] & $-25.0$\,[$-39.2$,\,$-10.9$] & $-26.5$\,[$-42.2$,\,$-10.9$] \\
\quad $+1.2$\,s & \footnotesize 342\,/\,182 & $-13.2$\,[$-23.8$,\,$-2.6$] & $-12.1$\,[$-23.0$,\,$-1.2$] & $-25.7$\,[$-42.4$,\,$-8.9$] & $-30.2$\,[$-50.1$,\,$-10.3$] \\
\addlinespace[2pt]
\multicolumn{6}{@{}l}{\textit{Second release (vs.\ FREE2)}} \\
\quad $-0.4$\,s & \footnotesize 325\,/\,171 & $-17.8$\,[$-28.4$,\,$-7.2$] & $-16.7$\,[$-26.7$,\,$-6.8$] & $-25.2$\,[$-41.2$,\,$-9.3$] & $-28.0$\,[$-49.2$,\,$-6.8$] \\
\quad $0$\,s & \footnotesize 325\,/\,171 & $-16.2$\,[$-28.6$,\,$-3.8$] & $-16.2$\,[$-28.1$,\,$-4.3$] & $-25.8$\,[$-42.9$,\,$-8.7$] & $-28.8$\,[$-48.7$,\,$-9.0$] \\
\quad $+0.4$\,s & \footnotesize 325\,/\,171 & $-13.2$\,[$-24.9$,\,$-1.5$] & $-11.9$\,[$-21.7$,\,$-2.2$] & $-27.0$\,[$-43.1$,\,$-10.9$] & $-29.3$\,[$-49.1$,\,$-9.5$] \\
\addlinespace[2pt]
\multicolumn{6}{@{}l}{\textit{Anchored on the first closure or opening}} \\
\quad first closure, object 1 & \footnotesize 622\,/\,306 & $-4.3$\,[$-10.9$,\,$+2.2$] & $-4.8$\,[$-11.2$,\,$+1.5$] & $+0.2$\,[$-8.3$,\,$+8.7$] & $-0.8$\,[$-9.5$,\,$+7.9$] \\
\quad first opening, object 1 & \footnotesize 617\,/\,302 & $+1.0$\,[$-6.4$,\,$+8.3$] & $+1.6$\,[$-8.5$,\,$+11.6$] & $+1.7$\,[$-7.1$,\,$+10.6$] & $-1.6$\,[$-10.7$,\,$+7.4$] \\
\quad first closure, object 2 & \footnotesize 353\,/\,186 & $-13.2$\,[$-28.3$,\,$+1.9$] & $-12.0$\,[$-26.2$,\,$+2.3$] & $-11.3$\,[$-22.9$,\,$+0.3$] & $-11.7$\,[$-22.1$,\,$-1.3$] \\
\bottomrule
\end{tabular}
\caption{\textbf{Finer windows and windows anchored on the first closure (Sec.~4.3), on all initial states and on the held-out half.}
Learned and trained rescue of each window minus that of free motion of the same object (pp of base failures; DerSimonian--Laird over the 15 passing cells, nine for CARRY1 and the first release at 0\,s).
Window center: relative to a closure (grasp) or opening (release) drawn at random, except in the last group.
CARRY1: the carry window of Table~3 of the main paper.
Failures: learned contrast, summed over the cells (all\,/\,held-out).}
\label{tab:split-fine}
\end{table*}

\begin{table*}[tp]
\centering
\small
\setlength{\tabcolsep}{4pt}
\begin{tabular}{@{}lcccccccc@{}}
\toprule
& \multicolumn{2}{c}{All attempts} & \multicolumn{3}{c}{First attempt} & \multicolumn{3}{c}{Re-try} \\
\cmidrule(lr){2-3}\cmidrule(lr){4-6}\cmidrule(lr){7-9}
Window center & Failures & Learned & Failures & Learned & $-$ free & Failures & Learned & $-$ free \\
\midrule
\multicolumn{9}{@{}l}{\textit{Object 1, centered on a closure (vs.\ FREE1)}} \\
\quad $-1.2$\,s & \footnotesize 622 & $+5.8$ & \footnotesize 369 & $+8.8$ & $+1.4$ & \footnotesize 253 & $+1.3$ & $-11.9$ \\
 & & \footnotesize[$+0.7$,\,$+10.9$] & & \footnotesize[$+2.6$,\,$+15.0$] & \footnotesize[$-5.2$,\,$+8.0$] & & \footnotesize[$-2.6$,\,$+5.2$] & \footnotesize[$-18.5$,\,$-5.2$] \\
\quad $-0.4$\,s & \footnotesize 622 & $+7.8$ & \footnotesize 369 & $+9.6$ & $+3.3$ & \footnotesize 253 & $+6.5$ & $-7.5$ \\
 & & \footnotesize[$+2.6$,\,$+12.9$] & & \footnotesize[$+3.0$,\,$+16.2$] & \footnotesize[$-4.9$,\,$+11.6$] & & \footnotesize[$0.0$,\,$+13.1$] & \footnotesize[$-15.7$,\,$+0.7$] \\
\quad $0$\,s & \footnotesize 622 & $+4.7$ & \footnotesize 369 & $+5.6$ & $-2.9$ & \footnotesize 253 & $+1.8$ & $-5.2$ \\
 & & \footnotesize[$+0.1$,\,$+9.3$] & & \footnotesize[$-1.4$,\,$+12.7$] & \footnotesize[$-9.7$,\,$+3.9$] & & \footnotesize[$-1.1$,\,$+4.7$] & \footnotesize[$-12.3$,\,$+1.9$] \\
\quad $+0.4$\,s & \footnotesize 622 & $+5.0$ & \footnotesize 369 & $+6.1$ & $-1.5$ & \footnotesize 253 & $+1.8$ & $-13.4$ \\
 & & \footnotesize[$0.0$,\,$+10.1$] & & \footnotesize[$-0.4$,\,$+12.6$] & \footnotesize[$-8.9$,\,$+5.8$] & & \footnotesize[$-3.0$,\,$+6.6$] & \footnotesize[$-19.1$,\,$-7.6$] \\
\quad $+1.2$\,s & \footnotesize 621 & $+7.9$ & \footnotesize 369 & $+9.9$ & $+1.9$ & \footnotesize 252 & $+4.8$ & $-10.9$ \\
 & & \footnotesize[$+4.0$,\,$+11.7$] & & \footnotesize[$+5.4$,\,$+14.4$] & \footnotesize[$-3.3$,\,$+7.0$] & & \footnotesize[$-0.4$,\,$+10.0$] & \footnotesize[$-16.0$,\,$-5.8$] \\
\addlinespace[2pt]
\multicolumn{9}{@{}l}{\textit{Object 2, centered on a closure (vs.\ FREE2)}} \\
\quad $-1.2$\,s & \footnotesize 395 & $+4.2$ & \footnotesize 139\,/\,131 & $+12.8$ & $0.0$ & \footnotesize 256\,/\,222 & $-0.2$ & $-17.9$ \\
 & & \footnotesize[$+0.1$,\,$+8.3$] & & \footnotesize[$+3.5$,\,$+22.0$] & \footnotesize[$-10.1$,\,$+10.0$] & & \footnotesize[$-2.9$,\,$+2.4$] & \footnotesize[$-26.6$,\,$-9.1$] \\
\quad $-0.4$\,s & \footnotesize 395 & $+1.0$ & \footnotesize 139\,/\,131 & $+1.5$ & $-15.0$ & \footnotesize 256\,/\,222 & $+1.8$ & $-14.3$ \\
 & & \footnotesize[$-1.7$,\,$+3.6$] & & \footnotesize[$-3.0$,\,$+6.1$] & \footnotesize[$-29.4$,\,$-0.6$] & & \footnotesize[$-1.2$,\,$+4.9$] & \footnotesize[$-22.5$,\,$-6.0$] \\
\quad $0$\,s & \footnotesize 395 & $-0.3$ & \footnotesize 139\,/\,131 & $-0.9$ & $-13.0$ & \footnotesize 256\,/\,222 & $+0.7$ & $-18.7$ \\
 & & \footnotesize[$-2.9$,\,$+2.4$] & & \footnotesize[$-6.4$,\,$+4.6$] & \footnotesize[$-26.8$,\,$+0.7$] & & \footnotesize[$-1.3$,\,$+2.8$] & \footnotesize[$-27.2$,\,$-10.2$] \\
\quad $+0.4$\,s & \footnotesize 395 & $-1.6$ & \footnotesize 139\,/\,131 & $-0.2$ & $-16.9$ & \footnotesize 256\,/\,222 & $0.0$ & $-16.5$ \\
 & & \footnotesize[$-4.8$,\,$+1.6$] & & \footnotesize[$-7.8$,\,$+7.4$] & \footnotesize[$-29.5$,\,$-4.4$] & & \footnotesize[$-2.2$,\,$+2.1$] & \footnotesize[$-26.1$,\,$-6.9$] \\
\quad $+1.2$\,s & \footnotesize 384 & $+2.9$ & \footnotesize 124\,/\,113 & $+5.7$ & $-10.7$ & \footnotesize 260\,/\,229 & $+1.6$ & $-16.2$ \\
 & & \footnotesize[$+0.5$,\,$+5.2$] & & \footnotesize[$+0.6$,\,$+10.8$] & \footnotesize[$-23.3$,\,$+1.9$] & & \footnotesize[$-0.7$,\,$+3.9$] & \footnotesize[$-29.0$,\,$-3.3$] \\
\addlinespace[2pt]
\multicolumn{9}{@{}l}{\textit{Anchored on the first closure or opening, and free motion}} \\
\quad first closure, object 1 & \footnotesize 622 & $+7.0$ & & & & & & \\
 & & \footnotesize[$+1.6$,\,$+12.4$] & & & & & & \\
\quad first opening, object 1 & \footnotesize 617 & $+11.9$ & & & & & & \\
 & & \footnotesize[$+5.1$,\,$+18.6$] & & & & & & \\
\quad first closure, object 2 & \footnotesize 395 & $-1.6$ & & & & & & \\
 & & \footnotesize[$-7.5$,\,$+4.2$] & & & & & & \\
\quad FREE1 & \footnotesize 655 & $+10.6$ & & & & & & \\
 & & \footnotesize[$+6.1$,\,$+15.2$] & & & & & & \\
\quad FREE2 & \footnotesize 435 & $+10.8$ & & & & & & \\
 & & \footnotesize[$+2.6$,\,$+19.0$] & & & & & & \\
\bottomrule
\end{tabular}
\caption{\textbf{Closure windows by attempt} (learned rescue, pp of base failures; DerSimonian--Laird over the 15 passing cells; interval below each value).
Learned: trained minus untrained rescue, per cell; $-$ free: minus that of free motion of the same object.
All attempts: the finer windows of Sec.~4.3; first attempt / re-try: split by whether the closure is the first one on the object.
Failures: summed over the cells (learned\,/\,$-$ free where they differ).
Anchored: windows on the first closure or opening (\cref{tab:split-fine} gives them minus free motion).}
\label{tab:attempt}
\end{table*}

\begin{table*}[tp]
\centering
\small
\setlength{\tabcolsep}{6pt}
\begin{tabular}{@{}lccccc@{}}
\toprule
& GRASP1 & GRASP2 & Learned & Noise-only & All steps \\
Policy & $-$\,FREE1 & $-$\,FREE2 & $2{\times}2$ & $2{\times}2$ & (pos.\ ctrl., \%) \\
\midrule
\multicolumn{6}{@{}l}{\textit{All initial states}} \\
\oft & $-21.4$ & $\mathbf{-54.7}$ & $\mathbf{-24.5}$ & $-6.1$ & $70.2$ \\
 & \footnotesize[$-51.6$,\,$+8.9$] & \footnotesize[$-64.5$,\,$-44.9$] & \footnotesize[$-33.8$,\,$-15.2$] & \footnotesize[$-18.1$,\,$+5.9$] & \footnotesize[$55.3$,\,$85.1$] \\
\piz & $-2.9$ & $-2.8$ & $-2.5$ & $+2.5$ & $31.1$ \\
 & \footnotesize[$-14.0$,\,$+8.2$] & \footnotesize[$-10.6$,\,$+5.0$] & \footnotesize[$-14.0$,\,$+9.0$] & \footnotesize[$-4.2$,\,$+9.1$] & \footnotesize[$6.4$,\,$55.7$] \\
\pizf & $-8.3$ & $-4.3$ & $\mathbf{-8.5}$ & $+4.7$ & $35.1$ \\
 & \footnotesize[$-24.7$,\,$+8.0$] & \footnotesize[$-12.0$,\,$+3.4$] & \footnotesize[$-14.8$,\,$-2.2$] & \footnotesize[$-3.6$,\,$+13.0$] & \footnotesize[$25.3$,\,$45.0$] \\
\cosmos & $-5.3$ & $-5.9$ & $-6.8$ & $+6.1$ & $38.0$ \\
 & \footnotesize[$-22.1$,\,$+11.4$] & \footnotesize[$-27.9$,\,$+16.1$] & \footnotesize[$-15.3$,\,$+1.7$] & \footnotesize[$-5.2$,\,$+17.4$] & \footnotesize[$26.8$,\,$49.3$] \\
\rynn & $-0.5$ & $\mathbf{-47.5}$ & $-13.4$ & $-7.1$ & $74.5$ \\
 & \footnotesize[$-28.6$,\,$+27.5$] & \footnotesize[$-84.8$,\,$-10.2$] & \footnotesize[$-30.4$,\,$+3.6$] & \footnotesize[$-17.9$,\,$+3.8$] & \footnotesize[$51.4$,\,$97.6$] \\
\midrule
Pooled (15 cells) & $-7.9$ & $\mathbf{-23.7}$ & $\mathbf{-10.3}$ & $-0.4$ & $50.1$ \\
 & \footnotesize[$-17.1$,\,$+1.3$] & \footnotesize[$-38.4$,\,$-8.9$] & \footnotesize[$-15.5$,\,$-5.2$] & \footnotesize[$-4.7$,\,$+3.8$] & \footnotesize[$37.1$,\,$63.1$] \\
\midrule
\groot$^\dagger$ & $-4.7$ & $-3.8$ & $-6.8$ & $+0.4$ & $10.4$ \\
 & \footnotesize[$-21.0$,\,$+11.7$] & \footnotesize[$-13.7$,\,$+6.0$] & \footnotesize[$-19.4$,\,$+5.7$] & \footnotesize[$-7.4$,\,$+8.1$] & \footnotesize[$2.0$,\,$18.9$] \\
\midrule
\multicolumn{6}{@{}l}{\textit{Held-out half only}} \\
\oft & $-24.0$ & $\mathbf{-48.0}$ & $\mathbf{-15.5}$ & $-12.9$ & $69.1$ \\
 & \footnotesize[$-53.6$,\,$+5.5$] & \footnotesize[$-63.0$,\,$-33.0$] & \footnotesize[$-27.6$,\,$-3.4$] & \footnotesize[$-27.9$,\,$+2.1$] & \footnotesize[$49.4$,\,$88.9$] \\
\piz & $-3.3$ & $-6.7$ & $\mathbf{-4.1}$ & $+6.8$ & $27.7$ \\
 & \footnotesize[$-17.4$,\,$+10.9$] & \footnotesize[$-17.4$,\,$+3.9$] & \footnotesize[$-8.1$,\,$-0.2$] & \footnotesize[$-1.1$,\,$+14.7$] & \footnotesize[$4.1$,\,$51.4$] \\
\pizf & $-10.7$ & $-15.9$ & $-11.0$ & $-5.1$ & $35.1$ \\
 & \footnotesize[$-22.5$,\,$+1.1$] & \footnotesize[$-36.4$,\,$+4.7$] & \footnotesize[$-25.2$,\,$+3.3$] & \footnotesize[$-35.5$,\,$+25.2$] & \footnotesize[$26.4$,\,$43.9$] \\
\cosmos & $-0.8$ & $-6.0$ & $+1.2$ & $+6.2$ & $40.1$ \\
 & \footnotesize[$-14.9$,\,$+13.3$] & \footnotesize[$-39.0$,\,$+27.0$] & \footnotesize[$-11.9$,\,$+14.2$] & \footnotesize[$-9.3$,\,$+21.7$] & \footnotesize[$28.8$,\,$51.4$] \\
\rynn & $+5.0$ & $\mathbf{-48.9}$ & $\mathbf{-10.4}$ & $-8.3$ & $73.7$ \\
 & \footnotesize[$-18.1$,\,$+28.1$] & \footnotesize[$-88.6$,\,$-9.1$] & \footnotesize[$-20.5$,\,$-0.3$] & \footnotesize[$-19.0$,\,$+2.3$] & \footnotesize[$48.0$,\,$99.3$] \\
\midrule
Pooled (15 cells) & $-7.0$ & $\mathbf{-26.2}$ & $\mathbf{-8.0}$ & $-2.4$ & $49.1$ \\
 & \footnotesize[$-16.0$,\,$+2.1$] & \footnotesize[$-41.1$,\,$-11.3$] & \footnotesize[$-12.7$,\,$-3.3$] & \footnotesize[$-10.3$,\,$+5.5$] & \footnotesize[$36.1$,\,$62.0$] \\
\midrule
\groot$^\dagger$ & $-4.0$ & $+3.0$ & $-5.3$ & $+0.8$ & $15.9$ \\
 & \footnotesize[$-36.8$,\,$+28.8$] & \footnotesize[$-10.2$,\,$+16.2$] & \footnotesize[$-19.9$,\,$+9.3$] & \footnotesize[$-10.1$,\,$+11.7$] & \footnotesize[$2.9$,\,$29.0$] \\
\bottomrule
\end{tabular}
\caption{\textbf{Per-policy contrasts of the fixing measure} (pp of base failures, 3 tasks per policy, DerSimonian--Laird; interval below each value; bold: significantly different from zero).
GRASP$-$FREE: trained rescue at the grasp minus that in free motion of the same object, on all base failures that have both windows.
Learned (noise-only) $2{\times}2$: learned (untrained) rescue of the two grasp windows minus that of the two free-motion windows, on the base failures that have all four windows.
All steps: positive control.
$^\dagger$Not pooled (no cell passes).}
\label{tab:permodel}
\end{table*}

\subsection{Held-out initial states}
\label{sec:supp-heldout}
The residual is trained on half of the initial states of a cell, and the main text computes rescues over the full pool (Sec.~3.3).
\Cref{tab:split-windows,tab:split-contrasts} repeat every window and every contrast on the held-out half alone and on the training half alone.
Pooling uses the same 15 cells as the main text.

The held-out half holds about half of each cell's failures.
On it alone, three of these cells would not pass the positive control (\piz tasks 0 and 6 and \cosmos task 4, sign-flip $p$ of 0.259, 0.055 and 0.063).
One \groot cell would pass it (task 8, $p=0.046$).
We keep the cells selected on all initial states.

On the held-out half alone, all 25 contrasts of \cref{tab:split-contrasts} keep their sign, and every grasp-minus-free contrast, of either object or of both, keeps its significance.
The main text quotes the contrasts below; each is given on all initial states and then on the held-out half.
For the trained residual, grasp minus free motion over both objects is $-12.2$\pp\ci{-20.7}{-3.7} and $-13.0$\pp\ci{-23.1}{-2.9}.
For the untrained residual, it is $-0.4$\pp\ci{-4.7}{+3.8} and $-2.4$\pp\ci{-10.3}{+5.5}.

\leavevmode\phantomsection\label{par:supp-heldout-learned}For the learned part, grasp minus free motion over both objects is $-10.3$\pp\ci{-15.5}{-5.2} on all initial states and $-8.0$\pp\ci{-12.7}{-3.3} on the held-out half.
At the first object it is $-3.7$\pp\ci{-8.5}{+1.2} and $-1.6$\pp\ci{-9.8}{+6.7}, at the second $-17.7$\pp\ci{-28.6}{-6.9} and $-16.4$\pp\ci{-27.6}{-5.2}.
The learned part of the second free-motion window minus that of the first is $+7.7$\pp\ci{+0.2}{+15.3} and $+7.9$\pp\ci{-1.5}{+17.3}.
This is not a grasp--free contrast; it keeps its sign, but on the held-out half its interval includes zero.

Three other contrasts change significance.
The untrained late contrast loses it ($-10.3$\pp\ci{-20.1}{-0.4} against $-9.2$\pp\ci{-19.9}{+1.4}).
So does the learned interaction, the second object's grasp-minus-free contrast minus the first's ($-15.1$\pp\ci{-27.8}{-2.5} against $-13.8$\pp\ci{-28.1}{+0.6}).
The trained GRASP2 $-$ RANDOM contrast gains it ($-5.2$\pp\ci{-11.8}{+1.4} against $-8.6$\pp\ci{-15.1}{-2.1}).

Two window-level values of Table~3 of the main paper change on the held-out half.
The learned part at the first grasp is $+4.6$\pp\ci{+0.1}{+9.2} on all initial states and $+4.5$\pp\ci{-1.0}{+10.0} on the held-out half, so its interval no longer excludes zero.
The learned part at the second grasp changes sign, from $-0.3$\pp\ci{-2.9}{+2.3} to $+0.7$\pp\ci{-2.7}{+4.0}; both intervals include zero.
The learned parts of free motion, carrying and release keep their sign and significance (held-out half: FREE1 $+9.2$, CARRY1 $+6.4$, REL1 $+9.6$, FREE2 $+12.5$\pp; \cref{tab:split-windows}).

On the training half, the quoted contrasts keep their significance.
The untrained residual's grasp-minus-free contrast changes sign ($+0.5$\pp\ci{-5.8}{+6.7}); both intervals include zero.
With only the training seeds drawn on the GPU (\cref{sec:supp-exec}), the learned parts of CARRY1 and REL1 (Table~3 of the main paper) and their contrasts with free motion change by at most 0.7\pp.
None of them changes significance.

\paragraph{Finer windows.}
For the five policies other than \groot, \cref{tab:split-fine} repeats the finer windows and the windows anchored on the first closure (Sec.~4.3) on the held-out half.
CARRY1 and the window centered on the first release are pooled over the nine cells of \oft, \pizf and \rynn.
No learned contrast with free motion changes significance.
Every window of the second object, from 1.2\,s before the closure to 0.4\,s after the release, still learns 12 to 18\pp less than the free motion before it (11 to 18\pp on all initial states).

The anchored windows and their free-motion windows are both drawn in software (\cref{sec:supp-exec}).
The window anchored on the first closure on the second object learns $-12.0$\pp\ci{-26.2}{+2.3} relative to free motion on the held-out half and $-13.2$\pp\ci{-28.3}{+1.9} on all initial states; both intervals include zero.
For \oft, \pizf and \rynn (nine cells) it learns $-22.3$\pp\ci{-46.9}{+2.4} relative to free motion on all initial states ($p=0.08$).

Four contrasts change sign, all close to zero and with intervals that include zero on both halves.
For the learned part, these are the first-object window 0.4\,s before the closure ($-1.9$\pp on all initial states, $+1.6$\pp on the held-out half) and the carry window ($+1.3$ and $-0.9$\pp, nine cells).
For the trained residual, they are the windows anchored on the first closure and on the first opening of the first object ($+0.2$ and $-0.8$\pp, $+1.7$ and $-1.6$\pp).

One trained contrast loses significance, 1.2\,s before the first release ($-9.4$\pp\ci{-18.4}{-0.4} on all initial states, $-8.2$\pp\ci{-17.0}{+0.5} on the held-out half).
One gains it, the window anchored on the first closure on the second object ($-11.3$\pp\ci{-22.9}{+0.3} and $-11.7$\pp\ci{-22.1}{-1.3}).
On the held-out half, as on all initial states (Sec.~4.3), the first-object windows learn about as much as free motion, and the second-object windows remain the least correctable.

\emph{\piz and \cosmos.} The finer windows also run for \piz on tasks 0, 6 and 8 and for \cosmos on tasks 4, 6 and 8, with the same analysis.
Pooled over these six cells, and for each policy alone, no window learns significantly more than free motion.
The largest contrasts are $+1.8$\pp\ci{-9.3}{+12.8} 1.2\,s before the second closure and $+1.5$\pp\ci{-10.1}{+13.1} for the window anchored on the first opening.

Their free motion learns less than that of \oft, \pizf and \rynn: $+7.4$\pp\ci{+0.3}{+14.6} before the first object and $+3.9$\pp\ci{-2.3}{+10.1} before the second.
The free motion of the three policies learns $+13.2$ and $+15.8$\pp with the same renderer ($+12.0$ and $+21.8$\pp with GPU rendering).
\phantomsection\label{par:supp-pizcosmos}The second-object windows of \piz and \cosmos learn between 5.9\pp less and 1.8\pp more than free motion, against 21 to 28\pp less for the three policies.

One window learns less than free motion at $p<0.05$ (1.2\,s before the first closure, $-7.8$\pp), none after a Bonferroni correction over the 18 windows; for \piz alone, the windows 1.2\,s before the first closure, 0.4\,s after it and 0.4\,s after the first release do ($-12.0$, $-17.4$ and $-11.1$\pp).
\phantomsection\label{par:supp-obj2win}Pooled over the 15 cells of the five policies (\cref{fig:supp-fixing}c), the second-object windows learn 11 to 18\pp less than free motion ($p\le0.03$).
The difference stays significant after a Bonferroni correction 0.4\,s before, at and 0.4\,s after the second closure and 0.4\,s before the second release.

At the first object, the window centered 0.4\,s before the closure learns $+7.8$\pp\ci{+2.6}{+12.9} over these 15 cells (two training seeds per cell).
The free-motion windows it is compared with learn $+9.7$\pp\ci{+6.1}{+13.4}; for \piz and \cosmos, these are the windows trained with software rendering (\cref{sec:supp-exec}).
Fig.~1 of the main paper shows the first value in the approach cell of its lower row.

\subsection{Re-grasps and first attempts}
\label{sec:supp-attempt}
Runs that fail at an object often close on it several times, so a finer window, centered relative to a closure drawn at random, often falls on a re-try (Sec.~4.3).
For the five policies other than \groot, \cref{tab:attempt} splits the closure windows by whether their closure is the first one on the object.
It also gives the learned rescue of the windows anchored on the first closure or opening.
At the second object, the contrasts with free motion use the failures that also have FREE2.

At the first object, first attempts learn 5.6 to 9.9\pp and re-tries 1.3 to 6.5\pp.
First attempts learn about as much as free motion (no difference significant); re-tries learn significantly less in three of the five windows.

At the second object, re-tries learn $-0.2$ to $+1.8$\pp, none significantly more than zero.
They learn significantly less than free motion in every window, by 14 to 19\pp.
First attempts on the second object learn up to 17\pp less than free motion, significantly in two of the five windows (0.4\,s before and after the closure).
They learn significantly more than zero 1.2\,s before and after the closure ($+12.8$ and $+5.7$\pp).

The window anchored on the first closure on the second object learns $-1.6$\pp\ci{-7.5}{+4.2}, against 10.8\pp in the FREE2 windows drawn with the same renderer.
In the last group of \cref{tab:attempt}, FREE1 and FREE2 are drawn in software, like the anchored windows.
For \oft, \pizf and \rynn, and for \piz and \cosmos at 0\,s, they are therefore not the free-motion windows that the closure windows above them are compared with.

\subsection{What the second-object failures are}
\label{sec:supp-obj2}
Sec.~4.2 gives the learned rescue on the base failures in which the policy goes for the right object and finds it where it was.
This subsection identifies these failures.
Of the base failures of the $2{\times}2$ design, 345 of the 352 have a placement goal that the base run never achieves.
In the other 7, both goals are achieved at some point, but the first object leaves its goal before the second reaches its own.

For each failure with a placement goal never achieved, we take the object of that goal and ask two questions of the base run.
The first is whether the first closure after the first release is nearest to another object.
The second is whether this object moved by 2\,cm or more between the start and the first release, \eg, when the first object was placed next to it.
The first holds for 88 failures and the second for 79, in all 90 failures (26\%), mostly on task~6.

No window rescues these 90 failures: the learned rescue is $+1.4$\pp\ci{-3.6}{+6.4} in FREE2 and $+1.1$\pp\ci{-0.9}{+3.2} at GRASP2.
On the other 255 failures, FREE2 learns $+23.3$\pp\ci{11.3}{35.4} and GRASP2 $-2.7$\pp\ci{-6.7}{+1.3}, a contrast of $-22.5$\pp\ci{-35.8}{-9.3}, against $-18.3$\pp\ci{-29.1}{-7.6} on all 345.
The deficit at the second grasp thus lies in failures where the policy goes for the right object and finds it where it was.
The first closure on the second object comes a median of 282 steps before the end of the episode, which leaves time to recover.

What goes wrong in these failures is the alignment of the hand at the closure.
Their first closure on the second object comes 1.5\,cm (median; interquartile range 0.4 to 2.4\,cm) farther from the object's center than the first closures on it in successful runs of the same cell.
It lifts the object by 2\,cm or more within 2\,s in 31\% of the failures, against 97\% in successful runs.

The failing runs close on the object repeatedly, and 10\% of all these closures lift it.
The extra distance exceeds 2.5\,cm in 23\% of the failures.
A distance of 2.5\,cm is about as far as the residual can move the hand in the 0.4\,s before the closure.
That is 8 steps of at most 0.3 action units, at about 1\,cm per unit and step for the pushes of Sec.~3.2.
A residual that cannot change the gripper command can thus still reach most of the misalignment these closures leave.

\paragraph{Time left.}
The second grasp comes late: after its window a median of 185 steps remain before the 520-step limit, against 320 after FREE2 and 420 after GRASP1.
A window that leaves fewer than 150 steps rescues at most 6\% of its failures, trained or not.

We take the 352 failures of all cells together and split them by the time left after the GRASP2 window (0--150, 150--250 and more than 250 steps; 140, 117 and 86 failures).
The other 9, whose GRASP2 window ends at the 520-step limit, are in no group.
In these groups GRASP2 learns $-1.3$, $-5.8$ and $+0.2$\pp and FREE2 $+18.7$, $+32.9$ and $+16.9$\pp on the same failures.
The differences are $-20.0$\pp\ci{-28.1}{-12.4}, $-38.7$\pp\ci{-50.7}{-27.6} and $-16.7$\pp\ci{-29.3}{-4.6}.
The deficit holds in each group, so the time left does not explain it.

\subsection{Per-policy results}
\label{sec:supp-permodel}
\Cref{tab:permodel} gives the numbers behind \cref{fig:supp-fixing}b, on all initial states and on the held-out half.
On all initial states, all ten grasp-minus-free contrasts of the five pooled policies and both of \groot's are negative.
The gap at the second grasp is large for \oft and \rynn ($-55$ and $-48$\pp, trained).
Their residuals also rescue the most failures in the positive control (70\% and 74\%, against 31 to 38\% for the other policies).

On the held-out half, two of these twelve contrasts are positive, both with wide intervals: the first grasp of \rynn ($+5.0$\pp\ci{-18.1}{+28.1}) and the second grasp of \groot ($+3.0$\pp\ci{-10.2}{+16.2}).
The learned $2{\times}2$ contrast is negative for every policy on all initial states, and for every policy except \cosmos ($+1.2$\pp\ci{-11.9}{+14.2}) on the held-out half.

Pooled over three cells, the per-policy values are less stable than the pooled ones.
On the held-out half the learned $2{\times}2$ contrast of \pizf no longer excludes zero, while those of \piz and \rynn do.
\groot's positive control rescues 10.4\%\ci{2.0}{18.9} when its three cells are pooled.
It is not significant in any single cell (\cref{tab:cells}), so no \groot cell passes the positive control.

Including \groot's cells changes the significance of no pooled grasp--free contrast.
Pooled over all 18 cells (\groot's $2{\times}2$ contrasts on its own 71 base failures), the trained contrast on all base failures that have both windows is $-7.3$\pp\ci{-15.5}{+0.8} for the first object and $-20.4$\pp\ci{-33.3}{-7.4} for the second.

\leavevmode\phantomsection\label{par:supp-allcells}Pooled over all 18 cells, on the base failures that have all four windows, grasp minus free motion is $-11.2$\pp\ci{-18.6}{-3.7} for the trained residual, $-0.1$\pp\ci{-3.6}{+3.3} for the untrained one and $-9.8$\pp\ci{-14.4}{-5.1} for the learned part.
For the learned part it is $-3.9$\pp\ci{-9.1}{+1.2} for the first object and $-15.5$\pp\ci{-24.8}{-6.2} for the second.
Each of these has the sign and significance of its 15-cell value.
One grasp--free contrast changes sign without changing significance: the trained first-object contrast on these failures ($+0.3$\pp\ci{-7.2}{+7.9} with 15 cells, $-1.0$\pp\ci{-8.0}{+6.1} with 18).

\paragraph{Single cells and training pools.}
No single cell carries the pooled contrasts.
Leaving out one cell at a time, the learned grasp-minus-free contrast on the base failures that have all four windows stays between $-11.7$ and $-9.3$\pp.
That of the second object stays between $-20.1$ and $-13.9$\pp.
Their upper interval bounds are at most $-4.1$ and $-4.6$\pp.

Only initial states whose base run closes on the second object take part in GRASP2, so a smaller share of its training half can be failures than of FREE2's.
The shares differ most in \cosmos task~4 (0.08 against 0.27 in FREE2) and \piz task~8 (0.29 against 0.62), the two cells with the fewest of the 352 failures (4 and 6).
These are the only two cells in which GRASP2 learns more than FREE2 ($+8.3$ and $+16.7$\pp).

Without them, the learned contrast is $-12.1$\pp\ci{-16.9}{-7.3} for both objects and $-22.4$\pp\ci{-33.2}{-11.7} for the second (13 cells).
On the 11 cells whose shares differ by at most 0.10, the second-object contrast is $-24.2$\pp\ci{-36.7}{-11.6}.
A random-effects meta-regression on the difference in shares (GRASP2 minus FREE2) gives $-21.3$\pp\ci{-32.7}{-9.9} at equal shares.
Its slope is $-7.8$\pp\ci{-17.1}{+1.6} per 0.10, opposite in sign to an effect of the pool.

On the initial states whose base run succeeds, the untrained residual lowers success by 1.4\pp at GRASP2 and 2.3\pp in FREE2.
The learned part there is $+0.6$\pp\ci{-0.7}{+1.9} at GRASP2 and $+0.6$\pp\ci{-0.8}{+2.0} in FREE2, so training at GRASP2 leans no more toward keeping successes than training in FREE2.
GRASP2's training groups also mix successes and failures as often as those of FREE2 (27\% against 29\%; \cref{sec:supp-mech-fix}).

\subsection{RoboCasa}
\label{sec:supp-robocasa-fix}
\begin{table*}[tp]
\centering
\small
\setlength{\tabcolsep}{4pt}
\begin{tabular}{@{}lrrrrlrrrl@{}}
\toprule
& \multicolumn{2}{c}{Failures} & & & \multicolumn{2}{c}{ALL (pos.\ ctrl.)} & \multicolumn{3}{c}{Learned rescue (pp)} \\
\cmidrule(lr){2-3}\cmidrule(lr){6-7}\cmidrule(l){8-10}
Cell & after & before & Succ. & Same (\%) & rescue (\%) & $p$ & FREE & GRASP & GRASP$-$FREE \\
\midrule
\multicolumn{10}{@{}l}{\cosmos} \\
\quad PnPCounterToCab$^\ast$ & 37 & 9 & 50 & $95.4$ & $5.4$\,[$-4.3$,\,$+16.3$] & $0.412$ & $+2.7$ & $-1.4$ & $-4.7$\,[$-16.2$,\,$+5.4$] \\
\quad OpenDrawer & 45 & 4 & 50 & $94.6$ & $29.6$\,[$13.8$,\,$44.4$] & $<0.001$ & $\mathbf{+26.0}$ & $-1.1$ & $\mathbf{-27.2}$\,[$-38.9$,\,$-16.7$] \\
\quad TurnOnMicrowave & 21 & 47 & 68 & $99.6$ & $78.7$\,[$68.7$,\,$87.6$] & $<0.001$ & $+0.6$ & $+2.4$ & $+1.2$\,[$-17.9$,\,$+16.7$] \\
\multicolumn{10}{@{}l}{\grootsix} \\
\quad PnPCounterToCab$^\ast$ & 56 & 7 & 37 & $87.9$ & $6.0$\,[$-3.6$,\,$+15.9$] & $0.250$ & $\mathbf{+7.5}$ & $+2.7$ & $-5.8$\,[$-15.2$,\,$+3.6$] \\
\quad OpenDrawer & 32 & 0 & 50 & $88.5$ & $33.6$\,[$13.3$,\,$52.3$] & $0.003$ & $\mathbf{+26.6}$ & $\mathbf{+19.5}$ & $-7.0$\,[$-23.4$,\,$+9.4$] \\
\quad TurnOnMicrowave$^\ast$ & 34 & 9 & 50 & $88.3$ & $-7.6$\,[$-16.9$,\,$+0.6$] & $0.155$ & $-0.6$ & $+2.2$ & $+4.4$\,[$-2.2$,\,$+11.0$] \\
\bottomrule
\end{tabular}
\caption{\textbf{Fixing cells on RoboCasa} (\cosmos, \grootsix). Failures: base failures in the pool, after or before the base run grasped or touched the target; Succ.: base successes.
Same: frozen-policy re-runs from the start of every window, with fresh noise, that end as the base run.
ALL: the positive control, with its interval and sign-flip $p$; $^\ast$the cell does not pass and is not pooled.
Learned rescue: trained minus untrained, on the base failures that have the window (GRASP$-$FREE: both windows); bold: significantly different from zero.}
\label{tab:rc-cells}
\end{table*}

\begin{table*}[tp]
\centering
\small
\setlength{\tabcolsep}{4pt}
\begin{tabular}{@{}lcccccccc@{}}
\toprule
& & \multicolumn{3}{c}{GRASP$-$FREE} & \multicolumn{4}{c}{Learned rescue} \\
\cmidrule(lr){3-5}\cmidrule(l){6-9}
Policy & Cells & trained & learned & noise-only & FREE & GRASP & CARRY & REL \\
\midrule
\cosmos & 2/3 & $-11.0$ & $-13.9$ & $+1.3$ & $+12.7$ & $-0.3$ & $0.0$ & -- \\
 & & \footnotesize[$-36.3$,\,$+14.2$] & \footnotesize[$-41.7$,\,$+13.9$] & \footnotesize[$-5.6$,\,$+8.2$] & \footnotesize[$-12.1$,\,$+37.6$] & \footnotesize[$-3.8$,\,$+3.2$] & \footnotesize[$-6.8$,\,$+6.8$] &  \\
\grootsix & 1/3 & $\mathbf{-19.0}$ & $-7.0$ & $-12.0$ & $\mathbf{+26.6}$ & $\mathbf{+19.5}$ & $0.0$ & -- \\
 & & \footnotesize[$-36.1$,\,$-1.9$] & \footnotesize[$-23.6$,\,$+9.5$] & \footnotesize[$-28.8$,\,$+4.8$] & \footnotesize[$+14.2$,\,$+38.9$] & \footnotesize[$+5.0$,\,$+34.1$] & \footnotesize[$-2.3$,\,$+2.3$] &  \\
\midrule
All tasks (3 cells) & & $-13.2$ & $-12.0$ & $-0.7$ & $+17.1$ & $+4.3$ & $0.0$ & -- \\
 & & \footnotesize[$-31.2$,\,$+4.8$] & \footnotesize[$-30.1$,\,$+6.0$] & \footnotesize[$-7.5$,\,$+6.0$] & \footnotesize[$-3.5$,\,$+37.7$] & \footnotesize[$-4.2$,\,$+12.9$] & \footnotesize[$-2.2$,\,$+2.2$] &  \\
Closure tasks (2 cells) & & $\mathbf{-22.3}$ & $-18.1$ & $-3.0$ & $\mathbf{+26.3}$ & $+8.0$ & $0.0$ & -- \\
 & & \footnotesize[$-33.3$,\,$-11.4$] & \footnotesize[$-37.8$,\,$+1.6$] & \footnotesize[$-16.9$,\,$+10.9$] & \footnotesize[$+18.2$,\,$+34.3$] & \footnotesize[$-12.1$,\,$+28.1$] & \footnotesize[$-2.2$,\,$+2.2$] &  \\
\bottomrule
\end{tabular}
\caption{\textbf{Fixing on RoboCasa, per policy and pooled} (pp of base failures rescued; cells that pass the positive control, pooled with DerSimonian--Laird; interval below each value; bold: significantly different from zero).
Cells: passing cells of those measured (\cref{tab:rc-cells}); closure tasks: PnPCounterToCab and OpenDrawer.
GRASP$-$FREE: trained, learned and untrained (noise-only) rescue at GRASP minus that in FREE, on the base failures that have both windows.
Learned rescue: trained minus untrained; --: no passing cell has the window.}
\label{tab:rcfix}
\end{table*}

Fixing on RoboCasa follows \cref{sec:supp-residual}, with the differences below.

\paragraph{Tasks and windows.}
\cosmos and \grootsix are each measured on three tasks.
PnPCounterToCab picks an object from the counter and places it in a cabinet.
OpenDrawer grasps the handle of a drawer and pulls it open.
TurnOnMicrowave presses the start button of a microwave with the gripper closed throughout.
The onsets are the closures on the object or the handle, and in TurnOnMicrowave the contacts of the gripper with the button (also in OpenDrawer runs that never close at the handle).
Only base failures that reach the target, by a closure or a contact, have a GRASP window, and GRASP$-$FREE uses these.

The windows are 16 steps long.
FREE lies before the first onset, with every step free motion; if no such window exists, the window farthest from the target is used.
GRASP is centered on an onset, re-tries included, and a second grasp window on the first onset only.
CARRY starts at least 16 steps after a closure onset, with the gripper commanded closed over the whole window, and ends by the next release onset (PnPCounterToCab and OpenDrawer).
REL is centered on a release onset after a closure (PnPCounterToCab), and ALL covers the whole episode.

\paragraph{Residual.}
The privileged state holds the end-effector pose and the gripper, and the positions of the object, the target part and the placement target relative to the end effector.
It also holds the joint position of the target fixture (\eg, how far the drawer is open), the distances of the fingers to the object and to the part, four contact flags and the task's goal and success flags.

Because the robot faces a different direction in different kitchens, positions and orientations are expressed in the frame of the arm's controller, in which the delta actions are interpreted.
For \grootsix the residual is added to the six arm dimensions of its 12-dimensional action.
The gripper, base and torso follow the policy, which executes 8 of the 16 actions of each query as in its released RoboCasa evaluation.

\paragraph{Pool of initial states.}
Each RoboCasa initial state is a new kitchen whose layout, style and objects follow from its seed.
Each cell starts from 100 initial states: the 50 of \cosmos's evaluation protocol (five kitchen scenes, ten each) and 50 more from the same scenes and object set with other seeds.
If these have fewer than 30 failures, further initial states are run, 64 at a time, until the cell has 40 failures or 1{,}000 runs.
The added initial states are the same for all policies.

A cell also needs at least 20 failures that occur after the gripper has grasped or touched the target, since only these have a GRASP window.
Runs are added until it has them, and those after the 40th failure keep only such failures.
The pool holds every kept failure and as many successes, at least 50 where the first 100 runs have them (\grootsix in PnPCounterToCab has 37 successes among them; \cref{tab:rc-cells}).

The pool is split into halves by hash as on LIBERO.
Failures before contact are weighted by their number among all runs of the cell over their number in the pool, and failures after contact by 1.
With these weights, rescues refer to the policy's own mix of failures.

\paragraph{Training and evaluation.}
Each training iteration draws four failures and four successes for its eight initial states; on LIBERO they are drawn uniformly from the training half.
In TurnOnMicrowave a failure often never touches the button and then has no GRASP window, so uniform draws would give GRASP far fewer failures to train on than FREE.
Each window is trained with two seeds and ALL with one; evaluation and statistics are those of LIBERO (\cref{sec:supp-residual}).

Rendering a restored state again can change a few pixels by one gray level.
After JPEG compression this can change the action chunk of \cosmos, so a re-run of the frozen policy does not always repeat the base run step by step; \grootsix receives uncompressed images.

Every comparison uses as its baseline the frozen policy re-run from the same start with the same noise, so the rendering change adds noise but no bias.
Re-run from the window starts with fresh noise, the frozen policy ends as the base run in 94.6 to 99.6\% of the runs for \cosmos and in 87.9 to 88.5\% for \grootsix (\cref{tab:rc-cells,tab:rc-noise}).
The outcome of \grootsix depends more on its sampling noise.

\paragraph{Results.}
Three of the six cells pass the positive control: OpenDrawer and TurnOnMicrowave for \cosmos and OpenDrawer for \grootsix.
PnPCounterToCab fails for both policies ($+5.4$\pp, $p=0.41$, and $+6.0$\pp, $p=0.25$), and TurnOnMicrowave for \grootsix ($-7.6$\pp, $p=0.15$; \cref{tab:rc-cells}).

Over the three passing cells the learned rescue is $+4.3$\pp at GRASP and $+17.1$\pp in FREE, a GRASP$-$FREE difference of $-12.0$\pp\ci{-30.1}{+6.0} ($p=0.19$) on the failures that have both windows (\cref{tab:rcfix}).
It is $-13.9$\pp\ci{-41.7}{+13.9} for \cosmos (two cells) and $-7.0$\pp\ci{-23.6}{+9.5} for \grootsix (one cell).
In \cref{tab:rcfix}, a value that comes from one cell has the normal interval used in the pooling, which can differ from the cell's bootstrap interval (\cref{tab:rc-cells} gives it for GRASP$-$FREE).
Pooled over all six cells, including those that fail the positive control, the learned GRASP$-$FREE is $-6.6$\pp\ci{-16.4}{+3.3}.

The two OpenDrawer cells differ.
The grasp window of \cosmos learns $-1.1$\pp, a GRASP$-$FREE difference of $-27.2$\pp\ci{-38.9}{-16.7}.
That of \grootsix learns $+19.5$\pp\ci{+5.4}{+34.4}, against $+26.6$\pp in FREE.
In training, GRPO learns only from groups of eight runs from one initial state whose outcomes differ.
In OpenDrawer such groups make up 8\% of the GRASP groups of \cosmos and 41\% of those of \grootsix (34\% and 43\% in FREE).

CARRY, which pulls the drawer open with the handle held, learns nothing for either policy (0.0\pp), 27.8\pp\ci{19.3}{36.3} less than FREE ($p<0.001$).
The grasp window on the first onset learns 14.5\pp\ci{1.6}{27.4} less than FREE ($p=0.028$).

\section{How the policies correct a push: details}
\label{sec:supp-mech}
This section gives the definitions and the data behind Sec.~5 of the main paper.
The analyses run on LIBERO-Long with the four VLAs and, where stated, the two WAMs.
The closed-loop model is also applied to \cosmos on RoboCasa.
Intervals come from resampling (policy, task, initial state), 1{,}000 times for the gains and 2{,}000 times for the losses.
Two-sided $p$-values come from the same resamples.

Of the parts of the account, the gain, the controller and contact are changed (\cref{sec:supp-mech-loop}).
Finger contact is switched off up to the closure.
The match of the gain with the demonstrators is observed, not changed.
The recovery segments (\cref{sec:supp-mech-retrain}) also change what the policy sees.

\begin{figure*}[t]
\centering
\includegraphics[width=\linewidth]{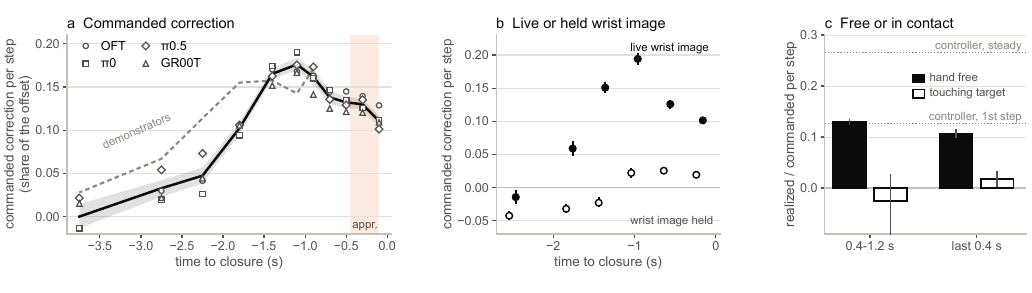}
\caption{\textbf{How the policies correct a push} (four VLAs, LIBERO-Long).
(a)~Commanded gain by time to the unpushed closure: per VLA (markers) and pooled (line, 95\% band); dashed: the demonstrators' convergence onto their grasp point; tint: where approach pushes are first re-observed.
(b)~Pooled gain with the wrist image live (filled) or held at the push start (open), 95\% intervals.
(c)~Realized correction divided by the commanded gain, with the hand free or touching the target; dotted: the controller's share of a commanded step.}
\label{fig:supp-mech}
\end{figure*}
\begin{table*}[tp]
\centering
\small
\setlength{\tabcolsep}{3.5pt}
\begin{tabular}{@{}lrcccc rccc@{}}
\toprule
 & \multicolumn{5}{c}{Share of the offset left at the closure} & \multicolumn{4}{c}{Failure after a push (\%)} \\
\cmidrule(lr){2-6}\cmidrule(l){7-10}
Time (s) & $n$ & Mean & Median & Model & No contact & $n$ & Measured & Model & $L$(measured) \\
\midrule
0--0.25 & 2058 & 0.94\,{\footnotesize[0.93,\,0.96]} & 0.99 & 0.95 & 0.90 & 1894 & 36.3\,{\footnotesize[33.9,\,38.4]} & 37.5 & 37.6 \\
0.25--0.5 & 4751 & 0.91\,{\footnotesize[0.90,\,0.93]} & 0.94 & 0.90 & 0.80 & 4207 & 33.8\,{\footnotesize[32.3,\,35.4]} & 28.8 & 30.6 \\
0.5--0.75 & 238 & 0.76\,{\footnotesize[0.71,\,0.81]} & 0.73 & 0.75 & 0.62 & 214 & 33.6\,{\footnotesize[27.1,\,40.1]} & 25.3 & 27.8 \\
0.75--1 & 275 & 0.61\,{\footnotesize[0.57,\,0.65]} & 0.54 & 0.60 & 0.48 & 260 & 24.6\,{\footnotesize[18.9,\,30.3]} & 18.2 & 20.8 \\
1--1.25 & 513 & 0.48\,{\footnotesize[0.45,\,0.52]} & 0.40 & 0.46 & 0.36 & 478 & 16.7\,{\footnotesize[13.1,\,20.7]} & 13.0 & 15.8 \\
1.25--1.5 & 724 & 0.41\,{\footnotesize[0.39,\,0.44]} & 0.31 & 0.35 & 0.27 & 680 & 12.2\,{\footnotesize[9.6,\,14.9]} & 10.1 & 13.8 \\
1.5--2 & 1737 & 0.37\,{\footnotesize[0.35,\,0.38]} & 0.29 & 0.28 & 0.21 & 1598 & 11.0\,{\footnotesize[9.1,\,13.0]} & 8.9 & 12.2 \\
2--2.5 & 1239 & 0.33\,{\footnotesize[0.31,\,0.35]} & 0.25 & 0.24 & 0.18 & 1175 & 9.4\,{\footnotesize[7.8,\,11.3]} & 8.2 & 11.3 \\
2.5--3 & 718 & 0.35\,{\footnotesize[0.32,\,0.38]} & 0.26 & 0.22 & 0.17 & 655 & 8.7\,{\footnotesize[6.2,\,11.6]} & 8.0 & 11.5 \\
\midrule
\multicolumn{10}{@{}l}{\textit{Approach starts, per VLA}} \\
\oft & & & & & & 1593 & 40.0\,{\footnotesize[37.8,\,42.5]} & 40.1 & 41.8 \\
\piz & & & & & & 1344 & 33.0\,{\footnotesize[30.1,\,35.9]} & 28.5 & 29.7 \\
\pizf & & & & & & 1650 & 23.3\,{\footnotesize[21.2,\,25.6]} & 19.7 & 20.7 \\
\groot & & & & & & 1524 & 42.5\,{\footnotesize[39.7,\,45.1]} & 37.7 & 39.2 \\
Pooled & & & & & & 6111 & 34.6\,{\footnotesize[33.2,\,36.0]} & 31.4 & 32.8 \\
\midrule
\multicolumn{10}{@{}l}{\textit{Approach starts, per VLA, push 0.5}} \\
\oft & & & & & & 1748 & 15.9\,{\footnotesize[13.9,\,17.9]} & 14.6 & 16.3 \\
\piz & & & & & & 1463 & 18.0\,{\footnotesize[15.6,\,20.5]} & 14.9 & 16.5 \\
\pizf & & & & & & 1692 & 9.9\,{\footnotesize[8.3,\,11.4]} & 9.4 & 10.9 \\
\groot & & & & & & 1619 & 22.2\,{\footnotesize[20.0,\,24.5]} & 17.0 & 19.8 \\
Pooled & & & & & & 6522 & 16.4\,{\footnotesize[15.3,\,17.4]} & 13.9 & 15.8 \\
\bottomrule
\end{tabular}
\caption{\textbf{The closed-loop model against the runs} (four VLAs, LIBERO-Long, push 1.0 unless stated; $n$: branches; intervals from 2{,}000 resamples).
Time: from the first re-observation to the unpushed closure.
Share left: misalignment at the closure divided by the offset at the first re-observation; model: \cref{sec:supp-mech-model}; no contact: the model without the contact term.
Failure: share of pushed branches that fail among those whose unpushed branch succeeds; model: the failure curve $L$ at the model's offset; $L$(measured): at the measured misalignment.}
\label{tab:model}
\end{table*}

\begin{table}[tp]
\centering
\small
\setlength{\tabcolsep}{4pt}
\begin{tabular}{@{}lrccc@{}}
\toprule
Delay (steps) & $n$ & Measured & Model & +Delay \\
\midrule
\multicolumn{5}{@{}l}{\textit{First re-observed at most 0.5\,s before the closure}} \\
Earlier & 1382 & 1.03 & 0.91 & 0.99 \\
0--2 & 1441 & 0.99 & 0.92 & 0.98 \\
3--8 & 1445 & 0.93 & 0.91 & 0.93 \\
9--16 & 621 & 0.84 & 0.91 & 0.85 \\
17--32 & 577 & 0.74 & 0.91 & 0.73 \\
$>32$ & 1343 & 0.85 & 0.91 & 0.85 \\
\midrule
\multicolumn{5}{@{}l}{\textit{First re-observed 0.5--1.25\,s before the closure}} \\
Earlier & 149 & 0.49 & 0.51 & 0.51 \\
0--2 & 300 & 0.52 & 0.56 & 0.56 \\
3--8 & 301 & 0.49 & 0.56 & 0.56 \\
9--16 & 80 & 0.63 & 0.56 & 0.72 \\
17--32 & 41 & 0.58 & 0.64 & 0.82 \\
$>32$ & 155 & 0.93 & 0.64 & 0.82 \\
\bottomrule
\end{tabular}
\caption{\textbf{Share of the offset left at the closure, by when the pushed branch closes} (four VLAs, LIBERO-Long, push 1.0; first closure on the same object; $n$: branches).
Delay: steps from the unpushed to the pushed closure (earlier: before the unpushed closure).
Model: closing at the unpushed time; +Delay: the variant with the measured delay (\cref{sec:supp-mech-model}).}
\label{tab:delay}
\end{table}

\begin{table}[tp]
\centering
\small
\setlength{\tabcolsep}{4pt}
\begin{tabular}{@{}lrccc@{}}
\toprule
Time (s) & $n$ & Measured & Model & No contact \\
\midrule
\multicolumn{5}{@{}l}{\textit{Share of the offset left at the closure}} \\
0--0.25 & 157 & 0.80\,{\footnotesize[0.74,\,0.88]} & 0.98 & 0.94 \\
0.25--0.5 & 282 & 0.70\,{\footnotesize[0.65,\,0.75]} & 0.95 & 0.85 \\
1.25--2 & 16 & 0.42\,{\footnotesize[0.20,\,0.65]} & 0.70 & 0.47 \\
2--3 & 189 & 0.38\,{\footnotesize[0.32,\,0.43]} & 0.60 & 0.42 \\
$>3$ & 972 & 0.31\,{\footnotesize[0.28,\,0.34]} & 0.35 & 0.24 \\
\midrule
\multicolumn{5}{@{}l}{\textit{Failure after an approach push (\%)}} \\
Approach & 980 & 31.0 & 36.9 & \\
\bottomrule
\end{tabular}
\caption{\textbf{The closed-loop model for \cosmos on RoboCasa} (push 1.0; starts whose first interaction is a closure; $n$: branches).
Time: from the first re-observation to the unpushed closure; no branch lies between 0.5 and 1.25\,s.
Share left, failure and no contact as in \cref{tab:model}.}
\label{tab:rc-model}
\end{table}

\begin{table*}[tp]
\centering
\small
\setlength{\tabcolsep}{2pt}
\begin{tabular}{@{}l*{12}{r}@{}}
\toprule
& \multicolumn{6}{c}{\oft} & \multicolumn{6}{c}{\pizf} \\
\cmidrule(lr){2-7}\cmidrule(l){8-13}
& \multicolumn{3}{c}{1.2\,s} & \multicolumn{3}{c}{0.6\,s} & \multicolumn{3}{c}{1.2\,s} & \multicolumn{3}{c}{0.6\,s} \\
\cmidrule(lr){2-4}\cmidrule(lr){5-7}\cmidrule(lr){8-10}\cmidrule(l){11-13}
& Model & +Delay & Meas. & Model & +Delay & Meas. & Model & +Delay & Meas. & Model & +Delay & Meas. \\
\midrule
\multicolumn{13}{@{}l}{\emph{Share of the offset left at the closure}} \\
Unchanged push & 0.62 & 0.66 & 0.64 & 0.94 & 0.93 & 0.96 & 0.60 & 0.64 & 0.57 & 0.92 & 0.93 & 0.91 \\
Correction $\times2$ & 0.32 & 0.34 & 0.47 & 0.88 & 0.91 & 0.91 & 0.30 & 0.32 & 0.43 & 0.81 & 0.90 & 0.80 \\
Correction $\times4$ & $-0.06$ & $-0.07$ & 0.67 & 0.76 & 0.89 & 0.86 & 0.00 & 0.00 & 0.49 & 0.60 & 0.86 & 0.76 \\
Stiffness 300 & 0.67 & 0.72 & 0.65 & 0.93 & 0.91 & 0.95 & 0.60 & 0.64 & 0.54 & 0.87 & 0.88 & 0.85 \\
Stiffness 600 & 0.70 & 0.83 & 0.73 & 0.95 & 0.90 & 0.96 & 0.64 & 0.72 & 0.53 & 0.83 & 0.84 & 0.85 \\
No finger contact (a) & 0.48 & 0.49 & 0.60 & 0.88 & 0.85 & 0.95 & 0.48 & 0.49 & 0.53 & 0.83 & 0.79 & 0.91 \\
No finger contact (b) & 0.48 & 0.49 & & 0.88 & 0.94 & & 0.48 & 0.49 & & 0.83 & 0.94 & \\
\addlinespace[3pt]
\multicolumn{13}{@{}l}{\emph{Failure where the unpushed branch succeeds (\%; other rows: change in pp)}} \\
Unchanged push & 22.1 & 24.5 & 34.7 & 45.7 & 44.7 & 41.8 & 12.1 & 13.3 & 15.1 & 21.4 & 21.5 & 19.0 \\
Correction $\times2$ & $-13.3$ & $-15.2$ & $-10.0$ & $-5.0$ & $-1.1$ & $+0.9$ & $-5.8$ & $-6.6$ & $-2.0$ & $-3.5$ & $-0.7$ & $-2.0$ \\
 & & & {\scriptsize[$-12.7$,\,$-7.1$]} & & & {\scriptsize[$-1.7$,\,$+3.5$]} & & & {\scriptsize[$-5.5$,\,$+1.9$]} & & & {\scriptsize[$-5.3$,\,$+1.3$]} \\
Correction $\times4$ & $-18.5$ & $-20.9$ & $+1.4$ & $-14.6$ & $-3.2$ & $+0.5$ & $-9.1$ & $-10.3$ & $-1.3$ & $-9.1$ & $-2.2$ & 0.0 \\
 & & & {\scriptsize[$-2.4$,\,$+5.1$]} & & & {\scriptsize[$-2.4$,\,$+3.3$]} & & & {\scriptsize[$-4.9$,\,$+2.4$]} & & & {\scriptsize[$-4.0$,\,$+4.0$]} \\
Stiffness 300 & $+2.7$ & $+3.9$ & $-5.4$ & 0.0 & $-1.0$ & $+2.0$ & $+0.3$ & $+0.4$ & $-1.9$ & $-1.0$ & $-1.0$ & $-4.1$ \\
 & & & {\scriptsize[$-8.0$,\,$-2.8$]} & & & {\scriptsize[$-1.1$,\,$+4.8$]} & & & {\scriptsize[$-4.6$,\,$+0.6$]} & & & {\scriptsize[$-7.0$,\,$-1.3$]} \\
Stiffness 600 & $+4.6$ & $+12.7$ & 0.0 & $+1.3$ & $-1.9$ & $+2.1$ & $+1.3$ & $+2.3$ & 0.0 & $-2.2$ & $-1.9$ & $+4.8$ \\
 & & & {\scriptsize[$-3.0$,\,$+2.9$]} & & & {\scriptsize[$-1.6$,\,$+5.6$]} & & & {\scriptsize[$-2.8$,\,$+2.8$]} & & & {\scriptsize[$+1.3$,\,$+8.3$]} \\
\bottomrule
\end{tabular}
\caption{\textbf{Changing one part of the loop} (\cref{sec:supp-mech-loop}).
1.2, 0.6\,s: start of the push before the first closure of the base run.
Model: the closed-loop model of \cref{sec:supp-mech-model}; +Delay: its variant with the measured delay of the closure (\cref{tab:delay}); Meas.: mean over the starts.
Correction $\times c$: the horizontal command that the policy adds because of the push, times $c$; (a), (b): two readings of +Delay without finger contact.
Failure rows below the unchanged push: change from it at the same starts, with the 95\% interval of Meas.\ below it.}
\label{tab:loop}
\end{table*}

\subsection{Commanded and realized correction}
\label{sec:supp-mech-gain}
We take every pushed branch P of a free-motion or approach start (Sec.~3.2 of the main paper) and its unpushed branch N.
From P we use each query $q$ after the first re-observation and before N's first closure $g$.
Time to the closure is $(g - q)/20$\,s.
The offset at $q$ is the horizontal distance between the hands of P and N.
Queries with an offset below 1\,cm (push 1.0) or 0.5\,cm (push 0.5) are left out.
The distance to the demonstrations is the distance from P's hand, relative to the grasp point, to the nearest state of the 497 demonstrations at the same time before their grasp command.

The commanded correction is the mean, over the actions executed until the next query, of the difference between the translations commanded in P and in N.
It is projected on the direction from P's hand back to N's and converted to centimeters of controller target (1 action unit is 5\,cm).
The commanded gain is this correction per step divided by the offset.
The realized correction is the relative shrink of the offset per step until the next query.

The gain depends on the time to the closure, not on the time since the push (\cref{fig:supp-mech}a).
For pushes 3 to 6\,s before the closure it is 0.02 right after the push and rises to 0.14 by 1.2--1.6\,s before the closure.
For pushes 1.0 to 1.5\,s before the closure it is 0.21 at once.
Pooled over the tasks, the gain is near zero more than 3\,s before the closure, 0.17 per step at 1.0--1.2\,s (0.16 to 0.18 for single VLAs) and 0.10 in the last 0.2\,s.

For the two WAMs the gain is 0.16 (\cosmos) and 0.18 (\rynn) at 1.0--1.2\,s and 0.14 and 0.11 in the last 0.2\,s.
Pooled over the six policies it is 0.17\ci{0.16}{0.18} at 1.0--1.2\,s and 0.10\ci{0.10}{0.11} in the last 0.2\,s.
\cosmos already commands 0.13 at 2.0--2.5\,s before the closure, where the VLAs command 0.05.

The commanded correction is nearly linear in the push.
At the same time to the closure, the gains of push 0.5 and push 1.0 differ by $+0.005$ to $+0.019$.
The correction is spread over the queries.
In free-motion branches with at least 2\,s left, the largest single query carries a median of 32\% of the total commanded correction (interquartile range 25 to 42\%).

In the last 0.4\,s, states far from the demonstrations are corrected less, but still corrected.
Pooled over the two push sizes, the gain is 0.154 within 2\,cm of the demonstrations and 0.060 beyond 3\,cm, a difference of $+0.093$\ci{+0.086}{+0.101}.
For push 1.0 alone it is 0.181 and 0.065.
For the two WAMs the gain in the last 0.4\,s is 0.19 within 2\,cm and 0.12 beyond 3\,cm for \cosmos, and 0.18 and 0.04 for \rynn.
For push 1.0 alone it is 0.19 and 0.13 for \cosmos and 0.21 and 0.05 for \rynn.

The demonstrators converge onto their grasp point by 0.17, 0.14, 0.16, 0.16 and 0.11 per step (as a commanded share) at 0.8--1.0, 1.0--1.2, 1.2--1.6, 1.6--2.0 and 2.0--2.5\,s before the grasp command.
In the last 0.8\,s they converge faster, over the final millimeters after alignment.
A hand pushed 2 to 4\,cm away does not reach this state.
From 1.6 to 0.8\,s before the closure the two WAMs command 0.16 to 0.19 per step.

Task by task, the policies follow the demonstrators' approach.
Their fastest descent is within 2\,cm/s of the demonstrators' on every task, for example $-18.1$ against $-17.6$\,cm/s on task~1 and $-5.6$ against $-6.8$\,cm/s on task~8.
Their lateral distance to the own closure point 1 and 2\,s before it ranks the ten tasks as the demonstrators' does (Spearman correlation 0.89 at both times).

The timing of the commanded gain does not follow the demonstrators' convergence task by task.
Over 0.6--4\,s before the closure, the center of the gain window and that of the demonstrators' convergence have a Spearman correlation of 0.21 across the ten tasks.
For their onsets it is $-0.11$, and for their peaks $-0.19$.
The match of the gain with the demonstrators' convergence holds pooled over the tasks, in size and overall timing, but not task by task.

\paragraph{Wrist image held.}
The branches PW of \cref{sec:supp-h2} receive the wrist image of the push start for 8 steps after the re-observation, with the third-person image and the robot state live (\cref{fig:supp-mech}b).
At the same queries, the gain of P and PW is 0.10 and 0.02 in the last 0.4\,s, 0.13 and 0.03 at 0.4--0.8\,s and 0.19 and 0.02 at 0.8--1.2\,s before the closure.
At 1.2--1.6\,s it is 0.15 and $-0.02$, and at 1.6--2.0\,s 0.06 and $-0.03$.

At 0.4--1.6\,s the gain of P and PW is 0.141 and 0.008 for \oft, 0.158 and 0.008 for \piz, 0.160 and 0.009 for \pizf, and 0.132 and $-0.011$ for \groot.
\phantomsection\label{par:supp-wristheld}For \rynn the gain falls from 0.12 to 0.00 (tasks 0, 6 and 8).
\cosmos keeps about half of it (0.18 to 0.08).
Moving the hand in the robot state alone gives \cosmos a gain of at most 0.014, so the rest most likely comes from the third-person image.

\subsection{Controller}
\label{sec:supp-mech-ctrl}
LIBERO controls the arm with the operational-space controller of robosuite in delta mode.
Each action sets the target to the current hand position plus the action times 5\,cm.
The controller has stiffness 150, damping ratio 1 and no interpolation, and runs at 20\,Hz with 25 physics steps of 2\,ms.
With these settings the hand behaves like a critically damped mass with natural frequency $\sqrt{150}\approx12.2$\,rad/s that chases a target reset every 50\,ms ($\omega T=0.61$).
Per control step it covers 12.6\% of a commanded step in the first step from rest and 26.5\% in steady motion.

Measured on the base runs, every VLA moves the hand by 1.24 to 1.26\,cm per action unit and step (25\%), and by 11 to 13\% in the first steps of a correction.
For the two WAMs the hand moves by 25\% per step and by 10 to 17\% in the first steps.
A stiffness of 300 or 1{,}500 would raise the steady share to 36 or 65\%.
Control at 10 or 40\,Hz would give 47 or 14\%.
The LIBERO demonstrations are teleoperated through the same controller.

The realized correction per step is 3.6\% at 0.8--1.2\,s, 2.7\% at 0.4--0.8\,s and 1.4\% in the last 0.4\,s before the closure.
At these rates, three quarters of an offset take 1.5 to 2\,s to remove.
The two WAMs recover faster, at most 4.9\% (\cosmos) and 4.5\% (\rynn) of the offset per step, and 2.3 and 2.1\% in the last 0.4\,s.

Pooled over the six policies, the hand recovers at most 3.9\% of the offset per step (0.8--1.2\,s before the closure) and 1.6\% in the last 0.4\,s.
After an approach push first re-observed 0.1--0.45\,s before the closure, 94 and 97\% of the offset are still there when \cosmos and \rynn close the gripper.
\Cref{sec:supp-mech-model} combines the controller with the commanded gain and contact into a model of the offset left at the closure.

\subsection{Contact and closure}
\label{sec:supp-mech-contact}
In the last 0.4\,s before the closure the pushed hand touches the target in 47.7\% of the queries, against 13.9\% at 0.4--1.2\,s.
After an approach push, 63.6\% of the branches touch it in the four steps before the closure.
The realized correction divided by the commanded gain is 0.13 with the hand free and $-0.03$ while it touches the target at 0.4--1.2\,s, and 0.11 and 0.02 in the last 0.4\,s (\cref{fig:supp-mech}c).

In the last 0.4\,s \rynn carries out 2\% of the commanded correction per step in contact and 15\% without, and \cosmos 10 and 17\%.
Pooled over the six policies, the hand carries out 3\% of the commanded correction per step in contact and 12\% without.
It touches the target in 48\% of the queries in the last 0.4\,s.
In the four steps before the closure, the pushed approach branches command a descent of $-0.27$ action units, against $-0.29$ in N.
Their hand descends at $-3.4$ against $-7.6$\,cm/s, and at $-1.5$\,cm/s in the branches that touch the target.

The pushed branch closes a median of 4 steps after N (\cref{sec:supp-close}), at the same height (median difference $-0.11$\,cm, interquartile range $-1.05$ to $+0.70$).
About 15\% wait 12 to 40 steps longer and re-align in part, with 0.65 to 0.77 of the offset left.
They hold the object no more often.

The two WAMs close in the same way, 0.05 and 0.10\,s after N, at the same height and 4.1 and 4.2\,cm off target.
They hold the object in 58 and 39\% of these branches, against 97 and 94\% without the push.
The 11 and 8\% of their branches that wait longer hold it slightly more often (70 and 55\%, against 62 and 47\%).
Pooled over the six policies (11{,}796 approach branches), the first closure holds the object in 52\% of the pushed branches, against 95\% without the push.

Matched on the misalignment at the closure, the approach minus a free-motion push first re-observed at most 1.25\,s before the closure is $-4.0$\pp\ci{-9.2}{+1.4}.
This match uses the branches whose first closure is on the target, in 1\,cm bins reweighted to the approach.
The approach minus a free-motion push re-observed earlier is $+10.0$\pp\ci{+6.3}{+13.7}, and minus a grasp push that starts before the closure $+1.7$\pp\ci{-6.1}{+9.6}.
A grasp push that starts after the closure comes after it and is not matched on it.

Matched on the misalignment at the first re-observation instead (all branches), these three contrasts are $+11.0$\pp\ci{+7.5}{+14.5}, $+24.4$\pp\ci{+22.7}{+26.0} and $+11.0$\pp\ci{+8.2}{+13.8}.
The approach minus a grasp push after the closure is then $+7.5$\pp\ci{+4.8}{+10.2}, and minus all grasp pushes $+9.2$\pp (\cref{sec:supp-close}).
In most grasp pushes that start before the closure, the gripper closes during the push: the misalignment is 1.2\,cm at the closure against 3.3\,cm after the push.

\leavevmode\phantomsection\label{par:supp-contact-matched}Pooled over the six policies, the approach minus a grasp push that starts before the closure is $+1.1$\pp\ci{-2.5}{+5.2} ($p=0.57$) matched at the closure.
Matched at the re-observation it is $+10.5$\pp\ci{+8.4}{+12.7}.
For the four VLAs alone, the contrast matched at the closure has $p=0.68$.
For \rynn the same contrast is $+7.6$\pp matched at the closure and $+20.7$\pp matched at the re-observation.
For \cosmos neither differs significantly.

The demonstrators approach the same way as the policies.
We compare their 793 grasps with the unpushed branches of the VLAs (472 to 497 initial states per VLA).
The demonstrators start descending about 2\,s before they close the gripper and descend fastest 0.6--0.8\,s before it (11.4\,cm/s; the VLAs 11.9 to 12.2).
They are still descending at 6.8\,cm/s when they close (the VLAs 6.9 to 8.1, the two WAMs 8.0 and 8.4).
Their lateral distance to their own closure point is 4.0\,cm 0.8--1.0\,s before the closure (the VLAs 3.7) and 0.4\,cm in the last 0.2\,s (the VLAs 0.4).
The demonstrations close the gripper while still moving down and never wait for alignment.

Over the last 2\,s before the grasp command, the hand's height above its own closure point and its lateral distance to that point shrink together (rank correlation within a grasp: median 0.95).
Each alone tells the last step before the command from the earlier steps with an area under the ROC curve (AUC) of 0.97.
Telling the last four steps from the earlier ones, the AUC is 0.97 (height) and 0.95 (lateral distance).

A hand at the closure height that is off to the side is rare.
Of the states within 0.5\,cm of the closure height, 4.5\% are 2\,cm or more away laterally and 12.5\% are 1\,cm or more away.
Of the states within 0.5\,cm laterally, 32.5\% are still 1\,cm or more above the closure height.
Which input triggers the closure is tested by the single-query probes of \cref{sec:supp-mech-probe}.

\paragraph{Distance to a workable grasp.}
For the branches of push 1.0 whose first closure is on the target, we also take the hand's position relative to the target at this closure.
We measure its distance to the nearest such position at the first closure of an unpushed branch from another initial state of the same policy and task that held the target and succeeded.
Such a reference exists for 16{,}834 approach, free-motion and pre-closure grasp branches.

The median distance is 1.65\,cm after an approach push, 0.23 and 0.45\,cm after a free-motion push first re-observed more than and at most 1.25\,s before the closure, and 0.35\,cm after a grasp push that starts before the closure.
The medians of the misalignment to the own unpushed closure are 3.79, 1.17, 2.17 and 1.17\,cm.

Matched on this distance, the approach minus early free motion is $+2.1$\pp\ci{-1.6}{+5.7} and minus a grasp push before the closure $+3.4$\pp\ci{-1.1}{+7.6}.
The match reweights to the approach's distribution over 0--0.5, 0.5--1, 1--1.5, 1.5--2, 2--3 and over 3\,cm.
On these branches, matched instead on the misalignment to the own unpushed closure (1\,cm bins, as above), the two contrasts are $+8.7$\pp\ci{+5.1}{+12.2} and $+4.3$\pp\ci{-1.4}{+10.2}.
An early free-motion push often ends on another grasp that works, which the policy has time to reach.

For late free-motion pushes the contrast at equal distance is $-6.4$\pp\ci{-11.6}{-1.0}, and $-1.2$\pp\ci{-6.3}{+4.0} at equal misalignment.
The contrast at equal distance rests on the 163 late free-motion branches that end 2\,cm or more from a workable grasp.
This range holds 42.5\% of the approach branches and carries most of the weight, and we do not interpret this contrast.
At equal distance the approach minus early free motion is $-2.7$\pp for \rynn and $+12.1$\pp\ci{+4.7}{+18.7} for \cosmos.

\paragraph{Differences between the policies.}
Among the pushed branches whose first closure lies 3 to 6\,cm from the unpushed closure laterally (6{,}844 branches), this closure lifts the object by 3\,cm within 40 steps in 41, 37, 48 and 51\% of the branches for \groot, \oft, \piz and \pizf.
The task still succeeds after a closure that does not lift it in 37, 43, 51 and 64\%, and in total in 54, 57, 66 and 77\%.
The policies thus differ less in the first closure than in what they do after it misses.

\subsection{Closed-loop model}
\label{sec:supp-mech-model}
The model follows the lateral offset $d_t$ of the pushed hand from the unpushed branch, step by step at 20\,Hz.
\emph{Controller.} At every step the controller target is set to the hand position plus the commanded shift $c_t$ and tracked with stiffness 150 and critical damping ($\omega=\sqrt{150}$\,rad/s, $T=0.05$\,s).
With $v_t$ the hand's velocity times $T$, one step is linear:
\begin{align*}
d_{t+1}-d_t &= \bigl(1-(1+\omega T)\exp(-\omega T)\bigr)\,c_t+\exp(-\omega T)\,v_t,\\
v_{t+1} &= (\omega T)^2\exp(-\omega T)\,c_t+(1-\omega T)\exp(-\omega T)\,v_t,
\end{align*}
with coefficients 0.126, 0.542, 0.203 and 0.210, so that a constant command is carried out at 12.6\% in the first step and 26.5\% per step in steady motion.

\emph{Push.} A push of size $m$ adds $c_t=5m$\,cm in the four steps from the start $s$.
The rest of the chunk then runs unchanged until the first re-observation $s+e$.
\emph{Policy.} At every query $q$ from then on, one every $e$ steps, the policy commands $c_t=-k(\tau_q)\,d_q$ for the $e$ steps of its chunk.
Here $\tau_q$ is the time from $q$ to the unpushed closure.
\emph{Contact.} While the hand touches the target, the commanded shift is not carried out.
The model uses its expected share, $c_t\leftarrow\bigl(1-p(\tau_t)\bigr)\,c_t$, where $p(\tau)$ is the share of queries at that time whose pushed hand touches the target.

\emph{Closure.} The gripper closes at the unpushed closure $g$.
The pushed branches close a median of 4 steps later, with 94 to 98\% of the offset at the re-observation still left (\cref{sec:supp-mech-probe}).
\phantomsection\label{par:supp-delay}Of those re-observed before the closure, 37\% close more than 8 steps later, with 0.74 to 0.85 of it left.
Since the model is linear, the share $S=d_g/d_{s+e}$ of the offset left at the closure does not depend on the push size.
Each branch uses its own $e$, $s$ and $g$, and the model's offset at its closure is $S$ times the offset it measured at the first re-observation.

\emph{Parameters.} $k(\tau)$ is the commanded gain of each VLA (\cref{sec:supp-mech-gain}) in 0.2\,s bins of $\tau$, pooled over the two push sizes and interpolated linearly.
It uses the queries of push 1.0 with an offset of at least 1\,cm and of push 0.5 with at least 0.5\,cm.
$k(\tau)$ is 0.16 to 0.20 at 1.0--1.4\,s and 0.10 to 0.13 in the last 0.2\,s (the gains in Sec.~5 of the main paper are for push 1.0).
$p(\tau)$, pooled over the VLAs, is 0.50 in the last 0.2\,s, 0.46 at 0.2--0.4\,s, 0.28 at 0.4--0.6\,s, 0.14 at 0.6--0.8\,s and at most 0.075 earlier.
The controller's coefficients follow from its equations.
No parameter uses the offset at the closure.

\emph{Failure.} $L(d)$, the probability that a pushed branch fails when its unpushed branch succeeds, is a logistic function of $d$ and $d^2$ at the closure.
It is fitted for each VLA on its free-motion branches only, with the measured misalignment.

\emph{Fit.} \Cref{tab:model} compares the model with the runs on the free-motion and approach starts whose first closure after the push is on the same object.
Each branch's share left is capped at 3.
Up to 1.25\,s from the re-observation to the closure, the model's share left is within 0.02 of the measured mean.
Beyond, it falls below the mean and near the median, because some free-motion pushes end on another grasp that works (\cref{sec:supp-mech-contact}).

For the approach starts the model gives 31.4\% failure against 34.6\% measured, and each VLA is within 5\pp.
The VLAs keep their order except \oft and \groot, which differ by 2.5\pp in the runs.
By time from the re-observation, the model gives 5.0 to 8.3\pp less failure than measured for the branches first re-observed 0.25 to 1.0\,s before the closure (\cref{tab:model}).
In \cref{tab:model} the failure of the model and of $L$ at the measured misalignment is taken over the branches first re-observed before the closure.

The share left matches on average, not at each delay of the closure (\cref{tab:delay}).
After an approach push re-observed before the closure (6{,}835 branches), the VLAs close a median of 3 to 7 steps after the unpushed branch.
In 37\% of the pushes (2{,}543) they close more than 8 steps after it.
The branches that close 0 to 2 steps late keep 0.99 of the offset, and those that close more than 8 steps late keep 0.74 to 0.85.
The model, which closes at the unpushed time, gives about 0.91 throughout.

Before the unpushed closure the policies command about the same correction whatever the delay (0.11 to 0.13 per step; 0.06 in the branches that close early).
The hand recovers less than 1\% of the offset per step, with the target touched in more than half of the queries.
Part of the offset is removed later, while a late closure waits.
The model overstates the correction before the closure.
Run on to the pushed branch's own closure, its correction would leave 0.69 of the offset, against 0.92 measured.

In late free motion, the branches that close 0 to 2 steps late follow the model.
First re-observed 0.5--0.75, 0.75--1.0 and 1.0--1.25\,s before the closure, they keep 0.75, 0.54 and 0.42 of the offset, against 0.75, 0.59 and 0.46 in the model.
There the hand recovers 2.2 to 3.6\% of the offset per step before the closure, with the target touched in at most 21\% of the queries.
The correction that is not carried out before the closure is specific to the approach.
The delay and the correction during it are not part of the model.

\emph{Variant with a delayed closure.} A variant of the model adds the delay, fitted to the same runs.
Each VLA's delay is drawn from its measured distribution among the branches first re-observed in the same window.
For pushes first re-observed at most 0.5\,s before the closure, the commanded correction before the unpushed closure is scaled by 0.225, fitted on the branches that close 0 to 2 steps late.

For pushes first re-observed at most 0.5\,s before the closure, the offset also shrinks by 1.3\% per step while the closure is 1 to 32 steps late, fitted on delays of 3 to 32 steps.
For these pushes, a closure at or before the unpushed time keeps the share left at the unpushed closure, and one more than 32 steps late keeps the measured 0.85 of it.
For pushes first re-observed 0.5 to 1.25\,s before the closure, the model is unchanged, except that a closure more than 8 steps late multiplies the share left by the measured 1.28.

Fitted on the branches of \cref{tab:delay}, the variant leaves 0.99, 0.98, 0.93, 0.85, 0.73 and 0.85 of the offset in the six delay bins of the approach.
The measured shares are 1.03, 0.99, 0.93, 0.84, 0.74 and 0.85, the last by construction.
In late free motion the variant fits the closures more than 8 steps late less well (0.72, 0.82 and 0.82 against 0.63, 0.58 and 0.93).

The variant does not tell why the correction commanded before a closure on time is not carried out: by contact beyond the share the model gives it, or by something else.
Switching off finger contact before the closure tells the two apart by the offset left at the closure (\cref{sec:supp-mech-loop}).
Without the contact term the share left at 0.25--0.5\,s would be 0.80 instead of 0.90.
Switching off finger contact in the simulator leaves the correction unchanged up to the closure (\cref{sec:supp-mech-loop}).
The contact term therefore stands for the hand's slower response after a push, not for contact itself.

At push 0.5, with $L$ still fitted on free motion at push 1.0, the model gives 13.9\% failure for the approach against 16.4\% measured, and each VLA is within 5.2\pp.
For \rynn it gives 20.1 against 21.6\%, and for \cosmos 5.1 against 11.0\%.
With $k(\tau)$ from the single-query probes of \oft (\cref{sec:supp-mech-probe}) instead of the pushed branches, the model gives 0.96, 0.91, 0.79, 0.64 and 0.53 in the first five bins for \oft.
The measured shares there are 0.95, 0.89, 0.73, 0.58 and 0.39.

\emph{Where it does not apply.} A grasp push that starts before the closure overlaps it: the gripper often closes during the push, and the push moves the object along.
For these 2{,}711 branches the failure curve at the measured misalignment gives 10.4\% and the model 5.4\%, against 20.4\% measured.
For free-motion branches first re-observed more than 1.25\,s before the closure, the model gives 8.7\% against 11.6\% measured (12.1\% at the measured misalignment).
For later ones it gives 17.3\% against 22.9\% (20.0\%).

\emph{Other conditions.} For a push swept toward the closure, the model gives 13.7, 17.4, 13.6 and 8.9\% failure for \oft, \groot, \piz and \pizf when the push starts 1.5\,s before the closure.
When the push starts 0.3\,s before it, the model gives 46.6, 42.4, 32.5 and 23.2\%.
For \oft and \pizf the runs give 22.8 and 9.7\% at 1.5\,s, 47.7 and 20.8\% at the peak, 0.8\,s before the closure, and 22.2 and 11.1\% at 0.3\,s, as failure where the unpushed branch succeeds (\cref{sec:supp-other}).

The offset at the first re-observation is, at each start time, the median over the policy's starts of the breaking measurement that lie as many steps before the closure.
Where there are none, it is the median over all its starts.
This is the case 0.4 and 0.3\,s before the closure for the four VLAs and \rynn, and also 0.9\,s for \oft and \groot and 1.0\,s for \rynn.

The model has the rise, with 9 to 15\pp too little failure for \oft and at most 4.5\pp too little for \pizf.
It is within 5\pp for both 0.7 and 0.6\,s before the closure, but it does not have the fall.
For a push that starts within 0.5\,s of the closure, the model keeps nearly the whole offset, since the policy sees the push at most 0.25\,s before the closure.
The runs, in contrast, fail less the later the push comes, by 10.3 to 24.4\pp (\oft) and 6.5 to 12.1\pp (\pizf) less than the model at 0.5 to 0.3\,s.

In the last 0.5\,s the offset left at the closure is hardly smaller than at the peak.
For pushes that start 0.3\,s before the closure its median is 3.1 and 2.9\,cm, against 4.0 and 2.9\,cm at the peak (\oft and \pizf).
The push is carried out about as fully, 0.85 and 1.14 times the hand's offset at the peak.
The fingers touch the target during 40\% of these pushes, but the target does not move with the hand.
At the measured offset the failure curve gives 4 to 11\pp more failure than the runs for pushes that start 0.6 to 0.3\,s before the closure.

What changes is whether the policy sees the push before the closure.
The first query after the push comes before the closure in all pushes at the peak, but in 12\% (\oft) and 82\% (\pizf) of those that start 0.3\,s before it.
The pushes that are not seen close on time.
Among pushes that start 0.6 to 0.3\,s before the closure and close on the target, those that are seen fail more than those that are not at the same offset.
The difference is 7.6\pp\ci{4.3}{10.6} for \oft and 7.1\pp\ci{2.8}{10.7} for \pizf.

Within a single start, the difference is 5.9\pp\ci{0.2}{12.3} for \oft 0.4\,s before the closure, where half of the pushes are seen, and 4.6\pp\ci{-0.3}{+9.2} for \pizf 0.3\,s before it.
Whether a push is seen is not assigned at random.
It goes with a closure on time, a hand nearer the object and more contact.
The failure curve overrates the cost of a push that the policy does not see, because it is fitted on free-motion pushes, all of which the policy sees.

For the WAMs, the model uses each policy's own gain, contact share and failure curve.
It gives 7.4 to 17.9\% for \cosmos over the sweep, a third to a half of the 16.6 to 41.0\% in the runs.
For \rynn it gives a failure that rises until 0.7\,s before the closure, from 19.2 to 64.7\%, and then stays between 58.6 and 64.3\% (61.8\% at 0.3\,s).
The runs of \rynn rise to 70.0\% at 0.7\,s and fall to 30.3\% at 0.3\,s (\cref{sec:supp-other}).

For \groot and \piz the runs give 31.0 and 18.1\% at 1.5\,s, 48.6 and 33.2\% at their peaks, 0.8 and 0.7\,s before the closure, and 24.9 and 19.8\% at 0.3\,s (\cref{sec:supp-other}).
The model has the rise, with 10 to 17\pp too little failure for \groot up to 0.8\,s and 2 to 7\pp too little for \piz up to 0.6\,s.
It is within 6\pp for \groot at 0.7 to 0.5\,s and for \piz at 0.5\,s, but it does not have the fall.
At 0.4 and 0.3\,s the runs fail 10.3 and 17.5\pp (\groot) and 6.9 and 12.7\pp (\piz) less than the model.

For \groot and \piz, as for \oft and \pizf, the offset left at the closure is hardly smaller for pushes that start 0.3\,s before the closure: a median of 2.9 and 2.8\,cm, against 3.9 and 2.8\,cm at the peak.
The push is carried out about as fully (0.90 and 1.08 times the hand's offset at the peak).
The fingers touch the target during 44 and 39\% of these pushes, but the target does not move with the hand.

For \groot and \piz, at the measured offset the failure curve gives 0.5 to 5.9 and 1.5 to 5.9\pp more failure than the runs for pushes that start 0.6 to 0.3\,s before the closure.
The first query after the push comes before the closure in 98.7 and 99.9\% of the pushes at the peak.
For pushes that start 0.3\,s before the closure it does so in 25\% (\groot) and 75\% (\piz), since \piz executes 5 actions per query and \groot 8.

Among the pushes of \groot and \piz that start 0.6 to 0.3\,s before the closure and close on the target, those that are seen fail more than those that are not at the same offset.
The difference is 9.4\pp\ci{5.8}{13.0} for \groot and 7.4\pp\ci{1.0}{11.4} for \piz.
Within a single start, it is 6.3\pp\ci{-0.3}{+12.4} for \groot 0.4\,s before the closure, where 65\% of the pushes are seen, and 5.5\pp\ci{-1.8}{+10.5} for \piz 0.3\,s before it.

\emph{Fewer actions per query.} For \oft executing fewer actions per query, the model is run with a push that leaves the median offset of its approach starts (4.45\,cm).
It gives 50.8\% failure for a push 0.4\,s before the closure with 8 actions and 46.2 to 46.5\% with 1 to 4.
For a push 1.0\,s before the closure it gives 30.5 against 24.8 to 25.1\%, since with 4 actions or fewer the push is seen as soon as it ends.

In the runs an approach start is the last query step at least 10 steps before the closure.
With fewer actions the push comes later and is first seen about as late, 0.27, 0.38 and 0.30\,s before the closure with 8, 4 and 1 actions.
For these starts the model gives 42.9, 40.9 and 43.1\%.

With 8 actions the approach fails in 45.3\% of the starts whose unpushed branch succeeds.
With 4 and 1 actions it fails in 57.5 and 82.5\%, but free motion fails more often too (21.5, 33.1 and 61.9\%).
The unpushed branches also succeed less often (94.0, 90.8 and 47.6\%).
With fewer actions the policy no longer has the gain and failure curve that the model takes from 8 actions (\cref{sec:supp-mech-exec}).

For \pizf with 5, 2 and 1 actions, approach starts chosen by the same rule are first seen 0.36, 0.33 and 0.30\,s before the closure.
The model gives 20.2, 20.8 and 21.1\% failure for them, against 18.7, 22.9 and 28.0\% measured where the unpushed branch succeeds.
With 2 and 1 actions free motion fails more often too (7.2, 14.1 and 18.2\%), and the unpushed branches succeed in 94.0, 94.8 and 91.2\%.
The policy then no longer has the gain and failure curve that the model takes from 5 actions.

For \rynn with 10, 5 and 1 actions, approach starts chosen by the same rule are first seen 0.21, 0.35 and 0.30\,s before the closure.
The model gives 61.0, 57.0 and 60.3\% failure for them, against 67.8, 66.1 and 74.1\% measured where the unpushed branch succeeds.

\emph{Vertical pushes.} If the closure follows the hand's height above the object, a vertical push during the approach moves the closure in time by the push divided by the descent speed of the unpushed runs.
The lateral offset left is the hand's distance from its closure point at that time.
A downward push of size 1.0 (about 3.5\,cm) then closes 0.38 to 0.41\,s early, with 1.8 to 1.9\,cm left and 9 to 15\% failure.
An upward one closes 0.51 to 0.53\,s late, with 3 to 8\%.

This holds for pushes made before the unpushed hand comes within the push of its closure height.
A later downward push drives the hand into the object, which the model does not cover.
For \oft and \pizf (\cref{sec:supp-other}), a push of size 1.0 moves the hand 5.2 and 5.0\,cm up by the next query.
It moves the hand 2.1 and 2.3\,cm down, because the hand is then near the object.
For these offsets the model gives 0.25 and 0.28\,s early, 1.3 and 1.2\,cm left and 7.8 and 6.5\% failure downward, and 0.75 and 0.76\,s late upward.

Upward pushes close a median of 8 and 9 steps (0.40 and 0.45\,s) late, and downward ones 2 and 3 steps (0.10 and 0.15\,s) early.
The delays are $+8$\ci{+8}{+9}, $+9$\ci{+8}{+9}, $-2$\ci{-3}{-2} and $-3$\ci{-3.5}{-2} steps.
The pushed hand closes at the unpushed closure height (median difference $+0.02$\,cm for both upward, $-0.15$ and $-0.29$\,cm downward).
The closure follows the hand's height, but it moves about half as far as the model gives for these offsets.
After an upward push the hand descends faster than the unpushed one (10.8 and 10.7 against 9.0 and 9.4\,cm/s), and after a downward push slower (5.7 and 7.6 against 9.7 and 9.5\,cm/s).

Where the unpushed branch succeeds, a downward push fails in 12.0 and 6.5\% of the branches, with 0.9 and 1.0\,cm between the pushed and the unpushed closure points.
On the branches that close, the failure curve at these offsets gives 8.7 and 6.9\%, against 9.8 and 7.1\% measured.
An upward push fails in 13.4 and 3.6\%.
Its later closure lands 1.3\,cm from the unpushed one for both, and the failure curve gives 13.2 and 7.8\%, against 12.8 and 3.1\% measured.

\emph{Other policies and RoboCasa.} The model is applied in the same way to \cosmos and \rynn on LIBERO-Long, which execute 16 and 10 actions per query.
It is also applied to \cosmos on RoboCasa, which executes 16.
Its parameters do not use the outcome of a pushed branch.

$k(\tau)$ comes from the commands of P and N between the first re-observation and the unpushed closure, as above.
The controller's share comes from the hand's displacement per commanded displacement in the unpushed branches, checked against the controller's equations.
$p(\tau)$ comes from the recorded contacts, and $L(d)$ is fitted on the free-motion branches only.

For each policy we compare the share of the offset left at the closure with the measured mean in every bin up to 1.25\,s from the re-observation to the closure.
We also compare the approach failure with the measured one.
Pooled over the four VLAs the share left is within 0.02 in every bin (\cref{tab:model}).
Per policy it is within 0.05 in 5, 4, 2 and 5 of the five bins for \oft, \groot, \piz and \pizf, in 3 for \rynn and in none for \cosmos on LIBERO-Long.

On LIBERO-Long, 2.8 to 8.6\% of the free-motion branches reach the median offset of the approach branches, so there $L(d)$ is extrapolated.
The approach failure tests this extrapolation.
The model's approach failure is within 5\pp of the measured one for the four VLAs and \rynn but not for \cosmos, whose failure curve gives 12.5\% at the measured offsets of its approach branches against 25.0\% measured.

For \cosmos on LIBERO-Long the model does not match.
In the bins up to 1.25\,s (pushes of size 1.0 in the approach and in free motion) it leaves 0.95, 0.83, 0.70, 0.53 and 0.38 of the offset at the closure, against 0.82, 0.72, 0.56, 0.39 and 0.30 measured.
\phantomsection\label{par:supp-cosmos-model}For the 1{,}694 approach pushes whose unpushed branch succeeds it gives 15.1\% failure, against 25.0\% measured.

Its failure curve from free motion is flat: 2.6, 3.9, 6.3 and 10.6\% at 1 to 4\,cm, against 24 to 42\% at 4\,cm for the VLAs.
At the measured offsets of the approach branches it therefore gives 12.5\%.
At the same offset an approach branch fails more often than a free-motion branch (19.6 against 2.8\% within 1\,cm), as for the VLAs (24.5 against 4.4\% for \oft).
The VLAs' steeper failure curve and larger approach offsets make up for this on average.

After a re-observed approach push \cosmos closes a median of 4 steps late.
When it closes more than 8 steps late, 0.62\ci{0.56}{0.67} of the offset is left (0.73, 0.54 and 0.60 at 9--16, 17--32 and over 32 steps).
At a delay of 0 to 2 steps, 0.85 is left.
At a delay of more than 8 steps the VLAs leave 0.74 to 0.81, and \cosmos on RoboCasa 0.52 to 0.61 (below).
The object does not move along with the hand ($-0.02$\ci{-0.03}{-0.01} of the offset in the direction of the push, 860 branches).

For \rynn on LIBERO-Long the share left is within 0.05 in three of the five bins up to 1.25\,s (0.96, 0.86 and 0.36 against 0.98, 0.88 and 0.40 measured).
It is not within 0.05 in the two bins with the fewest branches (0.68 and 0.53 against 0.76 and 0.48; 64 and 78 branches).
For the 1{,}513 approach pushes whose unpushed branch succeeds the model gives 55.9\% failure, against 54.9\% measured.
Its failure curve from free motion is steeper than the VLAs' (6.7, 16.2, 33.3 and 55.3\% at 1 to 4\,cm), and at the measured offsets of the approach branches it gives 55.0\%.

After a re-observed approach push \rynn closes a median of 2 steps late.
When it closes more than 8 steps late, 0.80\ci{0.74}{0.86} of the offset is left (0.75, 0.70 and 1.01 at 9--16, 17--32 and over 32 steps), as for the VLAs.
At a delay of 0 to 2 steps, 0.94 is left.
The object does not move along with the hand (0.01\ci{0.00}{0.02} of the offset, 1{,}389 branches).

On RoboCasa we use the 663 starts whose first interaction is a closure (5{,}304 branches; \cref{tab:rc-model}).
There the unpushed branches carry out 0.243 of a commanded step per step before the closure, against 0.265 from the controller's equations.
$k(\tau)$ is 0.07 to 0.09 in the last 1.2\,s, 0.05 to 0.06 at 1.2--1.6\,s and 0.02 to 0.06 earlier.
$p(\tau)$ is 0.5 to 0.7 in the last 1.2\,s, about 0.35 at 1.2--1.6\,s and at most 0.11 earlier.

The approach starts lie 10 to 25 steps before the closure, so 912 of the 1{,}408 approach pushes of size 1.0 are not re-observed before it.
No branch is first re-observed 0.5 to 1.25\,s before it.
The model does not match.
Of the bins up to 1.25\,s, only those of 0--0.25 and 0.25--0.5\,s have branches, and there it leaves 0.98 and 0.95 of the offset at the closure, against 0.80 and 0.70 measured.
Beyond 1.25\,s it leaves 0.70 and 0.60 against 0.42 and 0.38 up to 3\,s, and 0.35 against 0.31 beyond.

Of the free-motion branches, 17.4\% end with at least the median approach offset (2.40\,cm), so $L(d)$ is fitted where it is needed.
The model gives 36.9\% failure for the approach, against 31.0\% measured.
The failure curve itself carries over: it gives 27.9\% at the measured offsets of the approach branches with a closure, against 29.6\% measured (950 branches).
The mismatch lies in how much of the offset is left at the closure.

After an approach push that is re-observed before the closure, \cosmos closes a median of 5 steps later than the unpushed branch.
It closes later for larger offsets (Spearman 0.42; medians of 2, 3, 6 and 13 steps over the quartiles of the offset).
Free-motion pushes do not delay the closure.
The VLAs on LIBERO-Long close later as well, by a median of 3 to 7 steps (Spearman 0.23 to 0.27; 6{,}835 branches).
The delay alone does not separate the two benchmarks.

With the closure time of the pushed branch, the model leaves 0.89 of the offset instead of 0.96 on RoboCasa, against 0.74 measured (439 branches).
On LIBERO-Long it leaves 0.69 instead of 0.91, against 0.92 measured.
Two things differ on RoboCasa, and both leave less of the offset at the closure.
They may cause the mismatch.

In pick-and-place tasks the fingers move the object along with the hand.
For pushes not re-observed before the closure, 0.74 of the offset is left at the closure (0.84 over all tasks, 477 branches, and 1.00 when opening a door or turning the stove knob).
The object moves by about a third of the offset in the direction of the push.
By comparison, the object moves by about 1\% of the offset for the VLAs on LIBERO-Long.

More of the offset is also gone at a late closure.
For approach pushes re-observed before the closure whose unpushed branch succeeds, 0.52 to 0.61 of it is left at a delay of more than 8 steps (27 to 46 branches in each of the bins 9--16, 17--32 and over 32 steps).
By comparison, the share is 0.74 to 0.81 for the VLAs on LIBERO-Long.
The share left is 0.87 against 0.96 at a delay of 0 to 2 steps.

Without the contact term the model leaves 0.94 and 0.85 in the first two bins, and 0.24 beyond 3\,s against 0.31 measured.
Removing the term does not make every bin match.
By kind of task, the model gives 29.4\% failure for the approach against 20.1\% measured with doors, drawers and knobs, and 42.3\% against 38.9\% in pick-and-place tasks.

\subsection{Execution length}
\label{sec:supp-mech-exec}
\begin{table*}[tp]
\centering
\small
\setlength{\tabcolsep}{4pt}
\begin{tabular}{@{}lrcrrlrrlc@{}}
\toprule
& & & \multicolumn{3}{c}{Loss (pp)} & \multicolumn{3}{c}{Failure where N succeeds (\%)} & \\
\cmidrule(lr){4-6}\cmidrule(lr){7-9}
Policy & Actions & N (\%) & Free & Appr. & Appr.\,$-$\,free & Free & Appr. & Appr.\,$-$\,free & Start \\
\midrule
\oft & 8 & 94.0 & 16.8 & 40.3 & $+23.5$\,{\footnotesize[$+8.0$,\,$+39.0$]} & 21.5 & 45.3 & $+23.9$\,{\footnotesize[$+8.0$,\,$+39.7$]} & 13.3 \\
 & 4 & 90.8 & 25.7 & 49.8 & $+24.4$\,{\footnotesize[$+16.9$,\,$+31.9$]} & 33.1 & 57.5 & $+24.4$\,{\footnotesize[$+16.6$,\,$+32.3$]} & 11.5 \\
 & 1 & 47.6 & 14.6 & 35.0 & $+20.6$\,{\footnotesize[$+9.9$,\,$+31.4$]} & 61.9 & 82.5 & $+19.6$\,{\footnotesize[$+9.6$,\,$+29.6$]} & 10.0 \\
\addlinespace[2pt]
\pizf & 5 & 94.0 & 2.1 & 12.9 & $+10.3$\,{\footnotesize[$+2.2$,\,$+18.5$]} & 7.2 & 18.7 & $+10.7$\,{\footnotesize[$+2.2$,\,$+19.3$]} & 12.3 \\
 & 2 & 94.8 & 8.4 & 18.1 & $+8.2$\,{\footnotesize[$+5.6$,\,$+10.8$]} & 14.1 & 22.9 & $+8.0$\,{\footnotesize[$+5.3$,\,$+10.7$]} & 10.6 \\
 & 1 & 91.2 & 9.7 & 20.3 & $+10.5$\,{\footnotesize[$+6.2$,\,$+14.8$]} & 18.2 & 28.0 & $+10.8$\,{\footnotesize[$+6.5$,\,$+15.0$]} & 10.0 \\
\addlinespace[2pt]
\rynn & 10 & 86.0 & 11.0 & 53.5 & $+42.6$\,{\footnotesize[$+29.2$,\,$+56.0$]} & 22.0 & 67.8 & $+45.3$\,{\footnotesize[$+31.4$,\,$+59.1$]} & 14.1 \\
 & 5 & 86.8 & 23.1 & 55.3 & $+31.5$\,{\footnotesize[$+14.5$,\,$+48.6$]} & 34.7 & 66.1 & $+31.2$\,{\footnotesize[$+15.0$,\,$+47.5$]} & 11.9 \\
 & 1 & 64.0 & 31.6 & 45.4 & $+13.4$\,{\footnotesize[$+0.6$,\,$+26.2$]} & 58.0 & 74.1 & $+16.1$\,{\footnotesize[$-1.7$,\,$+33.8$]} & 10.0 \\
\bottomrule
\end{tabular}
\caption{\textbf{Execution length} (\cref{sec:supp-mech-exec}; LIBERO-Long tasks 0, 1, 4, 6 and 7, push 1.0; first row of each policy: its official execution length).
Actions: actions executed per query; N: success of the unpushed branches; loss: perturbation loss of Sec.~3.2 of the main paper, in free motion and at the approach (Appr.).
Failure where N succeeds: share of pushed branches that fail; start: mean steps from an approach start to the closure of the unpushed branch.
95\% intervals for the differences.}
\label{tab:exec}
\end{table*}

We run the breaking measure for \oft with 8 (its official execution length), 4 and 1 actions per query (\cref{tab:exec}).
It runs on the 50 official initial states of tasks 0, 1, 4, 6 and 7, with pushes of size 1.0 in the four horizontal directions.
Values are pooled over the tasks as in the breaking measure.
With fewer than 4 actions per query, the push is added to the next four actions of the unpushed branch.

Starts lie on query steps, and an approach start is the last query step at least 10 steps before the closure of the unpushed branch.
With fewer actions per query the approach start comes later: a mean of 13.3, 11.5 and 10.0 steps before the closure, against 40 to 45 steps for a free-motion start.
An approach push is therefore first seen about as late with every execution length, 0.27, 0.38 and 0.30\,s before the closure (\cref{sec:supp-mech-model}).
What changes is how often the policy updates its command once it sees the offset.

The policy itself changes when it executes fewer of the actions it was trained to predict together: its unpushed branches succeed in 94.0, 90.8 and 47.6\% of the starts.
With 4 actions both phases cost more than with 8, free motion by $+8.4$\pp\ci{+3.4}{+13.4} and the approach by $+9.6$\pp\ci{-2.8}{+22.1}.
With 1 action they cost about as much as with 8.

The approach costs more than free motion by about the same amount at every execution length: $+23.5$\pp\ci{+8.0}{+39.0}, $+24.4$\pp\ci{+16.9}{+31.9} and $+20.6$\pp\ci{+9.9}{+31.4}.
This difference changes by $+0.7$\pp\ci{-9.1}{+10.5} with 4 actions and $-2.7$\pp\ci{-20.9}{+15.5} with 1.
Counted over the starts whose unpushed branch succeeds, the difference is $+23.9$, $+24.4$ and $+19.6$\pp.
A push of size zero leaves the actions of the unpushed branch unchanged at all 22 starts checked for each execution length.

\pizf is run in the same way with 5 (its official execution length), 2 and 1 actions per query.
Its approach starts lie a mean of 12.3, 10.6 and 10.0 steps before the closure and are first seen 0.36, 0.33 and 0.30\,s before it.
Its unpushed branches succeed in 94.0, 94.8 and 91.2\% of the starts.
With 2 and 1 actions free motion costs more than with 5 ($+6.0$\pp\ci{+1.7}{+10.3} and $+8.0$\pp\ci{+3.6}{+12.4}), and so does the approach ($+4.7$\pp\ci{-0.2}{+9.6} and $+8.6$\pp\ci{+3.5}{+13.7}).

The approach again costs more than free motion by about the same amount at every execution length: $+10.3$\pp\ci{+2.2}{+18.5}, $+8.2$\pp\ci{+5.6}{+10.8} and $+10.5$\pp\ci{+6.2}{+14.8}.
This difference changes by $-1.0$\pp\ci{-8.9}{+7.0} with 2 actions and $+0.1$\pp\ci{-8.6}{+8.8} with 1.
Counted over the starts whose unpushed branch succeeds, the difference is $+10.7$, $+8.0$ and $+10.8$\pp.
A push of size zero again leaves the actions of the unpushed branch unchanged at all 27 starts checked for each execution length.

\rynn is run in the same way with 10 (its official execution length), 5 and 1 actions per query.
Its approach starts lie a mean of 14.1, 11.9 and 10.0 steps before the closure and are first seen 0.21, 0.35 and 0.30\,s before it.
Its unpushed branches succeed in 86.0, 86.8 and 64.0\% of the starts (with 1 action, at none of the initial states of task 6).
With 5 and 1 actions free motion costs more than with 10 ($+10.4$\pp\ci{+2.2}{+18.6} and $+20.8$\pp\ci{+5.9}{+35.7}), but the approach about as much ($+2.7$\pp\ci{-3.2}{+8.6} and $-8.1$\pp\ci{-39.9}{+23.7}).

Unlike for \oft and \pizf, the approach costs more than free motion by less the fewer actions are executed: $+42.6$\pp\ci{+29.2}{+56.0}, $+31.5$\pp\ci{+14.5}{+48.6} and $+13.4$\pp\ci{+0.6}{+26.2}.
This difference changes by $-10.9$\pp\ci{-22.4}{+0.6} with 5 actions and $-29.0$\pp\ci{-50.0}{-7.9} with 1.
Counted over the starts whose unpushed branch succeeds, the difference is $+45.3$, $+31.2$ and $+16.1$\pp, which changes by $-13.6$\pp\ci{-25.3}{-1.9} and $-26.2$\pp\ci{-48.8}{-3.5}.

With 1 action, task 6 enters the loss with about zero, since its unpushed branches fail as well.
It does not enter the failure counted where the unpushed branch succeeds.
Without task 6 at all three execution lengths, the approach minus free motion in the loss is $+39.5$, $+33.0$ and $+16.8$\pp, which changes by $-6.3$\pp\ci{-15.8}{+3.1} with 5 actions and $-22.4$\pp\ci{-42.0}{-2.9} with 1.
A push of size zero leaves the actions of the unpushed branch unchanged at all 21 starts checked for each execution length.

\subsection{Changing the gain, the controller and contact}
\label{sec:supp-mech-loop}
We change one part of the loop at a time for \oft and \pizf on the 50 official initial states of tasks 0, 1, 4, 6 and 7.
Pushes of size 1.0 in the four directions start 24 or 12 steps (1.2 or 0.6\,s) before the first closure $g$ of the base run.
This follows the sweep of the push start (\cref{sec:supp-other}).
Every start runs N and P as in the breaking measure and the branches below, all with the noise of N (\cref{tab:loop}).
For \pizf we leave out task 7 and the initial states 30 to 49 of task 6.
There the unpushed runs from the saved states do not repeat those of the sweep.

Branches with a neutral change (gain $\times1$, stiffness 150, a push of size 0) repeat the unchanged branches of the same start exactly.
N and P repeat the branches of the sweep exactly for \oft, and for \pizf everywhere except at initial states 10 to 19 of task 0.
There the first actions of N differ by at most 0.003.
Those of P after its first re-observation differ by at most 0.08, except in one branch in which the gripper command after the re-observation changes sign.
In the runs without finger contact, initial states 20 to 29 of task 1 are a second exception: there the first actions of N differ by at most 0.0033.

\emph{Amplified correction.} From the end of the push to the first closure of N, each horizontal translation command of P (x and y) is replaced by $a_N+c\,(a_P-a_N)$, clipped to the action range, with $c=2$ or 4.
Here $a_P$ and $a_N$ are the commands of P and N at the same step.
The vertical, rotation and gripper commands are P's own.
$a_P-a_N$ is what the policy commands because of the push, so this multiplies the commanded gain by $c$ and leaves the unpushed motion as it is.

\emph{Stiffer controller.} The controller's stiffness for the translation is raised from 150 to 300 or 600, critically damped, in N and P alike.
The change lasts from the end of the push until the policy commands the closure (at the latest 4\,s later); then the stiffness returns to 150.
At 300 and 600 a constant command is carried out at 21.5 and 34.6\% in the first step and at 35.6 and 46.8\% per step in steady motion, against 12.6 and 26.5\% at 150 (\cref{sec:supp-mech-ctrl}).
Failures are counted where the unpushed branch with the same controller succeeds.

\emph{No finger contact.} Collisions between the fingers and the target object are switched off, in N and P alike.
This lasts over the same steps, from the end of the push until the policy commands the closure (at the latest 4\,s later).
The target object is the object nearest the hand at the first closure of the base run.
The fingers still collide with everything else, and the object with the table, the palm and the other objects.
When the collisions return, a finger is more than 2\,mm inside the object in 36\% of the branches (median depth 17.9\,mm among them).
We therefore use what happens up to the closure and not the outcome after it.

Without finger contact, where the unchanged push touches the target, the hand carries out 0.111\ci{0.045}{0.185} of the commanded correction per step, as without contact in the breaking runs (0.11).
In the unchanged branches it carries out 0.011 on the same steps.
The commanded gain changes by 4\% (0.957\ci{0.906}{1.014} of the unchanged gain; \oft and \pizf, task 0, initial states 0 to 4, 80 pushed branches).

Over all starts, the pushed branches close a median of 1 to 2 steps after the unpushed ones, against 2 to 5 with contact.
Over these starts, the share of the offset left at the closure is 0.954 and 0.907 when the push starts 0.6\,s before it, against 0.962 and 0.915 for the unchanged push.
When the push starts 1.2\,s before the closure, the share is 0.599 and 0.528, against 0.644 and 0.575 (\oft and \pizf; \cref{tab:loop}).

\emph{Model.} The model of \cref{sec:supp-mech-model} gives each condition with the commanded gain multiplied by $c$, or with the controller's coefficients at the higher stiffness.
For the stiffer controller it also takes the closure time of the unpushed branches under that controller, which comes sooner and leaves less time to correct.
The model's change for the stiffer controller is the difference to the unchanged push at the closure times of N.
Without finger contact, the model drops the contact term and gives the share left at the closure, not the failure.

$k(\tau)$, $p(\tau)$ and $L(d)$ are not refitted, and the offset at the first re-observation is the median of each policy's approach starts (4.45\,cm for \oft and 3.96\,cm for \pizf).
A negative share in \cref{tab:loop} means that the hand overshoots the unpushed path.
Because the model's failure runs 3 to 8\pp below the measured one (\cref{sec:supp-mech-model}), we compare changes from the unchanged push at the same starts.

The amplified correction tests the core of the account.
In both policies it should help more 1.2\,s before the closure, where there is time to correct, than 0.6\,s before it.

\emph{Variant.} The variant with a delayed closure (\cref{sec:supp-mech-model}) gives each condition in the same way, with each policy's delays drawn from the window of its start.
A push 1.2\,s before the closure is first re-observed 0.8 to 0.95\,s before it, one 0.6\,s before the closure 0.2 to 0.35\,s before it.
For the stiffer controller the shrink during a late closure is scaled by the ratio of the steady-state shares.
\Cref{tab:loop} gives the variant alongside the model.

Without finger contact the variant is read in two ways, both without the contact term and with the closure delays measured without contact.
The correction missing before the closure is held back either by contact, so its scaling returns to 1 (a), or by something else, so it stays (b).
The measured values of row (a) in \cref{tab:loop} apply to both readings.

Amplifying the correction 0.6\,s before the closure separates the model from the variant: at gain $\times4$ the model gives 9 to 15\pp less failure and the variant 2 to 3\pp.
Switching off finger contact 0.6\,s before the closure separates the two readings of the variant by the offset left at the closure.
It is 0.07 and 0.13 less than for the unchanged push in (a) and 0.02 more in (b) (\oft and \pizf; with the closure delays measured without contact).

\emph{Results.} \Cref{tab:loop} gives the changes for the 500 starts of \oft and the 360 of \pizf.
Doubling the correction lowers the failure of \oft by 10.0\pp\ci{7.1}{12.7} 1.2\,s before the closure and changes it by $+0.9$\pp\ci{-1.7}{+3.5} 0.6\,s before it (model $-13.3$ and $-5.0$\pp).
For \pizf it changes the failure by $-2.0$\pp\ci{-5.5}{+1.9} 1.2\,s before the closure and by the same $-2.0$\pp\ci{-5.3}{+1.3} 0.6\,s before it (model $-5.8$ and $-3.5$\pp).
The doubled correction thus helps more where there is time to correct for \oft, but not for \pizf.

For \pizf the offset at the closure therefore does not decide the outcome, or the commanded correction is not the path by which a push acts.
With a push 1.2\,s before the closure, the doubled correction leaves 0.43 of the offset at the closure instead of 0.57 for \pizf, against 0.30 instead of 0.60 in the model.
For \oft it leaves 0.47 instead of 0.64, against 0.32 instead of 0.62 in the model.

Under the stiffer controller the unpushed branch closes sooner.
From a start 1.2\,s before the closure it closes after a median of 20 and 16 steps at stiffness 300 and 600, against 24 at 150.
From a start 0.6\,s before the closure it closes after a median of 11 and 9 steps (10 for \pizf at 600), against 12.
With these closures the model gives changes of $+0.3$ to $+4.6$\pp 1.2\,s before the closure and $-2.2$ to $+1.3$\pp 0.6\,s before it.
Measured, the stiffer controller changes the failure by $-5.4$ to 0.0\pp 1.2\,s before the closure and by $-4.1$ to $+4.8$\pp 0.6\,s before it.

Of the twelve model values for the doubled correction and the stiffer controller, nine lie inside the 95\% interval of the measured change or within 5\pp of it.
The other three are the doubled correction 0.6\,s before the closure for \oft ($+0.9$ against $-5.0$\pp), stiffness 300 1.2\,s before it for \oft ($-5.4$ against $+2.7$\pp) and stiffness 600 0.6\,s before it for \pizf ($+4.8$ against $-2.2$\pp).

Of the quadrupled commands, 15\% are clipped to the action range (11\% for \oft and 20\% for \pizf). Quadrupling the correction changes the failure by $+1.4$ and $-1.3$\pp 1.2\,s before the closure and by $+0.5$ and 0.0\pp 0.6\,s before it (\oft and \pizf).
At 0.6\,s, where 7 and 24\% of the quadrupled commands are clipped, this is nearer the variant ($-3.2$ and $-2.2$\pp) than the model ($-14.6$ and $-9.1$\pp).

Without finger contact, the share of the offset left at the closure falls by 0.008\ci{-0.006}{+0.022} for \oft and by 0.008\ci{-0.014}{+0.030} for \pizf when the push starts 0.6\,s before the closure.
This is below the midpoints between the two readings (0.026 and 0.058) for both policies, and so are the upper ends of the intervals.
The correction missing before a late closure is therefore held back by something other than contact (reading b).

When the push starts 1.2\,s before the closure, the share falls by 0.045\ci{0.035}{0.056} and 0.047\ci{0.030}{0.066}.
The model without contact gives drops of 0.14 and 0.12 there and of 0.06 and 0.10 0.6\,s before the closure.
The variant gives drops of 0.17 and 0.15 1.2\,s before the closure.

\emph{What holds the correction back.}\phantomsection\label{par:supp-holdback}
Up to the closure of the unpushed branch, 0.6\,s after the push starts, the hand's offset along the push falls to 0.96 and 0.93 of its value at the first re-observation without finger contact (\oft and \pizf).
With finger contact it falls to 0.96 and 0.94.
The model gives 0.94 and 0.92 with its contact term and 0.88 and 0.83 without it.
With a push 1.2\,s before the closure the two conditions stay together until about 0.1\,s before the closure (0.59 and 0.49 of the offset without contact, 0.60 and 0.51 with it).

From the first re-observation to its own closure, the pushed hand carries out 13 and 8\% of the correction the policy commands without contact, and 14 and 9\% with it.
Driven by the policy's own commands, the model's controller would move it back by 0.11 and 0.43 of the offset in that time without contact, against 0.07 and 0.17 measured.
After the push the hand keeps moving outward for one step (\oft) or two (\pizf, to 1.04 of the offset).
It then returns more slowly than the controller predicts.
The controller matches the unpushed hand's own motion to within about 10\%.

For \oft the policy also commands less correction at these times than the gain curve gives; \pizf commands more.
The closure comes later than in the model, which leaves more time to correct.
The model's contact term therefore stands for the hand's slower response to the correction after a push, not for contact.

\leavevmode\phantomsection\label{par:supp-rynn-loop}For \rynn, which executes 10 actions per query, we make the same changes on its 500 starts.
N and P repeat the branches of the sweep exactly.
The changes are compared with the model with \rynn's own gain, contact share and failure curve and an offset of 4.66\,cm.
Doubling the correction lowers the failure by 13.4\pp\ci{10.0}{16.6} 1.2\,s before the closure and by 2.2\pp\ci{0.0}{4.3} 0.6\,s before it (model 22.8 and 2.1\pp), so it helps more where there is time to correct.

Quadrupling it lowers the failure by 3.2\pp\ci{0.5}{5.9} 0.6\,s before the closure (model 6.5\pp) but raises it by 11.2\pp\ci{7.2}{15.4} 1.2\,s before it (model a drop of 29.0\pp).
There the hand crosses to the other side of the unpushed path in 74\% of the branches (42\% with the doubled correction), against 5\% for the unchanged push.
There the share of the offset left at the closure is 1.02, against 0.68 for the unchanged push.

The stiffer controller closes 3 and 4 steps sooner 1.2\,s before the closure and leaves 0.79 and 0.89 of the offset.
At stiffness 600 the unpushed branch itself succeeds in 57\% of these starts, against 87\% at 150.
Where it succeeds, the pushed branches fail 10.1\pp\ci{6.0}{14.5} more (model a drop of 6.4\pp).
The other three stiffness values lie between 0.0 and $-3.2$\pp (model 0.0 to $-1.4$\pp).

Of \rynn's quadrupled commands, 8\% are clipped.
Of its eight model values, which include those of the quadrupled correction, five lie inside the 95\% interval of the measured change or within 5\pp of it, against nine of twelve for \oft and \pizf.
The other three all lie 1.2\,s before the closure, where the amplified correction overshoots and the stiffer controller makes the unpushed branch fail.

Pooled over \oft, \pizf and \rynn ((policy, task, initial state) resampled 2{,}000 times), doubling the correction changes the failure by $-9.0$\pp\ci{-10.9}{-7.0} 1.2\,s before the closure and by $-1.0$\pp\ci{-2.5}{+0.5} 0.6\,s before it.
The difference is $-8.1$\pp\ci{-10.5}{-5.7} ($p<0.001$).
With DerSimonian--Laird over the three policies instead, these are $-8.5$\pp\ci{-14.7}{-2.3}, $-1.1$\pp\ci{-3.1}{+0.9} and $-7.7$\pp\ci{-14.9}{-0.5} ($p=0.036$).

\subsection{Fixing}
\label{sec:supp-mech-fix}
For the nine cells of \oft, \pizf and \rynn, we evaluate each trained residual offline on the base states of its evaluation windows.
Late in training its mean is 0.014 to 0.027 action units per dimension (bound 0.3, sampling standard deviation 0.1), about the same in every window.
Over all six policies the mean is 0.010 to 0.027.
Over one window it shifts the controller target by a median of 2.3 to 3.2\,cm, which moves the hand by about 0.5\,cm.
Its direction varies little across initial states (the length of its mean over them is 0.76 to 0.95 of its mean length, depending on the window), with no component toward the target object.

During training, success rises by 16.1\pp in FREE1, 13.0\pp in the window anchored on the first closure on the first object and 10.4\pp in FREE2.
In the window anchored on the first closure on the second object it rises by 3.6\pp.
These runs are drawn in software.
With GPU rendering, success rises by 11.7\pp in FREE1 and in FREE2, against 3.4\pp in the grasp window of the second object.

In the base failures at the second object, the hand slows down early (5.5 against 12.1\,cm/s 0.4\,s before the closure in successful runs).
It closes 1.1 to 1.8\,cm higher and laterally 2.0\,cm off the median hand position, relative to the object, at the cell's successful closures (0.7\,cm in successful runs).
\paragraph{How far a residual can move the hand.}
In the model of \cref{sec:supp-mech-model}, a residual adds $5u$\,cm to $c_t$ in every step of its window, on top of the policy's command.
From the next query on, the policy's command pulls the shift back with $k(\tau)$.
The contact term here blocks the pull-back but not the residual, so the shift is an upper bound.
The bound assumes a residual that pushes in one direction through its window, as the trained residuals nearly do.

With $k(\tau)$ pooled over the four VLAs and a query every 8 steps, the hand moves at the closure by $5.8u$, $19.0u$ and $9.7u$\,cm.
These are for a window 2.4--1.6\,s before the closure (free motion), the last 16 steps before it (approach) and the 8 steps of a centered grasp window before it.
Each VLA's own $k(\tau)$ and $e$ change these by less than 10\%.

At the learned size, $u=0.014$ to 0.027, this is 0.08--0.16, 0.27--0.51 and 0.14--0.26\,cm.
The second-object failures are misaligned by a median of 2.7 to 3.6\,cm at the closure (\oft and \rynn, tasks 0 and 8).
Removing this would take $u=0.47$--0.62, 0.14--0.19 and 0.28--0.37, against the residual's bound of 0.3.
\paragraph{Fixed corrections at the second-object failures.}
We take the first failed grasps at the second object of \oft and \rynn on tasks 0 and 8 (39 and 43 failures).
For each, we restore the base run at the start of a window and add a fixed correction for 16 steps.
The window is in free motion 2.4--1.6\,s before the closure (FREE2), in the last 16 steps before it (APP2), or centered on it (GRASP2F).
The correction points toward the median hand position relative to the object at the closures of the successful second-object grasps of the same cell.

Its size spreads the failure's offset $D$ from that position over the window, $u=D/19$ per step.
The median $u$ is 0.143 and 0.181 for \oft on tasks 0 and 8 and 0.188 and 0.193 for \rynn, 5 to 14 times what the residual learns.
Two shifts of the same size perpendicular to it are the controls.

For \oft the correction rescues 37, 38 and 41\% of the failures, 32\ci{+16}{+47}, 36\ci{+21}{+51} and 36\pp\ci{+21}{+51} more than the unchanged runs, against 53, 24 and 17\% for the perpendicular shifts.
Its direction matters at the grasp ($+24$\pp\ci{+9}{+40} over the perpendicular shifts) and not in free motion ($-16$\pp\ci{-32}{0}); before the closure its effect, $+14$\pp\ci{-1}{+29}, is not significant.

For \rynn it rescues 57, 33 and 16\%, 52\ci{+40}{+67}, 26\ci{+12}{+40} and 9\pp\ci{0}{+21} more than the unchanged runs, against 56, 30 and 17\% for the perpendicular shifts.
Its direction matters in no window ($+1$\pp\ci{-14}{+17}, $+2$\pp\ci{-12}{+16} and $-1$\pp\ci{-13}{+9}).

In free motion the hand carries out 99 and 112\% of the intended shift (median; \oft and \rynn), in APP2 11 and 18\% and in GRASP2F 14 and 18\%.
There the first closure holds the object in 10 to 30\% of the corrected runs, so many rescues come from a later re-grasp.
Keeping the gripper open through GRASP2F without a correction rescues 5\pp\ci{-5}{+15} (\oft) and 14\pp\ci{0}{+28} (\rynn).
Before and at the grasp the bound above therefore overstates how far a correction moves the hand.

\paragraph{Training signal.}
GRPO learns from groups of rollouts from the same state whose outcomes differ.
Over the 15 cells that pass the positive control, 29\% of the training groups in FREE2 and 27\% in GRASP2 mix successes and failures (difference $-1.9$\pp\ci{-6.0}{+2.5}).
Late in training the residual is about as large in GRASP2 as in FREE2 (0.017 and 0.019 action units per dimension).

The exploration noise is drawn independently at every step with a standard deviation of 0.1 per translation dimension.
Over a 16-step window it sums to a standard deviation of 0.4 action-unit steps.
The correction above, 0.143 to 0.193 per step held in one direction, sums to 2.3 to 3.1, 5.7 to 7.7 standard deviations away.

The mixed groups therefore come from the noise re-drawing the outcome.
With the failures of the evaluation taken together, the untrained residual rescues 11.1\pp\ci{+8.1}{+14.4} more than the unchanged run at GRASP2, and training adds $-1.5$\pp\ci{-4.4}{+1.4}.
In FREE2 these are 14.7 and 18.9\pp.

On these failures the trained residual points up at the second grasp on average ($+0.008$ action units per step; down in 41\% of the failures) and down at the first ($-0.006$; down in 59\%).
Yet the second-object failures of \oft and \rynn on tasks 0 and 8 close 2.1 to 2.8\,cm higher than the successful closures of the same cell.
\paragraph{Exploration held in one direction.}
Here the translation noise is held fixed over the window (one draw per rollout, initial standard deviation 0.15, otherwise as in Sec.~3.3; \oft and \rynn, tasks 0 and 8, two seeds).
This puts the needed correction at 1.0 to 1.3 standard deviations of the noise summed over the window.
Half of the training groups then mix successes and failures (26\% with the per-step noise in these cells).
The residual grows 2.4 times larger (0.043 against 0.018 action units per dimension at the end of training).

Its seeds agree (cosine 0.75 to 0.96 in three of the four cells, $-0.71$ in the fourth).
On the base failures it points toward the fixed correction above (cosine $+0.15$\ci{+0.09}{+0.22}, against $-0.20$\ci{-0.27}{-0.13} with the per-step noise).
The trained residual rescues 15.7\pp\ci{10.9}{20.4} of the base failures, against 7.2\pp\ci{3.1}{11.2} with the per-step noise.

The untrained residual with the same noise rescues 14.6\pp\ci{8.3}{20.8}, so the learned part, taken within each cell before pooling, is $+1.4$\pp\ci{-5.5}{+8.3}.
It is $+2.8$\pp\ci{-3.3}{+9.0} against the untrained residual with the per-step noise, and $-5.0$\pp\ci{-12.1}{+2.1} for training with that noise.
For FREE2 it is $+35.4$\pp\ci{+3.4}{+67.4} with the same noise and $+36.8$\pp\ci{+13.4}{+60.2} with the per-step noise.

Under the noise, training does not change how many successes break.
In the training rollouts the base successes succeed 90.6\% of the time in the first four iterations and 91.7\% in the last four.
The untrained residual breaks 10.4\pp\ci{4.1}{16.7} of them and the trained one 1.4\pp.
The trained residual is evaluated at its mean, without the noise.
Over the 16 iterations, training success above the base success of the same initial states rises by 2.8\pp.
In FREE2 of the same cells it rises by 14.8\pp with the same noise and by 14.7\pp with the per-step noise.

\paragraph{Shifting the residual's mean.}
The needed correction points the same way for most failures of a cell (mean resultant length of its direction 0.73 to 0.88; 83 to 96\% of the failures close too high).
So a single direction per cell points roughly the right way for most of them.
But under the noise, little is gained by pushing in any one direction.
We estimate this from the training rollouts, without new ones.

In a rollout the translation noise is one draw $\epsilon\sim\mathcal{N}(0,I)$ for the whole window (in standard deviations).
Shifting the residual's mean by $\delta$ turns it into $\mathcal{N}(\delta,I)$.
Weighting each rollout by the likelihood ratio $w=\exp(\delta^\top\epsilon-\lVert\delta\rVert^2/2)$ gives the success the shifted residual would have with the same noise.
We report the change from the unshifted residual.
It is the $w$-weighted mean, over the rollouts of the 16 iterations, of each rollout's success minus the mean success of the other rollouts in its group.

A shift of one standard deviation, the needed size, stays within what the noise covers.
The effective sample size $(\sum w)^2/\sum w^2$ is 28 to 46\% of the rollouts, close to the $e^{-\lVert\delta\rVert^2}=37\%$ expected for a Gaussian (10 to 22\% at 1.5 standard deviations).
Intervals come from 1{,}000 bootstrap resamples of the initial states.

Pushing each failure along its own needed correction by one standard deviation lowers its success by 2.4\pp\ci{0.4}{4.4} (lower in three of the four cells).
The direction that helps the failures most is fitted on the rollouts of one seed and applied to those of the other.
Held in this direction, a shift of the needed size rescues 4.0\pp\ci{2.1}{6.2} more of them and breaks 5.0\pp\ci{3.1}{6.9} of the base successes.

The best of 400 directions chosen on the same rollouts rescues 5.2\pp; a shift of 1.5 standard deviations rescues 6.3\pp and breaks 10.1\pp.
That direction is up and sideways.
Within a group, a push of one standard deviation upward raises the success of a base failure by 2.8\pp\ci{1.1}{4.8}, and one along $-y$ by 3.1\pp\ci{1.6}{4.7}.
Upward it lowers the success of a base success by 2.3\pp\ci{1.3}{3.4}.
The pushes that rescue a failure do not point along the fixed correction (cosine $-0.13$).
The trained residual does not reach even this gain.

\paragraph{Opposing gradients.}
The policy gradients on the residual's mean from the groups of base failures and from those of base successes point in nearly opposite directions (cosine $-0.89$\ci{-0.99}{-0.50}).
\phantomsection\label{par:supp-gradients}Their sum keeps 24\%\ci{10}{58} of their combined length.

In FREE2 with the same noise they do not cancel (cosine $-0.13$, 77\% kept).
There the success of a base failure changes by 10.6\pp per standard deviation of the push along its steepest direction (18.7 and 18.4\pp in the two cells of task 8).
At GRASP2 it changes by 4.5\pp (6.2 and 5.4\pp).
That of a base success changes by 1.8\pp in FREE2 and 2.7\pp at GRASP2.

The residual does not tell the two kinds apart.
It pushes base successes and base failures in nearly the same direction (cosine 0.78 to 1.00 in seven of the eight runs; 0.94 to 1.00 with the per-step noise).
On top of the noise its mean adds 2.1\pp\ci{0.8}{3.7} on the failures and $+0.4$\pp\ci{-1.2}{+1.9} on the successes ($+0.0$ without \rynn on task 0, whose mean moves by 1.5 to 1.9 standard deviations).
At the second grasp a held push therefore changes a failure's outcome little, and the opposing gradients of the successes cancel much of what it does throughout training.

In each block of four iterations the two gradients point in opposite directions (cosine $-0.44$ to $-0.91$), and their sum keeps 26 to 53\% of their combined length.
This is within the range of any four of the 16 iterations (median 40\%, 95\% of the sets between 13 and 67\%).
Over all 16 iterations it keeps less, 24\%, because what is left of the sum points in a different direction in each block.

Added over the four blocks, the gradients of the failures and of the successes keep 95 and 92\% of their lengths, and what is left of their sum keeps 56\%.
In free motion the failures' gradient dominates until the residual has moved.
There the sum keeps 90 and 88\% over iterations 0--3 and 4--7, 29 and 51\% over 8--11 and 12--15, and 77\% over all 16.

\emph{Free motion with the same noise.} With the exploration held in one direction in FREE2 of the same cells (two seeds), the trained residual rescues 72.9\pp\ci{57.6}{88.2} of the base failures and the untrained residual 34.5\pp\ci{19.1}{49.9}.
The learned part is $+35.4$\pp\ci{+3.4}{+67.4}, $+34.6$\pp\ci{+1.1}{+68.0} more than at GRASP2 taken within each cell.
With the trained residual evaluated with its noise it is $+23.1$\pp\ci{-4.2}{+50.5}, against $+1.6$\pp\ci{-4.2}{+7.4} at GRASP2.

In the two cells of task 8 the learned part is $+71.4$ and $+55.3$\pp, against $-8.1$ and $+8.5$\pp at GRASP2.
On task 0 the two windows differ less ($-2.0$ against $-2.3$\pp for \oft, $+15.7$ against $+3.8$\pp for \rynn).
In both cells of task 8 the trained residual moves 1.7 to 2.0 standard deviations along $+x$ on the base failures and 1.2 to 1.8 on the base successes, in both seeds.

Estimated as at GRASP2, a push of the needed size held in the best direction rescues 6.5\pp more of the failures over the four cells and breaks 5.3\pp of the successes, about as at GRASP2.
In the two cells of task 8 it rescues 10.0 and 8.0\pp more (3.4 and 3.1\pp at GRASP2) and breaks 12.4 and 10.6\pp of the successes.
The trained residual, evaluated at its mean, does not break them ($-0.3$ and $+0.3$\pp).
The estimate counts the shift together with the full exploration noise.

Pooled over all 16 iterations, this estimate mixes the margin before training with what is left once the trained residual has taken it.
Over iterations 0--3, a shift of the needed size in the best direction rescues 14.0\pp\ci{9.1}{18.7} of the failures in free motion and lowers the successes by 1.2\pp (1.7 and 4.2\pp at GRASP2).
A held push changes a failure's success by 16.7\pp per standard deviation (4.6\pp at GRASP2).
Over iterations 12--15 it rescues 1.5\pp and lowers the successes by 6.9\pp in free motion, with 6.3\pp per standard deviation.
Fewer rollouts make the chosen direction less accurate, which pulls these estimates toward zero.
\paragraph{The first grasp.}
The $2{\times}2$ design of Sec.~3.3 of the main paper needs all four windows in the base run.
Those of the second object exist only once the first object is placed, so all 352 of its base failures occur at the second object.
A first-object window can rescue them only by changing the rest of the run.

The base failures at the first object itself number 126 in 14 cells, on the initial states where the base run has both first-object windows.
On them, pooled over the cells as in Sec.~4.2 of the main paper, the learned rescue is $+0.8$\pp\ci{-0.6}{+2.3} at the first grasp and $+5.7$\pp\ci{-6.9}{+18.3} in the free motion before it.
The difference, $-3.5$\pp\ci{-17.6}{+10.6}, is not significant.

These failures are few, about nine per cell, and the policies differ widely.
With each policy's failures taken together, the free motion learns $-11$\pp for \cosmos (9 failures) and $+10$ to $+26$\pp for the others.
With the failures of all cells taken together, the learned rescue is $-0.3$\pp\ci{-3.8}{+3.3} at the first grasp and $+12.7$\pp\ci{+5.6}{+19.2} in the free motion, a difference of $-13.0$\pp\ci{-20.5}{-6.0}.
These intervals come from 2{,}000 bootstrap resamples of the initial states.

Less of the episode is left after the grasp window (a median of 272 steps, against 488 after the free-motion window).
Where at least 250 steps remain (68 failures), the difference is $-13.5$\pp\ci{-24.3}{-3.2} with the failures taken together, as large as over all failures, so the time left does not explain it.
Pooled over the cells it is $-3.1$\pp\ci{-23.4}{+17.2}, too uncertain to tell.
The finer windows point the same way on the failures at the first object (\cref{sec:supp-h3}).
\paragraph{What can be learned in each window.}
The estimates above use training rollouts, in which the residual's mean moves.
For every window we run an untrained residual (mean zero) with the translation noise held in one direction over the window (one draw per rollout, standard deviation 0.15).
We record each rollout's draw and outcome.
This is done in FREE1, GRASP1, FREE2, APP2 and GRASP2 for \oft and \rynn on tasks 0 and 8.

In FREE1 and GRASP1 it is also done for the cell of \piz and the cell of \pizf with the most failures at the first object.
The four cells above have few failures at the first object (\piz and \pizf have 47 and 35 of the 126 first-object failures in the 14 cells).
Each window and cell uses 30 base failures and 30 base successes (all failures where there are fewer), with 16 rollouts each.
In the first-object windows, all failures at the first object are included first.

As above, we estimate the rescue of base failures and the breaks of base successes when the mean is shifted by one standard deviation in the direction that helps the failures most.
This direction is chosen on a random half of the initial states and evaluated on the other.
We also estimate them for a shift of each failure at the window's own object along its needed correction.
This correction points toward the median hand position relative to the object at the successful closures of the same cell.
This shift is not available for \piz.

First-object windows are reported separately for failures at the first and at the second object.
From the same rollouts we also report two quantities.
One is how much a push of one standard deviation along its steepest direction changes the success of a base failure and of a base success within its group.
The other is the share of their summed policy gradients that is kept, one value per window and cell.
It is the length of the sum of the gradients from base failures and from base successes as a share of their summed lengths.

Every quantity is given per cell next to the learned rescue of the same window, since pooled values mix cells that learn and cells that do not (\cref{tab:e63a,tab:e63b}).
The learned rescue is the rescue of the residual trained in the window minus that of the untrained residual, on all base failures of that kind in the cell (Sec.~4.2 of the main paper).

Pooled values cover the six cells for the failures at the first object and the four cells of \oft and \rynn for the failures at the second object.
The pooled gradients kept come from the four cells of \oft and \rynn (97 and 99\% for the cells of \piz and \pizf in FREE1 and GRASP1).
Pooled, the summed gradients keep 55\%\ci{28}{81} of their length at the second grasp, against 99\% in free motion and 96\% at the first grasp.
\begin{table*}[tp]
\centering
\footnotesize
\setlength{\tabcolsep}{4pt}
\begin{tabular}{@{}lcccccccc@{}}
\toprule
& & \multicolumn{2}{c}{Best direction, 1 SD} & Along the & \multicolumn{2}{c}{Change per SD} & Gradients & Learned \\
\cmidrule(lr){3-4}\cmidrule(lr){6-7}
Cell & Fail.\,/\,succ. & Failures & Successes & needed correction & Failures & Successes & kept (\%) & rescue \\
\midrule
\multicolumn{9}{@{}l}{\textit{FREE1, failures at the first object}} \\
\quad \oft, task 0 & 18\,/\,30 & $+19.0$\,[$+12.1$,\,$+25.0$] & $+13.5$ & $+5.0$\,[$-5.4$,\,$+15.0$] & 25.0 & 23.7 & 100 & $+31.5$ \\
\quad \oft, task 8 & 3\,/\,30 & -- & -- & -- & 16.2 & 11.5 & 97 & $+22.2$ \\
\quad \rynn, task 0 & 11\,/\,30 & $+15.6$\,[$+10.0$,\,$+22.1$] & $+6.6$ & $+2.8$\,[$-10.1$,\,$+16.3$] & 22.5 & 17.6 & 100 & $+12.1$ \\
\quad \piz, task 0 & 26\,/\,30 & $+7.5$\,[$-0.2$,\,$+14.6$] & $+6.0$ & -- & 13.3 & 17.5 & 92 & $+16.0$ \\
\quad \pizf, task 0 & 19\,/\,30 & $+23.3$\,[$+15.6$,\,$+30.7$] & $+6.4$ & $+7.3$\,[$-2.8$,\,$+19.4$] & 21.0 & 9.2 & 99 & $+25.4$ \\
\quad Pooled &  & $+15.3$\,[$+11.1$,\,$+19.4$] & $+8.2$ & $+5.5$\,[$-0.1$,\,$+11.3$] & 17.9 & 10.5 & 99 &  \\
\addlinespace[2pt]
\multicolumn{9}{@{}l}{\textit{FREE1, failures at the second object}} \\
\quad \oft, task 0 & 12\,/\,30 & $+20.0$\,[$+14.1$,\,$+24.8$] & $+13.9$ &  & 25.2 & 23.7 & 100 & $+4.0$ \\
\quad \oft, task 8 & 27\,/\,30 & $+8.9$\,[$+4.4$,\,$+13.1$] & $+5.2$ &  & 13.6 & 11.5 & 97 & $+14.0$ \\
\quad \rynn, task 0 & 19\,/\,30 & $+1.2$\,[$-8.1$,\,$+11.2$] & $+8.6$ &  & 11.9 & 17.6 & 100 & $+14.3$ \\
\quad \rynn, task 8 & 30\,/\,30 & $+2.6$\,[$-4.2$,\,$+9.5$] & $-1.7$ &  & 8.9 & 7.5 & 92 & $+15.3$ \\
\quad \piz, task 0 & 4\,/\,30 & $-6.5$\,[$-14.0$,\,$+6.2$] & $+4.5$ &  & 17.3 & 17.5 & 92 & $+7.1$ \\
\quad \pizf, task 0 & 11\,/\,30 & $+7.8$\,[$+2.5$,\,$+13.6$] & $+5.9$ &  & 13.7 & 9.2 & 99 & $+2.5$ \\
\quad Pooled &  & $+6.8$\,[$+2.6$,\,$+10.6$] & $+6.7$ &  & 5.8 & 9.6 & 99 &  \\
\addlinespace[2pt]
\multicolumn{9}{@{}l}{\textit{GRASP1, failures at the first object}} \\
\quad \oft, task 0 & 18\,/\,30 & $-0.2$\,[$-1.0$,\,$+0.4$] & $+0.4$ & $+0.6$\,[$-0.9$,\,$+3.0$] & 1.9 & 2.9 & 45 & $0.0$ \\
\quad \oft, task 8 & 3\,/\,30 & -- & -- & -- & 2.6 & 9.4 & 95 & $+22.2$ \\
\quad \rynn, task 0 & 11\,/\,30 & $+2.4$\,[$-0.2$,\,$+6.4$] & $-8.4$ & $+0.2$\,[$-3.3$,\,$+3.1$] & 6.4 & 2.1 & 58 & $-18.2$ \\
\quad \piz, task 0 & 23\,/\,30 & $+3.3$\,[$-0.1$,\,$+6.5$] & $+0.1$ & -- & 5.7 & 5.6 & 97 & $-3.6$ \\
\quad \pizf, task 0 & 19\,/\,30 & $+2.1$\,[$-0.5$,\,$+7.2$] & $-1.5$ & $-1.2$\,[$-5.0$,\,$+1.4$] & 2.7 & 4.6 & 95 & $+0.9$ \\
\quad Pooled &  & $+2.0$\,[$+0.5$,\,$+3.7$] & $-2.4$ & $-0.3$\,[$-2.0$,\,$+1.1$] & 3.3 & 5.5 & 96 &  \\
\addlinespace[2pt]
\multicolumn{9}{@{}l}{\textit{GRASP1, failures at the second object}} \\
\quad \oft, task 0 & 12\,/\,30 & $-1.1$\,[$-7.5$,\,$+5.0$] & $-5.7$ &  & 3.9 & 2.9 & 45 & $-18.7$ \\
\quad \oft, task 8 & 27\,/\,30 & $+10.6$\,[$+4.5$,\,$+17.3$] & $-5.1$ &  & 18.4 & 9.4 & 95 & $+22.8$ \\
\quad \rynn, task 0 & 19\,/\,30 & $-3.6$\,[$-8.8$,\,$+0.7$] & $-4.9$ &  & 2.2 & 2.1 & 58 & $0.0$ \\
\quad \rynn, task 8 & 30\,/\,30 & $+15.7$\,[$+9.1$,\,$+21.7$] & $+7.9$ &  & 18.4 & 16.2 & 97 & $+39.6$ \\
\quad \piz, task 0 & 7\,/\,30 & $+10.1$\,[$+0.5$,\,$+22.6$] & $+1.7$ &  & 16.5 & 5.6 & 97 & $-4.8$ \\
\quad \pizf, task 0 & 11\,/\,30 & $-8.8$\,[$-20.9$,\,$+0.4$] & $-2.7$ &  & 5.6 & 4.6 & 95 & $-1.9$ \\
\quad Pooled &  & $+7.7$\,[$+4.3$,\,$+11.3$] & $-2.5$ &  & 11.0 & 6.4 & 96 &  \\
\bottomrule
\end{tabular}
\caption{\textbf{What can be learned in each window: the first-object windows} (pp).
Best direction (interval from 1{,}000 bootstrap resamples of the initial states) and along the needed correction: change in success when the residual's mean is shifted by one standard deviation.
Change per SD: per standard deviation of a held push.
Gradients kept: length of the summed gradients of failures and successes as a share of their summed lengths.
Fail.\,/\,succ.: initial states used; --: fewer than four failures, or not available.
Pooled: cells as given in \cref{sec:supp-mech-fix}.}
\label{tab:e63a}
\end{table*}

\begin{table*}[tp]
\centering
\footnotesize
\setlength{\tabcolsep}{4pt}
\begin{tabular}{@{}lcccccccc@{}}
\toprule
& & \multicolumn{2}{c}{Best direction, 1 SD} & Along the & \multicolumn{2}{c}{Change per SD} & Gradients & Learned \\
\cmidrule(lr){3-4}\cmidrule(lr){6-7}
Cell & Fail.\,/\,succ. & Failures & Successes & needed correction & Failures & Successes & kept (\%) & rescue \\
\midrule
\multicolumn{9}{@{}l}{\textit{FREE2}} \\
\quad \oft, task 0 & 25\,/\,30 & $+0.7$\,[$-4.1$,\,$+4.6$] & $-3.5$ & $-2.6$\,[$-6.6$,\,$+1.7$] & 2.6 & 6.7 & 92 & $+16.0$\,/\,$-2.0$ \\
\quad \oft, task 8 & 30\,/\,30 & $+30.3$\,[$+22.9$,\,$+36.9$] & $+4.9$ & $+8.9$\,[$+1.8$,\,$+17.4$] & 23.8 & 17.1 & 99 & $+60.0$\,/\,$+71.4$ \\
\quad \rynn, task 0 & 30\,/\,30 & $+5.4$\,[$+1.1$,\,$+9.6$] & $+4.5$ & $-6.5$\,[$-15.7$,\,$+2.1$] & 10.7 & 8.6 & 98 & $+15.2$\,/\,$+15.7$ \\
\quad \rynn, task 8 & 30\,/\,30 & $+25.2$\,[$+20.6$,\,$+29.9$] & $+2.7$ & $+2.0$\,[$-5.3$,\,$+10.5$] & 29.2 & 15.5 & 97 & $+53.9$\,/\,$+55.3$ \\
\quad Pooled &  & $+16.3$\,[$+12.6$,\,$+19.8$] & $+1.9$ & $+1.0$\,[$-3.6$,\,$+5.7$] & 14.6 & 8.6 & 99 &  \\
\addlinespace[2pt]
\multicolumn{9}{@{}l}{\textit{APP2}} \\
\quad \oft, task 0 & 22\,/\,30 & $+1.0$\,[$-2.0$,\,$+4.6$] & $+0.7$ & $-1.0$\,[$-4.0$,\,$+1.7$] & 4.3 & 8.6 & 85 & $-6.8$ \\
\quad \oft, task 8 & 30\,/\,30 & $+2.1$\,[$-1.9$,\,$+6.0$] & $-9.5$ & $+4.0$\,[$-1.2$,\,$+10.2$] & 7.4 & 8.7 & 57 & $+8.1$ \\
\quad \rynn, task 0 & 26\,/\,30 & $+2.8$\,[$-1.7$,\,$+7.1$] & $+0.7$ & $-3.0$\,[$-7.1$,\,$+0.5$] & 7.2 & 7.9 & 95 & $0.0$ \\
\quad \rynn, task 8 & 30\,/\,30 & $+4.7$\,[$+1.4$,\,$+8.7$] & $-0.5$ & $-1.2$\,[$-4.4$,\,$+2.2$] & 7.4 & 10.0 & 82 & $0.0$ \\
\quad Pooled &  & $+2.8$\,[$+0.8$,\,$+4.8$] & $-2.1$ & $-0.1$\,[$-2.4$,\,$+2.2$] & 5.4 & 4.9 & 84 &  \\
\addlinespace[2pt]
\multicolumn{9}{@{}l}{\textit{GRASP2}} \\
\quad \oft, task 0 & 22\,/\,30 & $+1.4$\,[$-0.9$,\,$+4.6$] & $+1.9$ & $-0.3$\,[$-3.0$,\,$+1.6$] & 3.9 & 4.3 & 98 & $-6.1$\,/\,$-2.3$ \\
\quad \oft, task 8 & 30\,/\,30 & $+10.3$\,[$+4.9$,\,$+16.3$] & $-2.5$ & $-2.9$\,[$-7.0$,\,$+1.5$] & 9.2 & 8.9 & 64 & $0.0$\,/\,$-8.1$ \\
\quad \rynn, task 0 & 26\,/\,30 & $+6.4$\,[$+0.5$,\,$+13.1$] & $-12.5$ & $-1.6$\,[$-4.9$,\,$+1.2$] & 6.1 & 7.2 & 56 & $0.0$\,/\,$+3.8$ \\
\quad \rynn, task 8 & 30\,/\,30 & $+2.3$\,[$-1.9$,\,$+6.9$] & $-3.7$ & $-5.1$\,[$-9.6$,\,$0.0$] & 7.1 & 5.2 & 64 & $-12.8$\,/\,$+8.5$ \\
\quad Pooled &  & $+5.3$\,[$+2.7$,\,$+8.2$] & $-4.2$ & $-2.7$\,[$-5.0$,\,$-0.6$] & 5.6 & 2.9 & 55 &  \\
\bottomrule
\end{tabular}
\caption{\textbf{What can be learned in each window: the second-object windows} (pp; \oft and \rynn on tasks 0 and 8; columns as in \cref{tab:e63a}).
APP2: the 16 steps before a closure on the second object, the finer window centered 0.4\,s before it (Sec.~4.3 of the main paper).
Learned in FREE2 and GRASP2: with the exploration noise drawn at every step\,/\,held in one direction during training (two seeds).
Pooled: the four cells.}
\label{tab:e63b}
\end{table*}

\subsection{Single-query probes}
\label{sec:supp-mech-probe}
\begin{table*}[tp]
\centering
\small
\setlength{\tabcolsep}{3.5pt}
\begin{tabular}{@{}lccccccc@{}}
\toprule
 & \oft & \piz & \pizf & \groot & \cosmos & \rynn & Pooled \\
\midrule
\multicolumn{8}{@{}l}{\textit{Gain (share of the change per step)}} \\
Object moved 1--2\,cm, 1--1.6\,s & $0.128$ & $0.116$ & $0.127$ & $0.090$ & $0.133$ & $0.115$ & $0.116$ \\
Object moved 1--2\,cm, 0.4--0.8\,s & $0.109$ & $0.119$ & $0.121$ & $0.080$ & $0.100$ & $0.114$ & $0.107$ \\
Object moved 1--2\,cm, 0.1--0.3\,s & $0.096$ & $0.082$ & $0.097$ & $0.087$ & $0.084$ & $0.092$ & $0.090$ \\
Hand moved in state, 1--1.6\,s & $0.000$ & $0.012$ & $0.000$ & $0.001$ & $0.013$ & $0.000$ & $0.003$ \\
Hand moved in state, 0.4--0.8\,s & $0.000$ & $0.011$ & $0.000$ & $0.001$ & $0.014$ & $0.000$ & $0.003$ \\
Hand moved in state, 0.1--0.3\,s & $0.000$ & $0.012$ & $0.000$ & $0.002$ & $0.006$ & $0.000$ & $0.003$ \\
\midrule
\multicolumn{8}{@{}l}{\textit{Closures that still happen (\%)}} \\
Object sideways 1--2\,cm & 91 & 72 & 76 & 86 & 95 & 94 & 83 \\
Object sideways 3--4\,cm & 76 & 42 & 62 & 77 & 88 & 88 & 68 \\
Object sideways 6\,cm & 53 & 29 & 36 & 64 & -- & -- & 46 \\
Object up 1--2\,cm & 100 & 93 & 95 & 97 & 100 & 96 & 97 \\
Object up 4\,cm & 91 & 80 & 92 & 87 & -- & -- & 87 \\
Object down 1--2\,cm & 71 & 40 & 54 & 80 & 91 & 91 & 66 \\
Hand height in state, $-2$ to $+4$\,cm & 100 & 98 & 100 & 99 & 100 & 100 & 99 \\
Wrist image 0.4\,s older & 43 & 26 & 7 & 33 & 82 & 93 & 41 \\
Third-person image 0.4\,s older & 56 & 58 & 61 & 68 & 78 & 91 & 66 \\
New noise draw, same state & -- & 80 & 88 & 92 & 97 & -- & 88 \\
\bottomrule
\end{tabular}
\caption{\textbf{Single-query probes} (\cref{sec:supp-mech-probe}). Top: commanded gain by time to the unpushed closure; bottom: share of the states whose unpushed chunk closes the gripper that still close after one input is changed. New noise draw: the same state with a new draw of the policy's own noise instead of that of the base run. Pooled: every policy probed with the change; --: not probed, or no noise to draw (\oft and \rynn).}
\label{tab:probe}
\end{table*}

From the unpushed base runs we restore single states, change one input, render the scene again without a physics step, and query the policy once with the noise of the base run (\cref{tab:probe}).
Each policy is probed on tasks 0, 6 and 8.
The states at which the unpushed chunk closes the gripper number 75 for \oft, \pizf and \groot, 69 for \piz and 45 for \cosmos and \rynn.
\cosmos and \rynn are probed on 15 initial states per task.

\emph{Gain.} At states 0.1 to 2.5\,s before the closure, the target object is moved horizontally by 1 to 2\,cm (2\,cm for the two WAMs).
In a second probe, the hand position in the robot state alone is changed by as much, and the images are left as they are.
The gain is the commanded shift toward the moved object per step, as a share of the move.
Moving the object gives 0.09 to 0.13 at 1.0--1.6\,s before the closure and 0.08 to 0.10 at 0.1--0.3\,s, the same shape as the gain measured after a push and lower.
The largest gain from a changed robot state is 0.014 (\cosmos), and it is less than 0.001 for \oft, \pizf and \rynn.

\emph{Closure.} The changes are made at the query at which the unpushed branch closes the gripper and at the one or two before it.
There the object is moved sideways by 1 to 6\,cm, up by 1 to 4\,cm or down by 1 to 2\,cm.
Other probes change the hand height in the robot state by $-2$ to $+4$\,cm, or replace the wrist or third-person image by the frame from 0.4\,s earlier.
For the two WAMs, the object is moved sideways by 2 or 4\,cm (the rows of 1--2 and 3--4\,cm in \cref{tab:probe}) and up or down by 2\,cm.
Their hand height is changed by $\pm 2$\,cm.
We record whether the chunk commands the closure and at which step.

The closure follows the camera images, not the robot state.
A changed hand height in the robot state leaves 98 to 100\% of the closures at the same step.
In the VLAs an older frame in either camera withholds 32 to 93\% and a lowered object (the hand looks higher) 20 to 60\%.
A raised object (the hand looks lower) brings the closure 0.7 to 1.3 steps earlier in all six policies.
The two WAMs withhold 7 to 22\% of the closures after an older frame and 9\% after a lowered object, and close 0.7 to 4.2 steps later.

A lateral offset withholds 5 to 28\% of the closures at 1--2\,cm and 12 to 58\% at 3--4\,cm, most for \piz and \pizf and least for the two WAMs.
A new draw of the policy's own noise at the same state withholds 3\% of them for \cosmos, 8\% for \groot, 12\% for \pizf and 20\% for \piz.
A lateral offset of 1--2\,cm therefore withholds 2 to 12 points more than noise alone.

In the breaking runs the VLAs also close later after an approach push (a median of 7, 5, 3 and 4 steps after the unpushed branch for \piz, \pizf, \oft and \groot).
On average this changes the offset left at the closure little (0.94 to 0.98 of the offset at the re-observation for every VLA).
For the pushes whose closure comes more than 8 steps late, the share left falls to 0.74 to 0.85 (\cref{sec:supp-mech-model}).

\subsection{Retraining with recovery segments}
\label{sec:supp-mech-retrain}
We fine-tune \oft from its base model with the recipe of group A in \cref{sec:supp-h1} on the 497 demonstrations plus recovery segments.
The segments make up about a quarter of each batch.
For each of the 798 grasp events of \cref{tab:demo} we generate three segments.
From the saved demonstration state 2 to 12 steps before the grasp command, the next four demonstration actions are executed with a lateral push of 0.5, 0.75 or 1.0 action units added (gripper open; not used for training).

This leaves the hand a median of 2.2\,cm (10th to 90th percentile 0.8 to 4.1\,cm) laterally from the demonstrated grasp point, where the demonstration's hand is relative to the object at its grasp command.
A scripted controller that knows the object's position then commands 0.15 action units per centimeter of lateral error.
This is a commanded gain of 0.75 (\cref{sec:supp-mech-gain}; about 0.17 for the policies and the demonstrators), which recovers 14 to 20\% of the error per step.
It also turns the hand toward the demonstrated orientation.

In R1 the hand is held 2\,cm above the closure height until the lateral error is at most 0.8\,cm, and again whenever it exceeds 1\,cm.
The gripper closes once the error is at most 0.8\,cm and the hand is within 0.5\,cm of the closure height.
In R2 the hand descends at once and the gripper closes when it is within 0.5\,cm of the closure height, aligned or not.
In both, a hand that stalls for 6 steps, resting on or pressing against the object, backs off to 4\,cm above the closure height and tries again, at most three times.
After 9 steps of closing in place, the demonstration's own actions are replayed.

A segment is kept if the object rises with the hand (hand--object distance changed by at most 2\,cm) by at least the larger of 2\,cm and half the demonstration's rise, 5 steps after the demonstration has lifted it by 4\,cm.
Where the demonstration does not lift it that far, the segment is kept if the episode succeeds.
A segment runs from the end of the push to 20 steps after the closure command, without no-op actions, as in the demonstrations.

The segments are rendered with MuJoCo's EGL backend on an NVIDIA GPU, which matches the rendering of the demonstrations.
We check this at 1{,}442 demonstration states (every second step of one demonstration per task).
There a logistic regression on 43 simple image statistics does not tell frames rendered again from the demonstrations' own frames (cross-validated AUC 0.51 for the third-person camera and 0.50 for the wrist camera).

At the resolution used for training, we compare 1{,}500 frames of the recovery segments with 1{,}500 frames of the demonstrations between 15 steps before and 20 steps after a closure command.
The same regression tells them apart with an AUC of 0.54 and 0.53, near chance.
This holds even though the two also differ in content.

R1 keeps 2{,}036 of the 2{,}394 segments (85\%) and closes a median of 16 steps after the push, 12 steps later than the demonstration, 0.14\,cm off.
R2 keeps 1{,}909 (80\%) and closes a median of 1 step after the push, 1 step later than the demonstration, 1.26\,cm off.
In 62\% of its segments it closes more than 1\,cm off with the object still lifted.
So R2 adds the same pushes with the closure at its usual height and little correction before it.
Training uses the 2{,}035 and 1{,}906 segments that have at least the 8 steps of an action chunk (72{,}057 and 45{,}284 steps), 26 and 25\% of the training samples.

R1 against R2 measures waiting for alignment together with the correction that leads to it, and R2 against A the effect of the added pushed grasps.
The probes show whether a change comes from the commanded gain or from the closure condition.
A misaligned hand in R1 spends a median of 7 steps within 2\,cm of the closure height and 2 within 1\,cm of it.
So a policy trained on R1 may learn not to descend while misaligned, instead of not to close.
We therefore report the closure probe separately for query states within 1\,cm of the closure height and more than 1\,cm above it.

R3 adds the correction without the wait.
The hand is pushed off as in R1 and R2 but earlier, 12 to 40 steps (0.6 to 2.0\,s) before the grasp command.
The scripted controller pulls it back with the same lateral gain toward where the demonstration's hand is relative to the object at the same time before its grasp command.
The hand descends on the demonstration's schedule without stopping or backing off, and the gripper closes at the demonstration's grasp command, aligned or not.
Segments are kept by the same lift check and rendered in the same way.

At the training resolution, the same regression compares 1{,}500 frames of R3 with 1{,}500 frames of the demonstrations between 15 steps before and 20 steps after a closure command.
It tells them apart with an AUC of 0.60 for both cameras.
R3's segments start up to 36 steps before the closure command, so the two sets also show different phases.
For a match in phase, each R3 frame is paired with a frame of a demonstration of the same task at the same number of steps from the closure command ($\pm2$ steps).
The 900 pairs lie from 19 steps before to 24 steps after the command (10th to 90th percentile).

Matched in this way, the AUC is 0.47 for the third-person camera and 0.53 for the wrist camera.
The first frame after the push against the demonstration's frame at the same step, with the hand about 2.6\,cm away, gives 0.53 and 0.52 at 128 pixels (300 segments).
So R3 covers pushed states before the grasp with corrections, as noise injected while demonstrating would~\cite{dart}, without teaching the closure to wait.

R3 against A tests whether the gain is low because the demonstrations do not cover pushed states.
R1 against R3 separates waiting for alignment from the correction.
R3 keeps 2{,}066 of 2{,}373 segments (87\%), pushed a median of 26 steps before the grasp command.
It closes a median of 22 steps after the push, at the demonstration's grasp command, 0.17\,cm off (90th percentile 0.79\,cm).
Training uses all of them (84{,}529 steps), 25.7\% of the training samples.

\paragraph{Evaluation.}
We evaluate A, R1, R2 and R3 on the 50 official initial states of each of tasks 0, 1, 4, 6 and 7, without pushes and with the breaking measure (push 1.0 in the four horizontal directions).
We also evaluate them with the probes of \cref{sec:supp-mech-probe} on 50 initial states each of tasks 0, 6 and 8 (\cref{tab:recov}).
The success without pushes covers these five tasks.
\begin{table*}[tp]
\centering
\small
\setlength{\tabcolsep}{1.8pt}
\begin{tabular}{@{}lrrrrrrrr@{}}
\toprule
& \multicolumn{2}{c}{A} & \multicolumn{2}{c}{R1} & \multicolumn{2}{c}{R2} & \multicolumn{2}{c}{R3} \\
\cmidrule(lr){2-3}\cmidrule(lr){4-5}\cmidrule(lr){6-7}\cmidrule(l){8-9}
Training seed & 1 & 2 & 1 & 2 & 1 & 2 & 1 & 2 \\
\midrule
Success without pushes (\%) & 92.8 & 85.6 & 80.0 & 58.4 & 64.0 & 75.2 & 62.8 & 58.0 \\
\quad R$\,-\,$A (pp) &  &  & $-12.8$ & $-27.2$ & $-28.8$ & $-10.4$ & $-30.0$ & $-27.6$ \\
 &  &  & \scriptsize[$-18.8$,\,$-7.2$] & \scriptsize[$-34.4$,\,$-20.0$] & \scriptsize[$-35.2$,\,$-22.4$] & \scriptsize[$-16.8$,\,$-4.0$] & \scriptsize[$-36.8$,\,$-23.2$] & \scriptsize[$-34.8$,\,$-20.0$] \\
\addlinespace[2pt]
\multicolumn{9}{@{}l}{\emph{Failure where the unpushed run succeeds (\%)}} \\
\quad Free motion & 26.3 & 29.7 & 29.1 & 21.9 & 28.1 & 30.9 & 33.3 & 27.1 \\
\quad Approach & 57.8 & 64.9 & 44.3 & 33.4 & 45.3 & 59.9 & 58.4 & 55.5 \\
\quad\quad R$\,-\,$A (pp) &  &  & $-13.5$ & $-31.4$ & $-12.5$ & $-5.0$ & $+0.6$ & $-9.4$ \\
 &  &  & \scriptsize[$-18.8$,\,$-8.0$] & \scriptsize[$-36.7$,\,$-26.0$] & \scriptsize[$-18.4$,\,$-6.8$] & \scriptsize[$-10.2$,\,$-0.0$] & \scriptsize[$-4.0$,\,$+5.3$] & \scriptsize[$-14.5$,\,$-4.3$] \\
\quad Grasp & 23.6 & 22.2 & 39.7 & 29.3 & 32.8 & 37.9 & 45.1 & 27.8 \\
Approach loss (pp) & 52.0 & 49.4 & 32.4 & 16.3 & 26.4 & 41.3 & 33.6 & 28.4 \\
\addlinespace[2pt]
\multicolumn{9}{@{}l}{\emph{First closure after an approach push}} \\
\quad Delay, median (steps) & 5 & 5 & 35 & 26 & 20 & 19 & 7 & 9 \\
\quad Lateral offset, median (cm) & 4.03 & 4.24 & 2.59 & 2.15 & 3.12 & 3.51 & 4.18 & 3.72 \\
\quad Object held (share of closures) & 0.42 & 0.35 & 0.84 & 0.89 & 0.61 & 0.52 & 0.38 & 0.52 \\
\addlinespace[2pt]
\multicolumn{9}{@{}l}{\emph{Closure probe: still closes with the object moved 2\,cm sideways (\%)}} \\
\quad All query states & 77.2 & 84.1 & 38.7 & 50.2 & 81.1 & 79.2 & 88.2 & 82.4 \\
\quad\quad R$\,-\,$A (pp) &  &  & $-38.5$ & $-34.0$ & $+4.2$ & $-5.0$ & $+11.0$ & $-2.2$ \\
 &  &  & \scriptsize[$-43.8$,\,$-33.0$] & \scriptsize[$-39.4$,\,$-28.4$] & \scriptsize[$-1.7$,\,$+10.1$] & \scriptsize[$-10.6$,\,$+0.7$] & \scriptsize[$+5.7$,\,$+16.2$] & \scriptsize[$-7.1$,\,$+2.9$] \\
\quad Within 1\,cm of the closure height & 79.9 & 94.1 & 45.4 & 53.8 & 90.8 & 91.7 & 95.2 & 91.9 \\
\quad More than 1\,cm above it & 73.9 & 78.2 & 29.4 & 43.0 & 72.8 & 69.3 & 79.2 & 75.6 \\
\quad\parbox[t]{3.4cm}{\raggedright Moved 1--2\,cm, runs that succeed unpushed} & 88.1 & 89.1 & 51.7 & 58.0 & 86.4 & 86.9 & 92.5 & 89.2 \\
\addlinespace[2pt]
\multicolumn{9}{@{}l}{\emph{Gain probe: commanded gain}} \\
\quad 1.0--1.6\,s before the closure & 0.134 & 0.129 & 0.143 & 0.105 & 0.116 & 0.089 & 0.147 & 0.143 \\
\quad 0.4--0.8\,s & 0.105 & 0.092 & 0.193 & 0.126 & 0.156 & 0.115 & 0.128 & 0.145 \\
\quad Last 0.5\,s & 0.066 & 0.082 & 0.200 & 0.133 & 0.155 & 0.118 & 0.101 & 0.117 \\
\bottomrule
\end{tabular}
\caption{\textbf{Retraining \oft with recovery segments} (\cref{sec:supp-mech-retrain}; two training seeds per group).
A: the same recipe without segments; R1: segments in which the gripper waits for alignment; R2: the same pushes with the closure at its usual height; R3: earlier pushes, corrected while the hand descends as in the demonstration, with the closure at the demonstrated time.
R$\,-\,$A: within a seed, with its 95\% interval over (task, initial state) clusters below it.}
\label{tab:recov}
\end{table*}

For both seeds R1 changes what the policy closes on.
With the object moved 2\,cm sideways it closes on 38.7 and 50.2\% of the probe states, against 77.2 and 84.1\% for A.
This holds both within 1\,cm of the closure height and above it, and among runs that succeed without pushes.
After an approach push R1 waits: it closes a median of 35 and 26 steps after the unpushed run, 2.59 and 2.15\,cm off instead of 4.03 and 4.24\,cm.
It holds the object in 0.84 and 0.89 of its closures, against 0.42 and 0.35.

For R1, the failure of an approach push where the unpushed run succeeds falls by 13.5 and 31.4\pp (23 and 48\%).
Its success without pushes falls by 12.8 and 27.2\pp, and pushes at the grasp fail 16.1 and 7.1\pp more often.
R2 leaves the closure cue as it is (81.1 and 79.2\%) but also closes late after an approach push (20 and 19 steps).
Its approach failure falls by 12.5 and 5.0\pp, so R1 minus R2 is $-1.0$\pp\ci{-6.5}{+4.7} and $-26.4$\pp\ci{-32.3}{-20.5} for the two seeds.

R2's closures within 2 steps of the unpushed one succeed 0.76 and 0.54 of the time, against 0.56 and 0.51 for A (R3: 0.53 and 0.58).
The gain in the probes rises in the last 0.8\,s for R1 (by 0.088 and 0.034 at 0.4 to 0.8\,s and 0.134 and 0.051 in the last 0.5\,s) and less for R2 (0.052 and 0.023; 0.090 and 0.036).
It does not rise at 1.0 to 1.6\,s for either (from $-0.040$ to $+0.009$).
Both R1 and R2 contain the back-off of a stalled hand described above; R3 has none.

R3 raises the gain in the probes 0.4 to 1.6\,s before the closure from 0.12 and 0.11 to 0.14 for the two seeds.
From this, the model of \cref{sec:supp-mech-model} expects the failure after pushes first re-observed 0.5 to 1.25\,s before the closure to fall by 3.3 and 7.2\pp, and that after an approach push by 2.7 and 5.6\pp.
Measured, the first changes by $+1.7$\pp\ci{-7.5}{+10.6} and $-0.6$\pp\ci{-10.5}{+9.7} and the second by $-2.7$\pp\ci{-7.8}{+2.8} and $-9.2$\pp\ci{-14.7}{-3.7}.

Like the model, these comparisons count the pushed branches in which the pushed and the unpushed run both close on the target with a measured misalignment, 82 to 93\% of those whose unpushed run succeeds.
Counted over all of them, as in \cref{tab:recov}, the change is $-0.8$ and $-6.0$\pp for the first and $+0.6$ and $-9.4$\pp at the approach.
After a push the gain rises less than in the probes (from 0.15 and 0.14 to 0.16 at the first re-observation, and not at the later queries).
With the gains measured after the pushes, the model gives $+0.6$ and $+1.1$\pp for the first.

R3 also succeeds 30.0 and 27.6\pp less often than A without pushes.
After an approach push it closes a median of 7 and 9 steps after the unpushed run (A: 5 and 5), and pushes at the grasp fail 21.5 and 5.6\pp more often than for A.
With the object moved 2\,cm sideways it closes on 88.2 and 82.4\% of the probe states (A: 77.2 and 84.1\%).

Under the instruction of task 1, two of the four R1 and R2 checkpoints often grasp an object of task 0 from the same scene first.
R2 with the first seed succeeds in 4 of the 50 episodes of task 1 without pushes and R1 with the second seed in 23, against 49 and 48 for A.
In 87 and 78\% of their failures the first object they grasp is the alphabet soup or the tomato sauce.
Both R3 checkpoints do the same (1 and 15 successes; 49 of 49 and 33 of 35 failures), while R1 with the first seed and R2 with the second do not.
Every recovery segment's instruction and grasped object belong to the same task.

The failure after a push is computed over the starts whose unpushed branch succeeds.
At these starts, failing approach pushes close next to an object of another task in 0.0 to 3.1\% of the failures for R1 and R2 and in 11.9 and 8.6\% for R3, against 6.6 and 6.9\% for A.
None of these failures of A and R3 occur in task 1.

Without pushes, the retrained checkpoints lose their success on different tasks (50 episodes each).
R1 with the first seed loses success on tasks 4 and 6 (33 and 26, against 48 and 45 for A).
R2 with the first seed loses it on task 1 and on task 0 (26, against 45).
R1 with the second seed loses success on task 1 and on tasks 0 and 6 (10 and 17, against 40 and 39).
R3 with the first seed loses success on task 1 and less on tasks 0, 4 and 6 (39, 39 and 32, against 45, 48 and 45).
R3 with the second seed loses success on tasks 0, 1 and 6 (20, 15 and 24, against 40, 48 and 39).
R2 with the second seed, in contrast, loses 1 to 11 episodes on each task.

\section{Three intuitive explanations}
\label{sec:supp-why}
\begin{figure*}[t]
\centering
\includegraphics[width=\linewidth]{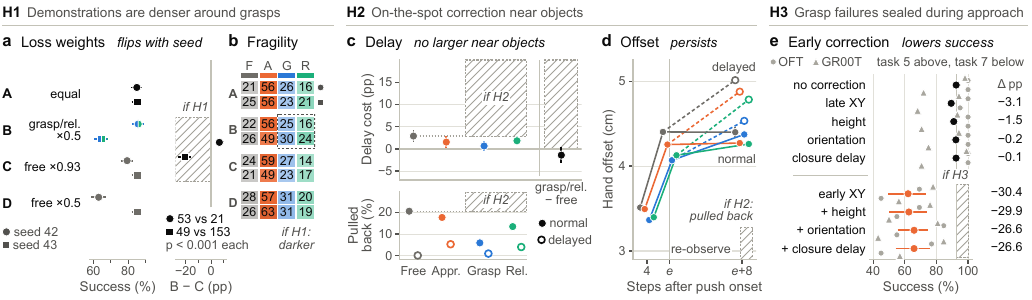}
\caption{\textbf{Three explanations, each tested against its own prediction.}
Hatched or dashed (``if H\#''): the prediction; italic after a title: the outcome; push 1.0 in (b)--(d).
(a)~Right: B$\,-\,$C, initial states solved only by B vs.\ only by C, McNemar $p$.
(b)~Pushed branches that fail when the unpushed branch succeeds (\%).
(c)~Dotted: the value in free motion; pulled back: offset 8 steps after the re-observation below 0.8 of its value there.
(d)~Median offset from N.
(e)~Dots: equal-weight mean of the four cells (gray); bars: interval of the difference to no correction.}
\label{fig:supp-why}
\end{figure*}
\begin{table*}[tp]
\centering
\small
\setlength{\tabcolsep}{4pt}
\begin{tabular}{@{}lp{3.0cm}p{4.0cm}p{4.1cm}p{4.4cm}@{}}
\toprule
& Explanation & Intervention & Prediction if true & Result \tabularnewline
\midrule
H1 & \raggedright Demonstrations are denser around grasps & \raggedright Halve the loss weight of grasp/release steps (B) or of free motion (C, D) & \raggedright Success drops more than after an equal cut of free motion (C), and the grasp of B becomes more fragile & \raggedright B vs.\ C 85.8 vs.\ 79.4\% (seed 42) and 64.6 vs.\ 85.4\% (seed 43); grasp fragility B$-$C $-1.9$\pp\ci{-4.4}{+0.7} and $+7.2$\pp\ci{+3.3}{+11.1}; holds in part for one seed, not supported \tabularnewline
\addlinespace[3pt]
H2 & \raggedright Near objects, the policy corrects small errors on the spot & \raggedright Delay visual feedback by 8 steps after the push, or hold only the wrist image & \raggedright Delay costs more at grasp and release than in free motion; the held wrist image costs more there & \raggedright $-1.4$\pp\ci{-3.1}{+0.3}; held wrist image $-2.4$\pp\ci{-4.3}{-0.5}; not supported \tabularnewline
\addlinespace[3pt]
H3 & \raggedright Grasp failures are sealed during the approach & \raggedright Learn a correction in windows before the closure (Sec.~4.3); steer the hand toward a reference pose during the approach & \raggedright From the approach on, corrections learn no more than at the grasp, while the free motion before it learns more & \raggedright On each object's own failures, yes: first object $+1.4$ and $+0.8$\pp at $-1.2$ and $-0.4$\,s vs.\ 14.3 and 14.0\pp in free motion (70 failures); second object $-2.5$ to $+2.1$ vs.\ 21.8\pp. Steering lowers success by 30.4\pp, and a push lets 37 to 61\% of failing branches succeed; holds in part \tabularnewline
\bottomrule
\end{tabular}
\caption{\textbf{Three intuitive explanations.}
H1 result: success of B and C and their difference in grasp fragility, for training seeds 42 and 43 (\cref{tab:h1succ,tab:h1con}).
H2 result: delay cost and cost of the held wrist image at grasp and release minus free motion (push 1.0; \cref{tab:h2,tab:fw}).
H3 result (\cref{sec:supp-h3}): learned rescue of the finer windows on each object's base failures, pooled over \oft, \pizf and \rynn; success change from early XY correction (\cref{fig:supp-why}e); pushed branches that succeed where the unpushed branch fails.}
\label{tab:why}
\end{table*}

\begin{table*}[tp]
\centering
\small
\setlength{\tabcolsep}{3.5pt}
\begin{tabular}{@{}rlrrccccccc@{}}
\toprule
& & & Grasp & \multicolumn{2}{c}{Share of actions (\%)} & \multicolumn{2}{c}{Actions per cm} & Density ratio & \multicolumn{2}{c}{Spread ratio} \\
\cmidrule(lr){5-6}\cmidrule(lr){7-8}\cmidrule(lr){10-11}
Task & & Demos & events & free & grasp/rel. & free & grasp & grasp/free & pre-grasp/free & grasp/free \\
\midrule
0 & soup and sauce in basket & 50 & 100 & $27.7$ & $6.8$ & $1.55$ & $4.29$ & $2.78$ & $1.12$ & $0.84$ \\
1 & cheese and butter in basket & 50 & 100 & $29.9$ & $7.7$ & $1.20$ & $4.92$ & $4.11$ & $1.24$ & $1.08$ \\
2 & stove on, moka pot on it & 50 & 50 & $46.3$ & $3.6$ & $1.39$ & $4.31$ & $3.10$ & $1.32$ & $1.17$ \\
3 & bowl in drawer, close it & 50 & 50 & $45.4$ & $4.1$ & $1.63$ & $3.68$ & $2.25$ & $0.77$ & $0.69$ \\
4 & two mugs on two plates & 50 & 100 & $44.6$ & $7.6$ & $1.43$ & $2.49$ & $1.74$ & $1.40$ & $1.17$ \\
5 & book in caddy & 50 & 50 & $30.2$ & $2.7$ & $1.63$ & $2.49$ & $1.53$ & $0.92$ & $0.87$ \\
6 & mug on plate, pudding right & 48 & 97 & $35.2$ & $6.7$ & $1.82$ & $3.43$ & $1.88$ & $1.30$ & $1.07$ \\
7 & soup and cheese in basket & 49 & 99 & $27.5$ & $7.5$ & $1.38$ & $4.74$ & $3.44$ & $1.00$ & $0.94$ \\
8 & both moka pots on stove & 50 & 101 & $41.6$ & $4.8$ & $1.68$ & $5.60$ & $3.34$ & $1.12$ & $1.05$ \\
9 & mug in microwave, close it & 50 & 51 & $66.3$ & $3.3$ & $1.62$ & $4.36$ & $2.68$ & $1.08$ & $0.95$ \\
\midrule
\multicolumn{2}{@{}l}{All tasks: total} & 497 & 798 & & & & & & & \\
\multicolumn{2}{@{}l}{Median over tasks} & & & & & & & $2.73$ & $1.12$ & $1.00$ \\
\multicolumn{2}{@{}l}{Range over tasks} & & & & & & & $1.53$--$4.11$ & $0.77$--$1.40$ & $0.69$--$1.17$ \\
\bottomrule
\end{tabular}
\caption{\textbf{H1: LIBERO-Long demonstrations the fine-tunes A--D were trained on}, per task (main-text task numbers).
Share of actions: supervised actions labeled free motion and grasp/release; the rest is ``other''.
Actions per cm: supervised actions per cm of end-effector travel; density ratio: grasp over free.
Spread ratio: free, the first 10 steps of the episode; pre-grasp, the 10 steps before the first grasp command on each object, aligned on the command; grasp, the five steps centered on it (per object, weighted by the number of demonstrations).}
\label{tab:demo}
\end{table*}

\begin{table*}[tp]
\centering
\small
\setlength{\tabcolsep}{6pt}
\begin{tabular}{@{}llccccccccccc@{}}
\toprule
& & \multicolumn{10}{c}{Task: successes of 50 initial states} & All tasks \\
\cmidrule(lr){3-12}
Seed & Group & 0 & 1 & 2 & 3 & 4 & 5 & 6 & 7 & 8 & 9 & (\%) \\
\midrule
42 & A & $48$ & $50$ & $50$ & $42$ & $47$ & $47$ & $45$ & $46$ & $9$ & $41$ & $85.0$ \\
 & B & $47$ & $48$ & $50$ & $47$ & $47$ & $46$ & $43$ & $43$ & $14$ & $44$ & $85.8$ \\
 & C & $42$ & $47$ & $49$ & $43$ & $48$ & $38$ & $38$ & $41$ & $4$ & $47$ & $79.4$ \\
 & D & $22$ & $8$ & $49$ & $37$ & $29$ & $49$ & $44$ & $32$ & $1$ & $44$ & $63.0$ \\
\addlinespace[3pt]
43 & A & $45$ & $49$ & $50$ & $43$ & $33$ & $49$ & $36$ & $48$ & $46$ & $28$ & $85.4$ \\
 & B & $31$ & $9$ & $50$ & $17$ & $38$ & $50$ & $6$ & $36$ & $50$ & $36$ & $64.6$ \\
 & C & $48$ & $50$ & $50$ & $40$ & $40$ & $32$ & $41$ & $48$ & $45$ & $33$ & $85.4$ \\
 & D & $44$ & $48$ & $50$ & $48$ & $22$ & $50$ & $35$ & $45$ & $49$ & $36$ & $85.4$ \\
\bottomrule
\end{tabular}
\caption{\textbf{H1: success of the fine-tunes A--D} after 10{,}000 training steps, for training seeds 42 and 43 (task numbers of the main text, named in \cref{tab:demo}). Last column: success over all 500 initial states.}
\label{tab:h1succ}
\end{table*}

\begin{table*}[tp]
\centering
\small
\setlength{\tabcolsep}{5pt}
\begin{tabular}{@{}llcccc@{}}
\toprule
Seed & Group & Free motion & Approach & Grasp & Release \\
\midrule
\multicolumn{6}{@{}l}{\textit{Conditional: pushed branches that fail when the unpushed branch succeeds (\%)}} \\
42 & A & $21.4$\,[$19.4$,\,$23.5$] {\footnotesize(416)} & $56.4$\,[$54.1$,\,$58.8$] {\footnotesize(414)} & $25.7$\,[$23.5$,\,$28.0$] {\footnotesize(414)} & $15.7$\,[$13.5$,\,$18.2$] {\footnotesize(321)} \\
 & B & $21.8$\,[$19.6$,\,$24.0$] {\footnotesize(415)} & $56.0$\,[$53.5$,\,$58.5$] {\footnotesize(415)} & $25.1$\,[$23.0$,\,$27.2$] {\footnotesize(412)} & $15.7$\,[$13.1$,\,$18.3$] {\footnotesize(318)} \\
 & C & $24.0$\,[$21.7$,\,$26.4$] {\footnotesize(393)} & $59.1$\,[$56.9$,\,$61.4$] {\footnotesize(391)} & $27.0$\,[$24.9$,\,$29.2$] {\footnotesize(391)} & $14.3$\,[$12.0$,\,$16.7$] {\footnotesize(306)} \\
 & D & $28.4$\,[$25.6$,\,$31.0$] {\footnotesize(313)} & $57.2$\,[$54.7$,\,$59.7$] {\footnotesize(312)} & $31.5$\,[$28.5$,\,$34.4$] {\footnotesize(312)} & $19.7$\,[$16.6$,\,$23.0$] {\footnotesize(216)} \\
\addlinespace[2pt]
43 & A & $24.7$\,[$22.4$,\,$27.0$] {\footnotesize(381)} & $56.3$\,[$53.9$,\,$58.7$] {\footnotesize(375)} & $23.3$\,[$20.6$,\,$26.0$] {\footnotesize(372)} & $21.2$\,[$18.0$,\,$24.2$] {\footnotesize(281)} \\
 & B & $26.3$\,[$23.4$,\,$29.3$] {\footnotesize(273)} & $49.2$\,[$46.0$,\,$52.3$] {\footnotesize(273)} & $30.5$\,[$26.8$,\,$34.2$] {\footnotesize(273)} & $23.9$\,[$19.9$,\,$28.2$] {\footnotesize(174)} \\
 & C & $20.8$\,[$18.6$,\,$23.0$] {\footnotesize(382)} & $48.6$\,[$45.7$,\,$51.5$] {\footnotesize(373)} & $23.2$\,[$20.5$,\,$26.0$] {\footnotesize(371)} & $16.8$\,[$14.2$,\,$19.4$] {\footnotesize(297)} \\
 & D & $25.7$\,[$23.1$,\,$28.2$] {\footnotesize(378)} & $62.6$\,[$60.1$,\,$65.0$] {\footnotesize(369)} & $31.4$\,[$28.4$,\,$34.3$] {\footnotesize(369)} & $18.6$\,[$15.4$,\,$22.0$] {\footnotesize(283)} \\
\addlinespace[4pt]
\multicolumn{6}{@{}l}{\textit{Unconditional perturbation loss (pp)}} \\
42 & A & $16.8$\,[$14.3$,\,$19.4$] {\footnotesize(450)} & $50.2$\,[$47.1$,\,$53.1$] {\footnotesize(448)} & $21.4$\,[$18.8$,\,$23.9$] {\footnotesize(448)} & $13.5$\,[$10.9$,\,$16.1$] {\footnotesize(335)} \\
 & B & $16.7$\,[$13.9$,\,$19.3$] {\footnotesize(450)} & $49.7$\,[$46.4$,\,$52.8$] {\footnotesize(449)} & $20.3$\,[$17.8$,\,$22.8$] {\footnotesize(449)} & $13.7$\,[$11.0$,\,$16.5$] {\footnotesize(336)} \\
 & C & $15.3$\,[$12.1$,\,$18.3$] {\footnotesize(450)} & $48.8$\,[$45.5$,\,$52.2$] {\footnotesize(444)} & $18.9$\,[$16.1$,\,$21.9$] {\footnotesize(444)} & $10.4$\,[$7.6$,\,$13.3$] {\footnotesize(330)} \\
 & D & $10.3$\,[$7.0$,\,$13.6$] {\footnotesize(450)} & $36.7$\,[$33.1$,\,$40.1$] {\footnotesize(446)} & $17.4$\,[$14.4$,\,$20.4$] {\footnotesize(446)} & $11.2$\,[$7.5$,\,$15.2$] {\footnotesize(258)} \\
\addlinespace[2pt]
43 & A & $14.4$\,[$11.2$,\,$17.6$] {\footnotesize(450)} & $42.5$\,[$38.7$,\,$46.4$] {\footnotesize(440)} & $13.9$\,[$10.7$,\,$17.0$] {\footnotesize(440)} & $15.7$\,[$12.3$,\,$19.1$] {\footnotesize(321)} \\
 & B & $6.2$\,[$2.9$,\,$9.4$] {\footnotesize(450)} & $24.0$\,[$20.3$,\,$27.5$] {\footnotesize(445)} & $11.2$\,[$7.7$,\,$14.6$] {\footnotesize(445)} & $8.8$\,[$4.3$,\,$13.3$] {\footnotesize(249)} \\
 & C & $10.3$\,[$7.1$,\,$13.6$] {\footnotesize(450)} & $37.6$\,[$33.8$,\,$41.2$] {\footnotesize(430)} & $14.8$\,[$11.6$,\,$17.9$] {\footnotesize(430)} & $11.8$\,[$8.7$,\,$15.1$] {\footnotesize(328)} \\
 & D & $15.1$\,[$11.9$,\,$18.3$] {\footnotesize(450)} & $48.0$\,[$44.0$,\,$51.7$] {\footnotesize(441)} & $20.7$\,[$17.1$,\,$24.2$] {\footnotesize(441)} & $13.3$\,[$10.1$,\,$16.6$] {\footnotesize(333)} \\
\bottomrule
\end{tabular}
\caption{\textbf{H1: per-phase fragility of the fine-tunes A--D} for training seeds 42 and 43 (push 1.0, normal feedback; the 50 official initial states of tasks 0--7 and 9, task~8 not included; 6{,}633 and 6{,}543 starts).
In parentheses: starts.
Intervals resample (task, initial state) clusters, the same clusters for every group of a seed.}
\label{tab:h1frag}
\end{table*}

\begin{table*}[tp]
\centering
\small
\setlength{\tabcolsep}{5pt}
\begin{tabular}{@{}lcccccc@{}}
\toprule
& \multicolumn{2}{c}{Seed 42} & \multicolumn{2}{c}{Seed 43} & \multicolumn{2}{c}{Mean of the two seeds} \\
\cmidrule(lr){2-3}\cmidrule(lr){4-5}\cmidrule(lr){6-7}
Contrast (pp) & Conditional & Unconditional & Conditional & Unconditional & Conditional & Unconditional \\
\midrule
Grasp, B$-$A & $-0.6$ & $-1.1$ & $+7.2$ & $-2.7$ & $+3.3$ & $-1.9$ \\
 & {\footnotesize[$-3.2$,\,$+2.0$]} & {\footnotesize[$-4.4$,\,$+2.2$]} & {\footnotesize[$+3.4$,\,$+10.8$]} & {\footnotesize[$-7.2$,\,$+1.9$]} & {\footnotesize[$+1.1$,\,$+5.4$]} & {\footnotesize[$-4.7$,\,$+0.9$]} \\
Grasp, B$-$C & $-1.9$ & $+1.4$ & $+7.2$ & $-3.6$ & $+2.7$ & $-1.1$ \\
 & {\footnotesize[$-4.4$,\,$+0.7$]} & {\footnotesize[$-2.1$,\,$+4.8$]} & {\footnotesize[$+3.3$,\,$+11.1$]} & {\footnotesize[$-8.1$,\,$+0.7$]} & {\footnotesize[$+0.3$,\,$+5.1$]} & {\footnotesize[$-3.8$,\,$+1.5$]} \\
Release, B$-$A & $0.0$ & $+0.2$ & $+2.7$ & $-6.9$ & $+1.3$ & $-3.4$ \\
 & {\footnotesize[$-2.8$,\,$+2.6$]} & {\footnotesize[$-2.9$,\,$+3.1$]} & {\footnotesize[$-1.9$,\,$+7.5$]} & {\footnotesize[$-12.0$,\,$-1.6$]} & {\footnotesize[$-1.4$,\,$+4.1$]} & {\footnotesize[$-6.3$,\,$-0.3$]} \\
Release, B$-$C & $+1.4$ & $+3.3$ & $+7.1$ & $-3.0$ & $+4.3$ & $+0.2$ \\
 & {\footnotesize[$-1.1$,\,$+3.9$]} & {\footnotesize[$0.0$,\,$+6.7$]} & {\footnotesize[$+2.6$,\,$+11.8$]} & {\footnotesize[$-8.0$,\,$+2.1$]} & {\footnotesize[$+1.9$,\,$+6.6$]} & {\footnotesize[$-2.7$,\,$+3.0$]} \\
Grasp$-$free, B$-$A & $-1.0$ & $-0.9$ & $+5.6$ & $+5.5$ & $+2.3$ & $+2.3$ \\
 & {\footnotesize[$-4.5$,\,$+2.6$]} & {\footnotesize[$-4.3$,\,$+2.6$]} & {\footnotesize[$+1.0$,\,$+9.9$]} & {\footnotesize[$+1.6$,\,$+9.3$]} & {\footnotesize[$-0.4$,\,$+5.1$]} & {\footnotesize[$-0.4$,\,$+5.0$]} \\
Grasp$-$free, B$-$C & $+0.4$ & $0.0$ & $+1.8$ & $+0.6$ & $+1.1$ & $+0.3$ \\
 & {\footnotesize[$-3.1$,\,$+3.9$]} & {\footnotesize[$-3.6$,\,$+3.5$]} & {\footnotesize[$-2.5$,\,$+5.9$]} & {\footnotesize[$-3.4$,\,$+4.4$]} & {\footnotesize[$-1.6$,\,$+3.7$]} & {\footnotesize[$-2.3$,\,$+2.9$]} \\
Release$-$free, B$-$A & $-0.4$ & $+0.3$ & $+1.1$ & $+1.3$ & $+0.3$ & $+0.8$ \\
 & {\footnotesize[$-4.2$,\,$+3.3$]} & {\footnotesize[$-3.7$,\,$+4.5$]} & {\footnotesize[$-4.5$,\,$+6.8$]} & {\footnotesize[$-4.0$,\,$+6.7$]} & {\footnotesize[$-3.0$,\,$+3.9$]} & {\footnotesize[$-2.5$,\,$+4.2$]} \\
Release$-$free, B$-$C & $+3.7$ & $+1.9$ & $+1.6$ & $+1.2$ & $+2.6$ & $+1.6$ \\
 & {\footnotesize[$0.0$,\,$+7.3$]} & {\footnotesize[$-2.4$,\,$+6.5$]} & {\footnotesize[$-4.0$,\,$+7.3$]} & {\footnotesize[$-4.5$,\,$+6.5$]} & {\footnotesize[$-0.6$,\,$+5.9$]} & {\footnotesize[$-1.7$,\,$+4.9$]} \\
\addlinespace[3pt]
Free, D$-$A & $+7.0$ & $-6.6$ & $+1.0$ & $+0.7$ & $+4.0$ & $-2.9$ \\
 & {\footnotesize[$+3.9$,\,$+10.0$]} & {\footnotesize[$-10.7$,\,$-2.5$]} & {\footnotesize[$-1.9$,\,$+3.8$]} & {\footnotesize[$-3.7$,\,$+5.3$]} & {\footnotesize[$+1.8$,\,$+6.1$]} & {\footnotesize[$-6.2$,\,$+0.3$]} \\
Free$-$grasp, D$-$A & $+1.2$ & $-2.6$ & $-7.1$ & $-6.0$ & $-2.9$ & $-4.3$ \\
 & {\footnotesize[$-3.0$,\,$+5.5$]} & {\footnotesize[$-6.6$,\,$+1.6$]} & {\footnotesize[$-10.8$,\,$-3.3$]} & {\footnotesize[$-9.6$,\,$-2.5$]} & {\footnotesize[$-5.9$,\,$0.0$]} & {\footnotesize[$-7.1$,\,$-1.5$]} \\
\bottomrule
\end{tabular}
\caption{\textbf{H1: contrasts of the per-phase fragility} (\cref{tab:h1frag}; interval below each value, paired by initial state).
H1 predicts positive values for the eight contrasts of B; the last two rows test whether halving the free-motion weight (D) makes free motion more fragile.
Mean of the two seeds: the two seeds' contrasts averaged, with intervals from resampling the (task, initial state) clusters of both seeds together.}
\label{tab:h1con}
\end{table*}

\begin{table*}[tp]
\centering
\small
\setlength{\tabcolsep}{5pt}
\begin{tabular}{@{}llccccccc@{}}
\toprule
& & \multicolumn{4}{c}{Delay cost per phase} & H2 & Approach & Equal-weight \\
\cmidrule(lr){3-6}
Policy & Push & Free motion & Approach & Grasp & Release & contrast & $-$ free & mean \\
\midrule
Pooled (40 cells) & 0.5 & $+1.1$ & $+1.6$ & $+0.2$ & $+0.1$ & $-0.7$ & $+0.3$ & $-1.1$ \\
 & & \footnotesize[$-0.2$,\,$+2.4$] & \footnotesize[$+0.6$,\,$+2.6$] & \footnotesize[$-0.4$,\,$+0.7$] & \footnotesize[$-0.4$,\,$+0.6$] & \footnotesize[$-2.0$,\,$+0.6$] & \footnotesize[$-1.3$,\,$+1.9$] & \footnotesize[$-3.2$,\,$+1.1$] \\
 & 1.0 & $+2.9$ & $+1.5$ & $+0.7$ & $+1.8$ & $-1.4$ & $-1.4$ & $-1.4$ \\
 & & \footnotesize[$+1.6$,\,$+4.2$] & \footnotesize[$+0.2$,\,$+2.9$] & \footnotesize[$-0.4$,\,$+1.8$] & \footnotesize[$+0.8$,\,$+2.8$] & \footnotesize[$-3.1$,\,$+0.3$] & \footnotesize[$-3.3$,\,$+0.4$] & \footnotesize[$-3.8$,\,$+1.0$] \\
\addlinespace[2pt]
\oft & 0.5 & $+1.4$ & $+1.9$ & $+0.3$ & $+0.2$ & $-1.0$ & $-0.1$ & $-2.2$ \\
 & & \footnotesize[$-0.9$,\,$+3.7$] & \footnotesize[$0.0$,\,$+3.9$] & \footnotesize[$-0.4$,\,$+1.0$] & \footnotesize[$-0.5$,\,$+0.8$] & \footnotesize[$-3.2$,\,$+1.2$] & \footnotesize[$-3.7$,\,$+3.4$] & \footnotesize[$-5.8$,\,$+1.4$] \\
 & 1.0 & $+3.1$ & $+1.9$ & $-0.1$ & $+1.4$ & $-2.2$ & $-1.5$ & $-2.7$ \\
 & & \footnotesize[$+0.7$,\,$+5.5$] & \footnotesize[$-0.4$,\,$+4.2$] & \footnotesize[$-1.6$,\,$+1.5$] & \footnotesize[$-0.1$,\,$+2.9$] & \footnotesize[$-5.0$,\,$+0.6$] & \footnotesize[$-5.5$,\,$+2.6$] & \footnotesize[$-5.9$,\,$+0.5$] \\
\addlinespace[2pt]
\piz & 0.5 & $-0.2$ & $+1.5$ & $+1.3$ & $+0.4$ & $+1.8$ & $+1.4$ & $+2.4$ \\
 & & \footnotesize[$-4.1$,\,$+3.7$] & \footnotesize[$-2.2$,\,$+5.1$] & \footnotesize[$-1.8$,\,$+4.4$] & \footnotesize[$-2.3$,\,$+3.0$] & \footnotesize[$-3.1$,\,$+6.7$] & \footnotesize[$-3.0$,\,$+5.7$] & \footnotesize[$-4.0$,\,$+8.8$] \\
 & 1.0 & $+2.2$ & $+1.9$ & $+3.3$ & $+3.7$ & $+2.0$ & $-0.7$ & $+2.4$ \\
 & & \footnotesize[$-1.5$,\,$+5.8$] & \footnotesize[$-1.7$,\,$+5.5$] & \footnotesize[$-0.5$,\,$+7.1$] & \footnotesize[$-0.6$,\,$+8.0$] & \footnotesize[$-3.4$,\,$+7.4$] & \footnotesize[$-4.6$,\,$+3.2$] & \footnotesize[$-5.4$,\,$+10.1$] \\
\addlinespace[2pt]
\pizf & 0.5 & $+0.6$ & $+2.0$ & $-0.2$ & $-0.2$ & $-0.4$ & $+1.8$ & $-2.0$ \\
 & & \footnotesize[$-1.4$,\,$+2.7$] & \footnotesize[$+0.5$,\,$+3.4$] & \footnotesize[$-1.5$,\,$+1.1$] & \footnotesize[$-0.7$,\,$+0.4$] & \footnotesize[$-2.4$,\,$+1.7$] & \footnotesize[$-0.1$,\,$+3.7$] & \footnotesize[$-5.9$,\,$+1.9$] \\
 & 1.0 & $+1.9$ & $+0.6$ & $+0.1$ & $+1.2$ & $-1.4$ & $-2.2$ & $-2.5$ \\
 & & \footnotesize[$-0.3$,\,$+4.0$] & \footnotesize[$-2.6$,\,$+3.7$] & \footnotesize[$-2.5$,\,$+2.7$] & \footnotesize[$-0.5$,\,$+2.9$] & \footnotesize[$-4.3$,\,$+1.5$] & \footnotesize[$-5.8$,\,$+1.5$] & \footnotesize[$-5.9$,\,$+0.9$] \\
\addlinespace[2pt]
\groot & 0.5 & $+1.7$ & $+0.4$ & $+0.2$ & $+0.4$ & $-1.3$ & $-1.4$ & $-2.4$ \\
 & & \footnotesize[$-1.1$,\,$+4.5$] & \footnotesize[$-1.6$,\,$+2.4$] & \footnotesize[$-1.2$,\,$+1.7$] & \footnotesize[$-1.0$,\,$+1.9$] & \footnotesize[$-4.0$,\,$+1.4$] & \footnotesize[$-4.9$,\,$+2.1$] & \footnotesize[$-7.3$,\,$+2.6$] \\
 & 1.0 & $+3.8$ & $+2.1$ & $+0.6$ & $+2.3$ & $-2.2$ & $-1.2$ & $-2.8$ \\
 & & \footnotesize[$+1.1$,\,$+6.5$] & \footnotesize[$-0.3$,\,$+4.5$] & \footnotesize[$-1.4$,\,$+2.6$] & \footnotesize[$+0.4$,\,$+4.2$] & \footnotesize[$-6.1$,\,$+1.8$] & \footnotesize[$-4.8$,\,$+2.3$] & \footnotesize[$-8.5$,\,$+2.9$] \\
\bottomrule
\end{tabular}
\caption{\textbf{H2: cost of delaying visual feedback by 8 steps after the push} (pp, DerSimonian--Laird over policy--task cells, interval below each value).
Delay cost: perturbation loss with delayed feedback minus that with normal feedback.
H2 contrast: mean delay cost at the grasp and the release minus that in free motion; H2 predicts a positive value.
Equal-weight mean: unweighted mean of the per-cell contrasts, with an interval that treats the cells as a random sample.}
\label{tab:h2}
\end{table*}

\begin{table*}[tp]
\centering
\small
\setlength{\tabcolsep}{5pt}
\begin{tabular}{@{}llrccccc@{}}
\toprule
& & & \multicolumn{3}{c}{Median hand offset from N (cm)} & \multicolumn{2}{c}{Offset below 0.8 of step $e$ (\%)} \\
\cmidrule(lr){4-6}\cmidrule(lr){7-8}
Phase & Push & Pairs & step $e$ & $e{+}8$, normal & $e{+}8$, delayed & normal & delayed \\
\midrule
Free motion & 0.5 & 8{,}000 & $2.3$ & $2.4$ & $2.6$ & $22$ & $0$ \\
 & 1.0 & 8{,}000 & $4.4$ & $4.4$ & $5.0$ & $21$ & $0$ \\
\addlinespace[2pt]
Approach & 0.5 & 7{,}816 & $2.2$ & $2.2$ & $2.5$ & $22$ & $6$ \\
 & 1.0 & 7{,}816 & $4.3$ & $4.3$ & $4.9$ & $18$ & $5$ \\
\addlinespace[2pt]
Grasp & 0.5 & 7{,}816 & $2.0$ & $2.1$ & $2.2$ & $11$ & $3$ \\
 & 1.0 & 7{,}816 & $4.1$ & $4.4$ & $4.5$ & $6$ & $1$ \\
\addlinespace[2pt]
Release & 0.5 & 6{,}236 & $2.1$ & $2.2$ & $2.4$ & $12$ & $4$ \\
 & 1.0 & 6{,}236 & $4.1$ & $4.2$ & $4.8$ & $13$ & $4$ \\
\bottomrule
\end{tabular}

\vspace{6pt}
\begin{tabular}{@{}lcccc@{}}
\toprule
Policy (push 1.0) & Free motion & Approach & Grasp & Release \\
\midrule
\oft & $23$ ($4.5$\,/\,$5.1$) & $19$ ($4.4$\,/\,$5.0$) & $7$ ($4.4$\,/\,$4.6$) & $15$ ($4.1$\,/\,$4.7$) \\
\piz & $18$ ($4.4$\,/\,$5.0$) & $15$ ($4.2$\,/\,$4.8$) & $4$ ($4.3$\,/\,$4.5$) & $15$ ($4.2$\,/\,$4.8$) \\
\pizf & $19$ ($4.3$\,/\,$5.0$) & $15$ ($4.1$\,/\,$4.8$) & $3$ ($4.4$\,/\,$4.6$) & $12$ ($4.1$\,/\,$4.7$) \\
\groot & $23$ ($4.5$\,/\,$5.0$) & $21$ ($4.4$\,/\,$4.9$) & $10$ ($4.4$\,/\,$4.5$) & $11$ ($4.5$\,/\,$4.9$) \\
\bottomrule
\end{tabular}
\caption{\textbf{Does the policy pull the hand back after it looks again?} (all pushed pairs, medians).
At step $e$ the normal and the delayed pushed branches are still identical; the normal branch then queries the policy and acts for 8 steps, the delayed branch replays N's actions for 8 steps.
Bottom: per policy at push 1.0, share of pairs whose normal-feedback offset at $e{+}8$ is below 0.8 of its value at step $e$, with the median offsets at $e{+}8$ (normal\,/\,delayed, cm).}
\label{tab:offset}
\end{table*}

\begin{table*}[tp]
\centering
\small
\setlength{\tabcolsep}{5pt}
\begin{tabular}{@{}lccccc@{}}
\toprule
& Held image & \multicolumn{2}{c}{Perturbation loss} & \multicolumn{2}{c}{Cost of the held image} \\
\cmidrule(lr){3-4}\cmidrule(lr){5-6}
(a) Phase & alone (N $-$ W) & live image & held image & all tasks & six bit-exact tasks \\
\midrule
Free motion & $+1.0$ & $+8.8$ & $+11.4$ & $+2.3$ & $+2.8$ \\
 & \footnotesize[$-0.2$,\,$+2.1$] & \footnotesize[$+6.5$,\,$+11.2$] & \footnotesize[$+8.6$,\,$+14.2$] & \footnotesize[$+0.8$,\,$+3.7$] & \footnotesize[$+0.9$,\,$+4.7$] \\
Approach & $+0.3$ & $+31.0$ & $+33.5$ & $+2.6$ & $+1.8$ \\
 & \footnotesize[$-0.5$,\,$+1.1$] & \footnotesize[$+25.0$,\,$+37.0$] & \footnotesize[$+28.1$,\,$+38.8$] & \footnotesize[$+1.0$,\,$+4.2$] & \footnotesize[$+0.1$,\,$+3.4$] \\
Grasp & $+0.1$ & $+13.2$ & $+12.6$ & $+0.2$ & $+0.4$ \\
 & \footnotesize[$-0.6$,\,$+0.8$] & \footnotesize[$+10.5$,\,$+16.0$] & \footnotesize[$+10.1$,\,$+15.1$] & \footnotesize[$-1.0$,\,$+1.5$] & \footnotesize[$-1.0$,\,$+1.8$] \\
Release & $0.0$ & $+7.2$ & $+7.9$ & $0.0$ & $+1.0$ \\
 & \footnotesize[$-0.5$,\,$+0.5$] & \footnotesize[$+5.2$,\,$+9.1$] & \footnotesize[$+5.8$,\,$+10.0$] & \footnotesize[$-0.5$,\,$+0.5$] & \footnotesize[$+0.1$,\,$+1.9$] \\
\midrule
Grasp/release $-$ free & $-0.7$ & -- & -- & $-2.4$ & $-2.4$ \\
 & \footnotesize[$-2.0$,\,$+0.5$] &  &  & \footnotesize[$-4.3$,\,$-0.5$] & \footnotesize[$-4.8$,\,$-0.1$] \\
Approach $-$ free & $-0.8$ & -- & -- & $+0.5$ & $-0.6$ \\
 & \footnotesize[$-2.0$,\,$+0.4$] &  &  & \footnotesize[$-1.5$,\,$+2.5$] & \footnotesize[$-2.7$,\,$+1.5$] \\
\bottomrule
\end{tabular}

\vspace{6pt}
\begin{tabular}{@{}lcccccc@{}}
\toprule
& \multicolumn{4}{c}{Cost of the held image} & Grasp/release & Approach \\
\cmidrule(lr){2-5}
(b) Policy & Free motion & Approach & Grasp & Release & $-$ free & $-$ free \\
\midrule
\oft & $+0.9$ & $+2.7$ & $+0.8$ & $0.0$ & $-0.7$ & $+1.5$ \\
 & \footnotesize[$-1.5$,\,$+3.3$] & \footnotesize[$+0.4$,\,$+5.0$] & \footnotesize[$-0.3$,\,$+2.0$] & \footnotesize[$-0.9$,\,$+0.9$] & \footnotesize[$-3.0$,\,$+1.7$] & \footnotesize[$-2.1$,\,$+5.1$] \\
\piz & $+3.0$ & $+3.9$ & $-0.1$ & $-0.6$ & $-3.5$ & $+1.4$ \\
 & \footnotesize[$-1.6$,\,$+7.6$] & \footnotesize[$+0.6$,\,$+7.3$] & \footnotesize[$-4.1$,\,$+3.8$] & \footnotesize[$-2.7$,\,$+1.5$] & \footnotesize[$-9.0$,\,$+2.0$] & \footnotesize[$-3.1$,\,$+6.0$] \\
\pizf & $+2.2$ & $+2.6$ & $0.0$ & $+0.4$ & $-2.5$ & $+0.3$ \\
 & \footnotesize[$-0.1$,\,$+4.6$] & \footnotesize[$-0.8$,\,$+5.9$] & \footnotesize[$-3.1$,\,$+3.0$] & \footnotesize[$-0.5$,\,$+1.3$] & \footnotesize[$-6.3$,\,$+1.3$] & \footnotesize[$-3.1$,\,$+3.6$] \\
\groot & $+3.6$ & $+1.2$ & $-1.3$ & $+0.6$ & $-3.3$ & $-1.7$ \\
 & \footnotesize[$+0.3$,\,$+7.0$] & \footnotesize[$-3.5$,\,$+5.8$] & \footnotesize[$-4.5$,\,$+2.0$] & \footnotesize[$-1.0$,\,$+2.1$] & \footnotesize[$-7.7$,\,$+1.0$] & \footnotesize[$-6.8$,\,$+3.4$] \\
\bottomrule
\end{tabular}
\caption{\textbf{H2: holding the wrist image for 0.4\,s after the chunk} (push 1.0; pp; DerSimonian--Laird over policy--task cells; interval below each value; 7{,}467 starts in 40 cells, of which 4{,}517 starts in 24 cells on the six bit-exact tasks).
W: no push, held image; PW: the four pushes of \cref{fig:supp-breaking}, held image.
Held image alone: success of N minus that of W.
Cost of the held image: perturbation loss with the held image minus that with live images, per start.
(b) all tasks, 10 cells per policy.}
\label{tab:fw}
\end{table*}

\begin{table*}[tp]
\centering
\small
\setlength{\tabcolsep}{5pt}
\begin{tabular}{@{}lccccrr@{}}
\toprule
& \multicolumn{2}{c}{\groot} & \multicolumn{2}{c}{\oft} & Equal-weight & Difference to \\
\cmidrule(lr){2-3}\cmidrule(lr){4-5}
Condition & task 5 & task 7 & task 5 & task 7 & success (\%) & no correction (pp) \\
\midrule
No correction & 102/104 & 115/160 & 13/13 & 20/20 & $92.5$ & -- \\
Late XY & 98/104 & 109/160 & 13/13 & 19/20 & $89.3$ & $-3.1$ \\
Height only & 97/104 & 113/160 & 13/13 & 20/20 & $91.0$ & $-1.5$ \\
Orientation only & 98/104 & 120/160 & 13/13 & 20/20 & $92.3$ & $-0.2$ \\
Closure delay only & 103/104 & 113/160 & 13/13 & 20/20 & $92.4$ & $-0.1$ \\
\addlinespace[2pt]
Early XY & 81/104 & 90/160 & 9/13 & 9/20 & $62.1$ & $-30.4$\,[$-42.9$,\,$-19.1$] \\
Early XY + height & 79/104 & 80/160 & 9/13 & 11/20 & $62.5$ & $-29.9$\,[$-42.3$,\,$-18.6$] \\
Early XY + orientation & 84/104 & 69/160 & 11/13 & 11/20 & $65.9$ & $-26.6$\,[$-37.1$,\,$-17.6$] \\
Early XY + closure delay & 88/104 & 91/160 & 10/13 & 9/20 & $65.9$ & $-26.6$\,[$-38.2$,\,$-16.4$] \\
\bottomrule
\end{tabular}
\caption{\textbf{Correcting the hand during the approach (H3, \cref{fig:supp-why}e).}
Successes over evaluations in each policy--task cell (66 of 80 policy--initial-state units, 2{,}673 evaluations; \groot is evaluated with 8 noise seeds per initial state, \oft with one); equal-weight success: mean of the four cells; difference: equal-weight mean minus that of no correction, with an interval for early XY and its combinations.
Early: 8 steps 1.0 to 0.65\,s before the closure; late: from the closure on.}
\label{tab:h3}
\end{table*}

\begin{table*}[tp]
\centering
\small
\setlength{\tabcolsep}{4pt}
\begin{tabular}{@{}lp{8.3cm}lcrrrr@{}}
\toprule
& & & Logged & \multicolumn{4}{c}{Failures (of 12; all: of 36)} \\
\cmidrule(lr){5-8}
& Perturbation and definition & Commanded size & as applied & A & G & C & all \\
\midrule
p01 & \textbf{Reverse translation:} hand moved 4.0\,cm along the end effector's local $-z$ axis & 3.2--4.6\,cm & yes & 1 & 1 & 0 & 2 \\
p02 & \textbf{Lateral offset:} hand moved 2.5\,cm along the local $y$ axis, random sign & 2.0--3.0\,cm & yes & 0 & 0 & 0 & 0 \\
p03 & \textbf{Forward-axis rotation:} hand rotated 0.1875\,rad (10.7$^\circ$) about the local $z$ axis, random sign & 8.6--12.7$^\circ$ & yes & 0 & 0 & 0 & 0 \\
p04 & \textbf{Lateral-axis rotation:} hand rotated 0.3\,rad (17.2$^\circ$) about the local $y$ axis, random sign & 13.9--20.3$^\circ$ & yes & 3 & 1 & 0 & 4 \\
p05 & \textbf{Inverted gripper:} gripper command inverted & -- & yes & 6 & 0 & 7 & 13 \\
p06 & \textbf{Joint noise:} random offset per joint ($\sigma$ 0.04\,rad, at most 0.08, peak at least 0.05), reached linearly over the cycle & peak 0.051--0.079\,rad & yes & 2 & 1 & 0 & 3 \\
p07 & \textbf{One distractor moved:} a non-target object moved by hand & not logged & no & 1 & 0 & 2 & 3 \\
p08 & \textbf{Two distractors moved:} two non-target objects moved by hand & not logged & no & 3 & 1 & 1 & 5 \\
\midrule
\multicolumn{4}{@{}l}{All perturbations (96 rollouts per phase, 288 in total)} & 16 & 4 & 10 & 30 \\
\bottomrule
\end{tabular}
\caption{\textbf{Real-robot perturbations} (\pizf on the left arm of a bimanual Franka; 4 tasks $\times$ 3 repeats per perturbation and phase).
p01--p06 are executed as one cycle of 10 actions (0.5\,s at 20\,Hz) before the policy acts again.
The sizes of p01--p04 are the nominal value times a factor drawn uniformly from [0.8, 1.2] per rollout; ``Commanded size'': the logged range over the 36 rollouts; the measured displacement of the hand is smaller (\cref{sec:supp-real}).
A, G, C: approach, grasp and carry.}
\label{tab:real}
\end{table*}
Sec.~5 of the main paper explains why the approach is fragile.
Most of the offset of an approach push is still there when the gripper closes, because the closed loop removes it slowly and the closure does not wait for alignment.
This section tests three intuitive explanations of why the gripper events matter less than assumed, each with an intervention whose outcome it predicts (\cref{tab:why,fig:supp-why}).

H1: demonstrations are denser around grasps, so the policy is well trained there.
H2: near objects the policy corrects small errors on the spot from what it sees.
H3: grasp failures are already sealed during the approach.
H1 and H2 are not supported, and H3 holds in part.
From the late approach on, corrections learn little on the failures at either object, and few of these failures occur at the first.
Most failures are not sealed: a push often lets the run succeed.

\subsection{H1: demonstrations are dense around grasps}
\label{sec:supp-h1}
A policy trained on demonstrations that hold more samples near grasps sees the grasp more often and may be well trained there.
If so, reducing the loss weight of grasp steps should hurt more than an equal reduction elsewhere, and should make the grasp more fragile to the pushes of Sec.~3.2 of the main paper.

\paragraph{Demonstrations.}
The fine-tunes are trained on 497 human demonstrations of the ten LIBERO-Long tasks (48 to 50 per task; \cref{tab:demo}).
Per centimeter of hand travel, the five actions centered on a grasp command are 1.53 to 4.11 times as dense as free motion (median 2.73).
The spread is the across-demonstration standard deviation of the translation action, averaged over $x,y,z$ and over aligned steps.

Aligned on the grasp command, the actions of different demonstrations spread 0.69 to 1.17 times as much as in the first ten steps of the episode (median 1.00).
The first ten steps are taken from the demonstrations in which they are free motion.
In the ten steps before the command the actions spread 0.77 to 1.40 times as much (median 1.12).
The demonstrations are thus denser near grasps, but not more uniform there.

Across the ten tasks, a denser grasp goes with a less fragile grasp, as H1 predicts, but not with a grasp that is less fragile than free motion.
The Spearman correlation between a task's density ratio and its grasp loss at push 1.0 (\cref{fig:supp-breaking}a, mean over the four policies) is $-0.56$ ($p=0.09$; $-0.38$ to $-0.54$ for single policies).
With its grasp loss minus its free-motion loss, the correlation is $-0.13$ ($p=0.73$; $-0.32$ to $+0.24$).

\paragraph{Fine-tuning A--D.}
We fine-tune \oft from the OpenVLA base model~\cite{openvla} on all ten LIBERO-Long tasks with an L1 loss.
Every supervised action carries the weight of its class: other, free motion (gripper open, every object farther than 12\,cm), or grasp/release (the five actions centered on a gripper command).
Free motion covers 38.78\% of the supervised actions, grasps and releases 5.55\% and other actions 55.68\%.

The class weights (other, free motion, grasp/release) are $(1, 1, 1)$ for A, $(1, 1, 0.5)$ for B, $(1, 0.928, 1)$ for C and $(1, 0.5, 1)$ for D.
B and C remove the same expected weight (2.8\% of the total) from different phases.
Training uses LoRA with rank 32, a batch of 2 with 8 accumulation steps (effective batch 16) and 10{,}000 steps in total.
The learning rate of $5\times10^{-4}$ is multiplied by 0.1 after 7{,}000 steps.
Each group is trained once with training seed 42 and once with 43.

Each model is evaluated once on the 50 official initial states of each task (\cref{tab:h1succ}, \cref{fig:supp-why}a).
After 10{,}000 steps with seed 42, A, B and C solve every task except task~8 in 38 to 50 of 50 episodes and task~8 in 4 to 14.
With this seed, D solves a task in 1 to 49 of 50 episodes.
With seed 43, A, C and D solve a task in 22 to 50 of 50 episodes and B in 6 to 50.

With seed 42, B (85.8\%) succeeds more often than C (79.4\%) and matches A (85.0\%), and halving the weight of free motion costs 22.0\pp (D, 63.0\%).
On the same 500 initial states, 53 succeed only with B and 21 only with C (exact McNemar $p<0.001$; B$\,-\,$C $+6.4$\pp\ci{+3.1}{+9.8}, Newcombe interval).
B$\,-\,$A is $+0.8$\pp\ci{-2.0}{+3.6}, C$\,-\,$A $-5.6$\pp\ci{-9.2}{-2.1} and D$\,-\,$A $-22.0$\pp\ci{-26.4}{-17.5}.

With seed 43 the comparison reverses: A, C and D each solve 85.4\% and B 64.6\%.
Here 49 initial states succeed only with B and 153 only with C ($p<0.001$; B$\,-\,$C $-20.8$\pp\ci{-26.0}{-15.5}).
B$\,-\,$A is $-20.8$\pp\ci{-25.7}{-15.7}, and C$\,-\,$A and D$\,-\,$A are both $0.0$\pp\ci{-4.1}{+4.1}.

Which class weight costs success thus changes with the training seed.
Between the two seeds B changes by $-21.2$ and D by $+22.4$\pp, A and C by $+0.4$ and $+6.0$\pp.
B is below C with seed 43, as H1 predicts, but not with seed 42.
The fine-tunes are weaker than the official checkpoint (85.0\% and 85.4\% for the two seeds of A vs.\ 93.6\%; within one renderer in \cref{sec:supp-exec}).

\paragraph{Per-phase fragility.}
The decisive prediction concerns fragility: if H1 holds, the grasp of B should become more fragile to the pushes.
We repeat the breaking measure (push 1.0, normal feedback) on A--D of both seeds, with the 50 official initial states of tasks 0--7 and 9 (6{,}633 and 6{,}543 starts for seeds 42 and 43; \cref{tab:h1frag}).
Each seed is analyzed on its own.

The unpushed branch succeeds in 93.1, 92.6, 88.8 and 72.1\% of the starts of A, B, C and D for seed 42 and in 85.3, 62.5, 86.9 and 84.0\% for seed 43.
D of seed 42 and B of seed 43 lie below the other six models (84.0 to 93.1\%), and a branch that already fails cannot lose success.
We therefore count the pushed branches that fail when the unpushed branch succeeds (\emph{conditional fragility}, \cref{fig:supp-why}b).
\Cref{tab:h1frag} also gives the perturbation loss of Sec.~3.2 of the main paper (unconditional).

In all eight models the approach is the most fragile phase (conditional, 48.6 to 62.6\%) and the release the least (14.3 to 23.9\%), with free motion and the grasp in between (20.8 to 31.5\%).
For seed 42, halving the weight of grasp and release steps does not make these phases more fragile (\cref{tab:h1con}).
At the grasp, B$\,-\,$C is $-1.9$\pp\ci{-4.4}{+0.7} (conditional) and $+1.4$\pp\ci{-2.1}{+4.8} (unconditional), and relative to free motion $+0.4$\pp\ci{-3.1}{+3.9} and 0.0\pp\ci{-3.6}{+3.5}.

H1 predicts eight contrasts of B to be positive.
For seed 42, two of them exclude zero, with $p=0.049$ each: release$\,-\,$free, B$\,-\,$C, $+3.7$\pp\ci{0.0}{+7.3} (conditional), and release, B$\,-\,$C, $+3.3$\pp\ci{0.0}{+6.7} (unconditional).
All others include zero under both measures.

For seed 43, whose B is the weakest model, four are positive under the conditional measure.
They are grasp, B$\,-\,$A $+7.2$\pp\ci{+3.4}{+10.8} and B$\,-\,$C $+7.2$\pp\ci{+3.3}{+11.1}; release, B$\,-\,$C $+7.1$\pp\ci{+2.6}{+11.8}; and grasp$\,-\,$free, B$\,-\,$A $+5.6$\pp\ci{+1.0}{+9.9}.
Under the unconditional measure one is positive (grasp$\,-\,$free, B$\,-\,$A $+5.5$\pp\ci{+1.6}{+9.3}) and one is negative (release, B$\,-\,$A, $-6.9$\pp\ci{-12.0}{-1.6}).
This B is also more fragile than C in free motion ($+5.5$\pp\ci{+2.0}{+9.1}, conditional).

For seed 43, relative to free motion, the grasp and release of B do not differ from those of C, which removes the same weight from free motion ($+1.8$\pp\ci{-2.5}{+5.9} and $+1.6$\pp\ci{-4.0}{+7.3}, conditional).
H1's prediction thus holds in part for one training seed and not for the other.
Averaged over the two seeds, three of the eight contrasts are positive under the conditional measure.
Under the unconditional measure none of the averaged contrasts is positive, and release, B$\,-\,$A is negative ($-3.4$\pp\ci{-6.3}{-0.3}; \cref{tab:h1con}).

Halving the weight of free motion (D) makes free motion more fragile than in A for seed 42 ($+7.0$\pp\ci{+3.9}{+10.0}, conditional) but not for seed 43 ($+1.0$\pp\ci{-1.9}{+3.8}).
For neither seed does it make free motion more fragile than the grasp (free$\,-\,$grasp, D$\,-\,$A, $+1.2$\pp\ci{-3.0}{+5.5} and $-7.1$\pp\ci{-10.8}{-3.3}).
Loss weights thus act on the whole episode here, and this test may miss a phase-local effect.

Under the unconditional measure, the weakest model of each seed loses less than A, because many of its unpushed branches already fail.
For seed 42, D$\,-\,$A is $-6.6$\pp\ci{-10.7}{-2.5} in free motion; for seed 43, B$\,-\,$A is $-18.5$\pp\ci{-24.0}{-12.9} at the approach.

\subsection{H2: on-the-spot correction near objects}
\label{sec:supp-h2}
Near an object the wrist camera shows any misalignment large and clear, and the policy may fix it at its next query.
In free motion an offset may instead persist or grow~\cite{rossbagnell,simchowitz}.
If this asymmetry hides the cost of errors at the grasp, then delaying the feedback after a push should hurt the grasp and the release more than free motion.

\paragraph{Delayed feedback.}
We add a delayed branch to each branch of the breaking measure (Sec.~3.2 and Fig.~2b of the main paper).
After the chunk it replays the next 8 actions of N, so the policy observes the scene 0.4\,s later than normal.
The \emph{delay cost} of a phase is its perturbation loss with delayed feedback minus that with normal feedback.
The \emph{H2 contrast} is the mean delay cost at the grasp and the release minus that in free motion.
In task 5, which has no release start, it is the grasp minus free motion.

The delay costs little in every phase (\cref{fig:supp-why}c, \cref{tab:h2}): $+2.9$\pp in free motion, $+1.5$ at the approach, $+0.7$ at the grasp and $+1.8$ at the release, for the larger push.
Per policy it reaches $+3.8$\pp (\groot, free motion, push 1.0).
The H2 contrast is $-1.4$\pp\ci{-3.1}{+0.3} for the larger push, within $\pm5$\pp and of the opposite sign to the prediction.
For the smaller push it is $-0.7$\pp, also within $\pm5$\pp.

The H2 contrast lies between $-2.2$ and $+2.0$\pp for every VLA and push size.
The equal-weight mean of the per-cell contrasts, which does not favor cells with few outcome changes, is $-1.1$\pp\ci{-3.2}{+1.1} at push 0.5 and $-1.4$\pp\ci{-3.8}{+1.0} at push 1.0.
For the two WAMs the H2 contrast is $-1.7$ and $-2.0$\pp (\cosmos) and $-2.7$ and $-5.2$\pp (\rynn) at push 0.5 and 1.0, again of the opposite sign to the prediction.
No interval of the six policies reaches $+10$\pp.

The intervals lie within $\pm5$\pp for \pizf at both push sizes and for \oft and \groot at push 0.5.
They reach beyond it for \piz at both sizes and for \oft and \groot at push 1.0, so for these policies a difference beyond $\pm5$\pp is not excluded.
For the two WAMs the intervals lie within $\pm5$\pp for \cosmos at both push sizes and reach beyond it, on the side opposite to the prediction, for \rynn.

\paragraph{Hand offsets.}
\Cref{tab:offset} shows how far the hand moves back once the policy looks again (\cref{fig:supp-why}c, bottom, and d).
At push 1.0 the median offset from N is 4.1 to 4.4\,cm at step $e$ and 4.2 to 4.4\,cm 8 steps later with normal feedback.
\Cref{tab:offset} counts all pairs; \cref{fig:supp-why}c and d leave out the 204 release pairs whose unpushed branch ends within $e{+}8$ steps of the start.

With normal feedback the offset falls below 0.8 of its value at step $e$ in 21\% of the free-motion pairs, 18\% of the approach pairs, 6\% of the grasp pairs and 13\% of the release pairs.
With delayed feedback it does so in 0 to 5\%.
With normal feedback the grasp has the lowest share for every policy (3 to 10\%).
Within 0.4\,s of the re-observation the hand thus rarely moves back, and no more often near objects than in free motion.

\paragraph{Wrist image held after the push.}
The delayed branch withholds every input for 0.4\,s; a narrower test withholds only the close-up view on which H2 rests (\cref{tab:fw}).
From every start of the breaking measure we run two more kinds of branch: W, without a push, and PW, with each of the four pushes of size 1.0.
In both, every query in the 8 steps after the chunk (steps $s{+}e$ to $s{+}e{+}7$; one query for \oft and \groot, two for \piz and \pizf) receives the wrist image of the start $s$.
The third-person image and the robot state are updated as usual.

W and PW draw the noise of N.
On the bit-exact tasks, W thus differs from N, and PW from P, only through the held wrist image and the small differences in the policy's output of \cref{sec:supp-noise}.
A branch WZ, run like W but with nothing held, repeats N's outcome in 157 of 159 starts, the other two on tasks whose rendering is not bit-exact.
It repeats N's actions exactly in 97 of the 101 starts on the bit-exact tasks.
Without a push, the success of N and W differs by at most 1.0\pp in any phase.

After a push, the cost of the held image is the perturbation loss with the held image (W minus PW) minus that with live images (N minus P).
It is $+2.3$\pp\ci{+0.8}{+3.7} in free motion, $+2.6$\pp\ci{+1.0}{+4.2} at the approach, $+0.2$\pp\ci{-1.0}{+1.5} at the grasp and 0.0\pp\ci{-0.5}{+0.5} at the release.

H2 predicts a larger cost at the grasp and the release than in free motion.
The cost is smaller there ($-2.4$\pp\ci{-4.3}{-0.5}), with a negative estimate for every policy ($-0.7$ to $-3.5$\pp, no single interval excluding zero).
The same contrast on the six bit-exact tasks is $-2.4$\pp\ci{-4.8}{-0.1}.
At the approach the cost does not differ from that in free motion ($+0.5$\pp\ci{-1.5}{+2.5}).

\paragraph{Interpretation.}
After a push the policies command a correction from the wrist image, and holding the image removes this command (Sec.~5 of the main paper).
The delay and the held wrist image cost little on average because the correction is slow: 0.4\,s without it matters only where enough time is left for it to act.

Resolved by the time from the first re-observation to the closure of the unpushed branch, the delay costs $+12.4$\pp\ci{+8.6}{+16.3} when this time is 0.5--1.25\,s.
This cost is positive for every policy (\oft $+14.6$, \groot $+14.8$, \pizf $+10.6$ and \piz $+9.3$\pp, the last with an interval that includes zero).
By comparison, the delay costs $+2.1$\pp at the approach and about zero more than 2\,s before the closure.
Holding only the wrist image costs $+6.7$\pp\ci{+1.5}{+11.7} in the same window.

\subsection{H3: grasp failures are sealed in the approach}
\label{sec:supp-h3}
If a failed grasp is decided before the hand reaches the object, the grasp itself would look uncorrectable while earlier steps carry the leverage.
H3 is tested in two ways.

\paragraph{Finer fixing windows.}
For three of the policies, \oft, \pizf and \rynn (nine cells), the finer windows of Sec.~4.3 of the main paper test H3 on the base failures.
If a failed grasp is decided before contact, windows from the late approach on should learn no more than the grasp window, while the free motion before them still learns.
On all base failures, the first-object windows 1.2 and 0.4\,s before the closure learn about as much as free motion and the grasp window (10.7 and 9.1\pp, against 12.0 and 7.0\pp).

Of the base failures, 82\% occur at the second object, which a first-object window reaches only by changing the rest of the run (\cref{sec:supp-mech-fix}).
On the failures at the first object itself (70 in 8 cells), the two windows learn $+1.4$ and $+0.8$\pp, against $+14.3$ and $+14.0$\pp in the free motion before them.
The differences are $-16.3$\pp\ci{-31.3}{-1.2} and $-14.8$\pp\ci{-30.1}{+0.4}.
At the second object, every window from 1.2\,s before the closure on learns $-2.5$ to $+2.1$\pp, against 21.8\pp in the free motion before it.

On first attempts alone, the windows 1.2 and 0.4\,s before the closure learn $+9.1$ and $-5.7$\pp (neither significant), significantly less than free motion (by 11.4 and 33.3\pp).
With \piz and \cosmos added (15 cells; \cref{tab:attempt}), first attempts on the second object learn $+12.8$\pp\ci{+3.5}{+22.0} 1.2\,s before the closure, as much as free motion (difference $0.0$\pp\ci{-10.1}{+10.0}).
At 0.4\,s before the closure they learn $+1.5$\pp\ci{-3.0}{+6.1}, 15.0\pp\ci{0.6}{29.4} less than free motion.

\paragraph{Pushed failures.}
Most failures are not sealed in this sense.
Where the unpushed branch fails, a push of size 1.0 lets 37 to 61\% of the pushed branches succeed, depending on the phase (the fewest at the approach).
In addition, 97\% of the 198 failing initial states with at least ten such branches succeed after at least one push, a median of half of their branches (four VLAs, ten tasks).

\paragraph{Steering the hand.}
For \groot and \oft on tasks 5 and 7, a reference grasp pose relative to the target object is taken from a separate development set.
During 8 steps early in the approach (1.0 to 0.65\,s before the closure) or late (from the closure on), each step adds $\gamma\,\mathrm{clip}(\Delta/5\,\mathrm{cm},\pm0.3)$ to the commanded XY position.
Here $\Delta$ is the remaining offset to the reference and $\gamma$ the strength of the correction.

Further conditions correct only the height, only the orientation or only the closure timing, or add one of these to early XY correction.
Every condition, including no correction, re-plans at the same steps.
The check uses 20 initial states per task beyond the official 50.
Of the 80 policy--initial-state units, 14 have no closure that meets the window rule, which leaves 33 initial states per policy (\cref{tab:h3}).

Without correction, \oft succeeds from every one of its initial states and \groot in 98\% (task 5) and 72\% (task 7) of its evaluations.
The check can therefore show harm but hardly any recovery.
Early XY correction significantly lowers success, from 92.5\% to 62.1\% (\cref{fig:supp-why}e), in every policy--task cell.
No added compensation of height, orientation or closure timing restores it, and steering from the closure on costs 3\pp.

On \piz, \pizf, \groot and \oft over all ten tasks (1{,}893 policy--initial-state units, strengths $\gamma\in\{0.5,1,1.5\}$), a selector uses two features of the early approach to choose between early and late correction.
It chooses early correction for 87 units, reduces the error of predicting which timing does better by 0.22\% relative to the training mean, and gains nothing over always correcting late ($+0.06$\pp\ci{-0.58}{+0.25}) or over no correction ($+0.13$\pp\ci{-0.86}{+0.82}).

\section{Real-robot perturbations}
\label{sec:supp-real}
\begin{figure}[t]
\centering
\includegraphics[width=\linewidth]{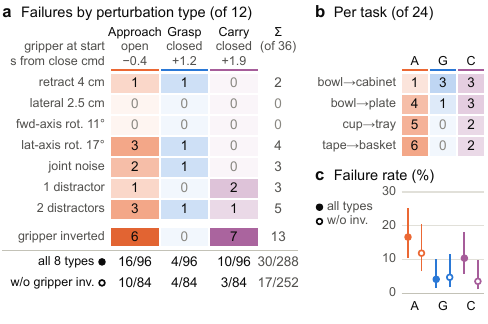}
\caption{\textbf{Real-robot perturbations: the approach led to the most failures.}
(a)~Failures by perturbation and phase, pooled over tasks (of 12); hue: phase; shade: failure rate (one scale for all cells).
(b)~Failures per task (of 24).
(c)~Failure rate with Wilson intervals; filled: all types ($n=96$), open: without the inverted gripper ($n=84$).}
\label{fig:supp-real}
\end{figure}

The real-robot rollouts of the main paper (Sec.~4.1) use \pizf fine-tuned on a bimanual Franka (\cref{fig:supp-real}).
The policy moves the left arm in four tasks: place the green bowl on top of the cabinet, the gray bowl on the green plate, the cup on the tray, and the tape in the green basket.
It outputs actions at 20\,Hz and executes 10 of them (0.5\,s) per query; the arm controller runs at 100\,Hz.

One natural rollout per task was recorded; it is taken as a success, without an operator's label.
Each perturbed rollout replays the natural rollout up to a fixed policy cycle and executes the perturbation there as one cycle of 0.5\,s instead of the policy's actions.
The policy then acts from the resulting state.
The operator labels the outcome, or the episode ends at the cycle limit (40 cycles).

The fixed cycle lies in the approach (cycle 4 or 5 of the natural rollout, depending on the task), at the grasp (cycle 7 or 8) or while the object is carried (cycle 8 to 10).
Relative to the first close command of the natural rollout, the approach cycle starts 0.25 to 0.5\,s before it, the grasp cycle 1.05 to 1.5\,s after it and the carry cycle 1.7 to 2.5\,s after it.
These times count executed 20\,Hz actions; on the robot a cycle took about 0.65\,s, with pauses of 0.5 to 0.9\,s between cycles.
The header of \cref{fig:supp-real}a gives, per phase, the measured gripper state at the start of the cycle and the median start over the tasks, in seconds from the first close command.

The gripper is commanded closed throughout the grasp and the carry cycle.
The measured gripper closes 0.75 to 1.5\,s after its first close command, so the approach cycle ends before the fingers close and the grasp cycle starts after they have closed.
During the grasp cycle the natural rollout lifts the object and moves the hand by 10 to 14\,cm, against 1 to 3\,cm during the approach cycle.
Because the perturbation replaces the policy's actions for that cycle, a perturbed hand at the grasp and while carrying also misses this motion.

In three of the four tasks the approach cycle contains the first close command of the natural rollout.
p01--p04 and p06 hold the gripper command at its value at the start of the cycle: open at the approach, closed at the grasp and while carrying.
In these three tasks they thus also delay the first close command until the policy acts again.
p05 holds the inverted value, and during p07 and p08 the policy keeps acting while the objects are moved.

\paragraph{Perturbations.}
\Cref{tab:real} defines the eight perturbations, and the rows of \cref{fig:supp-real}a give them short names with the nominal sizes of p01--p04.
p01--p06 are executed by the system, and the logs record their commanded size.
From the measured hand positions, p01 moved the hand by 2.4 to 4.0\,cm (median 3.2) and p02 by 1.4 to 2.4\,cm (median 1.8), a median 20\% and 26\% less than commanded.

The retraction p01 moves the hand back along the gripper axis, which is tilted 30 to 38$^\circ$ from the vertical at these phases, so it moves the hand mostly upward.
The lateral shift p02 is horizontal and is the perturbation closest to our pushes.
p07 and p08, which move one or two non-target objects, were applied by hand while the policy kept acting, so neither their timing nor their size is logged.
Each perturbation was run three times per task and phase, which gives 288 rollouts.

\paragraph{Failures.}
Perturbations at the approach caused 16 failures, at the grasp 4 and while carrying 10 (of 96 each).
Of the 30 failed rollouts, 25 reached the cycle limit and 5 were marked as failures by the operator.
The inverted gripper command (p05) caused 13 of the 30 failures, 6 at the approach and 7 while carrying; without it, the counts are 10, 4 and 3 of 84.
The lateral shift (p02) caused no failure in its 36 rollouts (\cref{tab:real}).
In \cref{fig:supp-real}a, $\Sigma$ sums the three phases, and the last two rows give the totals over all eight perturbations and without p05.

Of the other 10 failures at the approach, 6 come from p01--p04 and p06 in the three tasks where they delay the first close command (45 rollouts).
None come from them in the fourth task (15 rollouts), and 4 come from p07 and p08.
Per task, the approach caused 1, 4, 5 and 6 failures (of 24) in the four tasks above, the grasp 3, 1, 0 and 0, and carrying 3, 3, 2 and 2.
The approach is thus the most fragile phase in three of the four tasks; without the inverted gripper it leads in two and ties in one (\cref{fig:supp-real}b).

In failure rate, approach minus grasp is $+12.5$\pp\ci{3.9}{21.6} ($p=0.008$) and approach minus carry $+6.3$\pp\ci{-3.6}{+16.1} ($p=0.23$).
Without the inverted gripper they are $+7.1$\pp\ci{-1.5}{+16.3} ($p=0.17$) and $+8.3$\pp\ci{0.0}{17.3} ($p=0.08$).
The intervals are Newcombe intervals, and the $p$-values come from exact permutation tests within task and perturbation type.
The Wilson intervals of \cref{fig:supp-real}c treat rollouts as independent; they are optimistic, because repeats share a replayed start.
Without paired unperturbed runs from the same replayed starts, these rollouts are a check of direction, not a measurement of the size of the effect.

\paragraph{Logs and recordings.}
For p05, the natural and the inverted gripper command of the perturbed cycle are logged with the same values in all 36 rollouts: closed throughout in the approach and open throughout at the grasp and while carrying.
The logs thus do not show the command that the inversion replaced.
For the gray-bowl task, the log of the natural rollout keeps the 100\,Hz controller commands but not the 20\,Hz policy actions, and so do the replayed cycles of its 72 perturbed rollouts.

In a few recordings an object is already at its goal when the recording starts, and one rollout labeled a success does not lift its object.
All counts use the outcomes as labeled, and success is binary.

\end{document}